%% file: main.tex
\pdfoutput=1
\documentclass[10pt,twocolumn,letterpaper]{article}

\usepackage[pagenumbers]{cvpr}

\input{preamble}

\usepackage{colortbl}
\usepackage{multirow}
\definecolor{cvprblue}{rgb}{0.21,0.49,0.74}
\usepackage[pagebackref,breaklinks,colorlinks,allcolors=cvprblue]{hyperref}
\usepackage{xspace}
\usepackage{tikz}
\newcommand{\modelname}{\textnormal{\textsc{IDFormer}}\xspace}
\usepackage{xcolor}
\def\confName{CVPR}
\def\confYear{2027}

\title{Learning Affinities, Optimizing Identities: \\ Minimum Cost Multicut for 3D Object Mapping}
\author{
Yutong Chen$^{1}$ \quad
Shaoxuan Yuan$^{2}$\textsuperscript{*} \quad
Nikolai Kalischek$^{3}$ \quad
Sergey Prokudin$^{1}$ \quad
Siyu Tang$^{1}$ \\
$^{1}$ETH Zurich \qquad $^{2}$CUHK \qquad $^{3}$Google
}

\begin{document}
\input{figs/teaser}
{\renewcommand{\thefootnote}{*}\footnotetext{Work done during an exchange program at ETH Zurich.}}
\input{sec/0_abstract}
\input{figs/figure-method}
\input{sec/1_intro}
\input{sec/2_related}
\input{sec/3_method}
\input{sec/4_experiments}
\input{sec/5_Conclusion}
\input{sec/6_acknowledgments}

{
    \small
    \bibliographystyle{ieeenat_fullname}
    \bibliography{main}
}

\input{supplementary}

\end{document}

%% file: preamble.tex
\usepackage{afterpage}

%% file: figs/teaser.tex
\twocolumn[{%
  \renewcommand\twocolumn[1][]{#1}
  \vspace*{-5mm}
  \maketitle
  \vspace{-12mm}
  \begin{center}
    \begin{tikzpicture}
      \node[anchor=south west, inner sep=0] (img) at (0,0) {
        \includegraphics[width=0.9\linewidth, trim={0cm 0 0cm 0cm}, clip]{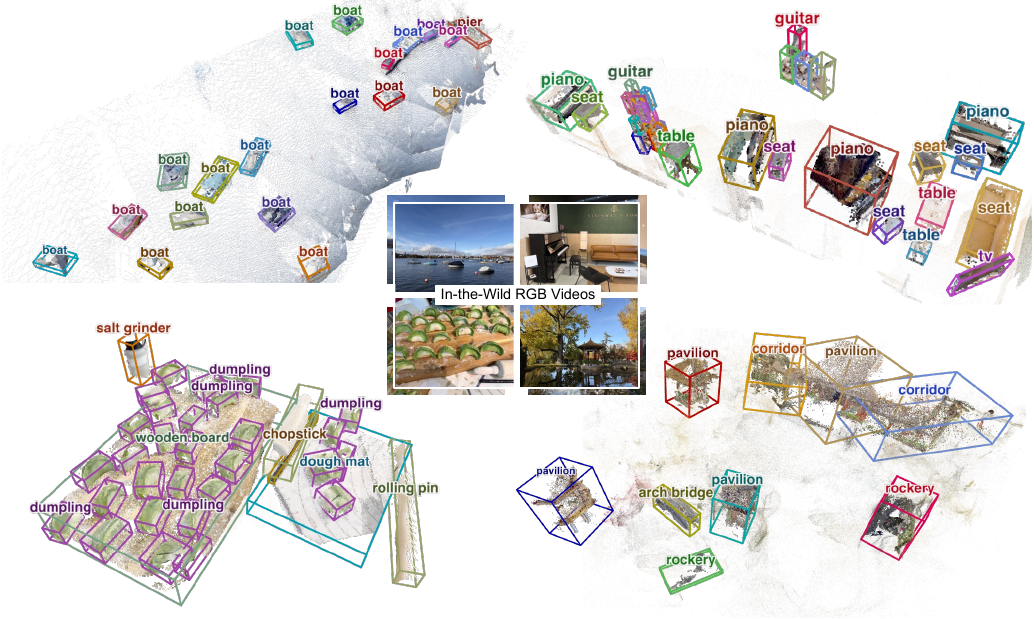}
      };
      \begin{scope}[x={(img.south east)}, y={(img.north west)}]
        \tikzset{
          scenetag/.style={
            font=\footnotesize\rmfamily\bfseries,
            text=black!85,
            inner sep=0pt
          }
        }
        \node[scenetag, anchor=north west] at (0.01, 0.96) {Outdoor Harbor};
        \node[scenetag, anchor=north east] at (0.99, 0.96) {Music Studio};
        \node[scenetag, anchor=south west] at (0.01, 0.04) {Kitchen Counter};
        \node[scenetag, anchor=south east] at (0.99, 0.04) {Outdoor Garden};
      \end{scope}
    \end{tikzpicture}
    \vspace{-3mm}
    \captionof{figure}{\textbf{Our open-vocabulary framework recovers a labeled point cloud and a 3D bounding box for every object in a video.} It associates per-frame 2D proposals into consistent identities with a minimum cost multicut optimization over affinities learned by \modelname.}
    \label{fig:teaser}
  \end{center}
}]

%% file: sec/0_abstract.tex
\begin{abstract}
\par\vspace{-6pt}\noindent

3D object mapping---parsing multi-view RGB observations of a static 3D environment into persistent, localized object entities---is central to spatial intelligence. Recent research efforts increasingly train large end-to-end models on curated 3D instance annotations, yet these models often struggle to generalize to unseen environments. Even proprietary frontier vision-language models can miss objects or fail to consistently associate identities across views in cluttered scenes. Instead of relying on monolithic end-to-end learning, we show that the core of this task can be formulated as a structured combinatorial problem. Specifically, given per-frame object masks extracted by off-the-shelf image detectors, we establish consistent identities by framing multi-view association as a Minimum Cost Multicut problem: solving for a globally coherent partition over an undirected graph whose nodes represent individual masks and whose edges are weighted by pairwise affinities. To supply the multicut optimization with unbiased affinity estimates, we introduce a novel transformer model that jointly processes appearance and geometric cues from multi-view 2D observations. Despite being trained solely on synthetic indoor data, this model generalizes reliably to out-of-domain scenes. Optimizing multicut over the predicted affinities achieves significantly better clustering than prior heuristic-based methods. Finally, pairing our identity association method with modern off-the-shelf image detectors achieves state-of-the-art zero-shot performance on downstream 3D instance segmentation and bounding box estimation, even outperforming a frontier VLM-based pipeline. Our results demonstrate that when a task possesses clear mathematical structure, combining learned local perception with principled global optimization offers a compelling alternative to scaling up end-to-end 3D training. Project page: \href{https://multicut-3dobjmap.github.io/}{\texttt{multicut-3dobjmap.github.io}}

\end{abstract}

%% file: figs/figure-method.tex
\begin{figure*}[ht!]
    \centering
    \includegraphics[width=1\linewidth]{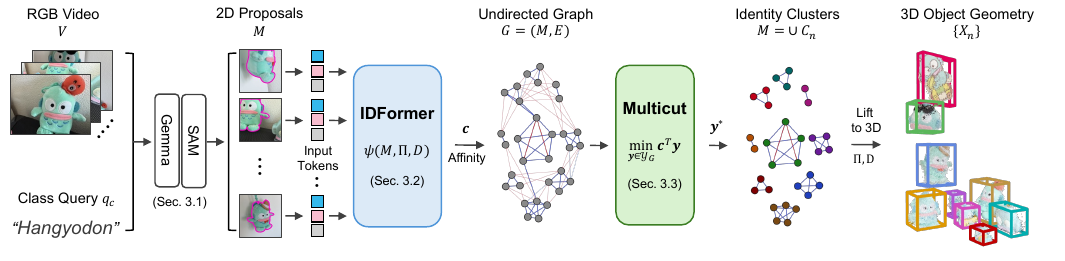}
    \caption{\textbf{Overview.} Given an RGB video and an open-vocabulary query, we first employ Gemma 4~\cite{gemmateam2026gemma4technicalreport} and SAM 3~\cite{carion2025sam3segmentconcepts} to propose per-frame 2D masks $M$ (Sec.~\ref{sec:proposals}). Next, we introduce \modelname{} $\psi$ to jointly process appearance, context, and geometric tokens across multi-view proposals and predict pairwise affinities $\mathbf{c}$ (Sec.~\ref{sec:affinity}), forming a graph $G = (M, E)$ with attractive (blue) and repulsive (red) edges. Then, we solve a minimum cost multicut ($\min_{\mathbf{y}\in\mathcal{Y}_G} \mathbf{c}^\top \mathbf{y}$) to obtain a globally consistent partition $\mathbf{y}^*$ into disjoint identity clusters $\{C_n\}$ (Sec.~\ref{sec:mcut}). Finally, we lift each cluster via estimated cameras $\Pi$ and depths $D$ into 3D object point clouds and bounding boxes.}
    \label{fig:method}
\end{figure*}

%% file: sec/1_intro.tex
\section{Introduction}
\label{sec:intro}

Humans instinctively map visual observations into persistent, object-centric 3D representations of their surroundings. In machine perception, this capability can be approached via open-vocabulary 3D instance segmentation and 3D bounding box estimation from RGB videos. Given an input video and arbitrary text queries, a model must recognize and localize all target instances in a global 3D coordinate frame. This task couples semantic visual perception with 3D spatial reasoning, and becomes particularly challenging when scenes contain numerous objects with similar appearances or tight spatial proximity.

Following the broader shift toward end-to-end learning, a growing body of work addresses this task by training monolithic networks with curated 3D scene annotations. Built upon feed-forward 3D reconstruction backbones~\cite{wang2025vggt,must3r_cvpr25,keetha2026mapanything,wang2026pi3}, these models take RGB sequences as input and directly predict 3D segmentations or bounding boxes in a single forward pass~\cite{li2025iggt,qu2026segvggt,cao2026vggtdet,yang2026mapdet3d,zust2025panst3r}.
Fine-tuned on indoor annotations, open-source models~\cite{qu2026segvggt,cao2026vggtdet,zust2025panst3r} achieve promising results on closed-vocabulary benchmarks. However, adapting them to open-vocabulary categories across diverse environments is difficult due to scarce 3D training data. Meanwhile, proprietary frontier Vision-Language Models (VLMs), such as GPT-6 Astra~\cite{openai_gpt6_astra_2026}, demonstrate remarkable spatial understanding and increasingly serve as a formidable benchmark across vision tasks. With a dedicated pipeline adaptation, we find it outperforms open-source zero-shot baselines by a large margin. Nevertheless, running its standard API costs $\$419$ across 147 test sequences. Moreover, as a closed proprietary model, its behavior remains opaque, occasionally producing unpredictable missed detections and identity-mixing errors in complex scenes. %

In this paper, we offer an alternative perspective: rather than relying on monolithic end-to-end learning, the core of RGB-based 3D object perception can be formulated as a structured combinatorial problem. Specifically, we decompose the task into two stages: per-frame 2D instance detection and global cross-view identity association. For the first stage, pairing the open-vocabulary recognition of Gemma 4~\cite{gemmateam2026gemma4technicalreport} with the promptable segmentation of SAM 3~\cite{carion2025sam3segmentconcepts} yields accurate, identity-agnostic 2D object masks in individual frames, supplying reliable per-view proposals for global spatial reasoning.

Once candidate object masks are detected in individual frames, the central puzzle is to group these identity-agnostic 2D proposals into coherent identity clusters. This task is non-trivial since the number of objects is unknown a priori, and large viewpoint shifts, partial occlusions, and visually similar instances make cross-view matching cognitively demanding even for humans. Rather than relying on ad-hoc merging heuristics, we cast cross-view association directly as a minimum cost multicut problem~\cite{chopra1993partition,keuper2015efficient}. Concretely, we represent per-view masks as nodes in an undirected graph weighted by pairwise affinity scores, solving for a globally consistent partition that groups nodes with positive affinities while separating those with negative affinities, subject to cycle consistency constraints.

Multicut optimization requires affinities to model both attractive and repulsive forces. Existing association methods, however, largely depend on hand-crafted criteria based on 3D geometric overlap~\cite{boxer2026}, multi-view consensus~\cite{yan2024maskclustering}, semantic feature similarity~\cite{carion2025sam3segmentconcepts,pan2026v2sam}, or combinations thereof~\cite{tang2025onlineanyseg,xu2024esam}. As these rigid rules rely on accurate 3D geometry or hand-tuned thresholds, they often skew towards over-merging, over-splitting, or discarding valid observations. In contrast, we introduce \modelname, a multi-view transformer that learns to estimate pairwise identity affinities directly from multi-view observations. \modelname encodes appearance and geometric cues from multiple 2D observations, jointly reasons over them via cross-view attention layers, and predicts pairwise affinities using a shared MLP head. Trained solely on synthetic indoor data, \modelname generalizes reliably to unseen datasets, outperforming prior heuristics and learning-based classifiers in pairwise classification and identity clustering when paired with minimum cost multicut.

By pairing off-the-shelf 2D detectors with \modelname and minimum cost multicut, our modular framework achieves strong performance on downstream 3D instance segmentation and bounding box estimation across both indoor and outdoor scenes. In a zero-shot setting, it establishes state-of-the-art results among open-source methods and consistently outperforms a dedicated pipeline built on proprietary GPT-6 Astra~\cite{openai_gpt6_astra_2026}, demonstrating that exploiting combinatorial structure offers a compelling, data-efficient alternative to scaling end-to-end 3D training. In summary, our main contributions are:
\begin{itemize}
    \item We formulate multi-view 3D object identity association as a minimum cost multicut problem, enabling globally consistent 3D clustering without heuristic thresholds or predefined object counts.
    \item We introduce \modelname, a multi-view transformer trained solely on synthetic indoor data that predicts both attractive and repulsive affinities and generalizes reliably out of domain.
    \item We achieve state-of-the-art zero-shot performance on indoor and outdoor 3D perception benchmarks, surpassing both open-source models and a frontier VLM pipeline, and open-source our code.
\end{itemize}

%% file: sec/2_related.tex
\section{Related Work}
\label{sec:related}
\noindent\textbf{End-to-End 3D Object Mapping Models.} Many 3D object mapping methods train monolithic models to directly predict objects from multi-view RGBs~\cite{li2025iggt,qu2026segvggt,cao2026vggtdet,zust2025panst3r,yang2026mapdet3d} or explicit 3D points~\cite{xia2026fire3d,Schult23ICRAmask3d,qu2025segdino3d,SpatialLM}. Building upon feed-forward geometry transformers~\cite{wang2025vggt,wang2026pi3,must3r_cvpr25}, IGGT~\cite{li2025iggt} trains an auxiliary head to predict instance-level features for post-hoc clustering, and others~\cite{qu2026segvggt,cao2026vggtdet,zust2025panst3r,yang2026mapdet3d,xia2026fire3d} attach DETR-style decoders~\cite{carion2020detr} to decode fixed sets of learned queries into 3D boxes or object segmentations. Despite their promise, open-source models generalize poorly beyond indoor scenes, and their bounded model capacity restricts inputs to short videos with a limited number of objects. While proprietary frontier VLMs like GPT-6 Astra~\cite{openai_gpt6_astra_2026} exhibit strong spatial reasoning, they are closed-source, prohibitively expensive to query on long videos, and struggle to disambiguate visually similar instances across views. In contrast, we leverage open-source 2D visual experts within a principled optimization framework, achieving superior scalability and generalization over end-to-end models.

\noindent\textbf{Lifting 2D Proposals to 3D Objects.} Another line of RGB-based 3D object mapping decomposes the task into two stages: extracting per-frame 2D implicit features or explicit detections using 2D foundation models~\cite{carion2025sam3segmentconcepts,oquab2024dinov2}, and subsequently lifting this 2D evidence into consistent 3D object representations.
To address the second stage, some methods~\cite{bhalgat2023contrastive,panopticlift,zhai2025panogs,li2025instancegaussian} use 2D supervision to optimize a 3D neural field per scene. This per-scene optimization is time-consuming, and its quality depends on an accurate 3D reconstruction.
Some online methods~\cite{xu2024esam,tang2025onlineanyseg,wang2026onlinesegany,li2024masa} measure pairwise mask similarities, either learned or from foundation-model features, and merge each new 2D observation into an existing object whenever the similarity exceeds a hand-tuned threshold.
Similarly, Boxer~\cite{boxer2026} projects per-frame 2D boxes to 3D boxes and merges them globally based on 3D IoU thresholds. These heuristic greedy-merging strategies are highly sensitive to threshold tuning and fail when pairwise similarity estimates are noisy.

A more reliable alternative uses 3D geometric proximity to reach a global consensus. For example, MaskClustering~\cite{yan2024maskclustering} measures mask affinity via multi-view consensus and iteratively merges masks, while other work~\cite{zhao2026mv3dis,nguyen2025any3dis,guo2024sam-graph,yin2024sai3d} groups 3D points guided by 2D masks. However, these methods assume accurate 3D scans as input and cannot process objects whose geometry estimation is unreliable. Moreover, their hand-crafted affinity and merging procedures require a number of hand-tuned parameters. In contrast, we resolve multi-view identity association by framing it as a structured combinatorial problem with a single optimization objective, and introduce a novel transformer architecture to learn the affinity, reducing the need for manual thresholds or scheduling heuristics.

\noindent\textbf{The Minimum Cost Multicut Problem.}
The minimum cost multicut problem~\cite{chopra1993partition,bansal2004correlation} formulates clustering as finding a graph partition that minimizes total cut costs subject to cycle constraints. In computer vision, multicut has proven effective for image decomposition~\cite{keuper2015efficient}, 3D points decomposition~\cite{kirillov2017instancecut,zhang2024freepoint}, multi-person  tracking~\cite{tang2016multi,insafutdinov2017arttrack,tang2017multiple}, and 3D pose estimation~\cite{Pishchulin2016deepcut}. To our knowledge, we are the first to formulate multi-view mask identity association from RGB videos as a minimum cost multicut problem. To provide affinities for multicut, previous multicut-based methods compute pairwise similarities using pretrained features~\cite{zhang2024freepoint}, fit a logistic regression model on pair-wise hand-crafted features~\cite{Pishchulin2016deepcut,tang2016multi} or use a CNN to process every stacked image pair~\cite{tang2017multiple}. In comparison, we propose a transformer-based architecture that jointly encodes all nodes into context-aware features and predicts pairwise affinities in a single forward pass. This architecture integrates multi-view context directly into affinity estimation. Although multicut optimization is NP-hard, efficient approximate GPU solvers~\cite{abbas2022rama} achieves empirically near-optimal results in practice.

%% file: sec/3_method.tex
\section{Method}

Given an RGB video $V\in \mathbb{R}^{T\times H\times W \times 3}$
of a static 3D scene and an open-vocabulary class query $q_c$, our goal is to identify and localize all target objects as a set of 3D geometric proxies $\{X_n\}$ in a shared global coordinate frame:
\begin{equation}
\label{eq:goal}
    (V, q_c) \mapsto \{X_n\}_{n=1}^{N},
\end{equation}
where each proxy $X_n$ is represented either as a 3D point cloud or a 3D bounding box (3DBB), and the total number of instances $N$ is \emph{unknown a priori}.

Rather than relying on end-to-end architectures~\cite{li2025iggt,qu2026segvggt,cao2026vggtdet,xia2026fire3d}, we decouple local visual perception from global identity association (Fig.~\ref{fig:method}). First, we extract per-frame 2D mask proposals and 3D scene geometry using off-the-shelf foundation models (Sec.~\ref{sec:proposals}). Next, we associate multi-view 2D proposals with persistent object identities. We formulate this as a graph partitioning problem: we develop \modelname to jointly reason over all proposals to predict pairwise affinities (Sec.~\ref{sec:affinity}), which are then globally resolved via minimum cost multicut optimization (Sec.~\ref{sec:mcut}).

\subsection{2D Observation Proposals and 3D Geometry}
\label{sec:proposals}

To obtain candidate object 2D regions across input frames, we extract a set of $K$ per-frame 2D instance masks $M = \{M_k\}_{k=1}^{K}$ matching the query $q_c$. We prompt Gemma 4~\cite{gemmateam2026gemma4technicalreport} on each keyframe to detect 2D bounding boxes for $q_c$, which subsequently prompts SAM 3~\cite{carion2025sam3segmentconcepts} to yield precise 2D segmentation masks. In parallel, we estimate per-frame camera parameters $\Pi$ and dense depth maps $D$ from $V$ using an off-the-shelf 3D reconstruction backbone~\cite{wang2026pi3,wang2026vggtomega}.
\subsection{\modelname: Learning Identity Affinities}
\label{sec:affinity}

Because per-frame 2D detections are identity-agnostic across views, recovering coherent 3D objects requires partitioning the observation set $M$ into an unknown number of disjoint equivalence classes:
\begin{equation}
\label{eq:id_association}
    M = \bigsqcup_{n=1}^{N} C_n, \quad \text{with } C_i \cap C_j = \emptyset \quad (\forall i \neq j),
\end{equation}
where each cluster $C_n \subseteq M$ collects all 2D masks depicting the same physical 3D object. We cast this partitioning, separately for each class query, on a complete undirected graph $G = (M, E)$, whose nodes represent the 2D observations $M$ and whose edges $e = (u,v) \in E$ carry real-valued affinity scores $c_{uv} \in \mathbb{R}$, modeled as the logit-probability that $M_u$ and $M_v$ observe the same 3D instance ($c_{uv} > 0$ favors merging; $c_{uv} < 0$ favors separation).

Unlike previous approaches that score node pairs in isolation~\cite{carion2025sam3segmentconcepts,boxer2026,xu2024esam}, our \modelname{} ($\psi$) conditions affinity prediction on the entire observation graph (Fig.~\ref{fig:architecture_details}). Global context is helpful when two masks $M_u$ and $M_v$ share little or no direct spatial overlap, as a third bridging mask $M_w$ overlapping with both may help resolve their identity. Therefore, \modelname{} jointly encodes $K$ observations through multi-view attention blocks in a single pass before decoding pairwise edge logits. We provide architecture details in Supp.~\ref{sec:supp_networkarc} and ablation studies in Supp.~\ref{sec:supp_ablate}.
\input{figs/figure-networkarc}
\noindent\textbf{2D Proposal Tokenization.}
Each mask $M_k \in M$ is represented as a variable-length token sequence combining appearance, 3D geometry, and global image context. From a dilated bounding crop of $l$ patches around $M_k$, we extract DINOv2~\cite{oquab2024dinov2} patch features $\mathbf{x}^A$, sinusoidal 3D coordinate embeddings $\mathbf{x}^G$ unprojected via $(\Pi, D)$, and a binary mask-indicator embedding $\mathbf{x}^\alpha \in \mathbb{R}^{l \times d}$, where $d$ is the token dimension. Here we drop index $k$ for brevity. Projecting appearance and geometry via linear layers ($f_A, f_G$) yields unified crop tokens $\mathbf{x}^{\text{Crop}} = f_A(\mathbf{x}^A) + f_G(\mathbf{x}^G) + \mathbf{x}^\alpha$. We append global DINOv2 image tokens $\mathbf{x}^{\text{Img}}$ for scene context and a learnable node register token $\mathbf{x}^{\text{Reg}} \in \mathbb{R}^{1 \times d}$ that serves as the node's summary representation:
\begin{equation}
    \mathbf{x} = \left[ \mathbf{x}^{\text{Crop}} \,;\, \mathbf{x}^{\text{Img}} \,;\, \mathbf{x}^{\text{Reg}} \right].
\end{equation}

\input{figs/multicut_figs/multicut-explain}
\noindent\textbf{Alternating Attention.}
Inspired by VGGT~\cite{wang2025vggt}, we process the concatenated node sequences $\{\mathbf{x}_k\}_{k=1}^{K}$ through $L=6$ blocks alternating between three attention layers: (i) \emph{within-node local attention}, which restricts self-attention to each node $\mathbf{x}_k$ so that $\mathbf{x}_k^{\text{Reg}}$ aggregates cues of its own node; (ii) \emph{cross-node global attention} across all tokens of all $K$ nodes; and (iii) \emph{cross-node register attention} operating solely across the $K$ node registers $\{\mathbf{x}_k^{\text{Reg}}\}_{k=1}^{K}$. To inform cross-node register attention of explicit 3D spatial overlap and occlusion, we project sampled 3D points of each mask $M_u$ into camera $M_v$ using $(\Pi, D)$ and measure frustum containment, depth consistency, and mask hit rates. An MLP maps these bidirectional projection statistics into a per-head \emph{covisibility bias} added directly to the attention logits between $\mathbf{x}_u^{\text{Reg}}$ and $\mathbf{x}_v^{\text{Reg}}$ (see Supp.~\ref{sec:supp_networkarc} for exact parameterization).

\noindent\textbf{Affinity Head and Training.}
From the final node registers $\{\tilde{\mathbf{x}}_k^{\text{Reg}}\}_{k=1}^{K}$, we form a symmetric pairwise descriptor for every edge $(u,v) \in E$:
\begin{equation}
    \mathbf{f}_{uv} = \left[ \tilde{\mathbf{x}}_u^{\text{Reg}} + \tilde{\mathbf{x}}_v^{\text{Reg}} \,;\, \tilde{\mathbf{x}}_u^{\text{Reg}} \odot \tilde{\mathbf{x}}_v^{\text{Reg}} \,;\, |\tilde{\mathbf{x}}_u^{\text{Reg}} - \tilde{\mathbf{x}}_v^{\text{Reg}}| \right]
\end{equation}
where $\mathbf{f}_{uv} \in \mathbb{R}^{3d}$. We use an MLP to map it to the affinity logit $c_{uv} \in \mathbb{R}$. We train $\psi$ with binary cross-entropy loss against ground-truth pairwise identity labels.

\subsection{Global Identity Optimization via Multicut}
\label{sec:mcut}

Given the predicted affinities $c_{uv}$, prior partition methods typically use greedy edge contraction (Union-Find) over positive links ($c_{uv} > 0$)~\cite{xu2024esam,boxer2026,tang2025onlineanyseg}. Yet, greedy grouping is very brittle: a single false-positive edge suffices to erroneously merge distinct objects. Some methods design elaborate heuristic merging rules that trade recall for precision~\cite{yan2024maskclustering,yin2024sai3d,zhao2026mv3dis}. Instead, we approach identity grouping as a \emph{structured combinatorial} problem: minimum cost multicut~\cite{chopra1993partition,bansal2004correlation}. By minimizing a single global objective, it jointly reconciles attractive ($c_{uv} > 0$) and repulsive ($c_{uv} < 0$) evidence across the entire graph. Fig.~\ref{fig:multicut_explain5} illustrates this on a toy example, and Fig.~\ref{fig:multicut_examples} shows how multicut achieves more coherent clustering
than previous heuristic-based methods on real data.

Formally, we represent a partition of $G=(M, E)$ by a binary edge-cut indicator vector $\mathbf{y} \in \{0,1\}^{|E|}$, where $y_e = 1$ indicates that edge $e=(u,v)$ is cut (distinct objects) and $y_e = 0$ indicates a merge (same object). Interpreting $c_e = c_{uv}$ as the cost of cutting edge $e$, we seek the maximum-likelihood graph partition via the integer linear program:
\begin{align}
    & \min_{\mathbf{y} \in \{0,1\}^{|E|}} \quad  \sum_{e \in E} c_{e} y_{e} \label{eq:mcut_goal} \\
    \text{s.t.} \quad & y_{e} \le \sum_{e' \in \mathcal{C} \setminus \{e\}} y_{e'}, \quad \forall \mathcal{C} \in \text{cycles}(G), \; \forall e \in \mathcal{C}. \label{eq:mcut_condition}
\end{align}
Cutting a repulsive edge ($c_e < 0, y_e = 1$) reduces the objective, whereas cutting an attractive edge ($c_e > 0, y_e = 1$) incurs a penalty. Crucially, the cycle inequalities in Eq.~\eqref{eq:mcut_condition} enforce transitivity: an edge cannot be cut when its two endpoints remain connected through a path of uncut edges, so every feasible $\mathbf{y}$ defines a valid partition. We denote all valid multicuts by $\mathcal{Y}_G$. We solve Eqs.~\eqref{eq:mcut_goal}--\eqref{eq:mcut_condition} on the GPU using RAMA~\cite{abbas2022rama}, an efficient approximate primal-dual solver. Finally, the masks within each resulting cluster $C_n$ are unprojected via $(\Pi, D)$ to form the 3D object point clouds or bounding boxes $\{X_n\}_{n=1}^{N}$.

%% file: figs/figure-networkarc.tex
\begin{figure}[t!]
    \centering
   \includegraphics[width=\linewidth]{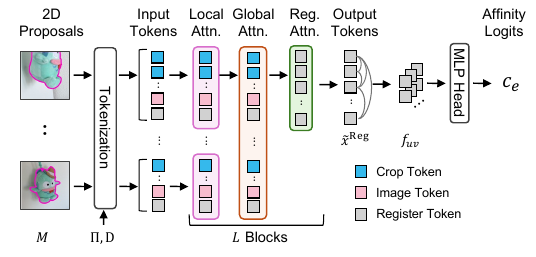}
    \caption{\textbf{Architecture} of \modelname{}. Given 2D proposals $M$ with estimated cameras $\Pi$ and depths $D$, each proposal is represented by a crop, image, and learnable register tokens. We feed all tokens through $L$ alternating attention blocks. Finally, we form pairwise features $\mathbf{f}_{uv}$ from the final-layer register tokens and apply a shared MLP head to predict affinity logits $c_e$.}
    \label{fig:architecture_details}
\end{figure}

%% file: figs/multicut_figs/multicut-explain.tex
\begin{figure*}[!ht]
  \centering
  \begin{minipage}[t]{0.210\textwidth}\centering
    \includegraphics[trim=20 24 13 24,clip,width=\linewidth]{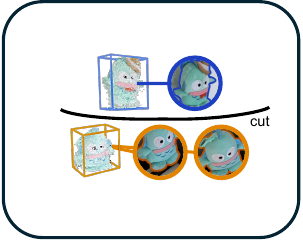}\par\vspace{3pt}
    \footnotesize $\vphantom{\mathbf{c}^{\top}\mathbf{y}^a}$\\ Ground-truth Identities\par
  \end{minipage}\hfill
  \begin{minipage}[t]{0.195\textwidth}\centering
    \includegraphics[trim=20 24 21 24,clip,width=\linewidth]{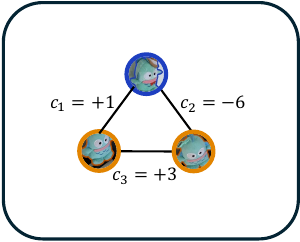}\par\vspace{3pt}
    \footnotesize $\mathbf{c} = (1,-6,3)$\\ Incoherent Affinities\par
  \end{minipage}\hfill
  \begin{minipage}[t]{0.195\textwidth}\centering
    \includegraphics[trim=20 24 21 24,clip,width=\linewidth]{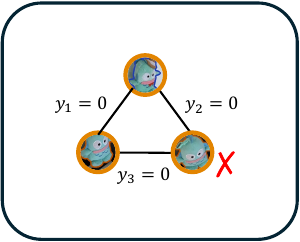}\par\vspace{3pt}
    \footnotesize $\mathbf{c}^{\top}\mathbf{y}^a = 0$\\ (a) Greedy contraction\par
  \end{minipage}\hfill
  \begin{minipage}[t]{0.195\textwidth}\centering
    \includegraphics[trim=20 24 21 24,clip,width=\linewidth]{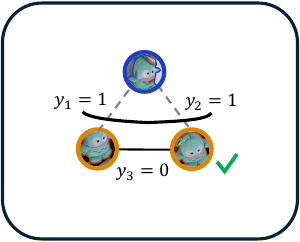}\par\vspace{3pt}
    \footnotesize $\mathbf{c}^{\top}\mathbf{y}^b = -5<0$\\ (b) Minimum cost multicut\par
  \end{minipage}
  \begin{minipage}[t]{0.195\textwidth}\centering
    \includegraphics[trim=20 24 21 24,clip,width=\linewidth]{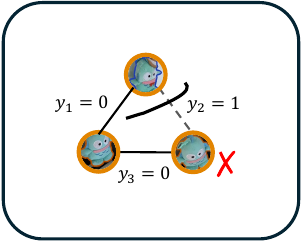}\par\vspace{3pt}
    \footnotesize $\mathbf{c}^{\top}\mathbf{y}^c = -6$, $y_2 > y_1 + y_3$\\ (c) Cycle constraints violated \par
  \end{minipage}\hfill

\caption{\textbf{A Toy Example of Minimum Cost Multicut.} When pairwise affinities exhibit conflicting noise, (a) greedy contraction naively merges all positive edges ($c_1, c_3$), erroneously grouping two distinct identities into one cluster ($\mathbf{c}^\top \mathbf{y}^a = 0$). (b) Minimum Cost Multicut recovers the ground-truth partition $\mathbf{y}^b$ by cutting both $c_1$ and $c_2$ to achieve a strictly lower cost ($\mathbf{c}^\top \mathbf{y}^b = -5$). Curved black lines denote the multicut. (c) Cycle constraints ($y_2 \le y_1 + y_3$) rule out infeasible solutions that cut only $c_2$.}
  \label{fig:multicut_explain5}
\end{figure*}

%% file: sec/4_experiments.tex
\section{Experiments}
\label{sec:experiments}

We evaluate our framework in two parts.
First, we assess multi-view identity association in isolation, with ground-truth 2D masks as input, and compare it to previous association methods.
Second, we evaluate the complete framework, with predicted 2D proposals, on two downstream tasks: open-vocabulary 3D instance segmentation and 3D bounding box detection. Ablation studies are in Supp.~\ref{sec:supp_ablate}.

\input{tabs/identity}
\subsection{Experimental Setup}
\label{sec:exp_setup}
\noindent\textbf{Datasets.} We train \modelname on synthetic indoor scenes generated by Infinigen Indoors~\cite{infinigen2024indoors} and evaluate on four test sets not seen during training. Three are indoor datasets: ScanNet~\cite{dai2017scannet}, ScanNet++~\cite{yeshwanth2023scannet++}, and Hypersim~\cite{roberts2021hypersim}. As suitable annotated outdoor test sets are lacking, we generate the fourth with Infinigen Nature~\cite{infinigen2023infinite} (InfNature): 24 sequences of photorealistic natural environments, with 8-48 animals placed in three different landscapes. Each dataset has a fixed vocabulary, and every method is asked to detect the full vocabulary in each sequence (details in Supp.~\ref{sec:supp_testset}). %

\noindent\textbf{Implementation Details.} 2D boxes are obtained with Gemma 4 31B~\cite{gemmateam2026gemma4technicalreport}, run with minimal thinking level in vLLM~\cite{vllm} and prompted with up to 15 classes per query and image. Cameras $\Pi$ and depths $D$ are estimated with Pi3X~\cite{wang2026pi3} for indoor and VGGT-Omega~\cite{wang2026vggtomega} for outdoor scenes. We follow VidMap~\cite{pataki2026vidmap} to select keyframes based on covisibility and use them as inputs to subsequent steps. At inference, we refine the cameras with a lightweight bundle adjustment~\cite{chen2026ggpt} and feed them back into Pi3X to obtain improved depths. The point cloud of an object is obtained by unprojecting the 2D masks of its identity cluster $C_n$ with $\Pi$ and $D$. These points cover only visible surfaces and do not suffice for a 3DBB, which describes the full object extent, so we estimate a 7-DoF 3DBB per frame with BoxerNet~\cite{boxer2026} for every mask in $C_n$, and fuse the per-frame predictions to obtain the final 3DBB. \modelname is trained on 1.3k sequences (112k frames, 250M object pairs) for 12k steps, which takes about 3 hours on 8$\times$ NVIDIA GH200 (96GB) GPUs. More details are given in Supp.~\ref{sec:supp_impl}.

\noindent\textbf{Run Time and Memory.}
On one GH200 GPU, a typical 4-minute ScanNet video (13 class queries, 145 masks of 14 instances) takes under 4\,min end-to-end: 2.9\,min for 3D reconstruction, 46\,s for 2D detection, 0.27\,s for \modelname{}, and 0.11\,s for multicut, with \modelname{} using below 8\,GB of GPU memory (Supp.~\ref{sec:supp_runtime}).

\subsection{Multi-View Identity Matching and Association}
\label{subsec:identity_association}

We assess the quality of \modelname{}'s affinity prediction, and the identity clusters that multicut optimization derives from them.
To isolate association from 2D detection noise, and to have unambiguous ground-truth (GT) identities, \textit{all methods} receive the same GT 2D masks as input.

\noindent\textbf{Metrics.} We measure affinity with binary classification metrics, Precision, Recall, and $\text{F}_1$. For the clustering quality, we report BCubed Precision ($\text{B}^3\text{P}$), Recall ($\text{B}^3\text{R}$), and their harmonic mean $\text{B}^3\text{F}_1$~\cite{bagga1998bcube}, the standard measure of cluster purity and completeness in previous correlation clustering tasks~\cite{wang2019linkage,yang2020clusterface,yang2019faceaffinity}.

\noindent\textbf{Baselines.} We compare with four multi-view association baselines with their default hyperparameters on all test sets. Boxer~\cite{boxer2026} merges 2D proposals with sufficient 3D IoU, MaskClustering~\cite{yan2024maskclustering} iteratively merges connected components with high multi-view consensus, OnlineAnySeg~\cite{tang2025onlineanyseg} incrementally fuses incoming masks based on a weighted average of voxel overlap and pretrained feature similarity~\cite{radford2021clip,choy2019fully}, and MASA~\cite{li2024masa} does the same with its own learned affinity. The last three update their affinities after every merge, so we count two masks as matched if they end up in the same final cluster. A mask on which a method abstains is treated as a singleton. Also, we include an ablation that applies greedy edge contraction to \modelname{}'s predicted affinities in place of multicut.

\input{figs/multicut_figs/multicut-example-vis}
\input{tabs/downstream-AP}
\input{figs/results/main-fig}
\noindent\textbf{Affinity Accuracy.} The ``Pair'' columns of Tab.~\ref{tab:identity} show that the baselines~\cite{tang2025onlineanyseg,yan2024maskclustering} favor precision at the expense of recall; methods that rely on 3D geometry, such as MaskClustering~\cite{yan2024maskclustering}, often abstain when the estimated depth is uncertain or inconsistent. They also model only attraction between masks without repulsion, which makes them unsuitable for multicut optimization. Our \modelname{} attains both competitive precision and recall, and the highest pairwise $\text{F}_1$ on all four unseen test sets. This suggests that multi-view identity matching can be learned as a general capability, rather than designed as a domain-specific heuristic.

\noindent\textbf{Clustering Accuracy.} In the ``Cluster'' columns of Tab.~\ref{tab:identity}, the baselines~\cite{li2024masa,tang2025onlineanyseg,boxer2026,yan2024maskclustering} struggle to reach high BCubed Precision and Recall at the same time, because their clustering rules are brittle: a permissive threshold merges distinct objects and lowers $\text{B}^3\text{P}$, whereas a restrictive one, or an abstention, splits objects or misses instances and lowers $\text{B}^3\text{R}$. Similarly, applying greedy contraction to \modelname{}'s affinities suffers from over-merging (See Fig.~\ref{fig:multicut_explain5}) and undermines $\text{B}^3\text{P}$, particularly in cluttered natural scenes of InfNature. \modelname{} with multicut balances the two, and achieves the highest $\text{B}^3\text{F}_1$ on all four datasets.

\noindent\textbf{Qualitative Evidence.} Fig.~\ref{fig:multicut_examples} illustrates this for six closely packed boxes (Fig.~\ref{fig:example_inputs}): Boxer merges all six into a single cluster because of their proximity, MaskClustering drops two of them for lack of geometric cues, and our method recovers all six.

\subsection{Downstream 3D Object Mapping Tasks}
\label{subsec:downstream_perception}

We now apply our identity association to predicted 2D proposals (Sec.~\ref{sec:proposals}), and evaluate the complete framework zero-shot on two tasks: RGB-based open-vocabulary \textit{3D instance segmentation} and \textit{3D bounding box detection}.

\noindent\textbf{Baselines.} We compare with three groups of methods.
(1) \emph{End-to-end models}~\cite{zust2025panst3r,li2025iggt,xia2026fire3d,qu2026segvggt,cao2026vggtdet,yang2026mapdet3d}. For class-agnostic ones~\cite{li2025iggt,xia2026fire3d,yang2026mapdet3d}, and for closed-vocabulary ones~\cite{zust2025panst3r,qu2026segvggt,cao2026vggtdet} when a class query lies outside their vocabulary, we follow the post-labeling strategy of~\cite{li2025iggt} and classify the 2D masks of every predicted object with Gemma 4. (2) \emph{Modular methods} that group 2D masks~\cite{tang2025onlineanyseg,yan2024maskclustering}, 3D super points~\cite{zhao2026mv3dis}, or 2D boxes~\cite{boxer2026} using the same 2D proposals as our method.
(3) \emph{A proprietary frontier VLM pipeline}~\cite{openai_gpt6_astra_2026}, a proprietary frontier VLM, is asked for multi-view consistent 2D polygons of the target objects, which we refine into masks with SAM 3~\cite{carion2025sam3segmentconcepts}. All segmentation methods are used with the same 2D-to-3D unprojection and 3DBB estimation as our method.
More details are provided in Supp.~\ref{sec:supp_baseline}.

\noindent\textbf{Metrics.} We report Average Precision (AP) for both tasks, ranking all predictions of a test dataset by their confidence. Our method and the baselines~\cite{tang2025onlineanyseg,zhao2026mv3dis,yan2024maskclustering,openai_gpt6_astra_2026} do not output a confidence, so we use the ratio of associated 2D masks to input frames as a proxy. Overlap is measured with the F-score~\cite{Knapitsch2017tandt,eth3d} for point clouds, at a distance threshold of $\tau = 5\text{ cm}$ indoors and $10\text{ cm}$ outdoors, and with the IoU for 3DBBs. We report $\text{AP}_{25}$ at a threshold of $0.25$, and $\text{mAP}$ averaged over the thresholds $[0.05:0.05:0.50]$.

\noindent\textbf{Results.} We provide metrics in Tab.~\ref{tab:downstream_ap_merged}, and visual comparisons with key baselines in Fig.~\ref{fig:qualitative_main_sn} and Fig.~\ref{fig:qualitative_main_nature}. Visual results on in-the-wild captures can be seen in Fig.~\ref{fig:teaser}. Extensive results can be found in Supp.~\ref{sec:supp_exp}.
Overall, our framework achieves the best zero-shot performance on both tasks.

\noindent\textbf{Comparison with End-to-End Models.} Our framework clearly outperforms all zero-shot end-to-end baselines,  improving point mAP by $+10.5$, $+10.9$, $+5.0$, and $+82.2$ on ScanNet, ScanNet++, Hypersim, and InfNature, respectively.
Closed-vocabulary models do well on the test split of their own training dataset (\eg, SegVGGT~\cite{qu2026segvggt} on ScanNet), but degrade on the other indoor test sets, and even indoors their identities are less consistent than ours (Fig.~\ref{fig:qualitative_main_sn}).
On InfNature, none of the end-to-end models produce reasonable predictions, which we attribute to the severe domain gap, whereas our framework maintains its segmentation and association quality (Fig.~\ref{fig:qualitative_main_nature}).

\noindent\textbf{Comparison with Proprietary Frontier VLM.} GPT-6 Astra considerably outperforms zero-shot open-source end-to-end models, but still misses detections (Fig.~\ref{fig:qualitative_main_sn}) and splits identities across views (Fig.~\ref{fig:qualitative_main_nature}). It is also costly: evaluating all 147 test sequences costs \$419 at standard API prices, and a 100-frame query takes roughly 11 minutes.
Task-specific prompt engineering may improve its accuracy or efficiency, but our framework offers a lightweight, open-source alternative for general-purpose 3D object mapping.

\noindent\textbf{Comparison with Modular Methods.}
Given our 2D proposals (Sec.~\ref{sec:proposals}), existing modular approaches~\cite{zhao2026mv3dis,yan2024maskclustering} also outperform zero-shot end-to-end models, supporting our motivation to pair modern 2D foundation models with a structured modular framework rather than scale up end-to-end 3D training.
Our more accurate association (Sec.~\ref{subsec:identity_association}) improves the downstream results further, except on ScanNet, where we are on par with MaskClustering~\cite{yan2024maskclustering}: its default hyperparameters were tuned on that dataset, and the ScanNet annotations miss some valid objects, which our method recovers and is penalized for, whereas MaskClustering discards them (Supp.~\ref{sec:supp_annotproblem}).
Heuristic methods are also sensitive to noisy depth, see the over-split chairs in inset (B) of Fig.~\ref{fig:qualitative_main_sn}, and to small or sparsely observed objects, which are under-represented in the overall AP.
Restricted to such objects, our margin over MaskClustering on ScanNet++ roughly doubles ($+10.7$ and $+9.7$ vs.\ $+5.1$ overall); the full breakdown is given in Supp.~\ref{sec:supp_apbreakdown}.

%% file: tabs/identity.tex
\begin{table*}[!ht]
    \centering

    \caption{\textbf{Evaluating Identity Affinity and Clustering.} Given identical ground-truth per-frame 2D masks, each method predicts their affinities and groups them into 3D identity clusters. We report pairwise Precision / Recall ($\text{P} / \text{R}$) and $\text{F}_1$ for affinity accuracy, alongside BCubed Precision / Recall ($\text{B}^3\text{P} / \text{R}$) and BCubed $\text{F}_1$ ($\text{B}^3\text{F}_1$~\cite{bagga1998bcube}) for clustering quality, with best $\text{F}_1$ and $\text{B}^3\text{F}_1$ in \textbf{bold}. \modelname{}+greedy contracts all positive edges of the same affinities, so its pair columns equal ours. While heuristic baselines rely on brittle thresholds that skew toward over- or under-splitting, \modelname{}+multicut achieves the best trade-off between precision and recall on all datasets.}

    \label{tab:identity}
    \scriptsize
    \setlength{\tabcolsep}{3.5pt}
    \resizebox{\linewidth}{!}{%
    \begin{tabular}{@{}l *{4}{cccc}@{}}
    \toprule
     & \multicolumn{4}{c}{\textbf{ScanNet~\cite{dai2017scannet}}} & \multicolumn{4}{c}{\textbf{ScanNet++~\cite{yeshwanth2023scannet++}}} & \multicolumn{4}{c}{\textbf{Hypersim~\cite{roberts2021hypersim}}} & \multicolumn{4}{c}{\textbf{InfNature~\cite{infinigen2023infinite}}} \\
     \cmidrule(lr){2-5} \cmidrule(lr){6-9} \cmidrule(lr){10-13} \cmidrule(lr){14-17}
     & \multicolumn{2}{c}{Pair} & \multicolumn{2}{c}{Cluster}
     & \multicolumn{2}{c}{Pair} & \multicolumn{2}{c}{Cluster}
     & \multicolumn{2}{c}{Pair} & \multicolumn{2}{c}{Cluster}
     & \multicolumn{2}{c}{Pair} & \multicolumn{2}{c}{Cluster} \\
     \cmidrule(lr){2-3} \cmidrule(lr){4-5} \cmidrule(lr){6-7} \cmidrule(lr){8-9} \cmidrule(lr){10-11} \cmidrule(lr){12-13} \cmidrule(lr){14-15} \cmidrule(lr){16-17}
    Method & P / R & $\text{F}_1$ &$\text{B}^3\text{P / R}$ & $\text{B}^3\text{F}_1$
           & P / R & $\text{F}_1$ &$\text{B}^3\text{P / R}$ & $\text{B}^3\text{F}_1$
           & P / R & $\text{F}_1$ &$\text{B}^3\text{P / R}$ & $\text{B}^3\text{F}_1$
           & P / R & $\text{F}_1$ &$\text{B}^3\text{P / R}$ & $\text{B}^3\text{F}_1$ \\
    \midrule
    MASA~\cite{li2024masa}
    & 93/16 & 28 & 96/23 & 36
    & 88/5 & 10 & 94/11 & 20
    & 88/13 & 23 & 86/15 & 25
    & 68/5 & 9 & 78/6 & 12 \\
    OnlineAnySeg~\cite{tang2025onlineanyseg}
    & 100/48 & 64 & 100/46 & 63
    & 99/49 & 66 & 100/47 & 64
    & 96/49 & 65 & 99/45 & 62
    & 95/46 & 62 & 97/45 & 61 \\
    Boxer~\cite{boxer2026}
    & 90/81 & 85 & 84/95 & 89
    & 78/76 & 77 & 70/94 & 80
    & 75/65 & 70 & 44/98 & 61
    & 42/40 & 41 & 4/100 & 8 \\
    MaskClustering~\cite{yan2024maskclustering}
    &100/77 & 87 & 100/73 & 85
    & 100/79 & 88 & 100/78 & 88
    & 100/73 & 84 & 100/72 & 84
    & 100/50 & 67 & 100/49 & 66 \\
    \midrule
    \multicolumn{17}{@{}l}{\textit{Ablation: same \modelname{} affinities}} \\
    \quad w/ greedy instead of multicut
    & -- & -- & 89/97 & 93
    & -- & -- & 85/99 & 91
    & -- & -- & 60/100 & 75
    & -- & -- & 6/100 & 11 \\
    \midrule
    \rowcolor{green!10} \modelname{} + multicut
    & 94/94 & \textbf{94} & 95/94 & \textbf{94}
    & 97/95 & \textbf{96} & 98/96 & \textbf{97}
    & 97/93 & \textbf{95} & 98/91 & \textbf{94}
    & 63/89 & \textbf{74} & 92/85 & \textbf{89} \\
    \bottomrule
    \end{tabular}%
    }
\end{table*}

%% file: figs/multicut_figs/multicut-example-vis.tex
\begin{figure}[t!]
    \centering
    \begin{subfigure}[b]{\linewidth}
        \centering
        \includegraphics[width=\linewidth]{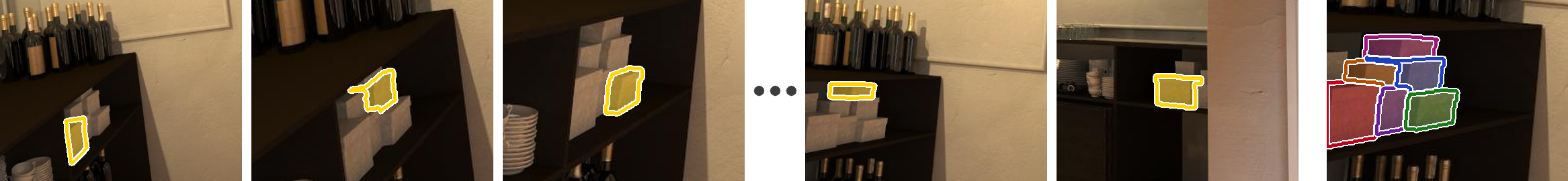}
    \caption{Input 2D proposals and color-coded ground-truth identities (right).}
        \label{fig:example_inputs}
    \end{subfigure}\\[4pt]
    \begin{subfigure}[b]{\linewidth}
        \centering
        \begin{minipage}[t]{0.325\linewidth}
            \centering
            \includegraphics[width=\linewidth]{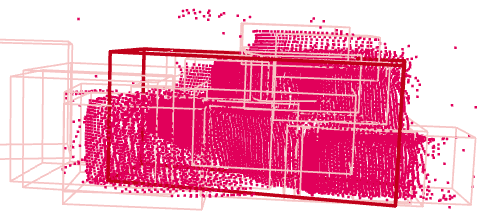}\\[-1pt]
            {\footnotesize Boxer~\cite{boxer2026}\\ $\text{B}^3\,\text{P/R}=20/100$}
        \end{minipage}\hfill
        \begin{minipage}[t]{0.325\linewidth}
            \centering
            \includegraphics[width=\linewidth]{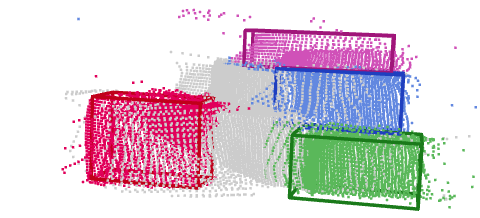}\\[-1pt]
            {\footnotesize MaskClustering~\cite{yan2024maskclustering}\\ $\text{B}^3\,\text{P/R}=100/61$}
        \end{minipage}\hfill
        \begin{minipage}[t]{0.325\linewidth}
            \centering
            \includegraphics[width=\linewidth]{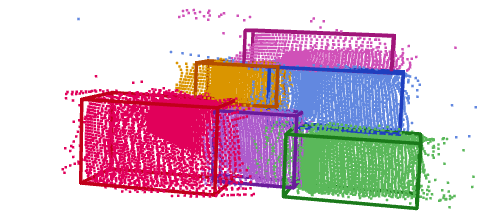}\\[-1pt]
            {\footnotesize \textbf{Ours}\\ $\text{B}^3\,\text{P/R}=\mathbf{100/100}$}
        \end{minipage}
        \caption{Predicted 3D clusters (gray indicates discarded masks; $\text{B}^3\,\text{P/R}$ denotes BCubed Precision and Recall).}
        \label{fig:example_results}
    \end{subfigure}
    \caption{\textbf{Comparing multi-view identity association methods.} On a shelf of six packed boxes from Hypersim~\cite{roberts2021hypersim} test set, heuristic baselines either merge neighbors~\cite{boxer2026} or discard objects lacking geometric cues~\cite{yan2024maskclustering}. Our method cleanly recovers all six objects.}
    \label{fig:multicut_examples}
\end{figure}

%% file: tabs/downstream-AP.tex
\begin{table*}[!ht]
    \centering
    \caption{\textbf{Evaluating Downstream 3D Object Perception.} We evaluate RGB-based open-vocabulary 3D instance segmentation and 3D bounding box with $\text{AP}_{25}$ (at threshold $0.25$) and $\text{mAP}$ (averaged over $[0.05:0.05:0.50]$). All methods use identical RGB frames, estimated cameras and depths, and all segmentation methods share our 3DBB estimation procedure. Results of models trained in-domain on the target dataset using its 3D semantic instance labels are \textcolor{gray}{grayed out} and excluded from the ranking. GPT-6 Astra~\cite{openai_gpt6_astra_2026}$^\star$ standard API costs \$419 across 147 test sequences. Best zero-shot results are in \textbf{bold}, and second-best are \underline{underlined}. }

    \label{tab:downstream_ap_merged}
    \vspace{4pt}
    \resizebox{\textwidth}{!}{%
    \begin{tabular}{l cccc cccc cccc cccc}
    \toprule
    \textbf{Method} & \multicolumn{4}{c}{\textbf{ScanNet~\cite{dai2017scannet}}} & \multicolumn{4}{c}{\textbf{ScanNet++~\cite{yeshwanth2023scannet++}}} & \multicolumn{4}{c}{\textbf{Hypersim~\cite{roberts2021hypersim}}} & \multicolumn{4}{c}{\textbf{InfNature~\cite{infinigen2023infinite}}} \\
    \cmidrule(lr){2-5} \cmidrule(lr){6-9} \cmidrule(lr){10-13} \cmidrule(lr){14-17}
     & \multicolumn{2}{c}{Point} & \multicolumn{2}{c}{Box} & \multicolumn{2}{c}{Point} & \multicolumn{2}{c}{Box} & \multicolumn{2}{c}{Point} & \multicolumn{2}{c}{Box} & \multicolumn{2}{c}{Point} & \multicolumn{2}{c}{Box} \\
    \cmidrule(lr){2-3} \cmidrule(lr){4-5} \cmidrule(lr){6-7} \cmidrule(lr){8-9} \cmidrule(lr){10-11} \cmidrule(lr){12-13} \cmidrule(lr){14-15} \cmidrule(lr){16-17}
     & $\text{AP}_{25}$ & mAP & $\text{AP}_{25}$ & mAP & $\text{AP}_{25}$ & mAP & $\text{AP}_{25}$ & mAP & $\text{AP}_{25}$ & mAP & $\text{AP}_{25}$ & mAP & $\text{AP}_{25}$ & mAP & $\text{AP}_{25}$ & mAP \\
    \midrule
    \addlinespace[2pt]
    \multicolumn{17}{l}{\textbf{End-to-End Models}} \\
    PanSt3R~\cite{zust2025panst3r} & 36.4 & 35.3 & 28.0 & 26.0 & \textcolor{gray}{54.2} & \textcolor{gray}{53.1} & \textcolor{gray}{37.5} & \textcolor{gray}{34.2} & 43.6 & 41.8 & 25.7 & \underline{27.7} & 0.9 & 1.0 & 1.0 & 1.6 \\
    IGGT~\cite{li2025iggt} & 5.4 & 5.6 & 3.6 & 4.1 & 5.3 & 5.1 & 1.9 & 2.3 & 5.2 & 4.7 & 1.7 & 2.0 & 2.5 & 4.6 & 2.2 & 3.8 \\
    SegVGGT~\cite{qu2026segvggt} & \textcolor{gray}{53.4} & \textcolor{gray}{50.7} & \textcolor{gray}{42.6} & \textcolor{gray}{39.0} & 50.3 & 49.3 & 36.9 & 32.6 & 41.9 & 39.4 & 25.1 & 26.2 & 6.6 & 6.6 & 4.1 & 3.6 \\
    VGGT-Det~\cite{cao2026vggtdet} & -- & -- & \textcolor{gray}{22.8} & \textcolor{gray}{20.7} & -- & -- & 2.2 & 3.5 & -- & -- & 1.0 & 1.6 & -- & -- & 0.0 & 0.1 \\
    Map-Det3D~\cite{yang2026mapdet3d} & -- & -- & 12.2 & 11.4 & -- & -- & 7.4 & 7.6 & -- & -- & 2.1 & 2.3 & -- & -- & 1.0 & 2.3 \\
    Fire3D~\cite{xia2026fire3d} & 19.0 & 18.7 & 17.8 & 15.8 & 22.5 & 21.6 & 15.7 & 14.4 & 15.7 & 15.2 & 8.1 & 8.8 & 13.5 & 13.9 & 7.8 & 7.8 \\
    \addlinespace[2pt]
    \multicolumn{17}{l}{\textbf{Proprietary VLM}} \\
    GPT-6 Astra~\cite{openai_gpt6_astra_2026}$^\star$ & 40.0 & 38.3 & 31.4 & 28.8 & 46.4 & 45.6 & 32.5 & 30.0 & 43.6 & 42.9 & 26.3 & 25.0 & 54.1 & 51.6 & 45.0 & 35.2 \\
    \addlinespace[2pt]
    \multicolumn{17}{l}{\textbf{Modular Methods} + 2D Proposals in Sec.~\ref{sec:proposals}} \\
    Boxer~\cite{boxer2026} & -- & -- & 29.2 & 25.7 & -- & -- & 29.3 & 26.4 & -- & -- & 18.4 & 17.2 & -- & -- & 31.9 & 24.1 \\
    OnlineAnySeg~\cite{tang2025onlineanyseg} & 35.3 & 33.3 & 28.9 & 26.1 & 41.0 & 40.3 & 31.7 & 28.2 & 31.6 & 31.1 & 20.2 & 19.2 & 63.3 & 59.2 & 51.3 & 40.2 \\
    MV3DIS~\cite{zhao2026mv3dis} & 46.6 & 44.4 & 36.6 & 33.6 & \underline{58.5} & \underline{57.2} & 41.2 & 37.1 & 42.2 & 40.9 & 25.8 & 24.4 & 84.4 & 81.5 & 73.3 & 54.9 \\
    MaskClustering~\cite{yan2024maskclustering} & \textbf{47.8} & \underline{45.3} & \underline{38.1} & \underline{34.9} & 56.2 & 55.1 & \underline{42.2} & \underline{37.5} & \underline{44.3} & \underline{43.4} & \underline{28.0} & 26.7 & \underline{93.6} & \underline{92.9} & \underline{84.3} & \underline{63.3} \\

    \rowcolor{green!10} \textbf{Ours}: \modelname + Multicut & \underline{47.6} & \textbf{45.8} & \textbf{38.6} & \textbf{35.0} & \textbf{61.2} & \textbf{60.2} & \textbf{44.9} & \textbf{40.2} & \textbf{48.7} & \textbf{46.8} & \textbf{29.8} & \textbf{29.0} & \textbf{97.5} & \textbf{96.1} & \textbf{88.5} & \textbf{65.7} \\
    \bottomrule
    \end{tabular}%
    }
\end{table*}

%% file: figs/results/main-fig.tex
\newcommand{\VisDir}{figs/results}
\input{figs/results/vis_template}
\input{figs/results/vis_files}

\begin{figure*}[t!]
    \VisBlock{scene0088_02}{left-nodoor}
    \caption{\textbf{Qualitative comparison on ScanNet~\cite{dai2017scannet}.} Top row shows point segmentations and bottom row shows 3D bounding boxes. Predictions from all methods are lifted to 3D using identical estimated cameras and depths and matched to ground-truth (GT) instances. Distinct colors denote different objects, with each matched prediction sharing the color of its corresponding GT instance. In insets (A) and (C), GPT-6 Astra~\cite{openai_gpt6_astra_2026} and Boxer~\cite{boxer2026} miss objects in cluttered regions. In inset (B), the baselines split or mix chair identities, while our method maintains consistency. Note that the GT labels two adjacent tables as a single instance.}
    \label{fig:qualitative_main_sn}
    \par\medskip
    \VisBlockPts{river-default-d4cat48-lv0}{right}
    \caption{\textbf{Qualitative comparison on Infinigen Nature~\cite{infinigen2023infinite}.} Point segmentation, visualized as in Fig.~\ref{fig:qualitative_main_sn}. In insets (A) and (B), baselines either merge distinct animals or split one animal into multiple clusters, whereas our method separates them cleanly.}
    \label{fig:qualitative_main_nature}
\end{figure*}

%% file: figs/results/vis_template.tex
\providecommand{\VisDir}{figs/results}
\newcommand{\VisIG}{\includegraphics}
\newcommand{\VisN}{5}
\newcommand{\VisLabFont}{\scriptsize}
\newlength{\VisCellW}
\newlength{\VisGap}\setlength{\VisGap}{1.5pt}
\newlength{\VisLabH}\setlength{\VisLabH}{9pt}
\newlength{\VisH}
\newlength{\VisPa}      %
\newlength{\VisRb}      %
\newlength{\VisD}
\newif\ifVisZoomI   %
\newif\ifVisZoomB   %
\newif\ifVisLabels \VisLabelstrue
\newsavebox{\VisR}
\newsavebox{\VisL}
\newsavebox{\VisT}

\newcommand{\VisLab}[2][\VisCellW]{\parbox[c][\VisLabH][c]{#1}{\centering\VisLabFont #2}}
\newcommand{\VisImg}[1]{\VisIG[width=\VisCellW]{#1}}
\newcommand{\VisG}{\hspace{\VisGap}}

\newcommand{\VisP}[4]{\VisImg{\VisDir/#1/#3_#4_#2.jpg}}
\newcommand{\VisS}[4]{\VisImg{\VisDir/#1/#3_#4_#2-strip.jpg}}   %

\newcommand{\VisNmSegVGGT}{SegVGGT~\cite{qu2026segvggt}}
\newcommand{\VisNmFire}{Fire3D~\cite{xia2026fire3d}}
\newcommand{\VisNmBoxer}{Boxer~\cite{boxer2026}}
\newcommand{\VisNmMapDet}{Map-Det3D~\cite{yang2026mapdet3d}}
\newcommand{\VisNmVGGTDet}{VGGT-Det~\cite{cao2026vggtdet}}
\newcommand{\VisNmAstra}{GPT-6 Astra~\cite{openai_gpt6_astra_2026}}
\newcommand{\VisNmMC}{MaskClustering~\cite{yan2024maskclustering}}
\newcommand{\VisNmOurs}{Ours}
\newcommand{\VisNmGT}{Ground Truth}
\newcommand{\VisInstA}{astra}
\newcommand{\VisInstB}{segvggt}
\def\VisSetInst#1,#2,#3\relax{\def\VisInstA{#1}\def\VisInstB{#2}}
\expandafter\newcommand\csname VisNm@astra\endcsname{\VisNmAstra}
\expandafter\newcommand\csname VisNm@segvggt\endcsname{\VisNmSegVGGT}
\expandafter\newcommand\csname VisNm@fire3d\endcsname{\VisNmFire}
\newcommand{\VisNmOf}[1]{\csname VisNm@#1\endcsname}
\newcommand{\VisLabsInst}{\VisLab{\VisNmOf{\VisInstA}}\VisG\VisLab{\VisNmOf{\VisInstB}}\VisG\VisLab{\VisNmMC}\VisG\VisLab{\VisNmOurs}\VisG\VisLab{\VisNmGT}}
\newcommand{\VisLabsBox}{\VisLab{\VisNmFire}\VisG\VisLab{\VisNmMapDet}\VisG\VisLab{\VisNmVGGTDet}\VisG\VisLab{\VisNmBoxer}\VisG\VisLab{\VisNmOurs}\VisG\VisLab{\VisNmGT}}
\newcommand{\VisImgsInst}[2]{%
  \VisP{#1}{#2}{inst3d}{\VisInstA}\VisG\VisP{#1}{#2}{inst3d}{\VisInstB}\VisG%
  \VisP{#1}{#2}{inst3d}{mc}\VisG\VisP{#1}{#2}{inst3d}{ours}\VisG\VisP{#1}{#2}{inst3d}{gt}}
\newcommand{\VisStripsInst}[2]{%
  \VisS{#1}{#2}{inst3d}{\VisInstA}\VisG\VisS{#1}{#2}{inst3d}{\VisInstB}\VisG\VisS{#1}{#2}{inst3d}{mc}\VisG\VisS{#1}{#2}{inst3d}{ours}\VisG\VisS{#1}{#2}{inst3d}{gt}}
\newcommand{\VisStripsBox}[2]{%
  \VisS{#1}{#2}{box3d}{fire3d}\VisG\VisS{#1}{#2}{box3d}{mapdet3d}\VisG\VisS{#1}{#2}{box3d}{vggtdet}\VisG\VisS{#1}{#2}{box3d}{boxer}\VisG\VisS{#1}{#2}{box3d}{ours}\VisG\VisS{#1}{#2}{box3d}{gt}}
\newcommand{\VisImgsBox}[2]{%
  \VisP{#1}{#2}{box3d}{fire3d}\VisG\VisP{#1}{#2}{box3d}{mapdet3d}\VisG\VisP{#1}{#2}{box3d}{vggtdet}\VisG%
  \VisP{#1}{#2}{box3d}{boxer}\VisG\VisP{#1}{#2}{box3d}{ours}\VisG\VisP{#1}{#2}{box3d}{gt}}

\newcommand{\VisBlock}[3][astra,segvggt]{{\VisSetInst#1,astra,\relax%
  \IfFileExists{\VisDir/#2/inst3d_ours_#3-zoom.jpg}{\VisBlockI{#2}{#3-zoom}}{\VisBlockI{#2}{#3}}}}
\newcommand{\VisBlockI}[2]{\par\noindent{%
  \IfFileExists{\VisDir/#1/inst3d_ours_#2-strip.jpg}{\VisZoomItrue}{\VisZoomIfalse}%
  \IfFileExists{\VisDir/#1/box3d_ours_#2-strip.jpg}{\VisZoomBtrue}{\VisZoomBfalse}%
  \IfFileExists{\VisDir/#1/#1_rgb-pts.jpg}{\def\VisRgb{\VisDir/#1/#1_rgb-pts.jpg}}{\def\VisRgb{\VisDir/#1/#1_rgb.jpg}}%
  \setlength{\VisCellW}{\dimexpr(\linewidth-5\VisGap)/6\relax}%
  \sbox{\VisR}{\vbox{\offinterlineskip
    \ifVisZoomI\hbox{\VisStripsInst{#1}{#2}}\vskip\VisGap\fi
    \hbox{\VisImgsInst{#1}{#2}}}}%
  \setlength{\VisH}{\dimexpr\ht\VisR+\dp\VisR\relax}%
  \sbox{\VisL}{\VisIG[height=\VisH]{\VisRgb}}%
  \ifdim\wd\VisL>\VisCellW \sbox{\VisL}{\VisIG[width=\VisCellW]{\VisRgb}}\fi   %
  \sbox{\VisT}{\vbox to\VisH{\vss\hbox to\VisCellW{\hss\usebox{\VisL}\hss}\vss}}%
  \makebox[\linewidth][l]{\vbox{\offinterlineskip
    \ifVisLabels\hbox{\VisLab{RGB Inputs}\VisG\VisLabsInst}\fi
    \hbox{\usebox{\VisT}\VisG\usebox{\VisR}}%
    \vskip\VisGap
    \ifVisLabels\hbox{\VisLabsBox}\fi
    \ifVisZoomB\hbox{\VisStripsBox{#1}{#2}}\vskip\VisGap\fi
    \hbox{\VisImgsBox{#1}{#2}}}}}\par}

\newcommand{\VisNmMVDIS}{MV3DIS~\cite{zhao2026mv3dis}}
\newcommand{\VisLabsPts}{\VisLab{\VisNmAstra}\VisG\VisLab{\VisNmMVDIS}\VisG\VisLab{\VisNmMC}\VisG\VisLab{\VisNmOurs}\VisG\VisLab{\VisNmGT}}
\newcommand{\VisImgsPts}[2]{%
  \VisP{#1}{#2}{inst3d}{astra}\VisG\VisP{#1}{#2}{inst3d}{mv3dis}\VisG\VisP{#1}{#2}{inst3d}{mc}\VisG%
  \VisP{#1}{#2}{inst3d}{ours}\VisG\VisP{#1}{#2}{inst3d}{gt}}
\newcommand{\VisBlockPts}[2]{\IfFileExists{\VisDir/#1/inst3d_ours_#2-pts.jpg}{\VisBlockPtsI{#1}{#2-pts}}{\VisBlockPtsI{#1}{#2}}}
\newcommand{\VisBlockPtsI}[2]{\par\noindent{%
  \sbox{\VisT}{\VisIG[width=100pt]{\VisDir/#1/inst3d_ours_#2.jpg}}\setlength{\VisPa}{\ht\VisT}%
  \IfFileExists{\VisDir/#1/#1_rgb-pts.jpg}{\def\VisRgb{\VisDir/#1/#1_rgb-pts.jpg}}{\def\VisRgb{\VisDir/#1/#1_rgb.jpg}}%
  \sbox{\VisT}{\VisIG[height=100pt]{\VisRgb}}\setlength{\VisRb}{\wd\VisT}%
  \setlength{\VisD}{\dimexpr\dimexpr 1pt*\VisPa/6553600\relax*\VisRb/6553600+\VisN pt\relax}%
  \setlength{\VisCellW}{\dimexpr\dimexpr\linewidth-\VisN\VisGap\relax*65536/\VisD\relax}%
  \sbox{\VisR}{\vbox{\offinterlineskip
    \ifVisLabels\hbox{\VisLabsPts}\fi
    \hbox{\VisImgsPts{#1}{#2}}}}%
  \setlength{\VisH}{\dimexpr\ht\VisR+\dp\VisR\relax}%
  \ifVisLabels\addtolength{\VisH}{-\VisLabH}\fi
  \sbox{\VisL}{\VisIG[height=\VisH]{\VisRgb}}%
  \makebox[\linewidth][l]{%
    \vbox{\offinterlineskip
      \ifVisLabels\hbox{\VisLab[\wd\VisL]{\makebox[0pt]{RGB Inputs}}}\fi
      \hbox{\usebox{\VisL}}}%
    \VisG\usebox{\VisR}}}\par}

\newcommand{\VisNmPanSt}{PanSt3R}   %
\newcommand{\VisLabsBoxRow}{\VisLab{\VisNmPanSt}\VisG\VisLab{\VisNmMVDIS}\VisG\VisLab{\VisNmMC}\VisG\VisLab{\VisNmOurs}\VisG\VisLab{\VisNmGT}}
\newcommand{\VisImgsBoxRow}[2]{%
  \VisP{#1}{#2}{box3d}{panst3r}\VisG\VisP{#1}{#2}{box3d}{mv3dis}\VisG\VisP{#1}{#2}{box3d}{mc}\VisG%
  \VisP{#1}{#2}{box3d}{ours}\VisG\VisP{#1}{#2}{box3d}{gt}}
\newcommand{\VisBlockBox}[2]{\IfFileExists{\VisDir/#1/box3d_ours_#2-box.jpg}{\VisRowI{#1}{#2-box}{box3d}{\VisLabsBoxRow}{\VisImgsBoxRow}}%
  {\VisRowI{#1}{#2}{box3d}{\VisLabsBoxRow}{\VisImgsBoxRow}}}
\newcommand{\VisRowI}[5]{\par\noindent{%
  \sbox{\VisT}{\VisIG[width=100pt]{\VisDir/#1/#3_ours_#2.jpg}}\setlength{\VisPa}{\ht\VisT}%
  \IfFileExists{\VisDir/#1/#1_rgb-pts.jpg}{\def\VisRgb{\VisDir/#1/#1_rgb-pts.jpg}}{\def\VisRgb{\VisDir/#1/#1_rgb.jpg}}%
  \sbox{\VisT}{\VisIG[height=100pt]{\VisRgb}}\setlength{\VisRb}{\wd\VisT}%
  \setlength{\VisD}{\dimexpr\dimexpr 1pt*\VisPa/6553600\relax*\VisRb/6553600+\VisN pt\relax}%
  \setlength{\VisCellW}{\dimexpr\dimexpr\linewidth-\VisN\VisGap\relax*65536/\VisD\relax}%
  \sbox{\VisR}{\vbox{\offinterlineskip
    \ifVisLabels\hbox{#4}\fi
    \hbox{#5{#1}{#2}}}}%
  \setlength{\VisH}{\dimexpr\ht\VisR+\dp\VisR\relax}%
  \ifVisLabels\addtolength{\VisH}{-\VisLabH}\fi
  \sbox{\VisL}{\VisIG[height=\VisH]{\VisRgb}}%
  \makebox[\linewidth][l]{%
    \vbox{\offinterlineskip
      \ifVisLabels\hbox{\VisLab[\wd\VisL]{\makebox[0pt]{RGB Inputs}}}\fi
      \hbox{\usebox{\VisL}}}%
    \VisG\usebox{\VisR}}}\par}

%% file: figs/results/vis_files.tex
\begingroup\setbox0=\hbox{%
  \includegraphics[draft]{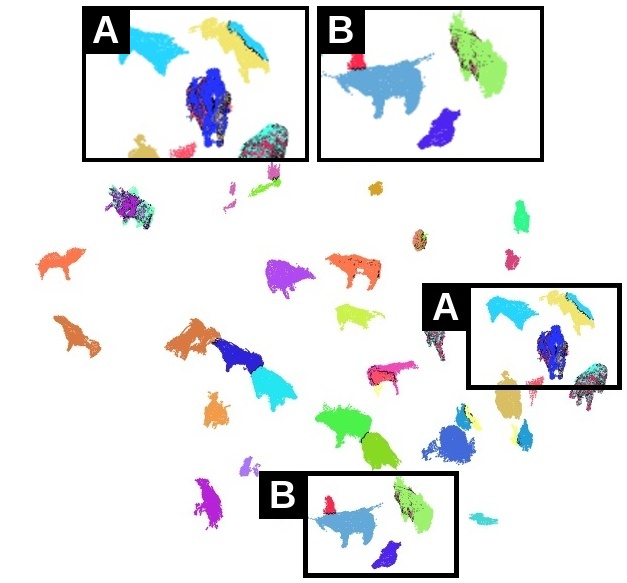}%
  \includegraphics[draft]{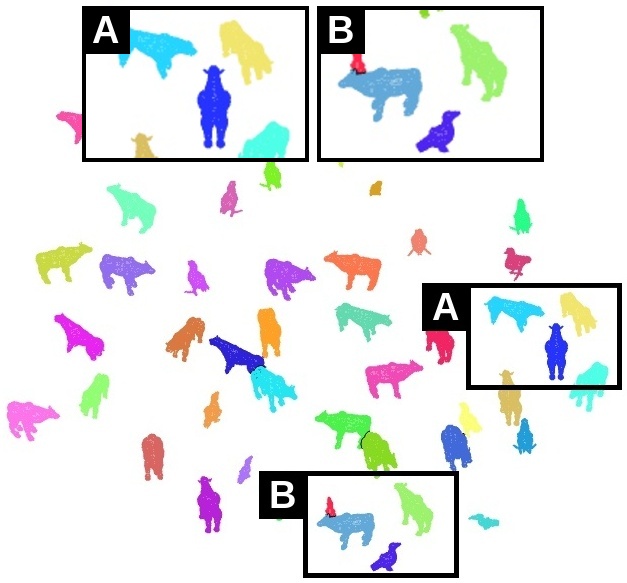}%
  \includegraphics[draft]{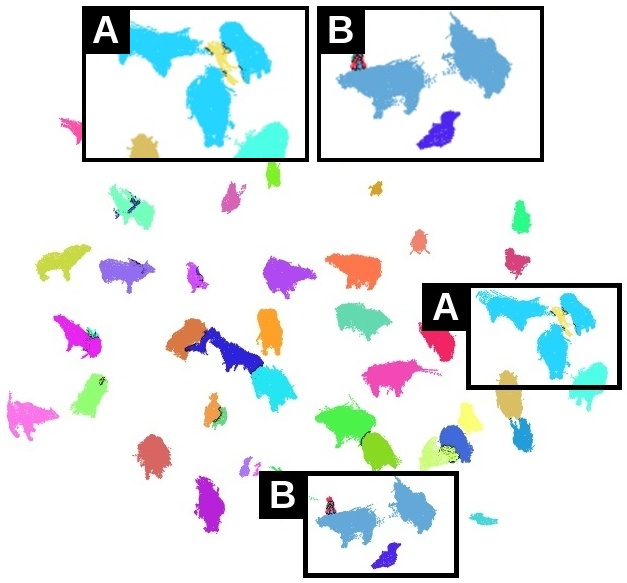}%
  \includegraphics[draft]{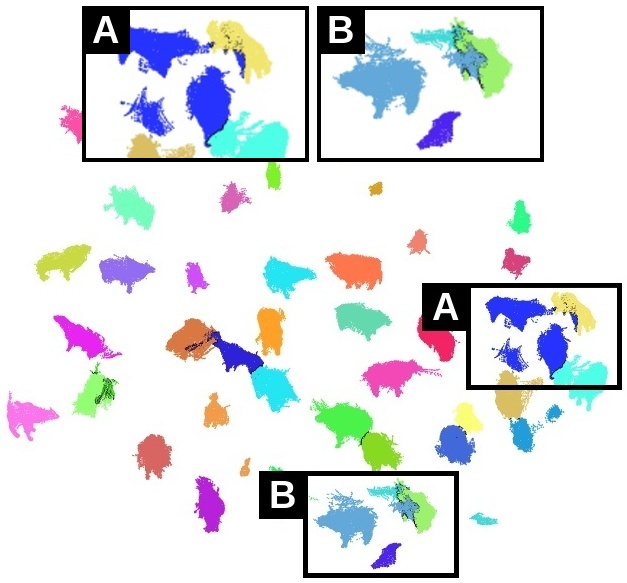}%
  \includegraphics[draft]{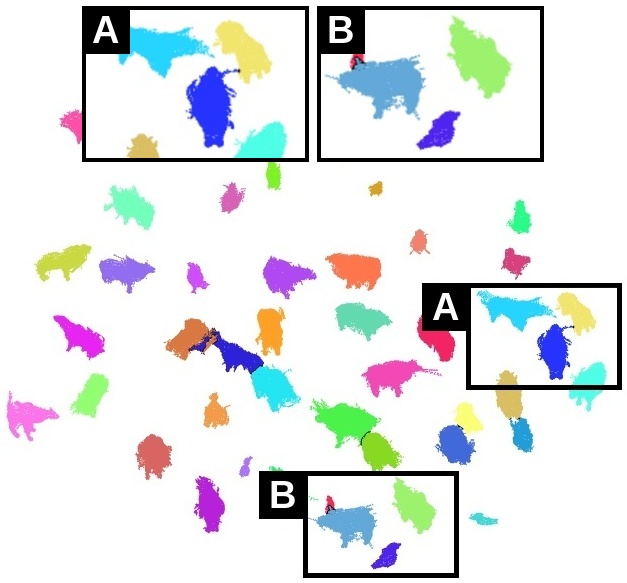}%
  \includegraphics[draft]{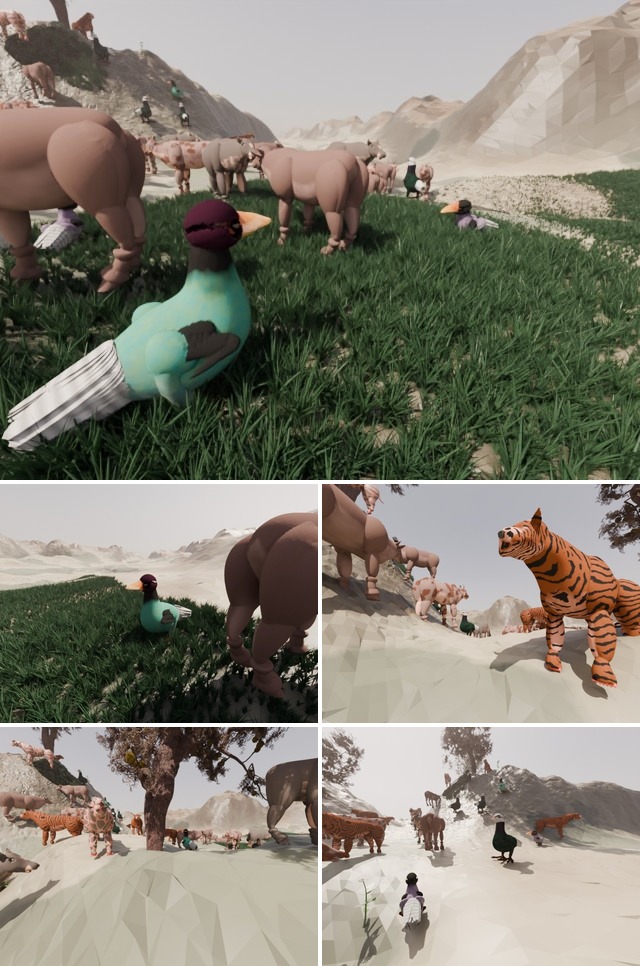}%
  \includegraphics[draft]{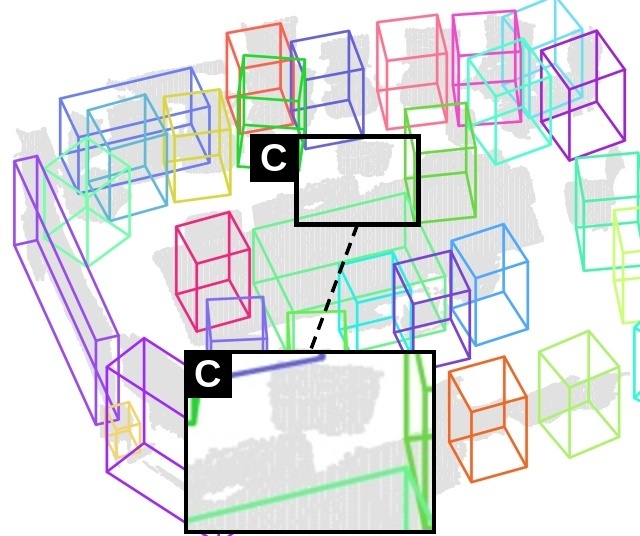}%
  \includegraphics[draft]{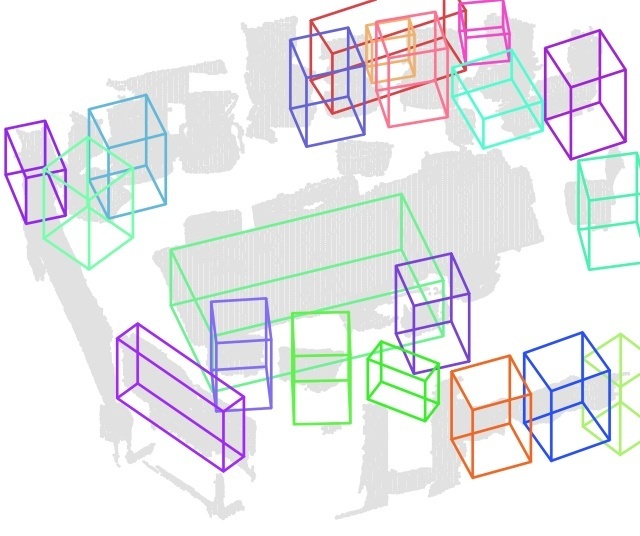}%
  \includegraphics[draft]{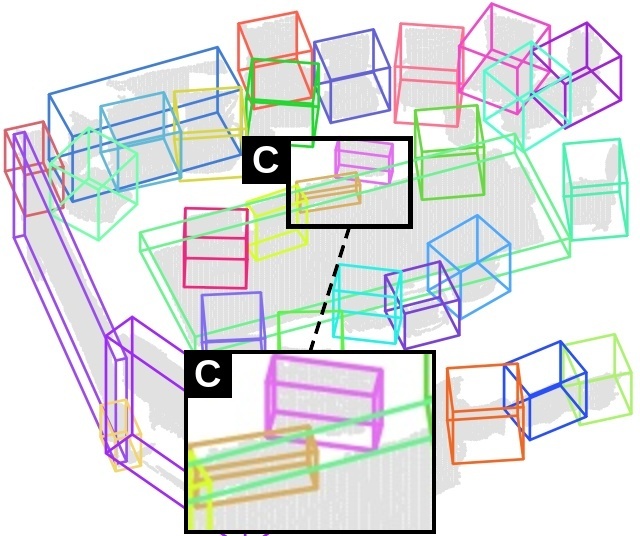}%
  \includegraphics[draft]{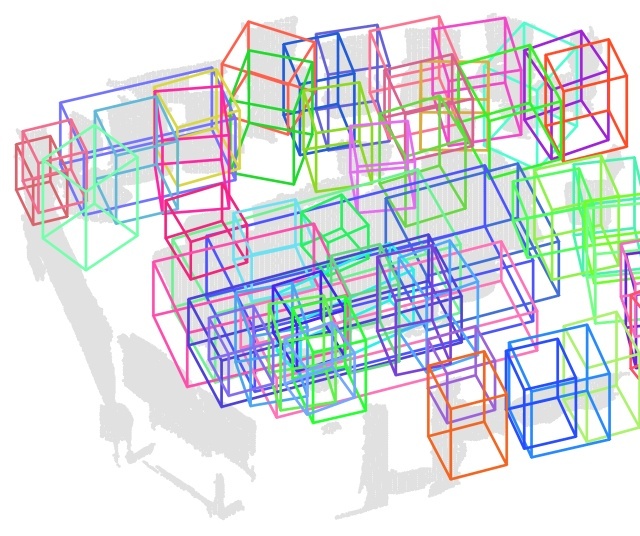}%
  \includegraphics[draft]{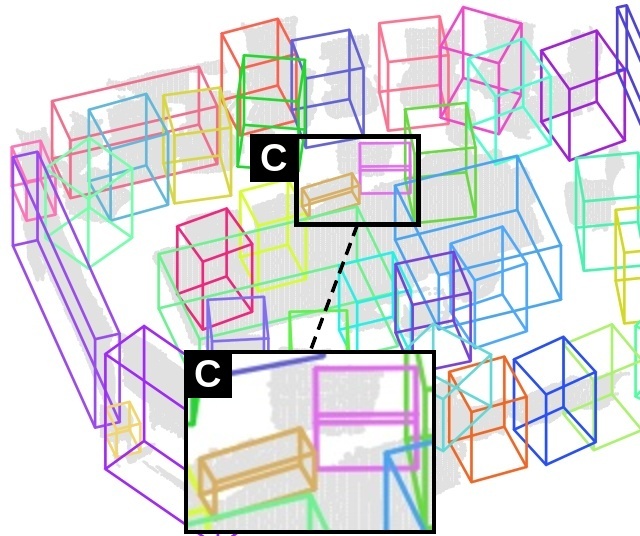}%
  \includegraphics[draft]{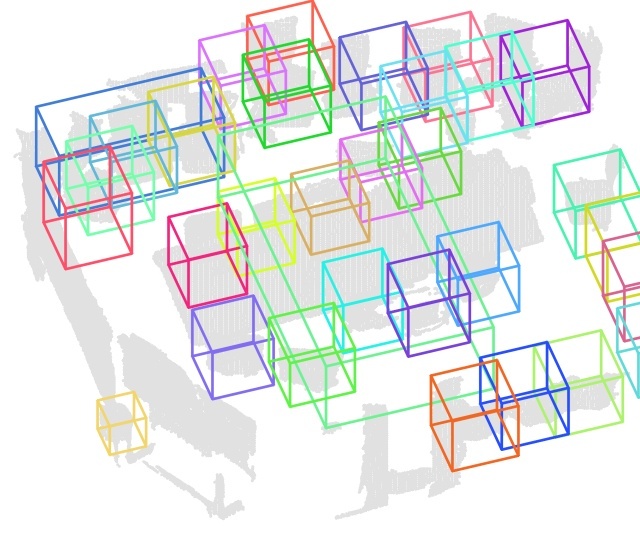}%
  \includegraphics[draft]{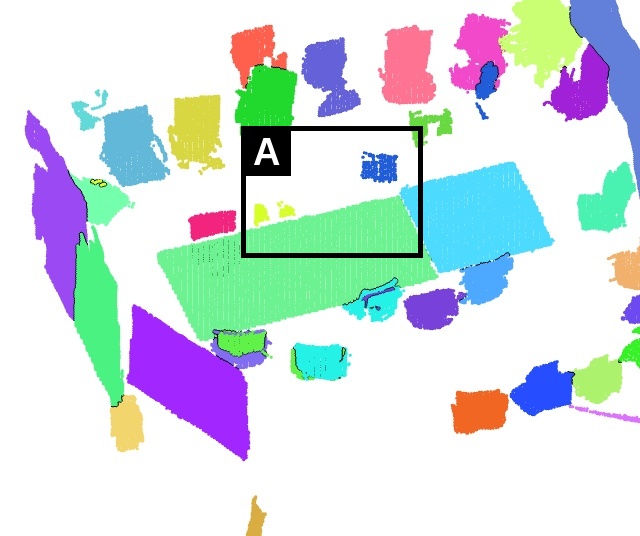}%
  \includegraphics[draft]{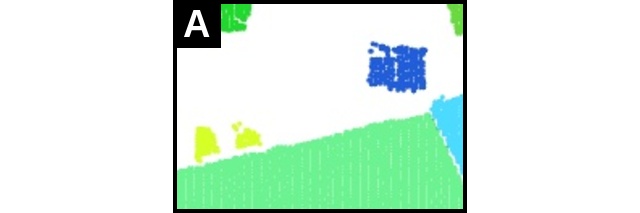}%
  \includegraphics[draft]{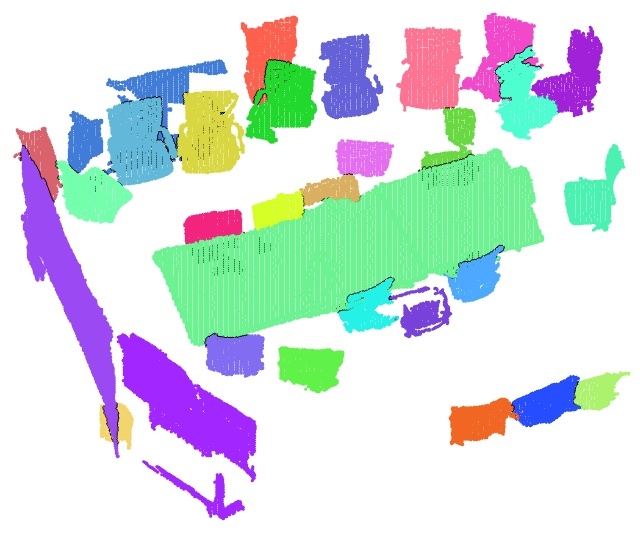}%
  \includegraphics[draft]{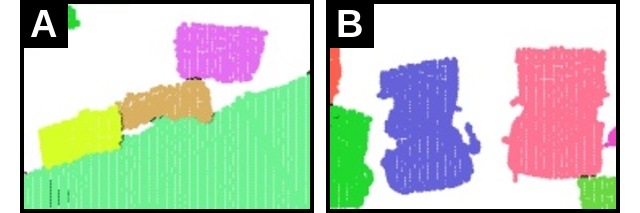}%
  \includegraphics[draft]{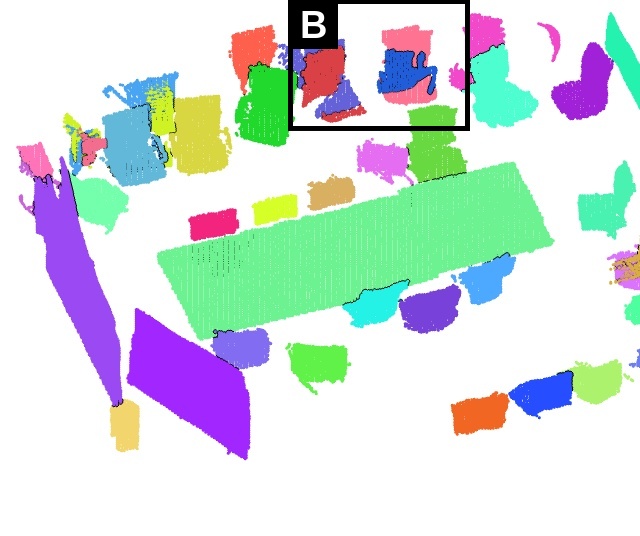}%
  \includegraphics[draft]{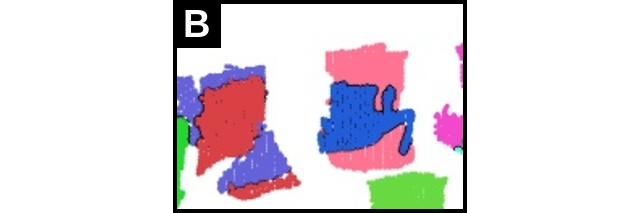}%
  \includegraphics[draft]{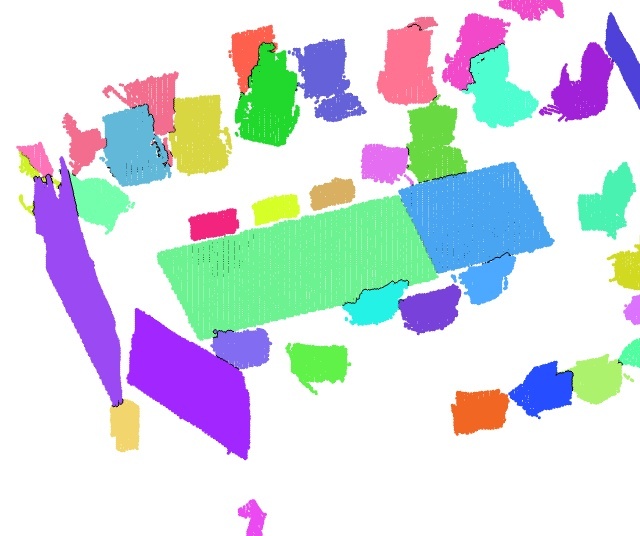}%
  \includegraphics[draft]{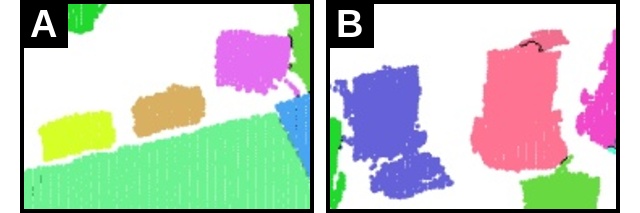}%
  \includegraphics[draft]{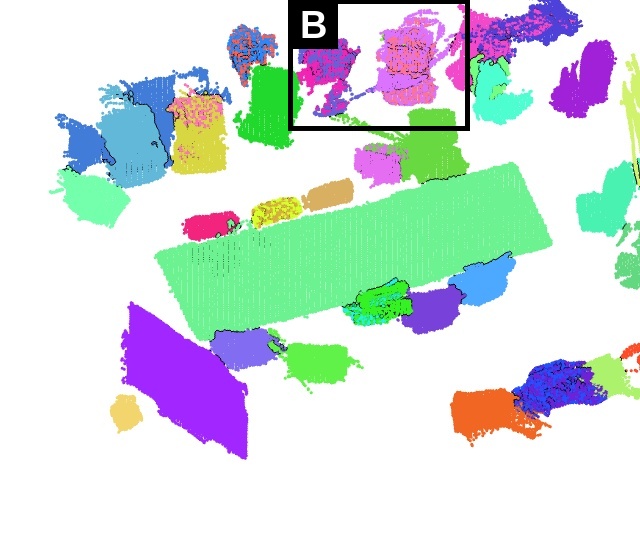}%
  \includegraphics[draft]{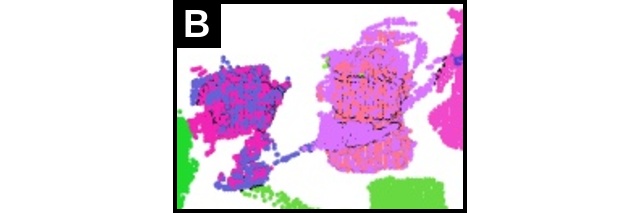}%
  \includegraphics[draft]{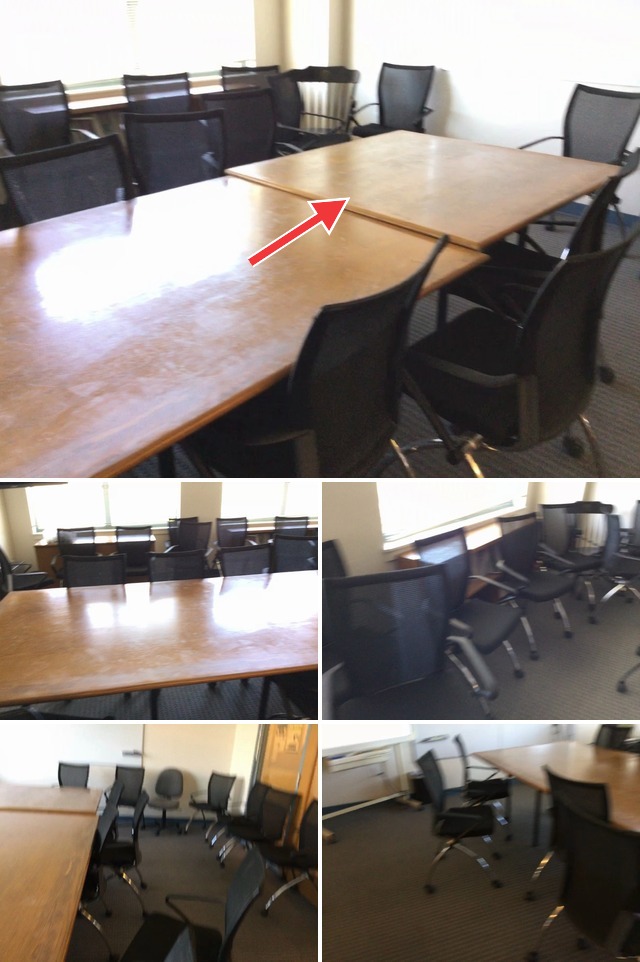}%
}\endgroup

%% file: sec/5_Conclusion.tex
\section{Limitations and Conclusion}
\vspace{-2mm}
We tackle 3D object mapping as a structured combinatorial problem. Given extracted 2D masks, we design \modelname{} to infer affinities and adopt minimum cost multicut to group masks into identity-consistent clusters. Our principled association significantly outperforms prior heuristic-based methods and our overall framework achieves strong zero-shot downstream performance. Our association focuses on instance-level grouping rather than point-level refinement, so it cannot filter out noisy points inherited from imperfect 3D reconstruction or 2D segmentation. However, we hope that the yielded 3D object map provides a useful object-centric scaffold for downstream high-fidelity object reconstruction and spatial understanding.

%% file: sec/6_acknowledgments.tex
\section*{Acknowledgments}
Yutong Chen is funded by a Google PhD Fellowship. This work was also supported by compute grants from the Swiss National Supercomputing Centre (CSCS) under project IDs abs33, ab037, and a0169. We are grateful to Federica Bogo, Gent Serifi, Yung-Hsu Yang, and Alexander Veicht for their insightful support to this project.

%% file: supplementary.tex
\clearpage
\maketitlesupplementary

\setcounter{equation}{0}
\renewcommand{\theequation}{S\arabic{equation}}
\setcounter{figure}{0}
\renewcommand{\thefigure}{S\arabic{figure}}
\setcounter{section}{0}
\renewcommand{\thesection}{S\arabic{section}}
\setcounter{table}{0}
\renewcommand{\thetable}{S\arabic{table}}
\renewcommand{\theHsection}{S\arabic{section}}
\renewcommand{\theHfigure}{S\arabic{figure}}
\renewcommand{\theHtable}{S\arabic{table}}
\renewcommand{\theHequation}{S\arabic{equation}}

\renewcommand{\topfraction}{0.9}\renewcommand{\dbltopfraction}{0.9}\renewcommand{\textfraction}{0.07}
\renewcommand{\floatpagefraction}{0.6}\renewcommand{\dblfloatpagefraction}{0.6}
\makeatletter
\setlength\@fptop{0pt}\setlength\@fpsep{24pt plus 6pt}\setlength\@fpbot{0pt plus 1fil}
\setlength\@dblfptop{0pt}\setlength\@dblfpsep{24pt plus 6pt}\setlength\@dblfpbot{0pt plus 1fil}
\makeatother
\newsavebox{\supptabbox}  %

\makeatletter
\let\supp@origaddcontentsline\addcontentsline
\def\supp@tocext{toc}
\renewcommand{\addcontentsline}[1]{\edef\supp@ext{#1}\ifx\supp@ext\supp@tocext\def\supp@ext{stoc}\fi
  \expandafter\supp@origaddcontentsline\expandafter{\supp@ext}}
\setcounter{tocdepth}{2}
\renewcommand*\l@section[2]{\ifnum\c@tocdepth>\z@\addpenalty\@secpenalty\addvspace{1.0em\@plus\p@}\setlength\@tempdima{2.2em}%
  \begingroup\parindent\z@\rightskip\@pnumwidth\parfillskip-\@pnumwidth\leavevmode\bfseries\advance\leftskip\@tempdima
  \hskip-\leftskip#1\nobreak\hfil\nobreak\hb@xt@\@pnumwidth{\hss#2}\par\endgroup\fi}
\renewcommand*\l@subsection{\@dottedtocline{2}{2.2em}{3.3em}}
\section*{Contents}
\definecolor{suppTocBlue}{rgb}{0.08,0.22,0.48}
{\hypersetup{linkcolor=suppTocBlue}\@starttoc{stoc}}
\makeatother
\newpage

\input{supp/implement}
\input{supp/runtime}
\input{supp/exp}
\input{supp/testset}
\input{supp/baselines}
\addtocontents{stoc}{\protect\setcounter{tocdepth}{1}}
\input{supp/futuredirection}

\clearpage
\input{tabs/alias}
\input{tabs/prompt-gemma-cls}
\clearpage
\makeatletter
{\captionsetup{hypcap=false}%
 \renewenvironment{table*}[1][]{\par\centering\def\@captype{table}}{\par}%
 \twocolumn[{\input{tabs/prompt-astra}\vspace{1.5em}}]}
\makeatother

%% file: supp/implement.tex
\section{Implementation Details}
\label{sec:supp_impl}

\subsection{3D Reconstruction}
\label{sec:supp_3drecon}

\noindent\textbf{Keyframes.} We extract candidate frames from the video at a fixed rate, 3\,fps indoors and 2\,fps on InfNature. We run Pi3X~\cite{wang2026pi3} on all candidates, in windows of 96 frames that overlap by 32, and chain the windows with a $\text{Sim}(3)$ transform. On InfNature we use VGGT-Omega~\cite{wang2026vggtomega} instead. Similar to VidMap~\cite{pataki2026vidmap}, we then select keyframes by covisibility to reduce temporal redundancy. We reproject a $64\times64$ grid of pixels between a candidate and the last keyframe. A candidate becomes a keyframe when more than 40\% of its pixels are not visible in the last keyframe, or the other way round. We also do not include a new frame when its covisibility IoU with an earlier keyframe is above $0.75$. If this gives $512$ keyframes or more, we raise the 40\% threshold by a factor of $1.2$ until it gives fewer. Our ScanNet sequences have 20 to 185 keyframes (median 55), and our ScanNet++ sequences 34 to 306 (median 128). On Hypersim, we use all given frames of each trajectory. All later steps, and all baselines, only see the keyframes.

\noindent\textbf{Geometry.} We refine the keyframe cameras with a lightweight bundle adjustment~\cite{chen2026ggpt}. For each keyframe, we match it to 8 covisible keyframes with RoMa v2~\cite{edstedt2026romav2} and build 128 tracks per pair. COLMAP then optimizes all cameras with one shared pinhole model and a Cauchy loss. We flag a camera as broken if, after a robust $\text{Sim}(3)$ alignment to the Pi3X cameras, it moves by more than $10^\circ$ or by more than $0.2$ of the scene size. We then run Pi3X again, conditioned on the refined cameras, in windows of 64 keyframes. This gives the final cameras $\Pi$ and depth maps $D$. Broken keyframes get zero confidence and no proposals. This drops 7.8\% of the keyframes on ScanNet and 1.7\% on ScanNet++. Pi3X runs at a width of 518 pixels, \eg $518\times392$ for 4:3 videos. We only use points with a Pi3X confidence above $1.05$.

\subsection{2D Proposal}
\label{sec:supp_proposal}

\noindent\textbf{2D Boxes.} We prompt Gemma 4 31B~\cite{gemmateam2026gemma4technicalreport} on every keyframe to detect 2D boxes of the queried classes. We serve it with vLLM~\cite{vllm} in bf16, with minimal thinking and 4-token speculative decoding. The keyframe is sent at its native resolution, and the server encodes it with 280 image tokens. We split the queries of a test set into chunks of at most 15 classes and send one request per chunk and keyframe. For example, ScanNet has 59 class queries in total, so its keyframe takes 4 requests. The prompt is
\begin{quote}
\small
\textit{Return bounding boxes as a JSON array with labels for the query objects: [class 1], [class 2], \ldots. If an object is present multiple times, describe them according to their unique characteristic (colors, size, position, unique characteristics, etc..). The format should be as follows: [\{"box\_2d": [ymin, xmin, ymax, xmax], "label": $\langle$label for the object, same as in query objects$\rangle$, "description": $\langle$unique description for the object$\rangle$\}] normalized to 0-1000. The values in box\_2d must only be integers.}
\end{quote}
The class names are the query names of Sec.~\ref{sec:supp_testset}. A merged class also names its members, \eg `table (desk or nightstand)'. We sample at temperature 1.0. We match the returned labels to the queried classes and drop boxes with an unknown label or a malformed box. If the answer cannot be parsed, we ask again with a new seed, at most 5 times.

\noindent\textbf{2D Masks.} For every box, we prompt SAM 3~\cite{carion2025sam3segmentconcepts} with the box and, as text, the description that Gemma 4 returns for it. SAM 3 returns several candidate masks. We keep the candidate with the highest product of its confidence and the IoU between its box and the prompt box. Boxes without any candidate are dropped. We finally resample each mask to the Pi3X grid. The resulting masks are the 2D observations $M=\{M_k\}_{k=1}^K$ of each class.

\subsection{\modelname{}}
\label{sec:supp_networkarc}

We now give the details of \modelname{} that we left out of Sec.~\ref{sec:affinity} of the main paper. \modelname{} processes one class query of one scene at a time. Its input is the set of 2D masks $M=\{M_k\}_{k=1}^K$ of this class, together with the keyframes, the cameras $\Pi$ and the depth maps $D$.

\subsubsection{Network Architecture}
\label{sec:supp_idformer_arch}
\input{supp/fig-network-arc}
We show the network architecture in Fig.~\ref{fig:architecture_details_supp}. We ablate major components in Sec.~\ref{sec:supp_ablate}.

\noindent\textbf{Appearance Tokens.} We resize each keyframe to a width of 518 pixels and run a frozen DINOv2 ViT-S/14 with registers~\cite{oquab2024dinov2}. This gives a grid of $14\times14$-pixel patches, \eg $28\times37$ patches for 4:3 images. For a mask $M_k$, we take the patches it covers, dilate them by one patch and take their bounding rectangle. This crop has $l$ patches. If a crop has more than $400$ patches, we average-pool it to the largest grid of the same aspect ratio that fits. The DINOv2 features of the crop are the appearance tokens $\mathbf{x}^A\in\mathbb{R}^{l\times 384}$.

\noindent\textbf{Geometry Tokens.} For each patch, we take a $7\times7$ grid of 3D points from the Pi3X point map at half resolution. We express all points of a sequence in the camera frame of a reference keyframe. In training, the reference keyframe is random, which acts as a rotation augmentation. At inference, it is the earliest keyframe. We then center the points on the median of all confident points inside the masks of the sequence, and scale them by the median distance of these points to that center. Each point $p$ becomes $[p, \sin(2^j\pi p), \cos(2^j\pi p), v]$ with $j=0,\ldots,5$, where $v$ flags whether the point is valid. Points with a confidence below $1.05$ are set to zero and flagged as invalid. The 49 encoded points of a patch are concatenated into the geometry token $\mathbf{x}^G$.

\noindent\textbf{Alpha Embedding.} To indicate whether a patch lies inside or outside the mask, we add an alpha embedding $\mathbf{x}^\alpha$ to the appearance and geometry tokens.
$\mathbf{x}^\alpha$ is one of two learnable embeddings, chosen by whether the mask covers more than half of the patch, so it is spatially aligned with $\mathbf{x}^A$ and $\mathbf{x}^G$.

\noindent\textbf{Input Sequence.} $f_A$ and $f_G$ are linear layers that map $\mathbf{x}^A$ and $\mathbf{x}^G$ to $d=1024$ dimensions, and $f_G$ is followed by a LayerNorm. The crop tokens are $\mathbf{x}^{\text{Crop}} = f_A(\mathbf{x}^A) + f_G(\mathbf{x}^G) + \mathbf{x}^\alpha$. The image tokens $\mathbf{x}^{\text{Img}}$ are the DINOv2 class token and the 4 register tokens of the keyframe, mapped by $f_A$. The node register $\mathbf{x}^{\text{Reg}}$ is one learned token, shared by all nodes. To separate crop, image and register tokens, we also add a learned type embedding to every token.

\noindent\textbf{Alternating Attention.} \modelname{} has $L=6$ blocks with 8 attention heads and a feed-forward width of 2048. Each block applies, with pre-normalization and residual connections,
\begin{enumerate}[label=(\roman*)]
    \item within-node local attention among the tokens of each node, with 2D RoPE~\cite{su2024roformer} on the crop tokens. The RoPE uses the absolute patch position in the keyframe, with base 100, and rotates the queries and keys of the crop tokens. We pack all nodes into one sequence and use the variable-length kernel of FlashAttention-2~\cite{dao2024flashattention};
    \item cross-node global attention over all tokens of all nodes in the sequence, without positional encoding;
    \item a feed-forward layer;
    \item cross-node register attention among the $K$ node registers, with the covisibility bias below. This layer has no feed-forward layer of its own.
\end{enumerate}
The register attention passes information between nodes. In the next block, the within-node attention passes it from each register to the crop tokens of its node. So the evidence that $M_u$ matches $M_w$ and $M_w$ matches $M_v$ can reach the pair $(M_u, M_v)$.

\noindent\textbf{Covisibility Bias.} For a pair of masks $M_u$ and $M_v$, we measure how the 3D points of $M_u$ appear in the whole image of $M_v$. We erode $M_u$ by one pixel and sample $n_p=400$ evenly spaced pixels with confident depth inside it. We lift them with $(\Pi, D)$ and project them into the camera of $M_v$. $r_{\text{in}}$ is the fraction of points in front of the camera and inside the image. $r_{\text{vis}}$ is the fraction of these points that pass a depth test, $|z - D_v| < \max(0.05, 0.05z)$, where $z$ is the projected depth and $D_v$ the depth map of the image of $M_v$. Among the $n_{\text{vis}}$ visible points, $s_{\text{hit}}$, $s_{\text{oth}}$ and $s_{\text{bg}}$ are the fractions that fall inside $M_v$, inside another mask of the same class in that keyframe, and on the background. We dilate the masks by 2 pixels for this test. The directional feature is
\begin{equation}
\label{eq:supp_covis}
\mathbf{b}_{u \to v} = \left[ r_{\text{in}}, \, r_{\text{vis}}, \, \alpha s_{\text{hit}}, \, \alpha s_{\text{oth}}, \, \alpha s_{\text{bg}}, \, \gamma, \, \alpha \right],
\end{equation}
where $\gamma = \log(1 + n_{\text{vis}}) / \log(1 + n_p)$ measures the support, and $\alpha = \mathbb{I}(n_{\text{vis}} \geq 20)$ flags whether the support is sufficient. The register attention of each block has its own small MLP ($14 \to 64 \to 8$). It maps $[\mathbf{b}_{u \to v} \,;\, \mathbf{b}_{v \to u}]$ to one bias per head, which is added to the attention logit between the registers of $M_u$ and $M_v$. The last layer of the MLP is initialized to zero, so the register attention starts as plain attention.

\noindent\textbf{Affinity Head.} After the last block, we apply a LayerNorm to the node registers $\{\tilde{\mathbf{x}}_k^{\text{Reg}}\}$ and form the pair descriptor $\mathbf{f}_{uv}$ of Sec.~\ref{sec:affinity}. A two-layer MLP ($3d \to d \to 1$, GELU) maps it to the logit $c_{uv}$. Since $\mathbf{f}_{uv}$ is symmetric, so is $c_{uv}$. \modelname{} has 106M trainable parameters, without the frozen DINOv2.

\subsubsection{Training}
\label{sec:supp_idformer_train}

\noindent\textbf{Data.} We train \modelname{} on 1,344 sequences of synthetic scenes generated by Infinigen Indoors~\cite{infinigen2024indoors}. We use the same keyframes, cameras and depth maps estimated by our geometry pipeline (Sec.~\ref{sec:supp_3drecon}), except that we do not refine the cameras and depths with bundle adjustment. The 2D masks are the rendered ground-truth instance masks, without noise or size filtering. In total, the training set has 112k frames (58 per sequence on median), 1.2M 2D masks and 70k object instances of 26 classes, such as chairs, sofas, tables, and small objects like tableware. A sequence contains 46 instances of 9 classes on median.

\noindent\textbf{Sequence Packing.} For each sequence, we load up to 192 random keyframes. For each class, we take up to $K_{\max}=256$ random masks as one input sequence. We pack the sequences of several classes and scenes into one batch of up to 50k tokens per GPU. If a class sequence does not fit into the remaining budget, we keep a random subset of its masks that fits, with at least two masks. Each packed sequence attends only to itself, in both the within-node and the global attention. One step sees about 460k labeled pairs on 8 GPUs.

\noindent\textbf{Optimization.} We supervise all pairs with the binary cross-entropy between $\sigma(c_{uv})$ and the ground-truth label $y_{uv}\in\{0,1\}$, averaged over the pairs of a batch. We do not reweight positive and negative pairs, and about 13\% of the pairs are positive. We use Adam with a learning rate of $10^{-4}$, a 500-step linear warm-up and no weight decay, clip the gradients at $1.0$, and train in bf16. We train for 12k steps on 8 NVIDIA GH200 GPUs, which takes about 3 hours.

\noindent\textbf{Training Dataset Generation.}
\noindent We generate our training dataset with Infinigen Indoors~\cite{infinigen2024indoors}. The indoor scenes include dining rooms, living rooms, bedrooms, kitchens and bathrooms. For each room type, we specify upper and lower bounds on the number of instances of each category. Given a random seed, Infinigen produces a complete 3D scene as a Blender file with detailed meshes and object semantics. The default camera trajectories of Infinigen follow random paths, which often observe few objects. To address this, we plan object-aware camera trajectories. We project all 3D objects of a scene onto the ground plane and take their 2D bounding boxes, which form a 2D occupancy grid. Starting from an initial point, we use the $A^*$ search algorithm to find a collision-free path that visits all target objects one after another. Along this path, we sample dense camera poses, and several viewpoints around each object, so that every object is observed from multiple views. We render the image sequences in Blender at 2\,fps, together with the depth maps and the instance segmentation masks.

\subsubsection{Inference}
\label{sec:supp_idformer_infer}

We input maximally $K_{\max}=256$ masks into \modelname{} in each forward pass. If more than $K_{\max}=256$ 2D masks of the same category need to be processed, we split them into chunks to predict affinities for all pairs. Specifically, we shuffle all masks with a fixed seed and split them into $g=\lceil K/128\rceil$ disjoint groups of at most 128 masks. Each of the $g(g-1)/2$ pairs of groups forms one input sequence of at most 256 masks. So every pair of masks is seen together at least once. A pair of masks from the same group is seen $g-1$ times, and we average its logits. The sequence length, and thus the memory of one forward pass, is bounded for any $K$. The run time grows with the number of group pairs (Sec.~\ref{sec:supp_runtime}). Empirically, only 4\% of the classes in our test sets need more than one sequence.

We use the averaged logits $c_{uv}$ directly as the edge costs of the multicut. We solve it with the primal-dual solver of RAMA~\cite{abbas2022rama} on the GPU. RAMA searches for violated cycle inequalities of up to a given length. We limit this length to 4, since searching all 5-cycles of our dense graphs overflows its 32-bit index. Every resulting cluster is one object, including clusters of a single mask.

\subsection{Post-processing}
\label{sec:supp_proxyest}

\noindent\textbf{3D Instance Point Clouds.} For each identity cluster $C_n$, we lift every pixel of its 2D masks to 3D with the estimated cameras and depths. As the contour of a 2D mask can contain background pixels, lifting them creates 3D floaters that do not belong to the instance. To alleviate this problem, we adopt a simple cross-view check to detect background pixels. For a yielded identity cluster $C_n$ consisting of multi-view 2D masks, we reproject each pixel into other views using $\Pi$ and $D$. Among them, we consider the views where the point is confidently visible, \ie the projected depth agrees with the depth of that keyframe within 3\% (and at least 5\,cm), and both depths have a Pi3X confidence above $1.05$. In a visible view, the pixel passes the check if it falls inside the instance mask of that view. We drop pixels in $C_n$ that fail the check in more than half of its visible reprojected views. Finally, we unproject the remaining pixels of $C_n$ to 3D using $\Pi$ and $D$. We apply the same check and 2D-to-3D lifting to all baselines that output multi-view instance segmentation masks~\cite{zust2025panst3r, qu2026segvggt,li2025iggt,openai_gpt6_astra_2026,yan2024maskclustering,tang2025onlineanyseg,zhao2026mv3dis}.

\noindent\textbf{3D Bounding Box Estimation.} The lifted points only cover the visible surfaces. They do not describe the full extent of an object, which a 3DBB needs. So we run BoxerNet~\cite{boxer2026} on the 2D box of every mask in $C_n$, which gives one 7-DoF 3DBB per keyframe. We then fuse these boxes into one. The fusion is similar to the native fusion of Boxer, except that we use the instance point cloud $P_n$ to check the BoxerNet boxes and filter out deviating ones before averaging. For this check, we only keep the points of $P_n$ with a confidence above $1.05$, and among them the 80\% most confident ones (at least half of the points).

More specifically, given an identity cluster $C_n$ and its members' per-view 3DBBs estimated by BoxerNet~\cite{boxer2026}, we first select a mutually consistent subset of per-view 3DBBs. We compute the 3D IoU between every two boxes, pick the box that overlaps with the most other boxes at an IoU above $0.3$, and keep it together with the boxes it overlaps. If no two boxes overlap, we keep only the most confident one. Second, we weight each kept box by how well it agrees with $P_n$. Let $d_k$ be the median distance from the points of $P_n$ to the surface of box $k$, normalized by the geometric mean of the box's side lengths, where points inside the box have zero distance. We multiply the confidence of box $k$ by $\exp(-d_k/0.03)$, on top of the robust weighting of Boxer that down-weights boxes far from the median. The fused box is the weighted average of the centers, sizes and yaw angles of the kept boxes.

As BoxerNet's amodal predictions can sometimes deviate from the real instance location, we check if the fused box includes most of the $P_n$. We compute the same distance $d$ for it and do not trust the fused box if $d>0.02$. In this case, we re-fit a 7-DoF 3DBB directly to the points of the instance. For our method, this fallback is used for 12\% of the instances on ScanNet, 16\% on ScanNet++, 45\% on Hypersim and 48\% on InfNature. BoxerNet is trained on real indoor captures, and its boxes agree less with our points on the synthetic Hypersim scenes and on the outdoor InfNature scenes, so almost half of their boxes are re-fitted to the points.

We apply the same 3DBB estimation to our method and all segmentation baselines~\cite{qu2026segvggt,zust2025panst3r,li2025iggt,openai_gpt6_astra_2026,tang2025onlineanyseg,zhao2026mv3dis,yan2024maskclustering}.  Additionally, as the native decoder of Fire3D~\cite{xia2026fire3d} only outputs 4-DoF cubes, we also use the same estimation to refit a 7-DoF 3DBB to its output instance point cloud, which yields much better performance on the 3DBB accuracy than its native output.

%% file: supp/fig-network-arc.tex
\begin{figure}[t]
  \centering
  \begin{subfigure}{\linewidth}
    \centering
    \includegraphics[width=\linewidth]{figs/network-arc-1.pdf}
    \caption{\textbf{Data flow.} Given the 2D proposals $M$ with the estimated cameras $\Pi$ and depths $D$, each proposal is represented by its crop tokens, image tokens and a learnable register token. We feed all tokens through $L$ alternating attention blocks. Finally, we form the pairwise features $\mathbf{f}_{uv}$ from the register tokens of the last block and apply a shared MLP head to predict the affinity logits $c_{e}$.}
    \label{fig:arc1}
  \end{subfigure}

  \begin{subfigure}{\linewidth}
    \centering
    \includegraphics[width=\linewidth]{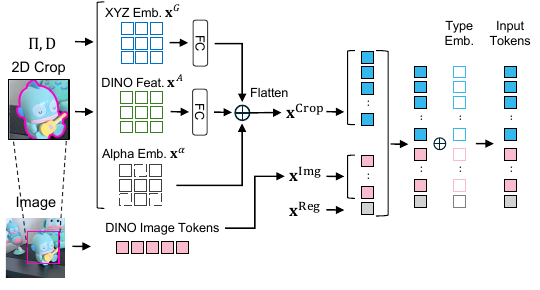}
    \caption{\textbf{Input tokens.} For each patch of a mask crop, we sum the 3D point embedding $\mathbf{x}^G$, the DINOv2 feature $\mathbf{x}^A$ and the learnable inside-mask embedding $\mathbf{x}^\alpha$, and flatten the patches into the crop tokens $\mathbf{x}^{\text{Crop}}$. We concatenate $\mathbf{x}^{\text{Crop}}$ with the global DINOv2 image tokens $\mathbf{x}^{\text{Img}}$ and a learnable register token $\mathbf{x}^{\text{Reg}}$. Finally, we add learnable type embeddings to all tokens.}
    \label{fig:arc2}
  \end{subfigure}

  \caption{\textbf{Architecture} of \modelname{}.}
  \label{fig:architecture_details_supp}
\end{figure}

%% file: supp/runtime.tex
\section{Run Time and Memory}
\label{sec:supp_runtime}

\noindent\textbf{Setup.} We time the full pipeline on ten sequences from each test set. To cover both small and large scenes, we sort the scenes of a test set by the largest number of 2D observations $K$ in one category and pick ten evenly spaced ranks, always including the largest scene. All stages run one after another on one NVIDIA GH200 GPU (96\,GB). We report the GPU time after a warm-up run, and leave out model loading, video decoding and file I/O. Pi3X, VGGT-Omega, DINOv2 and \modelname{} run in bf16, Gemma 4 runs in bf16 on a vLLM server, and SAM 3 runs in its default fp32.

\noindent\textbf{Results.} We list the run time and memory per stage on the four test sets in Tab.~\ref{tab:supp_runtime}. Fig.~\ref{fig:supp_runtime} complements it from three angles. Fig.~\ref{fig:supp_runtime_breakdown} shows how the total GPU time of each test set splits over the stages. Fig.~\ref{fig:supp_runtime_scaling} plots the time of \modelname{} and of the multicut for every category against its number of 2D observations $K$, and Fig.~\ref{fig:supp_runtime_memory} plots the peak memory of \modelname{} in the same way. We summarize our findings below.

\input{supp/runtime-supp-table}
\input{supp/runtime-supp-fig}

\noindent\textbf{Off-the-shelf models take most of the computation.} A few minutes of indoor video are processed in about $3$\,min, and the longer InfNature sequences in about $10$\,min. Fig.~\ref{fig:supp_runtime_breakdown} shows that about half of this time goes to the off-the-shelf 3D reconstruction, which all methods share for lifting and boxing, and most of the rest to the 2D proposals of Gemma 4 and SAM 3. The cost of the reconstruction grows with the length of the video, and Pi3X alone peaks at about $50$\,GB of GPU memory.

Notably, while BA + Depth Refinement accounts for $27\%$--$57\%$ of total run time in our default pipeline, we show in Sec.~\ref{sec:supp_ablate} (Tab.~\ref{tab:ablation_id}) that our association module achieves comparable clustering accuracy without it. Thus, BA is primarily required to maintain downstream 3D geometric accuracy (Sec.~\ref{sec:supp_ablate_downstream}, Tab.~\ref{tab:ablation_downstream}) rather than to support identity association.

\noindent\textbf{Our multi-view identity association adds minimal overhead.} On a typical indoor sequence, \modelname{} and the multicut take less than a second together, which is at most $2\%$ of the total time. Their cost does not depend on the length of the video but on the number of observations $K$ in a category. This cost grows more slowly than the number of mask pairs, which is quadratic in $K$ (Fig.~\ref{fig:supp_runtime_scaling}). The GPU-based RAMA solver can process even our largest categories, with thousands of observations of animals in InfNature, within minutes. Since \modelname{} sees at most $256$ observations in one forward pass, its memory stays below $8$\,GB for every category (Fig.~\ref{fig:supp_runtime_memory}).

%% file: supp/runtime-supp-table.tex
\providecommand{\colA}{\rowcolor{blue!7}}     %
\providecommand{\colB}{\rowcolor{orange!12}}  %
\providecommand{\colC}{\rowcolor{green!10}}   %
\begin{table}[t]
    \centering
    \caption{\textbf{Run time and memory per stage} on ten sequences from each test set, on one GH200 GPU. We report the median over the sequences, and the maximum for the peak memory. \colorbox{blue!7}{Purple} stages are shared by all methods, \ie the end-to-end models, the modular methods and ours. \colorbox{orange!12}{Orange} stages are shared by ours and the modular methods, which use the same 2D proposals. \textbf{Only} \colorbox{green!10}{\textbf{green}} \textbf{stages are unique to our association method, adding minimal computational overhead.} Hypersim provides rendered image sequences rather than videos, so it has no video duration. $^\dagger$Weights of Gemma 4 in bf16. vLLM pre-allocates GPU memory, so we report the model's footprint instead of a measured peak.}
    \label{tab:supp_runtime}
    \footnotesize
    \setlength{\tabcolsep}{4pt}
    \resizebox{\columnwidth}{!}{%
    \input{supp/tabs/runtime-supp}
    }
\end{table}

%% file: supp/tabs/runtime-supp.tex
\begin{tabular}{lcccc}
\toprule
 & ScanNet & ScanNet++ & Hypersim & InfNature \\
\midrule
\multicolumn{5}{l}{\textit{Problem size}} \\
\quad Video Duration (min) & 2.3 & 1.5 & -- & 5.9 \\
\quad Keyframes $T$ & 85 & 129 & 197 & 316 \\
\quad Class queries $C$ & 16 & 17 & 6 & 1 \\
\quad Predicted instances $N$ & 44 & 56 & 18 & 30 \\
\midrule
\multicolumn{5}{l}{\textit{Run time per sequence (s)}} \\
\colA \quad Feedforward Geometry & 64.2 & 37.8 & 20.5 & 111 \\
\colA \quad BA + Depth Refinement & 49.0 & 77.7 & 109 & 149 \\
\colB \quad Gemma 4 boxes & 30.6 & 38.2 & 35.2 & 65.8 \\
\colB \quad SAM 3 masks & 27.9 & 37.0 & 44.4 & 160 \\
\colC \quad \textbf{IDFormer} & 0.46 & 0.51 & 0.35 & 14.8 \\
\colC \quad \textbf{Multicut} & 0.24 & 0.34 & 0.30 & 21.5 \\
\colA \quad 3D Points Lifting & 0.23 & 0.34 & 0.24 & 0.74 \\
\colA \quad 3DBB Estimation & 8.1 & 8.5 & 8.2 & 31.1 \\
\quad Total (min) & 3.1 & 3.1 & 3.2 & 10.6 \\
\midrule
\multicolumn{5}{l}{\textit{Peak GPU memory (GB)}} \\
\colA \quad Feedforward Geometry & 45.9 & 50.6 & 49.7 & 35.5 \\
\colA \quad BA + Depth Refinement & 13.1 & 22.1 & 23.2 & 26.1 \\
\colB \quad Gemma 4 boxes & 59.9$^\dagger$ & 59.9$^\dagger$ & 59.9$^\dagger$ & 59.9$^\dagger$ \\
\colB \quad SAM 3 masks & 9.4 & 11.3 & 9.7 & 9.3 \\
\colC \quad \textbf{IDFormer} & 1.6 & 3.2 & 3.7 & 7.7 \\
\colA \quad 3DBB Estimation & 1.6 & 2.1 & 2.2 & 2.3 \\
\bottomrule
\end{tabular}

%% file: supp/runtime-supp-fig.tex
\begin{figure*}[t]
    \centering
    \begin{subfigure}[b]{0.32\textwidth}
        \centering
        \includegraphics[width=\linewidth]{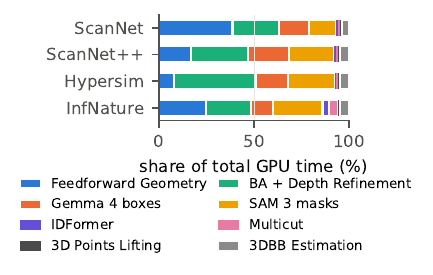}
        \caption{Share of the total GPU time}
        \label{fig:supp_runtime_breakdown}
    \end{subfigure}\hfill
    \begin{subfigure}[b]{0.32\textwidth}
        \centering
        \includegraphics[width=\linewidth]{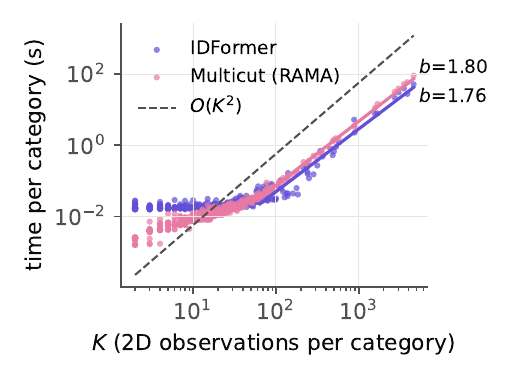}
        \caption{Time per category}
        \label{fig:supp_runtime_scaling}
    \end{subfigure}\hfill
    \begin{subfigure}[b]{0.32\textwidth}
        \centering
        \includegraphics[width=\linewidth]{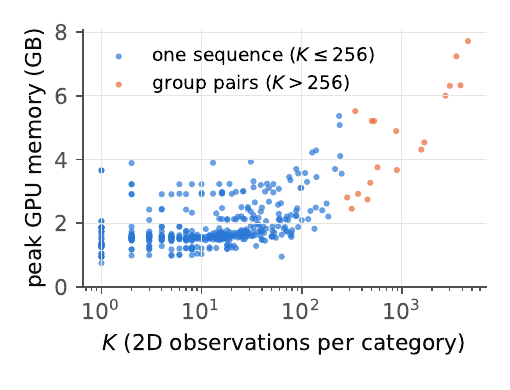}
        \caption{Peak memory of \modelname{}}
        \label{fig:supp_runtime_memory}
    \end{subfigure}
    \caption{\textbf{Run time and memory} on 40 sequences from the four test sets, measured on one GH200 GPU. (a) Share of each stage in the summed GPU time of each test set. Stages below 1\% are drawn at 1\% so that they stay visible. (b) Time of \modelname{} and of the multicut for every category of every sequence, against its number of 2D observations $K$. The lines are power-law fits $t = aK^b$ for $K \geq 64$. The dashed line marks quadratic growth. (c) Peak GPU memory of \modelname{} for every category. Categories with more than $256$ observations are split into group pairs (Sec.~\ref{sec:supp_idformer_infer}).}
    \label{fig:supp_runtime}
\end{figure*}

%% file: supp/exp.tex
\section{Additional Experiments}
\label{sec:supp_exp}

\subsection{Comparison with Modular Baselines}
\label{sec:supp_apbreakdown}

In Sec.~\ref{sec:experiments} (\textit{Comparison with Modular Methods}) of the main paper, we noted that prior modular approaches, such as MaskClustering~\cite{yan2024maskclustering} and MV3DIS~\cite{zhao2026mv3dis}, rely on handcrafted heuristics over 3D geometry to predict 3D instances from multi-view 2D masks, making them vulnerable to reconstruction noise and increased object density. While our principled, multicut-based association already outperforms these baselines on average, here we provide a fine-grained breakdown showing that the performance gap widens substantially for small-sized, sparsely observed and densely cluttered objects.

\input{supp/breakdown-supp-fig}

\subsubsection{Setup.}

We compare against the two strongest baselines from Tab.~\ref{tab:downstream_ap_merged}, MaskClustering~\cite{yan2024maskclustering} and MV3DIS~\cite{zhao2026mv3dis}. We break down the results of Tab.~\ref{tab:downstream_ap_merged}, where all methods receive the same predicted 2D proposals and estimated 3D geometry, and evaluate their 3D instance segmentation. We report point-cloud mAP on object partitions along three axes:

\begin{itemize}
    \item \textit{Object size.} The 3D bounding-box diagonal of the ground-truth (GT) or predicted points, binned into small ($<0.5$\,m), medium ($0.5$--$1.5$\,m), and large ($>1.5$\,m) objects. Because every animal in InfNature exceeds $0.5$\,m and is densely observed, InfNature is omitted from this split. Results are shown in Fig.~\ref{fig:ap_breakdown_supp}.
    \item \textit{Visible view count.} The number of input frames in which a ground-truth object has a 2D mask of at least $256$ pixels (predictions are binned by their predicted mask count). Because Hypersim and InfNature contain almost no sparsely observed objects, we evaluate this split only on ScanNet and ScanNet++.  Results are shown in Fig.~\ref{fig:ap_breakdown_supp}.
    \item \textit{Same-class instance density.} The number of ground-truth instances of the same category within a scene (predictions are binned by the count of their predicted category). On InfNature, each scene contains $8$, $16$, $32$, or $48$ animals of a single species, so scenes are grouped directly by animal count.  Results are shown in Fig.~\ref{fig:ap_crowd_supp}
\end{itemize}
For each bin, we collect ground-truth and predicted objects belonging to the bins and compute their AP scores. Following COCO's area-range evaluation~\cite{lin2014coco}, we ignore predictions that match GT objects outside these subsets.

\noindent\textbf{Sparse input views.} In addition to breaking down the existing results in Tab.~\ref{tab:downstream_ap_merged}, we also create new test sequences by subsampling the input views and re-evaluate methods' performance under sparse input views. We keep every $k$-th keyframe for $k \in \{2, 4, 8\}$ and re-run our geometry reconstruction pipeline on the subsampled frames only. We then provide the same geometry and predicted 2D proposals on the subsampled frames to all three methods, and compare their predicted instance point clouds against the ground-truth objects visible in those frames. Sparser input views mean fewer observations per object and noisier geometry, posing challenges to all methods. We report the results in Fig.~\ref{fig:sparse_supp}.

\subsubsection{Results.}
\label{sec:supp_apbreakdown_results}

\noindent\textbf{Our gain over MaskClustering widens on small and sparsely observed objects.} As shown in Fig.~\ref{fig:ap_breakdown_supp},  across all objects, our method outperforms MaskClustering by $0.5$, $5.1$, and $3.4$ mAP on ScanNet, ScanNet++, and Hypersim, respectively, whereas this margin expands to $3.4$, $10.7$, and $5.1$ mAP for small objects ($<0.5$\,m). Similarly, for objects observed in at most $4$ keyframes, the lead widens to $4.7$ mAP on ScanNet and $9.7$ mAP on ScanNet++. This occurs because MaskClustering discards 2D masks with uncertain depth estimates or insufficient covisible views when multi-view consensus cannot be reliably computed. Such filtering disproportionately drops small and sparsely observed objects, causing entire instances to be missed whenever all their masks are filtered out. In contrast, our learned affinity predictor (\modelname{}) requires no rigid geometric filtering heuristics. Qualitatively, MaskClustering misses two of the six boxes in Fig.~\ref{fig:abl_box}, one side of the bookshelf in Fig.~\ref{fig:abl_closet}, several pictures in Fig.~\ref{fig:supp_vis_sn_2}, a chair in Fig.~\ref{fig:supp_vis_hs_1}, and multiple chairs and tables in Fig.~\ref{fig:supp_vis_hs_3}, all of which our method successfully recovers.

\noindent\textbf{Our gain over MV3DIS widens on cluttered scenes.} As shown in Fig.~\ref{fig:ap_crowd_supp}, as the number of same-category instances per scene increases from $1$ to $8$ or more, our margin over MV3DIS grows from within $0.2$ mAP to $7.3$, $6.4$, and $11.2$ mAP on ScanNet, ScanNet++, and Hypersim, respectively. InfNature exhibits the same trend. MV3DIS drops from $99.1$ with $8$ animals sharply to $81.2$ and $75.7$ mAP with $32$ and $48$ animals, whereas our method maintains $93.3$ to $99.6$ mAP across all crowd densities.
This degradation occurs because MV3DIS greedily grows instances over neighboring 3D superpoints, merging two of them whenever their points fall into the same 2D mask in at least half of the views that see both. As a result, a single superpoint straddling the contact between two touching instances can join them. Such contacts are more frequent in cluttered scenes with noisy geometry at object boundaries.

Qualitatively, MV3DIS over-merges two pillows in Fig.~\ref{fig:supp_vis_sn_2}, two chairs in Fig.~\ref{fig:supp_vis_sn_3}, two tables in Fig.~\ref{fig:supp_vis_pp_1}, five pillows in Fig.~\ref{fig:supp_vis_hs_2}, tables in Fig.~\ref{fig:supp_vis_hs_3}, and animals in Fig.~\ref{fig:supp_vis_nat}. In contrast, by running multicut optimization over \modelname{}'s predicted affinities, our method cleanly separates these closely packed instances.

\noindent\textbf{With fewer keyframes, MaskClustering degrades the fastest, while our method stays best at every rate.} In Fig.~\ref{fig:sparse_supp}, we subsample the input frames, rerun our 3D reconstruction pipeline on the subsampled frames, and feed the re-estimated geometry and predicted 2D proposals from those frames into all three methods. We then unproject their predicted clusters into 3D instance segmentations using the re-estimated geometry and evaluate them against the ground truth. As geometric reconstruction becomes noisier under sparser views, segmentation errors naturally increase, degrading the mAP of all methods.

Our method achieves the highest mAP at every keyframe rate across all four test sets. From full density to $1/8$ of the keyframes, our margin over MaskClustering grows from $0.5$ to $10.6$ mAP on ScanNet and from $5.1$ to $10.8$ mAP on ScanNet++. MaskClustering's abstention rule is again the primary cause. At $1/8$ keyframe density ($k=8$), MaskClustering drops entire objects $35\%$, $29\%$, $19\%$, and $27\%$ of the time on the identity benchmarks of ScanNet, ScanNet++, Hypersim, and InfNature, compared with $9\%$, $6\%$, $7\%$, and $1\%$ at full density, whereas our method drops at most $4.3\%$ on the indoor test sets. With fewer views, fewer masks of an object share covisible keyframes, and the noisier geometry causes its back-projection test to fail more frequently. MV3DIS copes much better with fewer views, and our margin over MV3DIS remains roughly constant across sampling rates, staying between $0.6$ and $1.4$ mAP on ScanNet, $1.4$ and $3.0$ mAP on ScanNet++, and $3.7$ and $6.2$ mAP on Hypersim. On InfNature, this gap narrows from $14.6$ to $3.7$ mAP as all three methods lose substantial accuracy at $1/8$ density.

\noindent\textbf{Explaining the remaining gap.} On ScanNet, we slightly underperform MaskClustering on objects larger than $1.5$\,m ($-2.8$ mAP) and those seen in $>10$ keyframes ($-2.5$ mAP). This gap stems from precision rather than recall: at an F-score threshold of $0.25$, our recall matches MaskClustering on large objects ($70.0\%$) and exceeds it on densely observed ones ($80.4\%$ vs.\ $79.4\%$), yet we output more false positives ($273$ vs.\ $219$ and $78$ vs.\ $45$).

These extra false positives have two major sources. The first is the annotation noise discussed in Sec.~\ref{sec:supp_annotproblem}. Many of them are valid objects that ScanNet does not annotate, and MaskClustering avoids most of these because it drops them. The second source is errors of the shared 2D proposals. Our method and MaskClustering share $204$ false positives caused by 2D classification ambiguity or error, such as an armchair detected as a sofa. However, these false positives cost differently for two methods. Our method links every mask of such a detection, while MaskClustering drops some of them. Our false positive objects therefore have more masks and are ranked earlier than in MaskClustering, costing us more AP.

Both sources trace back to the same design difference. MaskClustering abstains whenever multi-view support is weak, and this rule is what costs it the small and sparsely observed objects above. On ScanNet's large and densely observed objects, the same rule filters out detector errors and unannotated objects alike, which happens to suit this benchmark. Our method assigns every proposal to an object and leaves the decision of what to keep to the confidence score. Learning to filter out real pixel noise is a natural way to close this gap without giving up our recall on small and sparse objects. We will discuss this in Sec.~\ref{sec:supp_limit_point}.

\subsection{Incomplete Labels in Real-world Datasets}
\label{sec:supp_annotproblem}

In Sec.~\ref{sec:experiments} (\textit{Comparison with Modular Methods}) of the main paper, we noted that ScanNet~\cite{dai2017scannet} does not annotate every object of the target classes in each scene. A method that finds such an unannotated object is penalized, because its prediction counts as a false positive. MaskClustering~\cite{yan2024maskclustering}, which relies on heuristic clustering rules, is much more conservative than our method. It drops objects that lack enough geometric support, so it outputs fewer of these objects and is penalized less by this annotation noise. This explains part of the small gap between our method ($\text{AP}_{25}=47.6$) and MaskClustering ($\text{AP}_{25}=47.8$) on ScanNet.

\input{supp/figs/sn-label/sn-label-fig}
\input{supp/tabs/ablation-id}
\noindent\textbf{Visual examples.} Fig.~\ref{fig:sn_label_missing} shows a TV screen, a table, a sofa, a chair and a bookshelf that our method recovers but ScanNet does not annotate. Each of these predictions counts as a false positive in the AP computation. MaskClustering outputs none of them as their 2D masks do not have confident geometry estimation or sufficient multi-view consensus, so it avoids the penalty. Fig.~\ref{fig:sn_label_dense} shows a second case, where both methods find an unannotated object. Our method links the keyboard across $13$ views and the whiteboard across $12$ views. MaskClustering keeps only $2$ and $7$ of these views and drops the rest. Both methods are charged a false positive here, but the cost is not the same. AP ranks predictions by the fraction of views that support them, so our well-supported prediction lands near the top of the ranking and lowers precision at every recall level after it. MaskClustering's prediction is ranked lower and hurts its AP less.

In addition to ScanNet, ScanNet++ also has incomplete annotation. Fig.~\ref{fig:supp_vis_pp_3} shows a typical example, where the ground-truth annotations omit a number of chairs and desks in the cluttered classroom.

\noindent\textbf{How often does this happen?} We focus on the two ScanNet bins of Fig.~\ref{fig:ap_breakdown_supp} where our method has lower mAP than MaskClustering due to more false positive samples, namely large objects (L, $44.7$ vs.\ $47.5$ mAP) and objects visible in more than $10$ frames ($66.6$ vs.\ $69.1$). In each bin, we collect the false positives (FP) of each method that the other method does \emph{not} predict, so these extra FPs are exactly the errors that separate the two methods. We then inspect each one in the input video without knowing which method produced it. We label it a \emph{label error} if it is a valid object of the predicted class that ScanNet does not annotate, \emph{genuine} if the prediction itself is wrong or a duplication, and \emph{ambiguous} if it cannot be decided from the video (\eg, a blurred object whose class is unclear, an L-shaped kitchen counter or a wall of bookshelf units that can be counted as one or multiple).

For large objects, $49$ of our $101$ extra false positives are label errors, compared with $13$ of MaskClustering's $42$. Once label errors are set aside, the two methods make a similar number of genuine mistakes ($18$ vs.\ $13$, plus $17$ vs.\ $15$ duplicates). The remaining difference lies mostly in ambiguous cases ($17$ vs.\ $1$). For densely observed objects, $19$ of our $35$ extra false positives are label errors, while MaskClustering has only $3$ extra false positives and none of them is a label error. In both bins, a large share of the errors that separate us from MaskClustering are therefore valid objects missing from the annotation rather than mistakes of our method. We use the original labels in our evaluation and leave improving the ScanNet annotation as a future direction.

\noindent\textbf{Broader implications for dataset labeling.} These findings also suggest that our method can have broader implications in improving existing datasets and annotating future datasets. Exhaustively annotating every object in a 3D scene is extremely labor-intensive, leaving even gold-standard benchmarks like ScanNet with unannotated instances of their own target categories. Because our framework automatically discovers multi-view consistent masks across diverse open-vocabulary object categories, even including overlooked items, it can act as an effective human-in-the-loop annotation assistant. Rather than exploring entire 3D scenes from scratch to hunt down missed objects, annotators can simply verify or refine our model's proposals, substantially reducing the cost of curating cleaner, more complete 3D datasets.

\subsection{Ablation on Identity Association}
\label{sec:supp_ablate}
\input{supp/figure-ablation}

In this section, we ablate the core design choices of our multi-view identity association pipeline, comparing architectural variants of \modelname{} and different clustering strategies. Following the evaluation protocol in the main paper (Sec.~\ref{subsec:identity_association}), we feed identical ground-truth 2D masks and estimated 3D geometry into every variant. We evaluate pairwise affinity prediction with classification Precision / Recall / $\text{F}_1$, and clustering accuracy with BCubed Precision / Recall / $\text{F}_1$~\cite{bagga1998bcube}. This isolates association from 2D detection noise and offers unambiguous ground-truth identity labels for evaluation, directly assessing the method's ability to match and re-identify multi-view 2D observations.

\noindent\textbf{Variants.} We study different variants by removing one or more components of our default setting.
\begin{itemize}
    \item \textit{w/o multicut.} We replace minimum cost multicut with greedy edge contraction, which merges all masks connected by positive affinities of our default model.
    \item \textit{w/o cross-node attn.} We remove the register attention, the global attention and the covisibility bias. Each mask is encoded independently, and only the affinity head compares two masks, as in a Siamese network.
    \item \textit{w/o register attn.}, \textit{w/o global attn.} and \textit{w/o covisibility bias.} We remove one of these three components at a time. Without the register attention, the covisibility bias is removed as well, since it is added to the register attention.
    \item \textit{isolated pairs.} The model takes only two masks as input, instead of attending over all masks of a class. It must encode every mask once per pair, so its cost grows quadratically with the number of masks. We therefore use a lighter backbone, with 2 blocks of width 256, to keep its run time comparable to our default model. All pairs of a scene share one normalized 3D frame, computed from the scene point cloud.
    \item \textit{w/o 3D ($\mathbf{x}^G$).} We remove all 3D cues, \ie the geometry tokens and the covisibility bias, so the affinities only rely on the appearance features $\mathbf{x}^A$.
    \item \textit{w/o DINO ($\mathbf{x}^A$), geometry only.} We remove the DINOv2 features, so the model only sees the geometry and the mask indicator.
    \item \textit{coarse geometry (w/o BA).} We keep our default model, but feed it the coarse geometry regressed by feed-forward backbone~\cite{wang2026pi3,wang2026vggtomega} without bundle adjustment and depth refinement.
    \item \textit{$L=3$ blocks.} We halve the number of blocks.
\end{itemize}

For architectural variants, we retrain a new model using the same training data as our default model (Sec.~\ref{sec:supp_idformer_train}).

\noindent\textbf{Multicut is essential.} With greedy contraction on the same affinities, a single false positive edge merges two objects. Its $\text{B}^3$ precision drops on every test set, and its $\text{B}^3\text{F}_1$ falls from $94$ to $75$ on Hypersim and from $89$ to $11$ on InfNature, where many look-alike animals stand close to each other.

\noindent\textbf{Geometry is the main cue and appearance is redundant.} Without 3D cues, $\text{B}^3\text{F}_1$ drops by $12$ to $68$ points. Appearance alone cannot tell apart similar instances, and on InfNature, where the animals of a scene look alike, the pairwise $\text{F}_1$ falls to $12$. The DINOv2 features, in contrast, can be removed without loss. The geometry-only model matches or exceeds our default model on all four test sets, and on InfNature it raises the pairwise precision from $63$ to $83$, since appearance features tend to link look-alike animals. We keep the DINOv2 features in all other experiments for consistency, and will release both the full and geometry-only checkpoints for future development.

\noindent\textbf{Association is robust to coarse geometry.} In \textit{coarse geometry}, our default model receives the feed-forward geometry before bundle adjustment. Its cameras are clearly less accurate. The pose AUC at $5^\circ$ of the keyframes drops from $79.9$ to $51.6$ on ScanNet++, from $99.2$ to $90.3$ on Hypersim and from $99.6$ to $41.8$ on InfNature. Only on ScanNet are the feed-forward cameras slightly more accurate than the refined ones ($38.7$ vs.\ $33.3$), possibly because the ground-truth poses of ScanNet, estimated by BundleFusion~\cite{dai2017bundlefusion}, are themselves noisy. Still, both the pairwise $\text{F}_1$ and the $\text{B}^3\text{F}_1$ stay within one point of our default setting on ScanNet++ and Hypersim, and rise from $94$ to $97$ on ScanNet. On InfNature, despite the strong camera drift, the pairwise $\text{F}_1$ only drops from $74$ to $70$, and the $\text{B}^3\text{F}_1$ from $89$ to $82$. This suggests that \modelname{} retains much of its accuracy even with considerably noisier geometry input.

\noindent\textbf{Cross-node context improves the affinities.} Without any cross-node attention, the pairwise $\text{F}_1$ drops on all four test sets, \eg from $96$ to $87$ on ScanNet++ and from $95$ to $85$ on Hypersim. When two masks barely overlap in 3D, it can be ambiguous to decide their affinity merely based on the two masks' geometry and appearance. For example, they may show opposite sides of one large bed, or two stacked boxes. Cross-node attention resolves this ambiguity by jointly processing multiple observations where two non-overlapping masks can be bridged by the others. The isolated-pairs model confirms the effectiveness of multi-view context in indoor scenes, where its pairwise $\text{F}_1$ is $4$ to $9$ points lower. On InfNature, by contrast, animals do not physically overlap or stack like indoor furniture and the wide field-of-view cameras rarely split an individual across disjoint partial views, making pairwise cues sufficient for accurate affinity prediction.

\noindent\textbf{Which part of the cross-node context matters?} \modelname{} passes information between masks in three ways. The register attention exchanges information among the register tokens of all masks, the global attention runs over all tokens of all masks, and the covisibility bias tells the register attention which masks overlap in 3D. We remove them one at a time (\textit{w/o register attn.}, \textit{w/o global attn.} and \textit{w/o covisibility bias}). The register attention and the covisibility bias carry most of the benefit. Without either of them, $\text{B}^3\text{F}_1$ drops by $1$ to $3$ points on ScanNet++, Hypersim and InfNature. The global attention is not needed. Without it, the results stay the same on ScanNet and ScanNet++ and even improve on Hypersim and InfNature, probably because register attention is sufficient to model cross-node interaction. Therefore, we will release a light-weight checkpoint without global attention.

\noindent\textbf{Multicut absorbs part of the affinity errors.} The gaps in $\text{B}^3\text{F}_1$ are smaller than those in pairwise $\text{F}_1$. On ScanNet++, \textit{w/o cross-node attn.} trails our default model by $9$ points in pairwise $\text{F}_1$ but by only $4$ points in $\text{B}^3\text{F}_1$, since the cycle constraints override isolated wrong edges. Confident and consistent errors still survive, as the examples in Figs.~\ref{fig:ablation_merge} and~\ref{fig:ablation_split} show.

\noindent\textbf{A deeper model slightly improves the affinities.} With half of the blocks ($L=3$), the pairwise $\text{F}_1$ drops by $1$ to $2$ points and the $\text{B}^3\text{F}_1$ by $1$ point on ScanNet++ and Hypersim, while ScanNet is unchanged. On InfNature, the two models are on par. Our default depth of $L=6$ therefore gives a small gain on ScanNet++ and Hypersim.

\noindent\textbf{Visual examples.} Figs.~\ref{fig:ablation_merge} and~\ref{fig:ablation_split} compare the variants on two hard cases, touching objects and large objects whose views barely overlap. We also show MaskClustering~\cite{yan2024maskclustering} and Boxer~\cite{boxer2026}. All methods take the same ground-truth 2D masks, and we lift each cluster to 3D with the same geometry. In Fig.~\ref{fig:ablation_merge}, greedy contraction over-merges the touching boxes and containers (Figs.~\ref{fig:abl_box} and~\ref{fig:abl_container}). Without cross-node context, the model predicts confident false positive affinities, and even multicut merges the boxes, the lamps and the containers (Figs.~\ref{fig:abl_box}, \ref{fig:abl_lamp} and~\ref{fig:abl_container}). MaskClustering drops two valid boxes for lack of geometric support, yet splits the containers when it accepts their inconsistent depth. Boxer merges objects whose boxes touch. In Fig.~\ref{fig:ablation_split}, the variants without cross-node context split the bed and the bookshelf into two objects (Figs.~\ref{fig:abl_bed} and~\ref{fig:abl_closet}), and MaskClustering splits the bed into three and drops one side of the bookshelf. Our default model recovers every object of both figures as one cluster.

\subsection{Ablation on Other Modular Stages}
\label{sec:supp_ablate_downstream}

Having studied the multi-view identity association in Sec.~\ref{sec:supp_ablate}, we now fix our default \modelname{} and multicut module and examine how the other stages of our modular pipeline affect downstream 3D instance segmentation and bounding box detection. Specifically, we ablate (1) off-the-shelf 2D proposal detectors, (2) 3D reconstruction with and without bundle adjustment, and (3) 3D bounding box (3DBB) estimation methods, reporting downstream point-level and 3DBB AP in Tab.~\ref{tab:ablation_downstream}.

\noindent\textbf{2D detection.} We compare four sources of 2D proposals. Our default setting \textit{Gemma 4 (31B)} uses Gemma 4 to detect 2D boxes and SAM 3 to predict 2D masks from the 2D boxes. In \textit{SAM 3 text prompt}, we prompt SAM 3 with each class name alone on every keyframe to generate masks without Gemma 4's 2D boxes. On ScanNet and ScanNet++, SAM 3 alone is a much weaker open-vocabulary detector than Gemma 4 and misses many objects, \eg, its 2D mask recall drops from $0.51$ to $0.38$ on ScanNet. The downstream point mAP drops accordingly, by more than half on ScanNet and ScanNet++. This verifies the importance of combining an open-source VLM's object-level perception with SAM 3's pixel-level refinement. A lighter detector also works on real scans. With \textit{Gemma 4 (4B active)}, which activates about 4B instead of 31B parameters per token, the point mAP is $39.3$ on ScanNet and $53.1$ on ScanNet++, still far above SAM 3 alone. On Hypersim, however, it finds no object at all in 8 of the 42 camera trajectories and falls slightly below SAM 3 alone.

In \textit{GPT-6 Astra}, we replace Gemma 4 with GPT-6 Astra, feeding keyframes in chunks to obtain per-frame 2D bounding boxes without cross-frame identities. Querying GPT-6 Astra for these per-frame boxes costs \$294 over all 147 test sequences. Leveraging GPT-6 Astra's stronger 2D perception raises point mAP by $+6.5$ on Hypersim and $+1.3$ on ScanNet++. On ScanNet, replacing Gemma 4 with GPT-6 Astra lowers the point mAP by $2.0$, which may be due to the incomplete manual annotations of ScanNet analyzed in Sec.~\ref{sec:supp_annotproblem}. Notably, compared with querying GPT-6 Astra end-to-end in Tab.~\ref{tab:downstream_ap_merged}, combining its 2D proposals with our association module yields substantially higher accuracy (\eg, $53.3$ vs.\ $42.9$ point mAP on Hypersim) while reducing the API cost by $30\%$ (\$294 vs.\ \$419 over all 147 test sequences). This demonstrates that our identity association method serves as a principled complementary tool for frontier proprietary models to tackle 3D vision tasks more effectively and efficiently.
\input{supp/tabs/ablation-downstream}

\noindent\textbf{3D reconstruction.} Bundle adjustment (BA) substantially reduces geometric drift, particularly in long sequences and outdoor scenes (InfNature) where feed-forward geometry backbones~\cite{wang2026pi3,wang2026vggtomega} are prone to metric inaccuracies. Without BA, keyframe pose $\text{AUC}@5^\circ$ drops from $79.9$ to $51.6$ on ScanNet++, from $99.2$ to $90.3$ on Hypersim, and from $99.6$ to $41.8$ on InfNature. Because we rely on the estimated geometry to unproject clustered 2D masks into 3D, removing BA decreases point mAP by $7.2$ on ScanNet++, $1.5$ on Hypersim, and $29.1$ on InfNature. However, as shown in Sec.~\ref{sec:supp_ablate}, multi-view association itself is barely affected by this coarser geometry, suggesting that the mAP drop stems primarily from misaligned 3D point unprojection. Conversely, on ScanNet, the raw feed-forward camera poses are slightly more accurate than the BA-refined ones, increasing point mAP from $45.8$ to $49.5$ without BA. Nevertheless, we retain bundle adjustment across all test sets for pipeline consistency.

\noindent\textbf{3D bounding box estimation.} As described in Sec.~\ref{sec:supp_proxyest}, our default pipeline uses BoxerNet~\cite{boxer2026} to predict per-frame 3DBBs and fuses them into the final 3DBB of each object cluster. Alternatively, we can fit a gravity-aligned box with a yaw angle directly to the lifted 3D points of each object, as our pipeline does when it falls back to the point fit. However, this fitting can only cover the visible surface of objects, failing to estimate the object's full extent beyond the observation. We demonstrate that using BoxerNet~\cite{boxer2026} for amodal inference plays a critical role in improving downstream bounding box accuracy.
Compared with the point fit, BoxerNet's amodal boxes improve the box AP substantially on the three indoor test sets, \eg, from $18.2$ to $38.6$ $\text{AP}_{25}$ on ScanNet. On InfNature, BoxerNet, which is trained on indoor scenes, is less reliable for animals. There our fusion often falls back to the point fit, whenever a fused box disagrees with the points (Sec.~\ref{sec:supp_proxyest}), and both variants perform similarly ($88.5$ vs.\ $89.8$ $\text{AP}_{25}$).

\subsection{Visual Results}
\label{sec:supp_visresults}

We provide additional qualitative results on ScanNet~\cite{dai2017scannet} (Fig.~\ref{fig:supp_vis_sn}), ScanNet++~\cite{yeshwanth2023scannet++} (Fig.~\ref{fig:supp_vis_pp}), Hypersim~\cite{roberts2021hypersim} (Fig.~\ref{fig:supp_vis_hs}), and Infinigen Nature~\cite{infinigen2023infinite} (Fig.~\ref{fig:supp_vis_nat}). For each sequence, we compare both point instance segmentations and 3D bounding boxes produced by our method against major baselines. Please refer to the individual figure captions for detailed scene-by-scene analyses.
\input{supp/supp-vis-results/supp-vis}
\makeatletter
\def\supp@flushfloats{\if@firstcolumn\clearpage\else\afterpage{\supp@flushfloats}\fi}
\afterpage{\supp@flushfloats}
\makeatother

%% file: supp/breakdown-supp-fig.tex
\begin{figure*}[t]
    \centering
    \begin{subfigure}{\textwidth}
        \centering
        \includegraphics[width=0.92\textwidth]{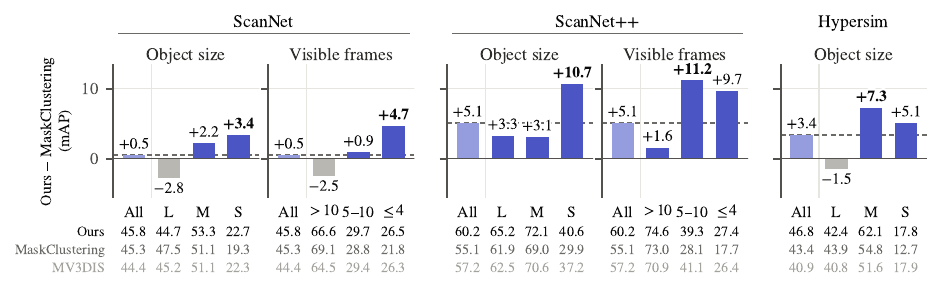}
        \caption{\textbf{Our gain over MaskClustering~\cite{yan2024maskclustering} widens on small and few-view objects.} Breakdown by object box diagonal size (S: $<0.5$\,m, M: $0.5$--$1.5$\,m, L: $>1.5$\,m) and by the number of visible frames. We omit the frame split on Hypersim and both splits on InfNature, which have too few objects in some bins.}
        \label{fig:ap_breakdown_supp}
    \end{subfigure}

    \vspace{2pt}

    \begin{subfigure}{\textwidth}
        \centering
        \includegraphics[width=0.92\textwidth]{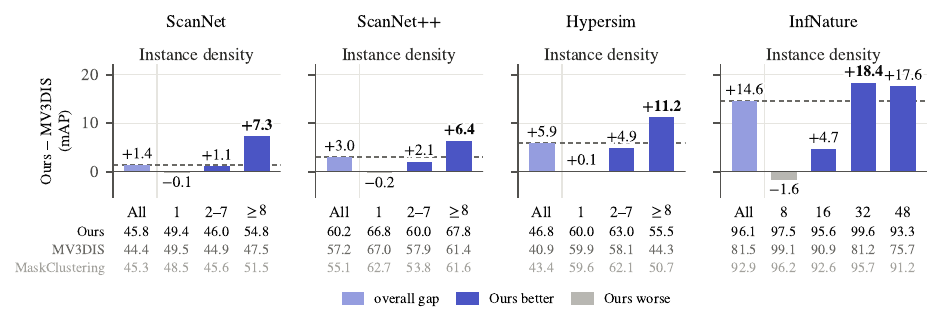}
        \caption{\textbf{Our gain over MV3DIS~\cite{zhao2026mv3dis} widens with increasing instance density.} Breakdown by the number of instances of the same class in a scene. On InfNature, scenes are grouped by their number of animals.}
        \label{fig:ap_crowd_supp}
    \end{subfigure}
    \caption{\textbf{Performance breakdown of the point mAP in Tab.~\ref{tab:downstream_ap_merged}.} We group objects by their size, visible view count, and same-class instance density. We compare our method with the two strongest modular methods~\cite{zhao2026mv3dis,yan2024maskclustering}, which receive the same geometry and predicted 2D proposals. Each bar is the mAP gap of our method over the compared baseline; the lighter first bar and the dashed line mark the gap on all objects. Below each bar are the absolute mAP of the three methods. See Sec.~\ref{sec:supp_apbreakdown_results} for more details.}
    \label{fig:ap_breakdown_supp_0}
\end{figure*}

\begin{figure*}[t]
    \centering
    \includegraphics[width=0.92\textwidth]{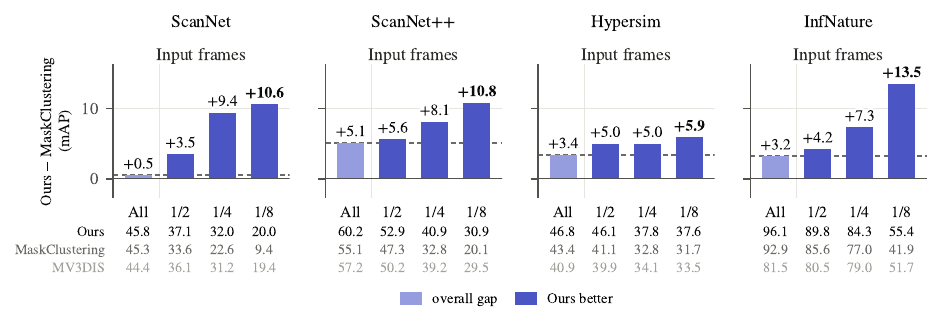}
    \caption{\textbf{Our gain over MaskClustering~\cite{yan2024maskclustering} widens under sparser input views.} The evaluation protocol follows Tab.~\ref{tab:downstream_ap_merged} except that we keep every $k$-th input frame for $k \in \{2, 4, 8\}$. We provide all three methods with predicted 2D proposals on the subsampled frames and geometry estimated only from those frames. Point-cloud mAP are reported. Each bar is the mAP gap of our method over MaskClustering; the lighter first bar and the dashed line mark the gap with all keyframes. Below each bar are the absolute mAP of the three methods. See Sec.~\ref{sec:supp_apbreakdown_results} for more details.}
    \label{fig:sparse_supp}
\end{figure*}

%% file: supp/figs/sn-label/sn-label-fig.tex
\begin{figure*}[t]
    \centering
    \renewcommand{\thesubfigure}{\roman{subfigure}}
    \begin{subfigure}[t]{0.325\linewidth}\centering
        \includegraphics[width=\linewidth]{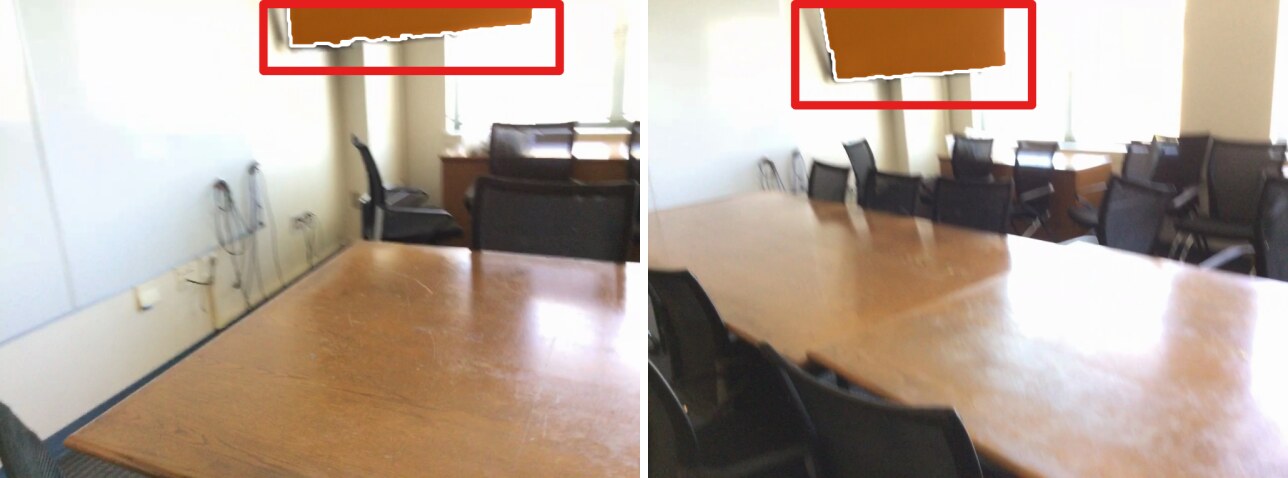}
        \caption{\emph{TV screen} hanging above a meeting table.}\label{fig:snlabel_tv}
    \end{subfigure}\hfill
    \begin{subfigure}[t]{0.325\linewidth}\centering
        \includegraphics[width=\linewidth]{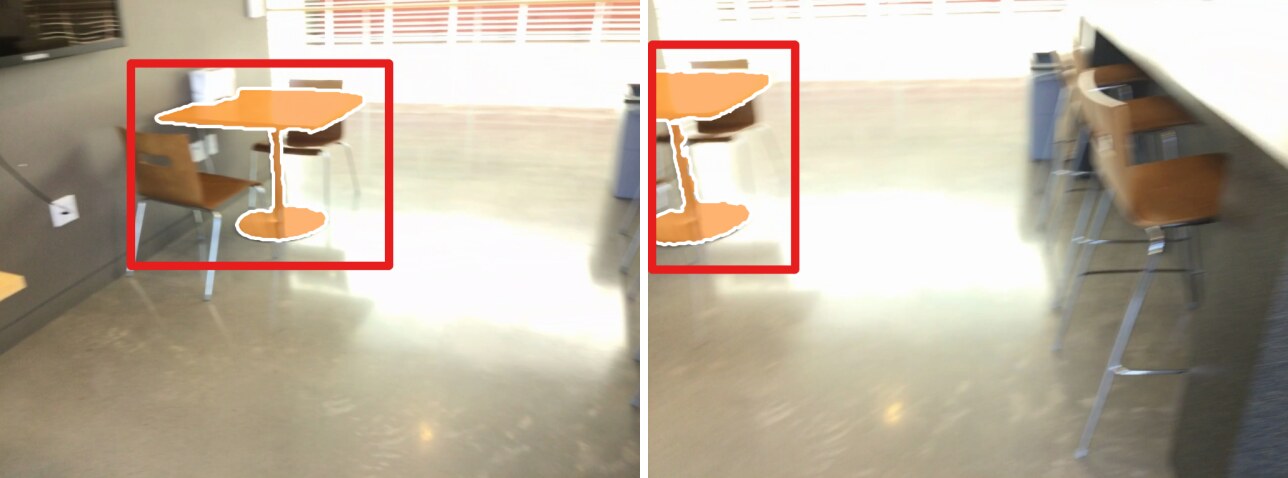}
        \caption{\emph{Table} in a cafeteria.}\label{fig:snlabel_table}
    \end{subfigure}\hfill
    \begin{subfigure}[t]{0.325\linewidth}\centering
        \includegraphics[width=\linewidth]{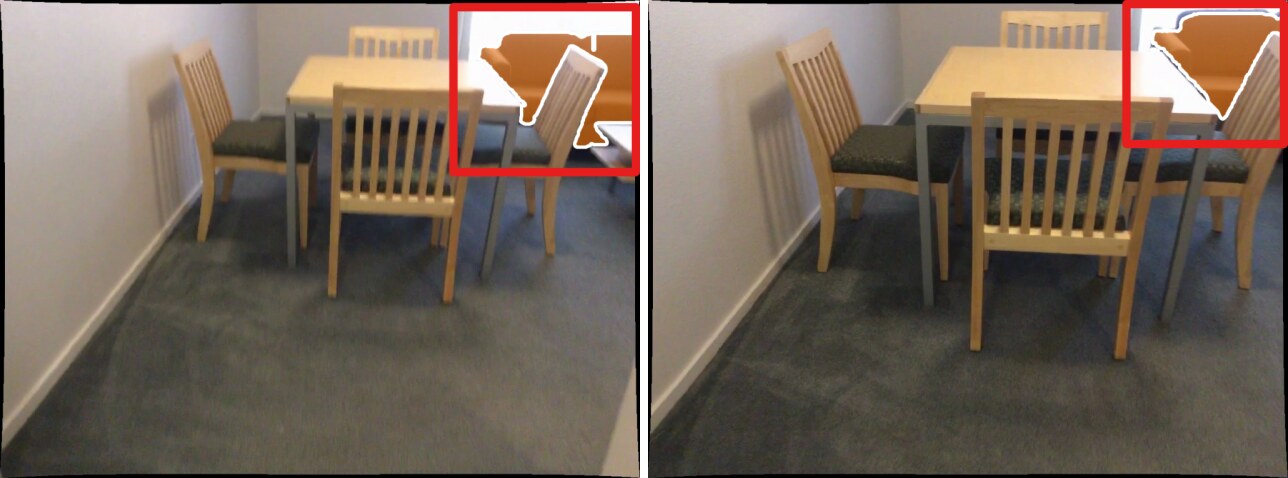}
        \caption{\emph{Sofa} behind a dining set.}\label{fig:snlabel_sofa}
    \end{subfigure}\\[4pt]
    \begin{subfigure}[t]{0.49\linewidth}\centering
        \includegraphics[width=\linewidth]{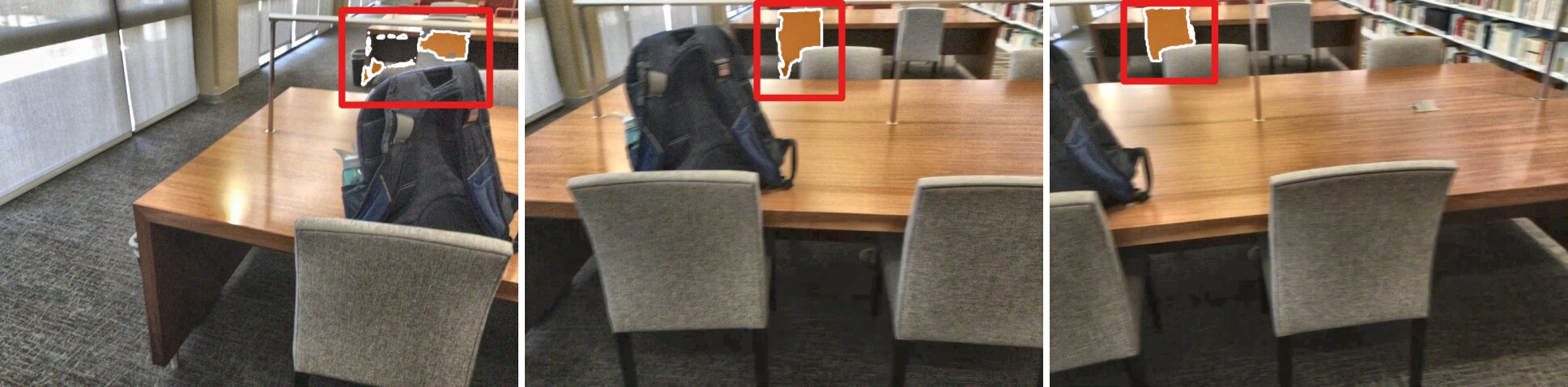}
        \caption{\emph{Chair} at the far table of a library.}\label{fig:snlabel_chair}
    \end{subfigure}\hfill
    \begin{subfigure}[t]{0.49\linewidth}\centering
        \includegraphics[width=\linewidth]{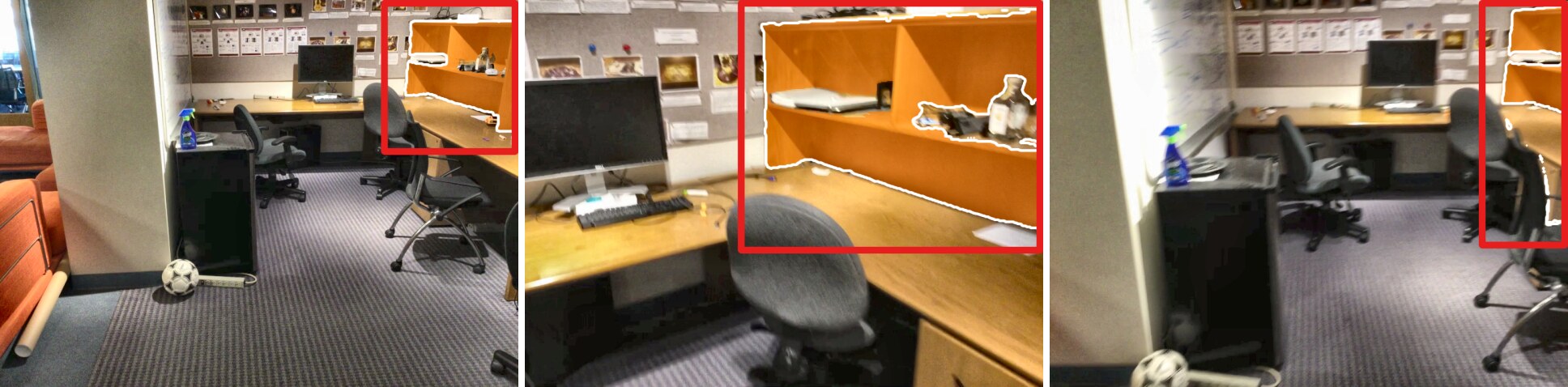}
        \caption{\emph{Bookshelf} above a desk.}\label{fig:snlabel_bookshelf}
    \end{subfigure}
    \caption{\textbf{Our method discovers valid objects overlooked in ScanNet's ground-truth annotations.} Each example shows every 2D mask that our method groups into the object (orange), one view per mask. These objects are counted as false positives in our evaluation. A red box marks the object in each view. Using the same 2D per-frame masks, MaskClustering~\cite{yan2024maskclustering} does not output any of these objects as it drops all of their masks.}
    \label{fig:sn_label_missing}
\end{figure*}

\begin{figure*}[t]
    \centering
    \renewcommand{\thesubfigure}{\roman{subfigure}}
    \begin{subfigure}[b]{\linewidth}\centering
        \includegraphics[width=\linewidth]{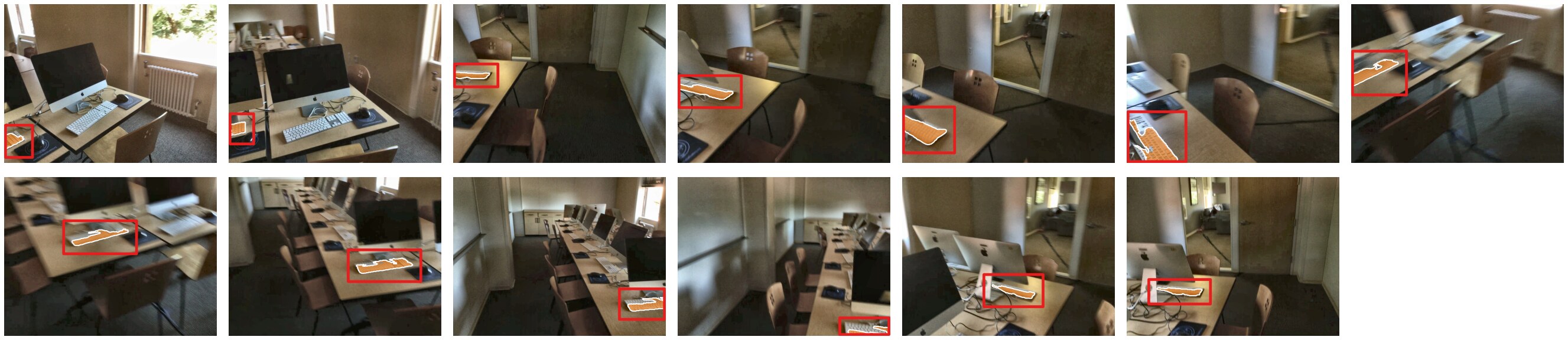}
        \caption{\emph{Computer keyboard}. Our method groups all $13$ masks into one object. MaskClustering recalls only $2$ of these masks.}\label{fig:snlabel_keyboard}
    \end{subfigure}\\[6pt]
    \begin{subfigure}[b]{\linewidth}\centering
        \includegraphics[width=\linewidth]{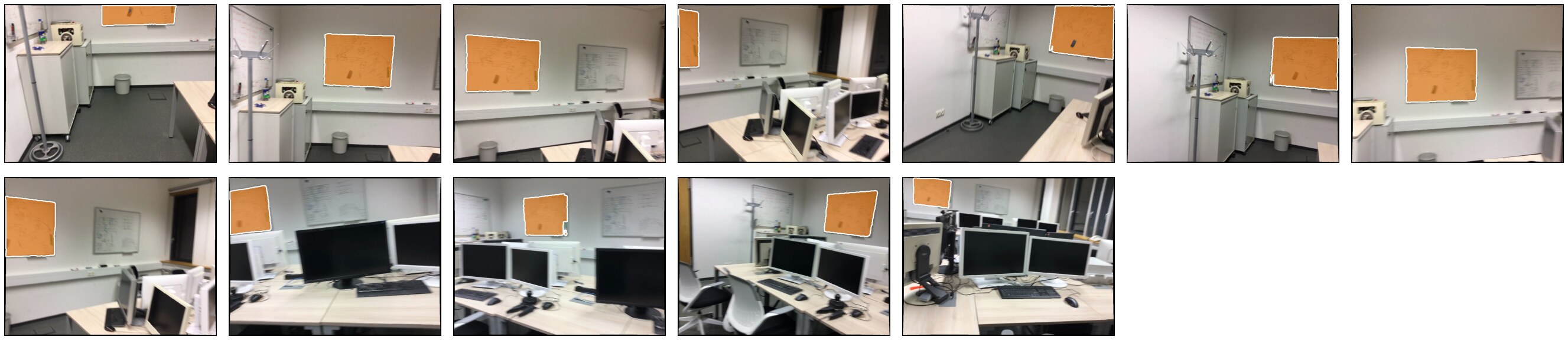}
        \caption{\emph{Whiteboard} (class \emph{writing board or bulletin board}). Our method groups all $12$ masks into one object. MaskClustering recalls only $7$ of these masks.}\label{fig:snlabel_board}
    \end{subfigure}
    \caption{\textbf{Our method discovers valid objects overlooked in ScanNet's ground-truth annotations, retaining more 2D observations than MaskClustering.} Each tile shows one view with our identity-consistent 2D masks of the object (orange). In (i), a red box marks the small keyboard. MaskClustering~\cite{yan2024maskclustering} also outputs both objects, but drops most of their masks. ScanNet does not annotate either object, so both predictions count as false positives.}
    \label{fig:sn_label_dense}
\end{figure*}

%% file: supp/tabs/ablation-id.tex
\definecolor{rk1}{RGB}{120,190,120}\definecolor{rk2}{RGB}{180,220,180}
\providecommand{\rkA}[1]{\cellcolor{rk1}#1}\providecommand{\rkB}[1]{\cellcolor{rk2}#1}
\begin{table*}[t]
    \centering
    \caption{\textbf{Ablation on multi-view identity association.} All variants take the same ground-truth 2D masks, as in Tab.~\ref{tab:identity}. Pair: precision / recall and $\text{F}_1$ of the predicted affinities as a binary classifier. Cluster: BCubed precision / recall ($\text{B}^3\text{P/R}$) and BCubed $\text{F}_1$ ($\text{B}^3\text{F}_1$) of the clusters after multicut. \textit{w/o multicut} uses the affinities of the default model, so its pair columns equal those of the default model. In the $\text{F}_1$ columns, \colorbox{rk1}{best} and \colorbox{rk2}{second} values are shaded. See Sec.~\ref{sec:supp_ablate} for more details.}
    \label{tab:ablation_id}
    \setlength{\tabcolsep}{3pt}
    \ifdefined\abIdPRw\else\newlength{\abIdPRw}\newlength{\abIdFw}\fi   %
    \settowidth{\abIdPRw}{\small $\text{B}^3\text{P/R}$}\settowidth{\abIdFw}{\small $\text{B}^3\text{F}_1$}
    \small
    \sbox{\supptabbox}{%
    \begin{tabular}{@{}l cccc cccc cccc cccc@{}}
    \toprule
     & \multicolumn{4}{c}{\textbf{ScanNet}~\cite{dai2017scannet}} & \multicolumn{4}{c}{\textbf{ScanNet++}~\cite{yeshwanth2023scannet++}} & \multicolumn{4}{c}{\textbf{Hypersim}~\cite{roberts2021hypersim}} & \multicolumn{4}{c}{\textbf{InfNature}~\cite{infinigen2023infinite}} \\
    \cmidrule(lr){2-5} \cmidrule(lr){6-9} \cmidrule(lr){10-13} \cmidrule(lr){14-17}
     & \multicolumn{2}{c}{Pair} & \multicolumn{2}{c}{Cluster} & \multicolumn{2}{c}{Pair} & \multicolumn{2}{c}{Cluster} & \multicolumn{2}{c}{Pair} & \multicolumn{2}{c}{Cluster} & \multicolumn{2}{c}{Pair} & \multicolumn{2}{c}{Cluster} \\
    \cmidrule(lr){2-3} \cmidrule(lr){4-5} \cmidrule(lr){6-7} \cmidrule(lr){8-9} \cmidrule(lr){10-11} \cmidrule(lr){12-13} \cmidrule(lr){14-15} \cmidrule(lr){16-17}
    Variant & \makebox[\abIdPRw]{P/R} & \makebox[\abIdFw]{$\text{F}_1$} & $\text{B}^3\text{P/R}$ & $\text{B}^3\text{F}_1$ & \makebox[\abIdPRw]{P/R} & \makebox[\abIdFw]{$\text{F}_1$} & $\text{B}^3\text{P/R}$ & $\text{B}^3\text{F}_1$ & \makebox[\abIdPRw]{P/R} & \makebox[\abIdFw]{$\text{F}_1$} & $\text{B}^3\text{P/R}$ & $\text{B}^3\text{F}_1$ & \makebox[\abIdPRw]{P/R} & \makebox[\abIdFw]{$\text{F}_1$} & $\text{B}^3\text{P/R}$ & $\text{B}^3\text{F}_1$ \\
    \midrule
    \multicolumn{17}{@{}l}{\textit{Clustering}} \\
    w/o multicut (greedy) & -- & -- & 89/97 & 93 & -- & -- & 85/99 & 91 & -- & -- & 60/100 & 75 & -- & -- & 6/100 & 11 \\
    \midrule
    \multicolumn{17}{@{}l}{\textit{Capacity}} \\
    $L=3$ blocks & 94/94 & 94 & 95/94 & \rkB{94} & 96/95 & 95 & 98/95 & \rkB{96} & 93/92 & 93 & 96/91 & 93 & 64/91 & 75 & 90/86 & 88 \\
    \midrule
    \multicolumn{17}{@{}l}{\textit{Cross-node context}} \\
    w/o cross-node attn. & 92/89 & 91 & 96/91 & 93 & 84/90 & 87 & 95/91 & 93 & 84/85 & 85 & 94/86 & 90 & 57/93 & 71 & 89/88 & 89 \\
    isolated pairs & 95/86 & 90 & 97/88 & 93 & 89/87 & 88 & 98/91 & 95 & 87/86 & 86 & 97/88 & 92 & 83/84 & 83 & 98/83 & \rkB{90} \\
    w/o register attn. & 95/94 & 94 & 95/93 & \rkB{94} & 95/94 & 95 & 96/94 & 95 & 91/90 & 91 & 93/90 & 91 & 71/89 & 79 & 88/86 & 87 \\
    w/o covisibility bias & 96/93 & \rkB{95} & 96/93 & \rkB{94} & 96/92 & 94 & 97/93 & 95 & 94/88 & 91 & 94/88 & 91 & 74/87 & 80 & 91/84 & 87 \\
    w/o global attn. & 95/93 & 94 & 95/93 & \rkB{94} & 97/94 & \rkB{96} & 98/95 & \rkA{97} & 98/93 & \rkA{95} & 98/92 & \rkA{95} & 83/91 & \rkA{87} & 96/90 & \rkA{93} \\
    \midrule
    \multicolumn{17}{@{}l}{\textit{Inputs}} \\
    w/o 3D ($\mathbf{x}^G$), DINO only & 57/92 & 70 & 75/90 & 82 & 51/82 & 63 & 71/79 & 75 & 40/71 & 51 & 56/60 & 58 & 7/52 & 12 & 17/28 & 21 \\
    w/o BA (coarse geometry) & 99/95 & \rkA{97} & 98/96 & \rkA{97} & 98/94 & \rkB{96} & 99/95 & \rkA{97} & 96/92 & \rkB{94} & 97/90 & \rkB{94} & 61/82 & 70 & 89/76 & 82 \\
    w/o DINO ($\mathbf{x}^A$), geometry only & 96/94 & \rkB{95} & 96/93 & \rkB{94} & 98/95 & \rkA{97} & 99/96 & \rkA{97} & 95/95 & \rkA{95} & 97/93 & \rkA{95} & 83/85 & \rkB{84} & 96/83 & 89 \\
    \midrule
    \textbf{Default} & 94/94 & 94 & 95/94 & \rkB{94} & 97/95 & \rkB{96} & 98/96 & \rkA{97} & 97/93 & \rkA{95} & 98/91 & \rkB{94} & 63/89 & 74 & 92/85 & 89 \\
    \bottomrule
    \end{tabular}}%
    \ifdim\wd\supptabbox>\linewidth\resizebox{\linewidth}{!}{\usebox{\supptabbox}}\else\usebox{\supptabbox}\fi
\end{table*}

%% file: supp/figure-ablation.tex
\begin{figure*}[t]
    \centering
    \renewcommand{\thesubfigure}{\roman{subfigure}}
    \begin{subfigure}[b]{\linewidth}\centering
        \includegraphics[width=\linewidth]{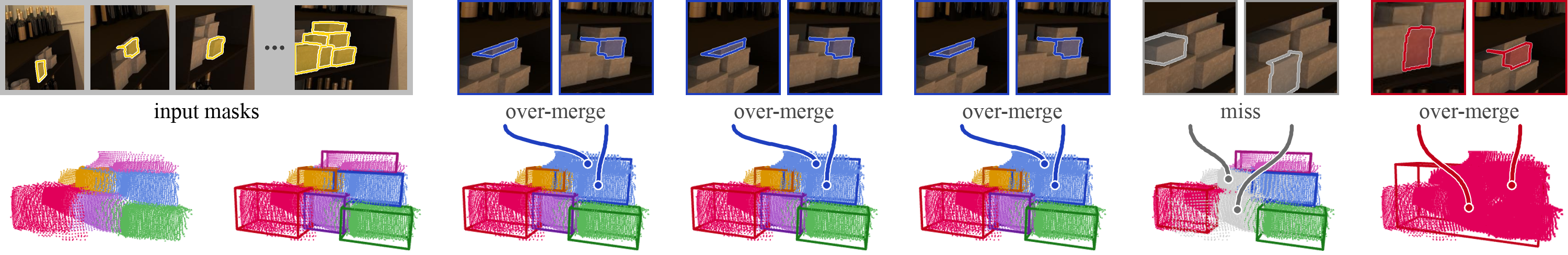}\\[-1pt]
        \begin{minipage}[t]{0.126\linewidth}\centering\scriptsize Ground-truth\end{minipage}\hfill
        \begin{minipage}[t]{0.126\linewidth}\centering\scriptsize \textbf{Default}\\(a) $\text{B}^3$ P/R 100/100\end{minipage}\hfill
        \begin{minipage}[t]{0.126\linewidth}\centering\scriptsize w/o cross-node attn.\\(b) $\text{B}^3$ P/R 87/100\end{minipage}\hfill
        \begin{minipage}[t]{0.126\linewidth}\centering\scriptsize isolated pairs\\(c) $\text{B}^3$ P/R 87/100\end{minipage}\hfill
        \begin{minipage}[t]{0.126\linewidth}\centering\scriptsize w/o multicut\\(d) $\text{B}^3$ P/R 87/100\end{minipage}\hfill
        \begin{minipage}[t]{0.126\linewidth}\centering\scriptsize MaskClustering~\cite{yan2024maskclustering}\\(e) $\text{B}^3$ P/R 100/61\end{minipage}\hfill
        \begin{minipage}[t]{0.126\linewidth}\centering\scriptsize Boxer~\cite{boxer2026}\\(f) $\text{B}^3$ P/R 20/100\end{minipage}
        \caption{Six neighboring boxes (Hypersim). (b), (c) and (d) merge two of the boxes into a third one. (e) leaves two boxes unassigned (gray). (f) merges all six boxes, since their 3D boxes touch.}\label{fig:abl_box}
    \end{subfigure}\\[6pt]
    \begin{subfigure}[b]{\linewidth}\centering
        \includegraphics[width=\linewidth]{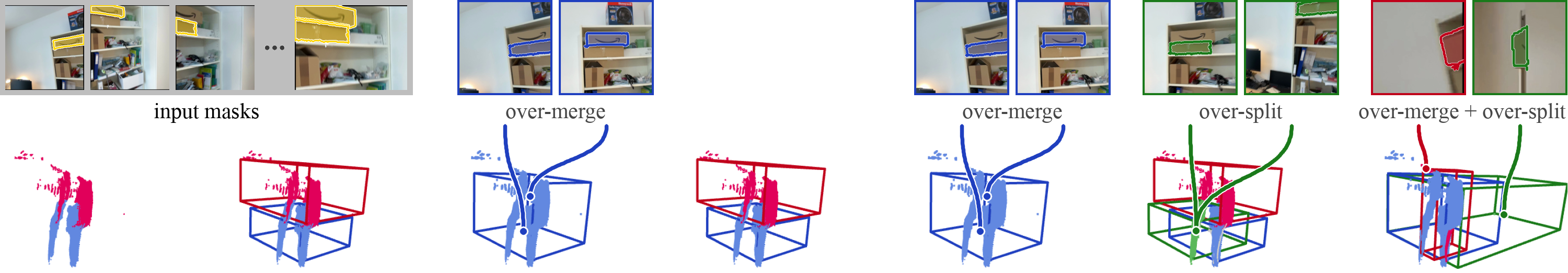}\\[-1pt]
        \begin{minipage}[t]{0.126\linewidth}\centering\scriptsize Ground-truth\end{minipage}\hfill
        \begin{minipage}[t]{0.126\linewidth}\centering\scriptsize \textbf{Default}\\(a) $\text{B}^3$ P/R 100/100\end{minipage}\hfill
        \begin{minipage}[t]{0.126\linewidth}\centering\scriptsize w/o cross-node attn.\\(b) $\text{B}^3$ P/R 50/100\end{minipage}\hfill
        \begin{minipage}[t]{0.126\linewidth}\centering\scriptsize isolated pairs\\(c) $\text{B}^3$ P/R 100/100\end{minipage}\hfill
        \begin{minipage}[t]{0.126\linewidth}\centering\scriptsize w/o multicut\\(d) $\text{B}^3$ P/R 50/100\end{minipage}\hfill
        \begin{minipage}[t]{0.126\linewidth}\centering\scriptsize MaskClustering~\cite{yan2024maskclustering}\\(e) $\text{B}^3$ P/R 100/76\end{minipage}\hfill
        \begin{minipage}[t]{0.126\linewidth}\centering\scriptsize Boxer~\cite{boxer2026}\\(f) $\text{B}^3$ P/R 51/87\end{minipage}
        \caption{Two neighboring containers (ScanNet++), shown from the \emph{side}. From this view, \emph{the estimated depth of the two containers is visibly inconsistent.} (b) and (d) merge the two containers into one object. (e) splits some views of one container off into a third object, caused by the geometry noise. (f) merges the main parts of the two containers and also produces duplicated splits.}\label{fig:abl_container}
    \end{subfigure}\\[6pt]
    \begin{subfigure}[b]{\linewidth}\centering
        \includegraphics[width=\linewidth]{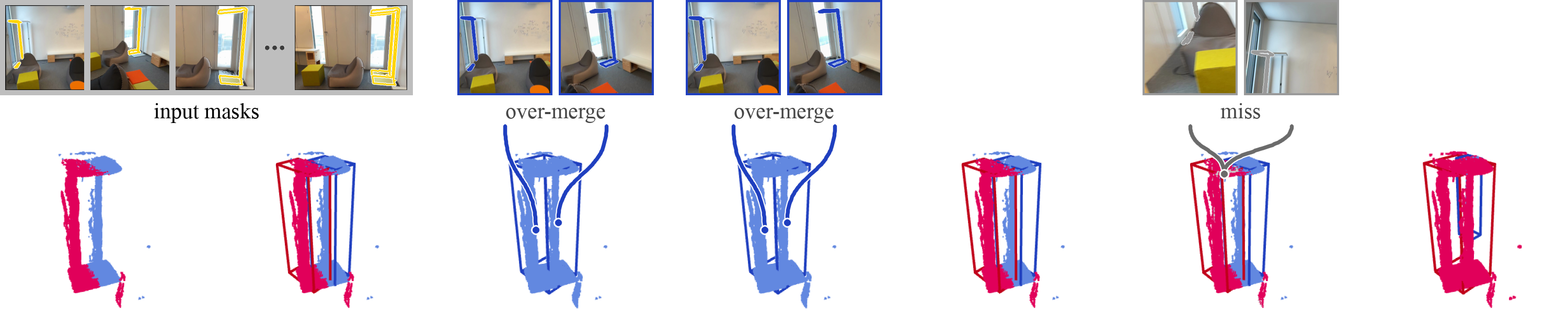}\\[-1pt]
        \begin{minipage}[t]{0.126\linewidth}\centering\scriptsize Ground-truth\end{minipage}\hfill
        \begin{minipage}[t]{0.126\linewidth}\centering\scriptsize \textbf{Default}\\(a) $\text{B}^3$ P/R 100/100\end{minipage}\hfill
        \begin{minipage}[t]{0.126\linewidth}\centering\scriptsize w/o cross-node attn.\\(b) $\text{B}^3$ P/R 50/100\end{minipage}\hfill
        \begin{minipage}[t]{0.126\linewidth}\centering\scriptsize isolated pairs\\(c) $\text{B}^3$ P/R 50/100\end{minipage}\hfill
        \begin{minipage}[t]{0.126\linewidth}\centering\scriptsize w/o multicut\\(d) $\text{B}^3$ P/R 100/100\end{minipage}\hfill
        \begin{minipage}[t]{0.126\linewidth}\centering\scriptsize MaskClustering~\cite{yan2024maskclustering}\\(e) $\text{B}^3$ P/R 100/93\end{minipage}\hfill
        \begin{minipage}[t]{0.126\linewidth}\centering\scriptsize Boxer~\cite{boxer2026}\\(f) $\text{B}^3$ P/R 51/96\end{minipage}
        \caption{Two neighboring lamps (ScanNet++). (b) and (c) merge the two lamps into one object. (f) merges them as well, and (e) leaves a few views out.}\label{fig:abl_lamp}
    \end{subfigure}
    \caption{\textbf{Separating neighboring objects.} Qualitative examples of ablation on multi-view identity association (Sec.~\ref{sec:supp_ablate}, Tab.~\ref{tab:ablation_id}). The setting and layout are the same as Fig.~\ref{fig:ablation_merge}. All methods take the same ground-truth 2D masks, as in the protocol of Tab.~\ref{tab:identity}. We compare (a) our default model, (b)--(d) its ablated variants, (e) MaskClustering~\cite{yan2024maskclustering} and (f) Boxer~\cite{boxer2026}. We unproject each method's mask clusters into 3D with the estimated geometry, and points of one cluster share one color. Above each method, we show the masks it groups wrongly, framed in the color of the cluster they end up in. Gray means the mask is dropped. $\text{B}^3$ P/R is the BCubed precision and recall over the masks shown. Our default model (a) keeps neighboring instances apart. The ablated variants and Boxer merge them. MaskClustering can drop valid masks, or split an object when its estimated geometry is noisy or inconsistent, as for the containers in (ii).}
    \label{fig:ablation_merge}
\end{figure*}

\begin{figure*}[t]
    \centering
    \renewcommand{\thesubfigure}{\roman{subfigure}}
    \begin{subfigure}[b]{\linewidth}\centering
        \includegraphics[width=\linewidth]{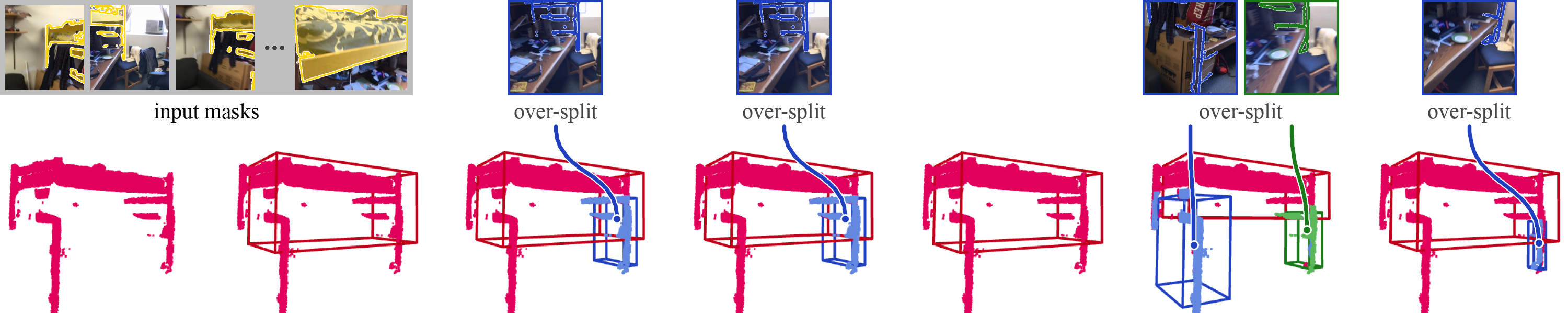}\\[-1pt]
        \begin{minipage}[t]{0.126\linewidth}\centering\scriptsize Ground-truth\end{minipage}\hfill
        \begin{minipage}[t]{0.126\linewidth}\centering\scriptsize \textbf{Default}\\(a) $\text{B}^3$ P/R 100/100\end{minipage}\hfill
        \begin{minipage}[t]{0.126\linewidth}\centering\scriptsize w/o cross-node attn.\\(b) $\text{B}^3$ P/R 100/73\end{minipage}\hfill
        \begin{minipage}[t]{0.126\linewidth}\centering\scriptsize isolated pairs\\(c) $\text{B}^3$ P/R 100/73\end{minipage}\hfill
        \begin{minipage}[t]{0.126\linewidth}\centering\scriptsize w/o multicut\\(d) $\text{B}^3$ P/R 100/100\end{minipage}\hfill
        \begin{minipage}[t]{0.126\linewidth}\centering\scriptsize MaskClustering~\cite{yan2024maskclustering}\\(e) $\text{B}^3$ P/R 100/56\end{minipage}\hfill
        \begin{minipage}[t]{0.126\linewidth}\centering\scriptsize Boxer~\cite{boxer2026}\\(f) $\text{B}^3$ P/R 100/92\end{minipage}
        \caption{A bed seen from both sides (ScanNet). (b) and (c) split the views that do not overlap with the rest off into a second object. (e) splits the bed into three objects, and (f) splits off one of its legs.}\label{fig:abl_bed}
    \end{subfigure}\\[6pt]
    \begin{subfigure}[b]{\linewidth}\centering
        \includegraphics[width=\linewidth]{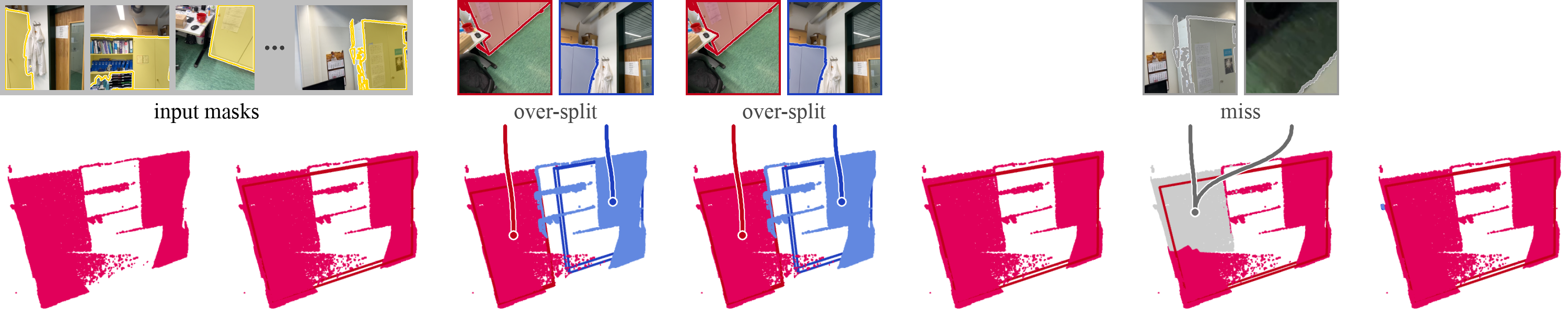}\\[-1pt]
        \begin{minipage}[t]{0.126\linewidth}\centering\scriptsize Ground-truth\end{minipage}\hfill
        \begin{minipage}[t]{0.126\linewidth}\centering\scriptsize \textbf{Default}\\(a) $\text{B}^3$ P/R 100/100\end{minipage}\hfill
        \begin{minipage}[t]{0.126\linewidth}\centering\scriptsize w/o cross-node attn.\\(b) $\text{B}^3$ P/R 100/51\end{minipage}\hfill
        \begin{minipage}[t]{0.126\linewidth}\centering\scriptsize isolated pairs\\(c) $\text{B}^3$ P/R 100/51\end{minipage}\hfill
        \begin{minipage}[t]{0.126\linewidth}\centering\scriptsize w/o multicut\\(d) $\text{B}^3$ P/R 100/100\end{minipage}\hfill
        \begin{minipage}[t]{0.126\linewidth}\centering\scriptsize MaskClustering~\cite{yan2024maskclustering}\\(e) $\text{B}^3$ P/R 100/63\end{minipage}\hfill
        \begin{minipage}[t]{0.126\linewidth}\centering\scriptsize Boxer~\cite{boxer2026}\\(f) $\text{B}^3$ P/R 100/87\end{minipage}
        \caption{A bookshelf (ScanNet++). (b) and (c) split the views that do not overlap with the rest off into a second object. (e) leaves some views unassigned (gray), and (f) splits off a few views.}\label{fig:abl_closet}
    \end{subfigure}
    \caption{\textbf{Associating non-overlapping views of large objects.} Qualitative examples of ablation on multi-view identity association (Sec.~\ref{sec:supp_ablate}, Tab.~\ref{tab:ablation_id}). Our default model (a) recovers each object as one cluster. Without cross-node attention (b) or with isolated pairs (c), the views that do not overlap with the rest are split off into a second object. MaskClustering and Boxer split the object as well, and MaskClustering can also drop valid masks, as for the bookshelf in (ii).}
    \label{fig:ablation_split}
\end{figure*}

%% file: supp/tabs/ablation-downstream.tex
\begin{table}[!t]
    \centering
    \caption{\textbf{Ablation on other modular stages for the downstream tasks.} We keep \modelname{} and multicut fixed and vary the other stages of our pipeline. We report dataset-level $\text{AP}_{25}$ / mAP as in Tab.~\ref{tab:downstream_ap_merged}, for 3D instance segmentation (point) in the first two groups and for 3D bounding boxes (box) in the last group. Gemma 4 (4B active) is the mixture-of-experts variant of Gemma 4 with 26B parameters, of which 4B are active per token. Within each group, the \textbf{best} and \underline{second best} results are marked. Our default setting is shaded.}
    \label{tab:ablation_downstream}
    \setlength{\tabcolsep}{2.5pt}
    \small
    \sbox{\supptabbox}{%
    \begin{tabular}{@{}l cc cc cc cc@{}}
    \toprule
     & \multicolumn{2}{c}{\textbf{ScanNet}} & \multicolumn{2}{c}{\textbf{ScanNet++}} & \multicolumn{2}{c}{\textbf{Hypersim}} & \multicolumn{2}{c}{\textbf{InfNature}} \\
    \cmidrule(lr){2-3} \cmidrule(lr){4-5} \cmidrule(lr){6-7} \cmidrule(lr){8-9}
    Variant & $\text{AP}_{25}$ & mAP & $\text{AP}_{25}$ & mAP & $\text{AP}_{25}$ & mAP & $\text{AP}_{25}$ & mAP \\
    \midrule
    \multicolumn{9}{@{}l}{\textit{2D detection (point), masks by SAM 3}} \\
    SAM 3 text prompt & 25.0 & 23.7 & 25.6 & 25.2 & 40.0 & 38.8 & \textbf{98.7} & \underline{96.8} \\   %
    Gemma 4 (4B active) & 41.1 & 39.3 & 53.9 & 53.1 & 38.1 & 37.1 & 97.3 & 96.0 \\   %
    \rowcolor{green!10} Gemma 4 (31B) & \textbf{47.6} & \textbf{45.8} & \underline{61.2} & \underline{60.2} & \underline{48.7} & \underline{46.8} & 97.5 & 96.1 \\
    GPT-6 Astra & \underline{45.9} & \underline{43.8} & \textbf{62.3} & \textbf{61.5} & \textbf{54.5} & \textbf{53.3} & \underline{98.3} & \textbf{97.0} \\   %
    \midrule
    \multicolumn{9}{@{}l}{\textit{3D reconstruction (point)}} \\
    w/o BA & \textbf{52.3} & \textbf{49.5} & 54.4 & 53.0 & 46.4 & 45.3 & 72.7 & 67.0 \\
    \rowcolor{green!10} w/ BA & 47.6 & 45.8 & \textbf{61.2} & \textbf{60.2} & \textbf{48.7} & \textbf{46.8} & \textbf{97.5} & \textbf{96.1} \\
    \midrule
    \multicolumn{9}{@{}l}{\textit{3D bounding box estimation (box)}} \\
    Point fit & 18.2 & 19.9 & 27.7 & 25.8 & 19.0 & 18.8 & \textbf{89.8} & \textbf{67.9} \\
    \rowcolor{green!10} BoxerNet~\cite{boxer2026} fusion & \textbf{38.6} & \textbf{35.0} & \textbf{44.9} & \textbf{40.2} & \textbf{29.8} & \textbf{29.0} & 88.5 & 65.7 \\
    \bottomrule
    \end{tabular}}%
    \ifdim\wd\supptabbox>\linewidth\resizebox{\linewidth}{!}{\usebox{\supptabbox}}\else\usebox{\supptabbox}\fi
\end{table}

%% file: supp/supp-vis-results/supp-vis.tex
\input{supp/supp-vis-results/vis_files}
\expandafter\def\csname VisNm@panst3r\endcsname{PanSt3R~\cite{zust2025panst3r}}
\expandafter\def\csname VisNm@mapdet3d\endcsname{\VisNmMapDet}
\expandafter\def\csname VisNm@vggtdet\endcsname{\VisNmVGGTDet}
\expandafter\def\csname VisNm@boxer\endcsname{\VisNmBoxer}
\expandafter\def\csname VisNm@mv3dis\endcsname{\VisNmMVDIS}
\expandafter\def\csname VisNm@mc\endcsname{\VisNmMC}
\providecommand{\VisRowSep}{6pt}
\providecommand{\VisLabB}[1]{\parbox[c][\dimexpr\VisLabH+\VisRowSep\relax][b]{\VisCellW}{\centering\VisLabFont #1}}
\providecommand{\VisBoxRow}[4]{%
  \renewcommand{\VisLabsBox}{\VisLabB{\VisNmOf{#1}}\VisG\VisLabB{\VisNmOf{#2}}\VisG\VisLabB{\VisNmOf{#3}}\VisG%
    \VisLabB{\VisNmOf{#4}}\VisG\VisLabB{\VisNmOurs}\VisG\VisLabB{\VisNmGT}}%
  \renewcommand{\VisImgsBox}[2]{\VisP{##1}{##2}{box3d}{#1}\VisG\VisP{##1}{##2}{box3d}{#2}\VisG\VisP{##1}{##2}{box3d}{#3}\VisG%
    \VisP{##1}{##2}{box3d}{#4}\VisG\VisP{##1}{##2}{box3d}{ours}\VisG\VisP{##1}{##2}{box3d}{gt}}%
  \renewcommand{\VisStripsBox}[2]{\VisS{##1}{##2}{box3d}{#1}\VisG\VisS{##1}{##2}{box3d}{#2}\VisG\VisS{##1}{##2}{box3d}{#3}\VisG%
    \VisS{##1}{##2}{box3d}{#4}\VisG\VisS{##1}{##2}{box3d}{ours}\VisG\VisS{##1}{##2}{box3d}{gt}}}

\expandafter\def\csname VisNm@ours\endcsname{\VisNmOurs}
\providecommand{\VisPtRow}[3]{%
  \renewcommand{\VisLabsInst}{\VisLab{\VisNmOf{#1}}\VisG\VisLab{\VisNmOf{#2}}\VisG\VisLab{\VisNmOf{#3}}\VisG%
    \VisLab{\VisNmOurs}\VisG\VisLab{\VisNmGT}}%
  \renewcommand{\VisImgsInst}[2]{\VisP{##1}{##2}{inst3d}{#1}\VisG\VisP{##1}{##2}{inst3d}{#2}\VisG\VisP{##1}{##2}{inst3d}{#3}\VisG%
    \VisP{##1}{##2}{inst3d}{ours}\VisG\VisP{##1}{##2}{inst3d}{gt}}%
  \renewcommand{\VisStripsInst}[2]{\VisS{##1}{##2}{inst3d}{#1}\VisG\VisS{##1}{##2}{inst3d}{#2}\VisG\VisS{##1}{##2}{inst3d}{#3}\VisG%
    \VisS{##1}{##2}{inst3d}{ours}\VisG\VisS{##1}{##2}{inst3d}{gt}}}

\begin{figure*}[p]
  \renewcommand{\thesubfigure}{\roman{subfigure}}   %
  \renewcommand{\VisDir}{supp/supp-vis-results/scannet_hl}   %
  \renewcommand{\VisRowSep}{3pt}
  \captionsetup[subfigure]{skip=3pt}
  \begin{subfigure}{\linewidth}
    {\VisBoxRow{panst3r}{mapdet3d}{boxer}{mv3dis}\VisBlock{scene0578_01}{back-hl}}
    \caption{In (A), MaskClustering splits the whiteboard into two objects, although the bottom-left fragment is only a reconstruction artifact rather than a valid instance. In (B), GPT-6 Astra misses the desk and Boxer misses the keyboard.}
    \label{fig:supp_vis_sn_1}
  \end{subfigure}
  \par\vspace{0pt}  %
  \begin{subfigure}{\linewidth}
    {\VisBoxRow{fire3d}{vggtdet}{boxer}{astra}\VisBlock[segvggt,mv3dis]{scene0608_00}{left-s2}}   %
\caption{In (A), MV3DIS and Fire3D over-merge different photos on the wall, while SegVGGT, MaskClustering and Boxer miss most of them. Our method recovers half of them with the correct identities, and GPT-6 Astra recovers the most (see Sec.~\ref{sec:supp_limit-future2d} for more discussion). In (B), the two pillows on the armchair are missing from the ground-truth labels, yet correctly recovered by our method, MaskClustering and GPT-6 Astra. SegVGGT, MV3DIS, and Boxer over-merge the two pillows.}
    \label{fig:supp_vis_sn_2}
  \end{subfigure}
  \par\vspace{0pt}  %
  \begin{subfigure}{\linewidth}
    {\VisPtRow{mc}{segvggt}{mv3dis}\VisBoxRow{mapdet3d}{fire3d}{boxer}{astra}\VisBlock{scene0131_01}{backr30-s3}}   %
    \caption{In (A), MV3DIS merges two chairs. All methods separate the long U-shaped table into two or three sections.}
    \label{fig:supp_vis_sn_3}
  \end{subfigure}
  \caption{\textbf{Qualitative results on ScanNet~\cite{dai2017scannet}.} Predictions are lifted to 3D using identical estimated geometry and matched to GT point clouds or bounding boxes. Distinct colors denote different objects, with each matched prediction sharing the color of its corresponding GT instance.}
  \label{fig:supp_vis_sn}
\end{figure*}

\begin{figure*}[p]
  \renewcommand{\thesubfigure}{\roman{subfigure}}   %
  \renewcommand{\VisDir}{supp/supp-vis-results/scannetpp_hl}   %
  \begin{subfigure}{\linewidth}
    {\VisBoxRow{panst3r}{fire3d}{vggtdet}{boxer}\VisBlock[astra,mv3dis]{a8bf42d646}{left-hl}}
    \caption{In (A), MV3DIS over-merges the two neighboring tables.}
    \label{fig:supp_vis_pp_1}
  \end{subfigure}
  \par\medskip
  \begin{subfigure}{\linewidth}
    {\VisBoxRow{panst3r}{fire3d}{boxer}{mv3dis}\VisBlock[segvggt,astra]{fb5a96b1a2}{front-hl}}
    \caption{In (A) and (B), MaskClustering over-splits the bookshelf and the chair. In (C), GPT-6 Astra splits the chair.}
    \label{fig:supp_vis_pp_2}
  \end{subfigure}
  \par\medskip
  \begin{subfigure}{\linewidth}
    {\VisBoxRow{fire3d}{panst3r}{vggtdet}{boxer}\VisBlock[astra,mv3dis]{38d58a7a31}{top-nolamp-hl}}
    \caption{A very challenging and ambiguous case. GPT-6 Astra~\cite{openai_gpt6_astra_2026} and end-to-end models~\cite{zust2025panst3r,cao2026vggtdet} miss many objects or over-merge neighbors. MV3DIS and MaskClustering tend to over-merge tables. Our method also predicts overlapping point clouds for some desks due to noisy 2D proposals (see Sec.~\ref{sec:supp_limit-future2d} for more discussion).}
    \label{fig:supp_vis_pp_3}
  \end{subfigure}
  \caption{\textbf{Qualitative results on ScanNet++~\cite{yeshwanth2023scannet++}.} Predictions are lifted to 3D using identical estimated geometry and matched to GT point clouds or bounding boxes. Distinct colors denote different objects, with each matched prediction sharing the color of its corresponding GT instance.}
  \label{fig:supp_vis_pp}
\end{figure*}

\begin{figure*}[p]
  \renewcommand{\thesubfigure}{\roman{subfigure}}   %
  \renewcommand{\VisDir}{supp/supp-vis-results/hypersim_hl}   %
  \begin{subfigure}{\linewidth}
    {\VisBoxRow{panst3r}{vggtdet}{fire3d}{boxer}\VisBlock[astra,mv3dis]{ai_023_005}{front-c}}
    \caption{In (A), MaskClustering misses a chair. In (B), GPT-6 Astra splits a chair into two objects.}
    \label{fig:supp_vis_hs_1}
  \end{subfigure}
  \par\medskip
  \begin{subfigure}{\linewidth}
    {\VisBoxRow{panst3r}{mapdet3d}{fire3d}{boxer}\VisBlock[astra,mv3dis]{ai_015_010}{front-merge-hl}}
    \caption{In (A), MV3DIS over-merges five pillows into one and GPT-6 Astra misses them. In (B), Boxer splits a single picture into multiple boxes.}
    \label{fig:supp_vis_hs_2}
  \end{subfigure}
  \par\medskip
  \begin{subfigure}{\linewidth}
    {\VisBoxRow{fire3d}{mapdet3d}{astra}{boxer}\VisBlock[panst3r,mv3dis]{ai_010_003}{top-s1}}   %
    \caption{The left side of the scene is observed only sparsely and from a distance across a few input frames, resulting in large geometric reconstruction errors that degrade all methods. In (A), MV3DIS merges two tables into one. In (B), MaskClustering misses all objects. Our method finds the four chairs and one table, though their 3D segmentations remain noisy due to the 3D reconstruction error (see Sec.~\ref{sec:supp_limit_point} for more discussion).}
    \label{fig:supp_vis_hs_3}
  \end{subfigure}
  \caption{\textbf{Qualitative results on Hypersim~\cite{roberts2021hypersim}.} Predictions are lifted to 3D using identical estimated geometry and matched to GT point clouds or bounding boxes. Distinct colors denote different objects, with each matched prediction sharing the color of its corresponding GT instance.}
  \label{fig:supp_vis_hs}
\end{figure*}

\begin{figure*}[p]
  \renewcommand{\thesubfigure}{\roman{subfigure}}   %
  \renewcommand{\VisDir}{supp/supp-vis-results/infnature_hl}   %
  \begin{subfigure}{\linewidth}
    {\VisBoxRow{boxer}{astra}{mv3dis}{mc}\VisBlock[astra,mv3dis]{plain-default-b2cat16-lv0}{right-hl}}
    \caption{In (A), MV3DIS merges two neighboring animals into one, and GPT-6 Astra gives the top-left animal the same identity as the brown animal in (B). In (B), MaskClustering merges two animals. Our method separates all of them.}

    \label{fig:supp_vis_nat_1}
  \end{subfigure}
  \par\smallskip  %
  \begin{subfigure}{\linewidth}
    {\VisBoxRow{boxer}{astra}{mv3dis}{mc}\VisBlock[astra,mv3dis]{forest-default-b2cat16-lv0}{front-hl}}
    \caption{In (A), MV3DIS splits one animal into two. GPT-6 Astra assigns it a wrong identity in some frames, which shows up as the blue strip after unprojection. In (B), MV3DIS misses the small animal shown in red in the ground truth. Boxer, trained indoors, detects only a few of the animals.}

    \label{fig:supp_vis_nat_2}
  \end{subfigure}
  \par\smallskip  %
  \begin{subfigure}{\linewidth}
    {\VisBoxRow{boxer}{astra}{mv3dis}{mc}\VisBlock[astra,mv3dis]{river-default-d4cat48-lv0}{right-hl}}
    \caption{In (A) and (B), MV3DIS and MaskClustering merge two or three nearby animals into one, while GPT-6 Astra splits single animals into several pieces. Our method separates the cluttered animals much better. A few geometry floaters remain, such as the pink box in (A); see Sec.~\ref{sec:supp_limit_point} for more discussion.}
    \label{fig:supp_vis_nat_3}
  \end{subfigure}
  \caption{\textbf{Qualitative results on Infinigen Nature~\cite{infinigen2023infinite}.} Predictions are lifted to 3D using identical estimated geometry and matched to GT point clouds or bounding boxes. Distinct colors denote different objects, with each matched prediction sharing the color of its corresponding GT instance.}
  \label{fig:supp_vis_nat}
\end{figure*}

%% file: supp/supp-vis-results/vis_files.tex
\begingroup\setbox0=\hbox{%
  \includegraphics[draft]{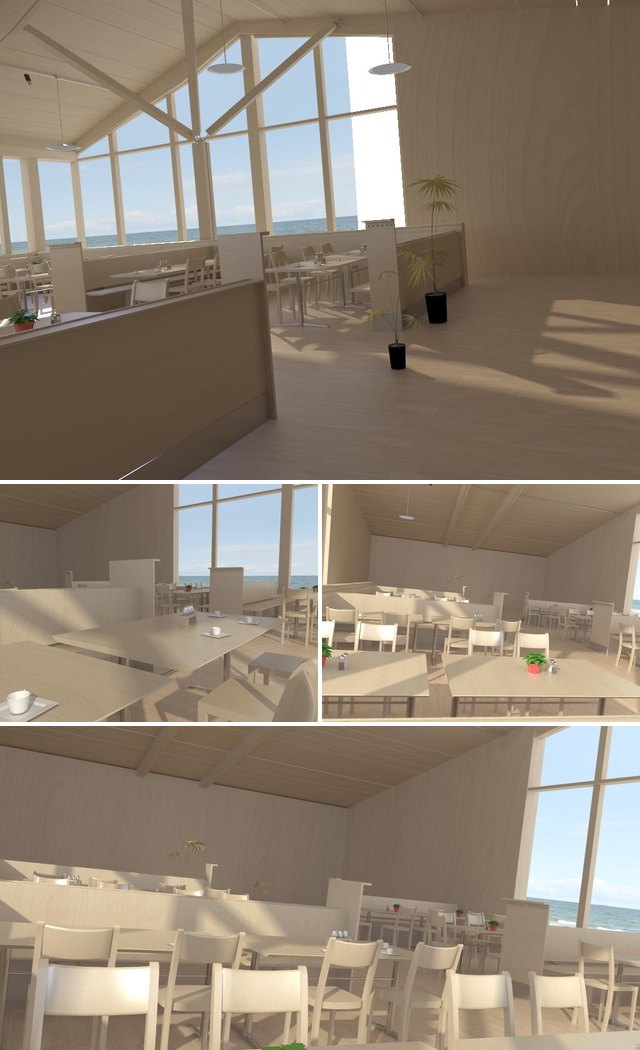}%
  \includegraphics[draft]{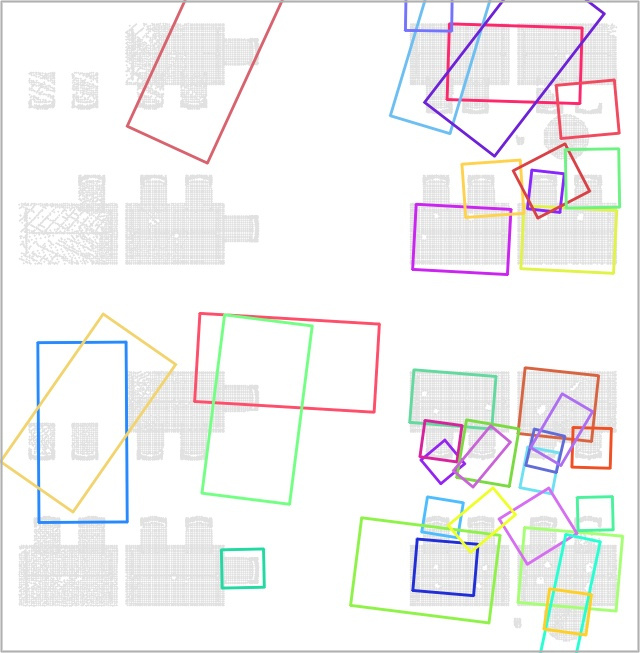}%
  \includegraphics[draft]{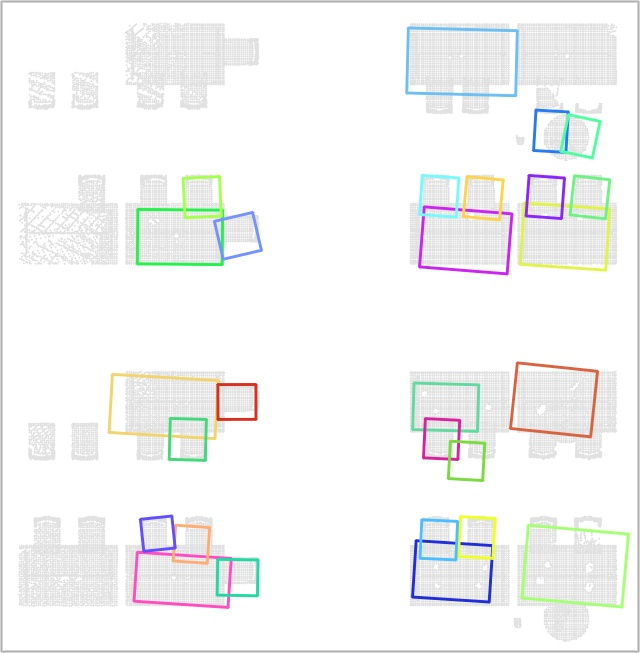}%
  \includegraphics[draft]{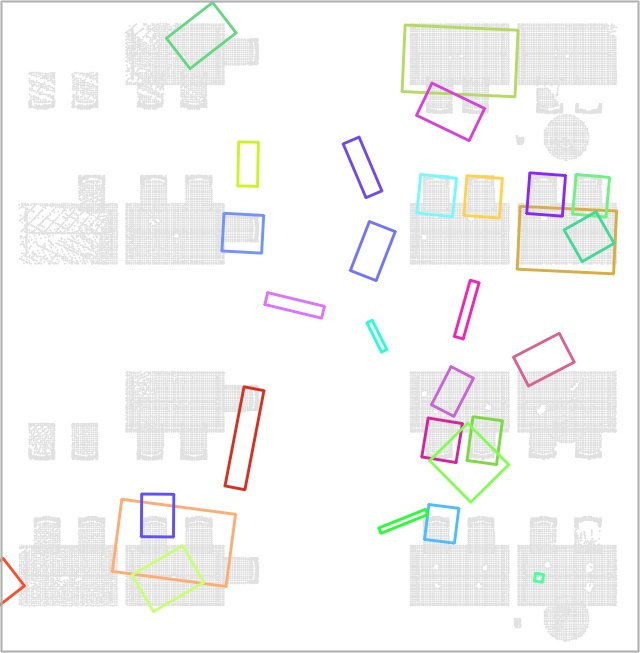}%
  \includegraphics[draft]{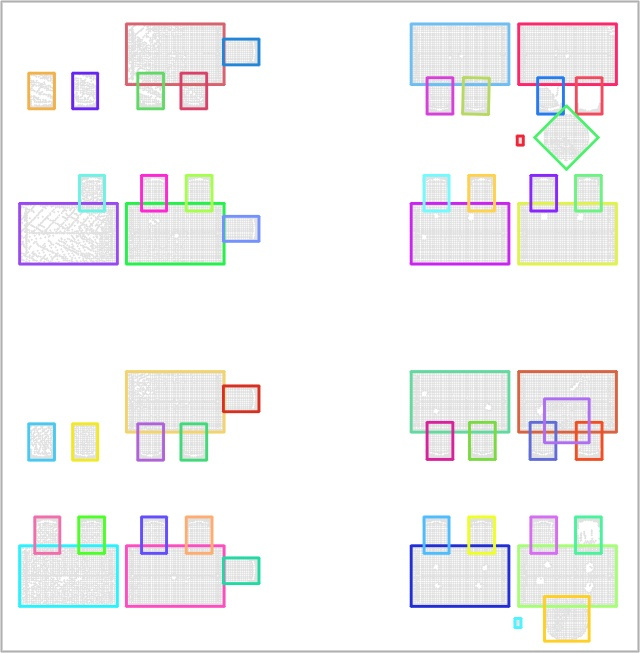}%
  \includegraphics[draft]{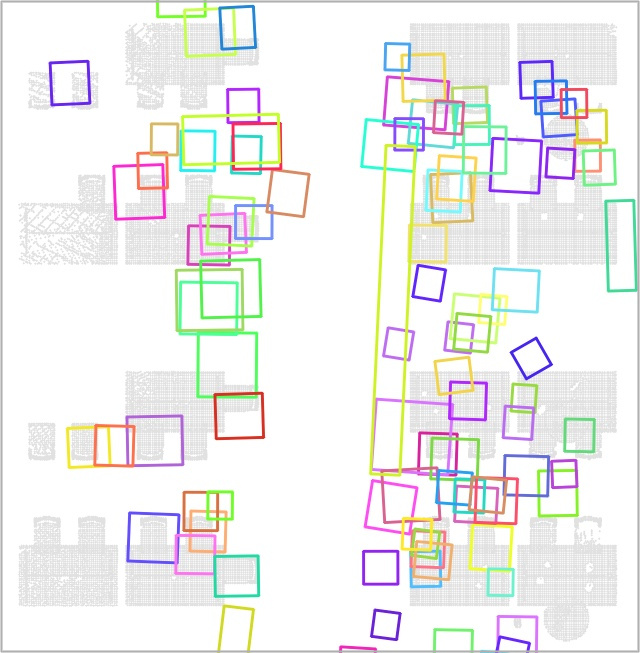}%
  \includegraphics[draft]{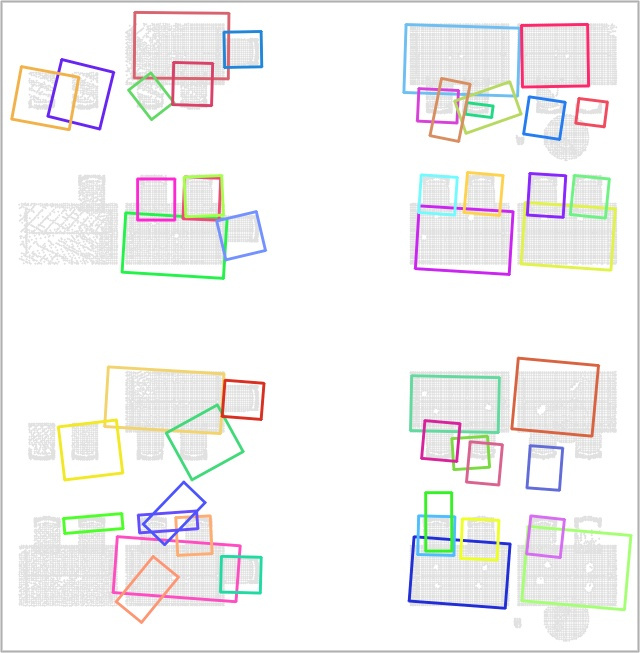}%
  \includegraphics[draft]{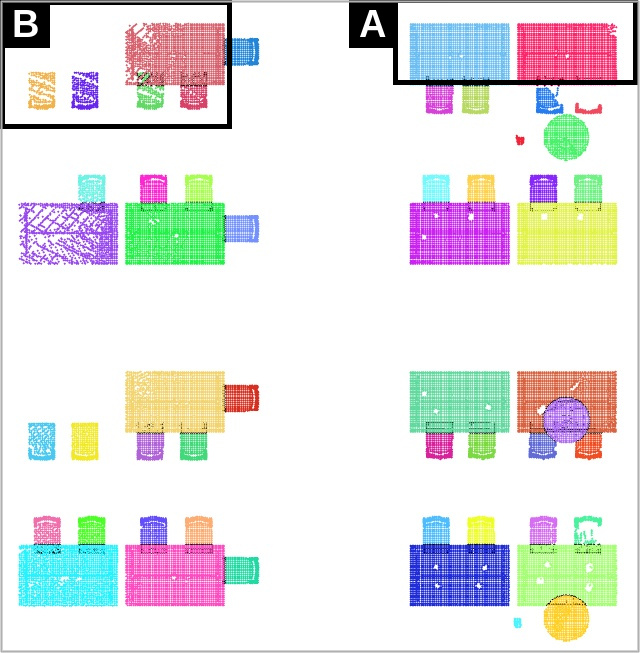}%
  \includegraphics[draft]{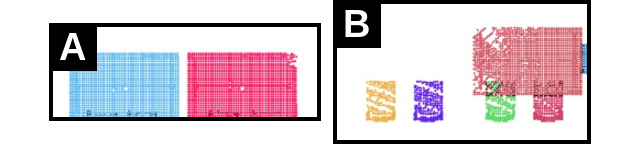}%
  \includegraphics[draft]{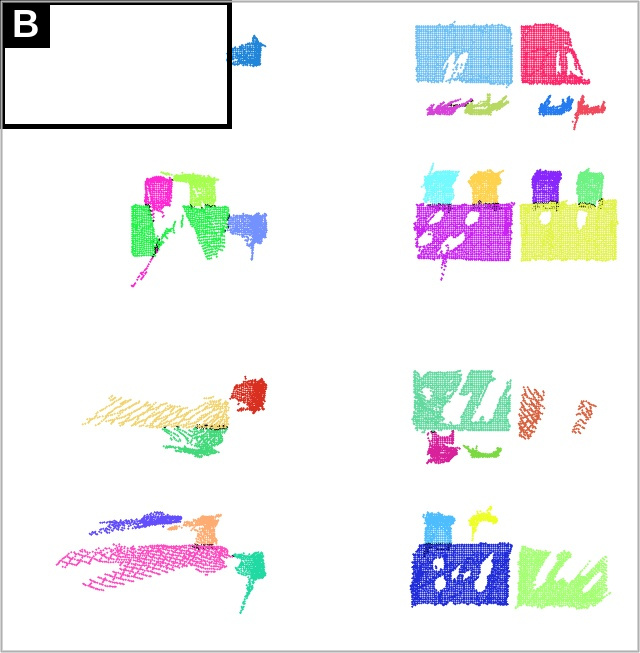}%
  \includegraphics[draft]{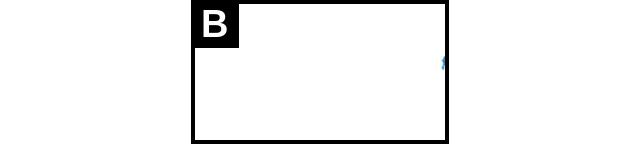}%
  \includegraphics[draft]{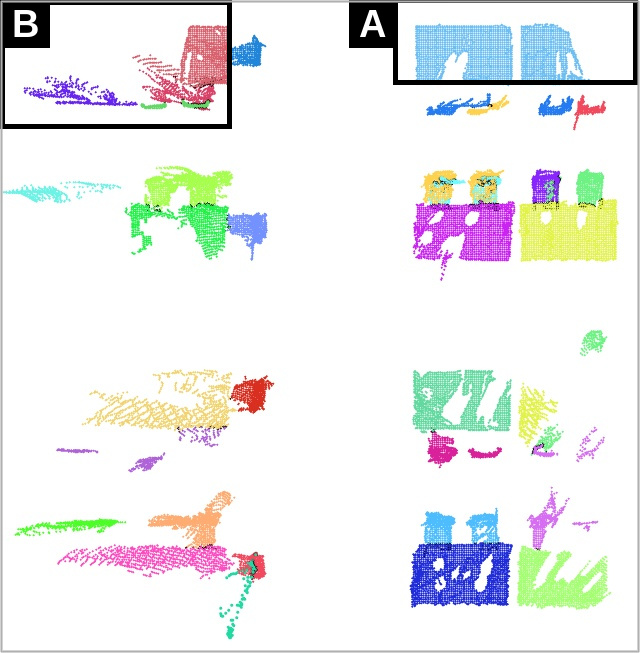}%
  \includegraphics[draft]{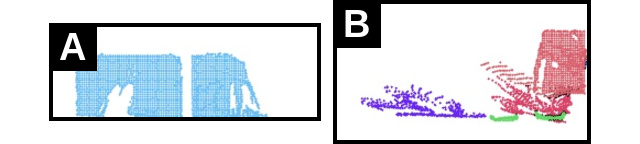}%
  \includegraphics[draft]{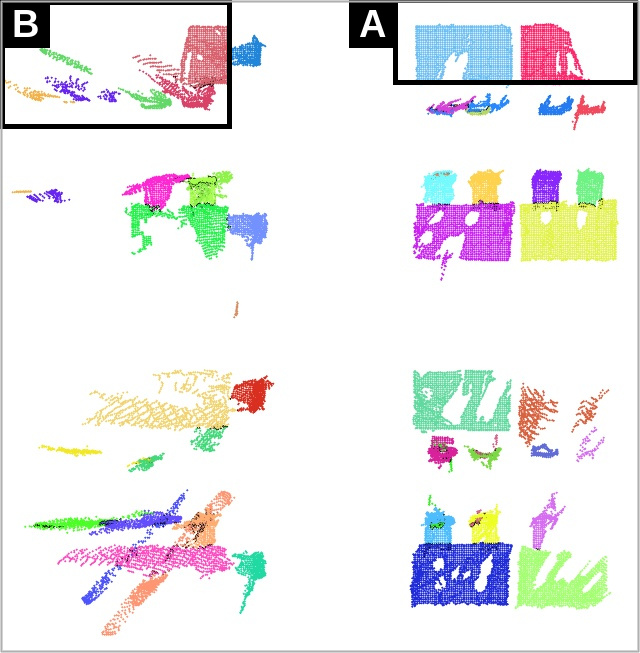}%
  \includegraphics[draft]{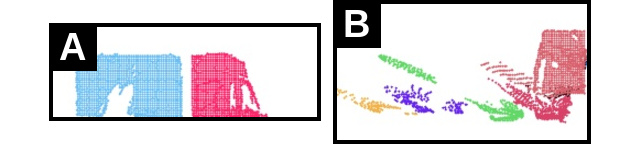}%
  \includegraphics[draft]{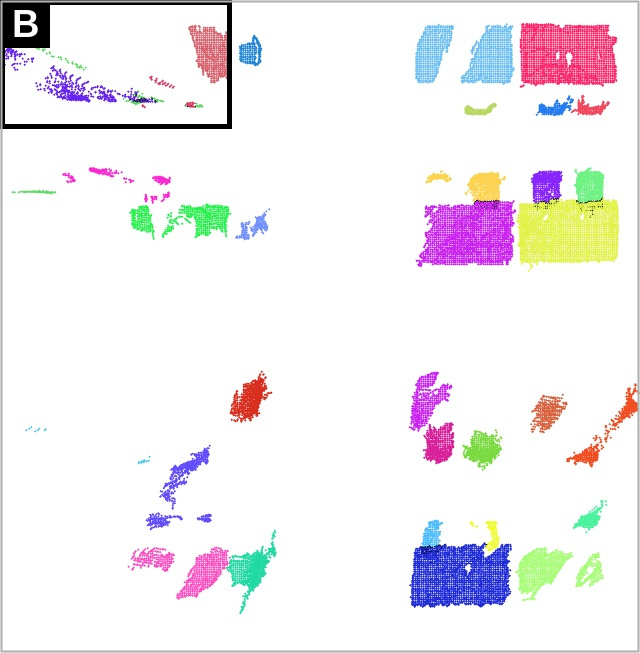}%
  \includegraphics[draft]{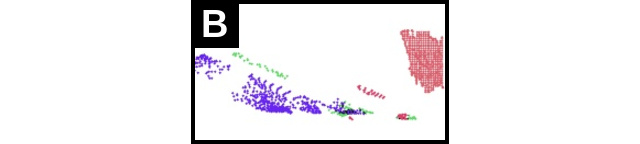}%
  \includegraphics[draft]{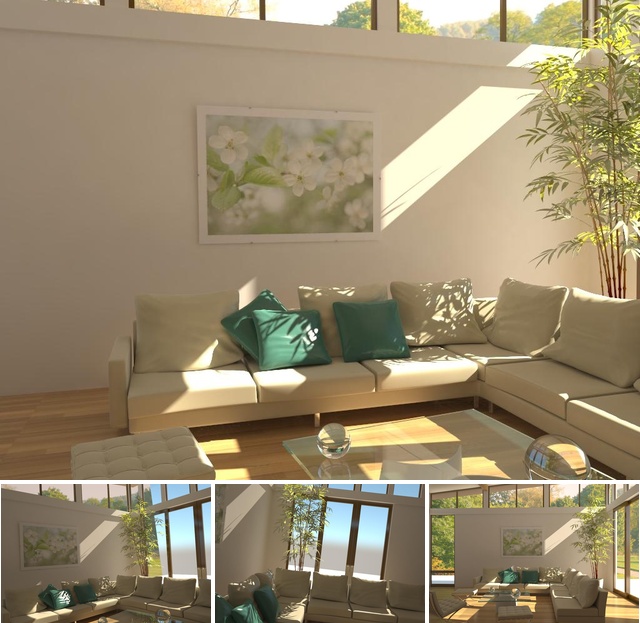}%
  \includegraphics[draft]{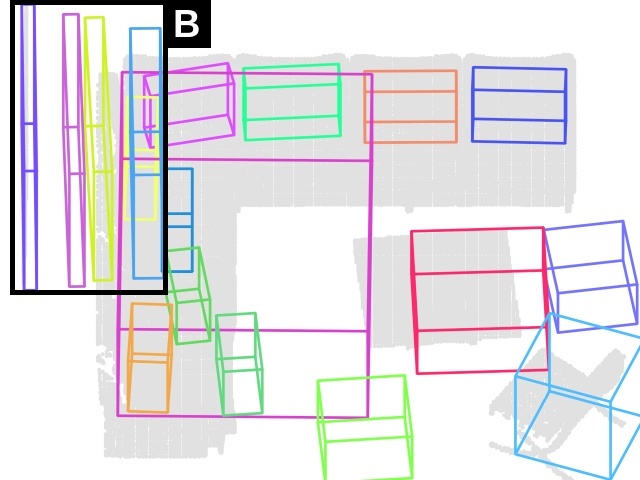}%
  \includegraphics[draft]{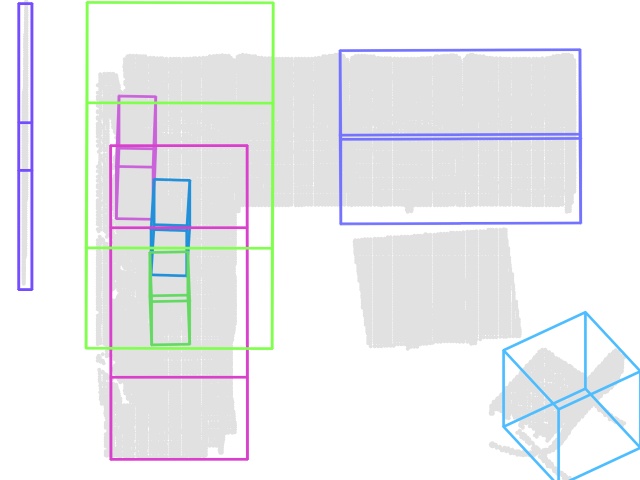}%
  \includegraphics[draft]{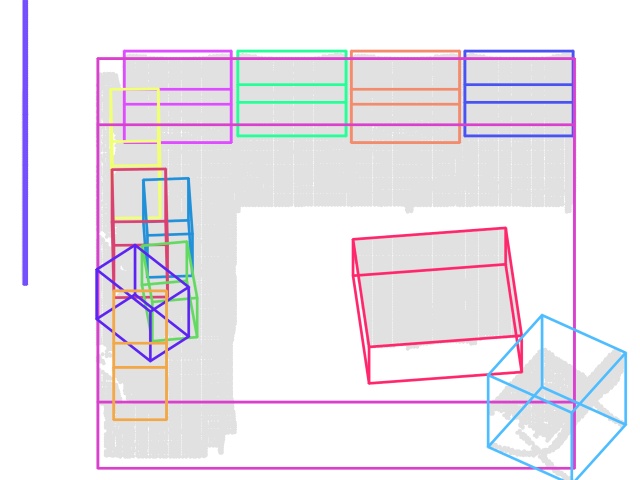}%
  \includegraphics[draft]{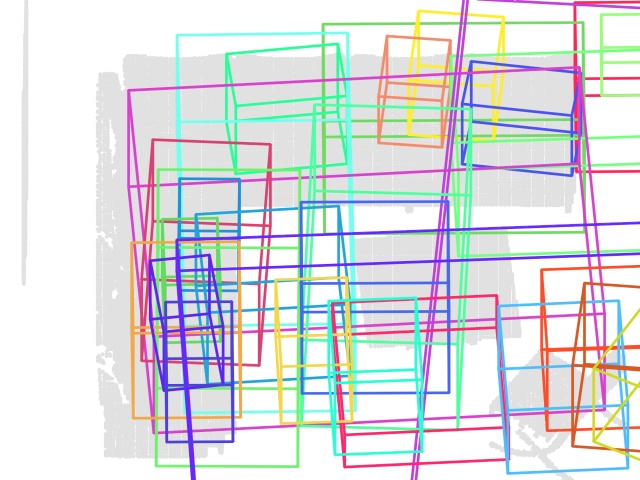}%
  \includegraphics[draft]{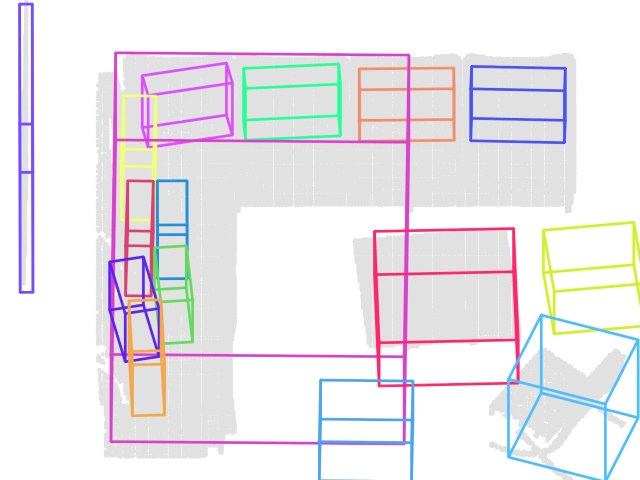}%
  \includegraphics[draft]{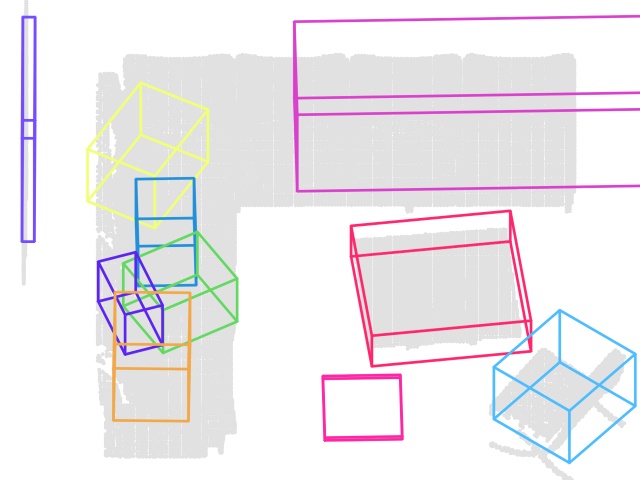}%
  \includegraphics[draft]{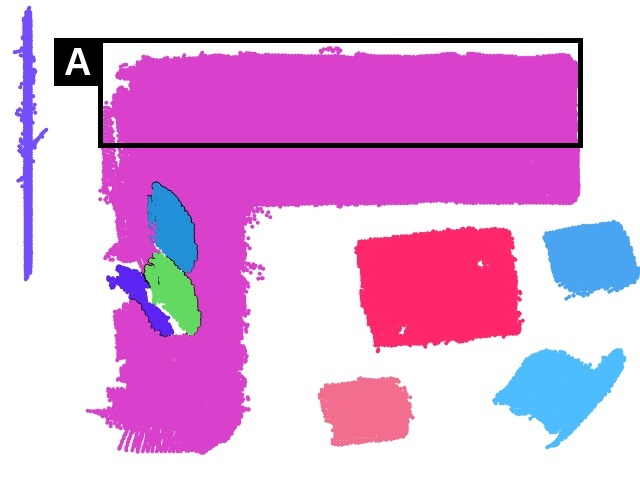}%
  \includegraphics[draft]{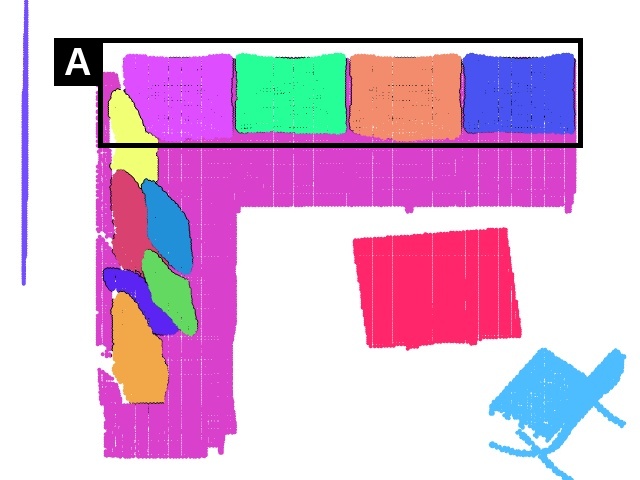}%
  \includegraphics[draft]{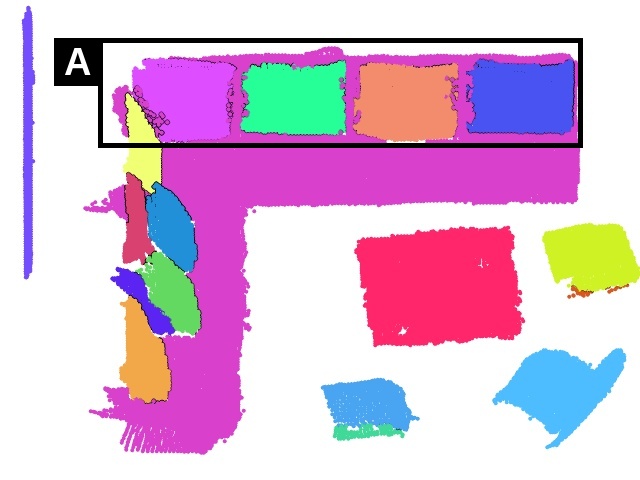}%
  \includegraphics[draft]{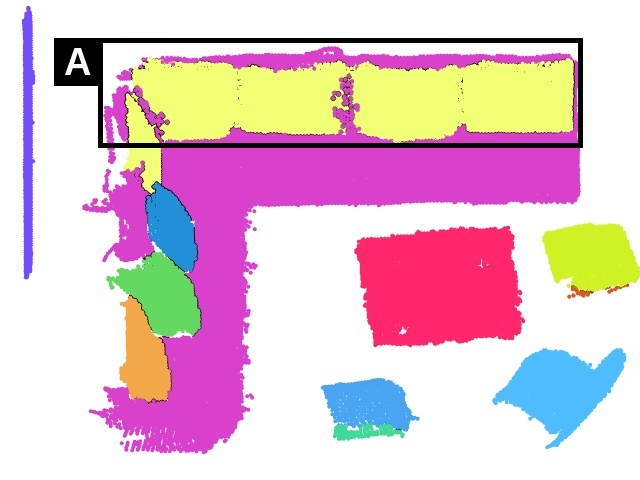}%
  \includegraphics[draft]{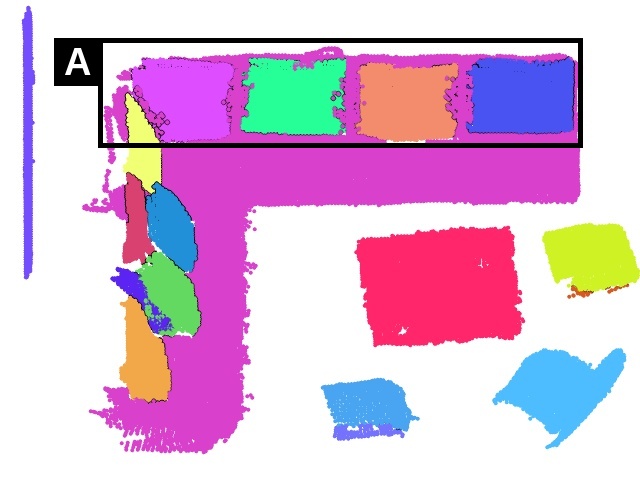}%
  \includegraphics[draft]{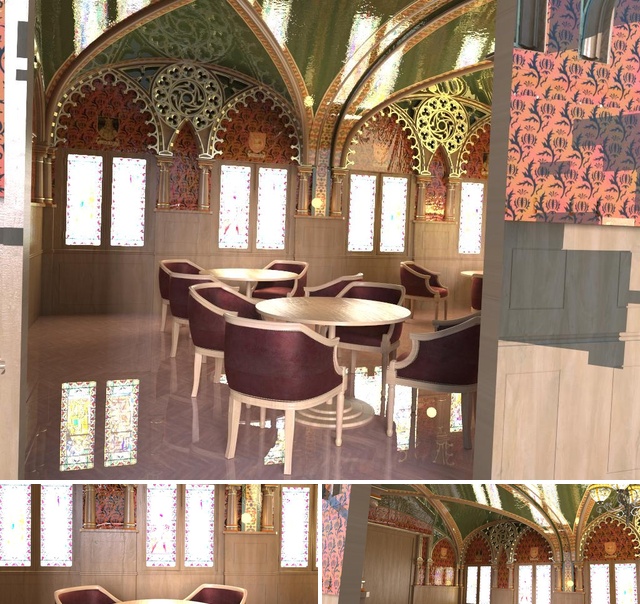}%
  \includegraphics[draft]{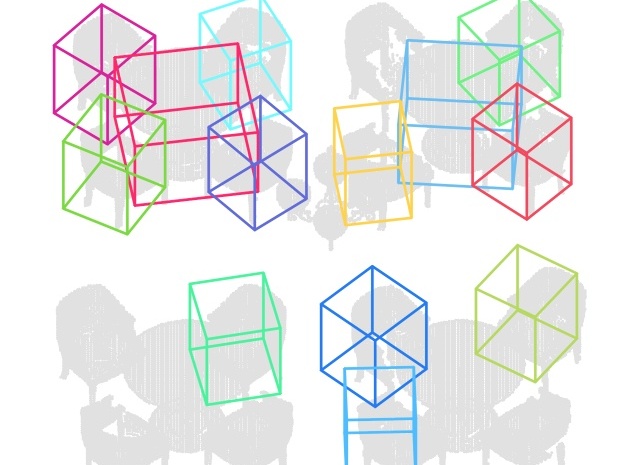}%
  \includegraphics[draft]{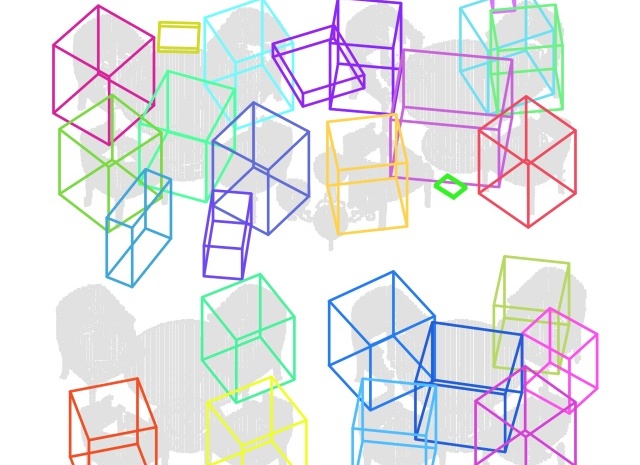}%
  \includegraphics[draft]{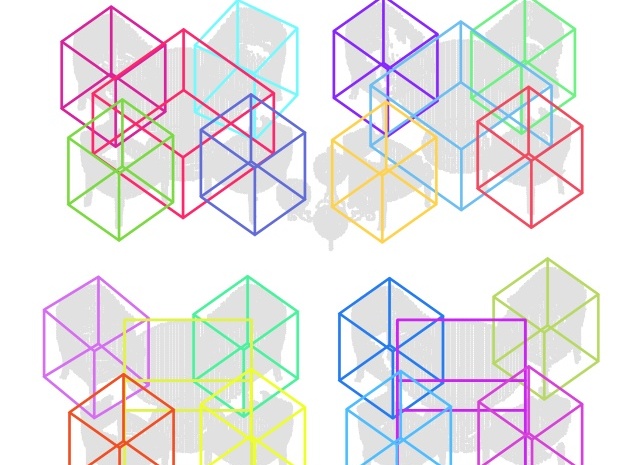}%
  \includegraphics[draft]{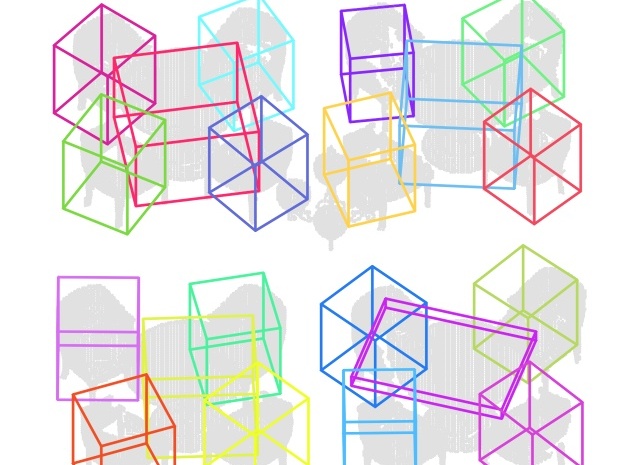}%
  \includegraphics[draft]{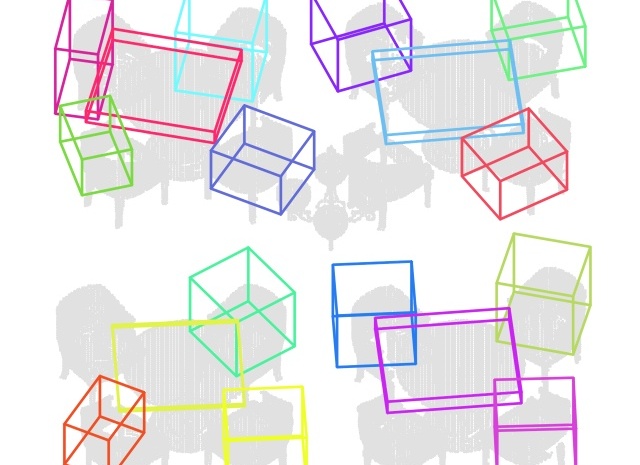}%
  \includegraphics[draft]{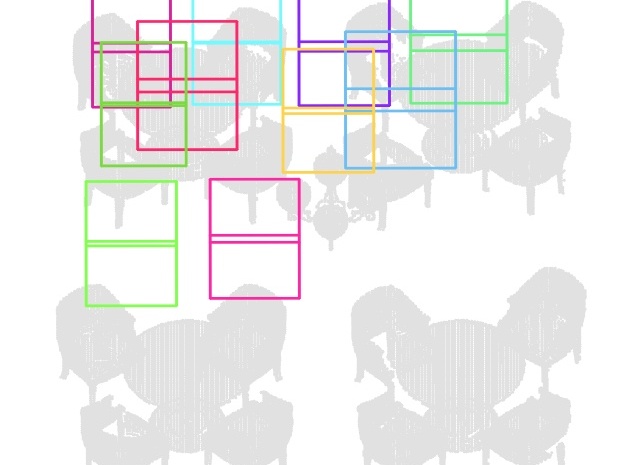}%
  \includegraphics[draft]{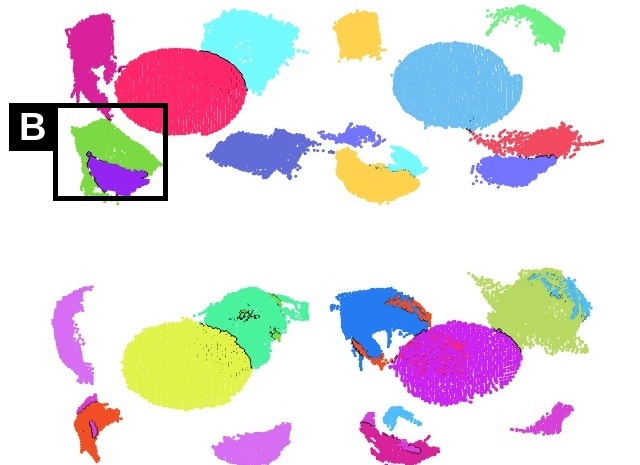}%
  \includegraphics[draft]{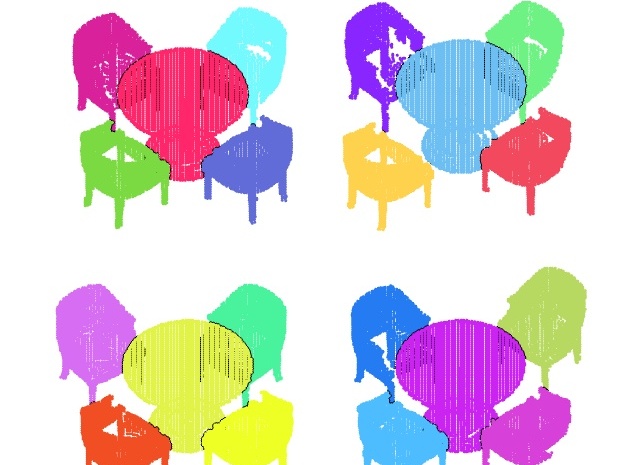}%
  \includegraphics[draft]{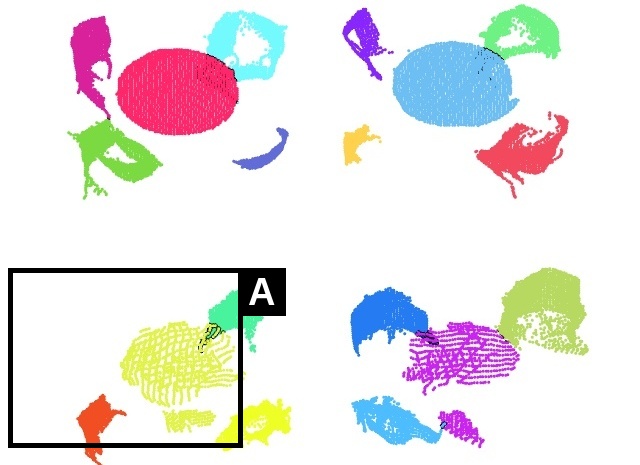}%
  \includegraphics[draft]{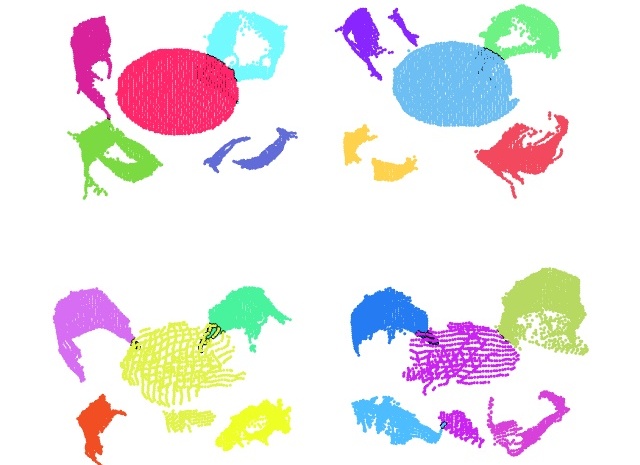}%
  \includegraphics[draft]{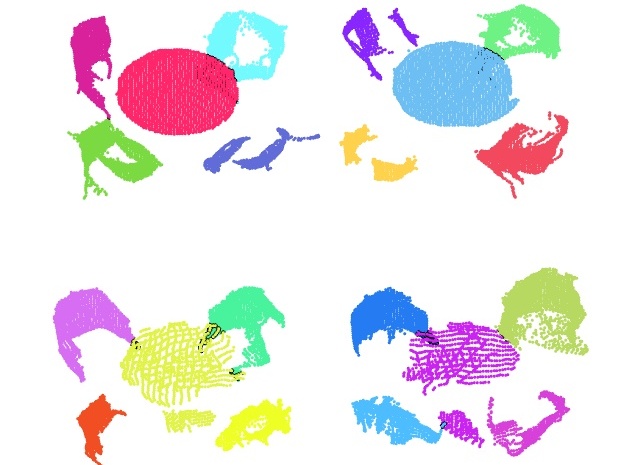}%
  \includegraphics[draft]{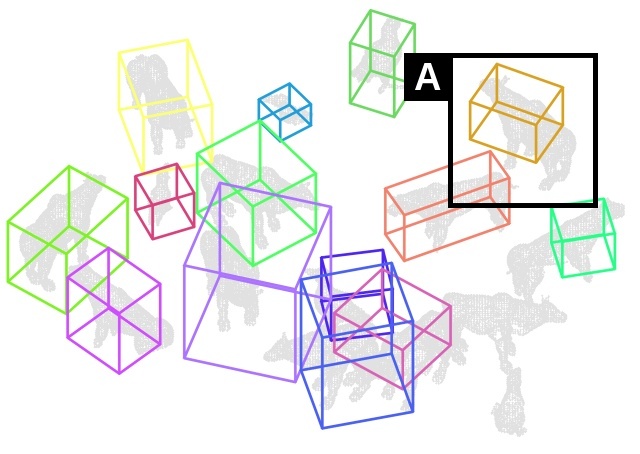}%
  \includegraphics[draft]{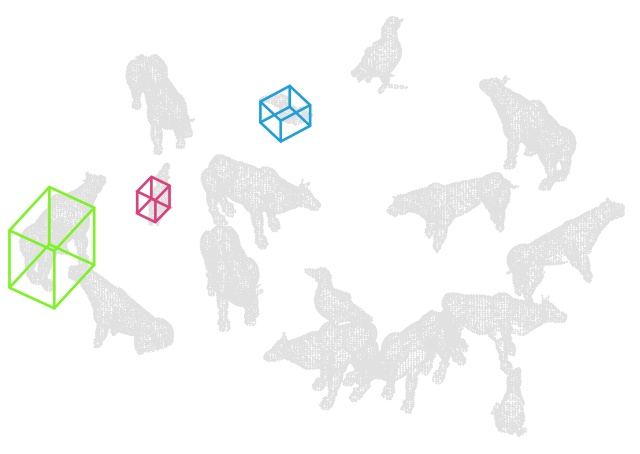}%
  \includegraphics[draft]{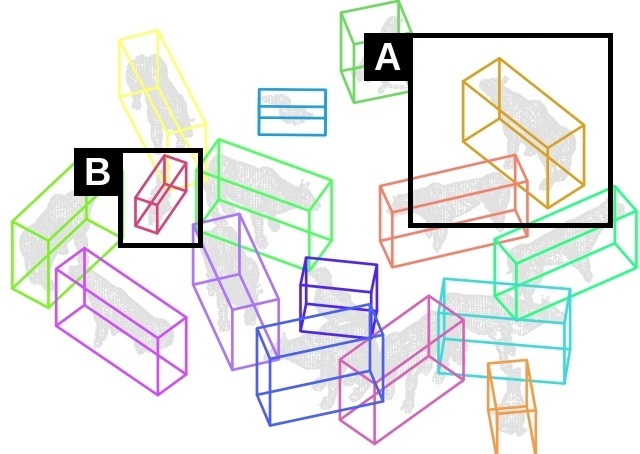}%
  \includegraphics[draft]{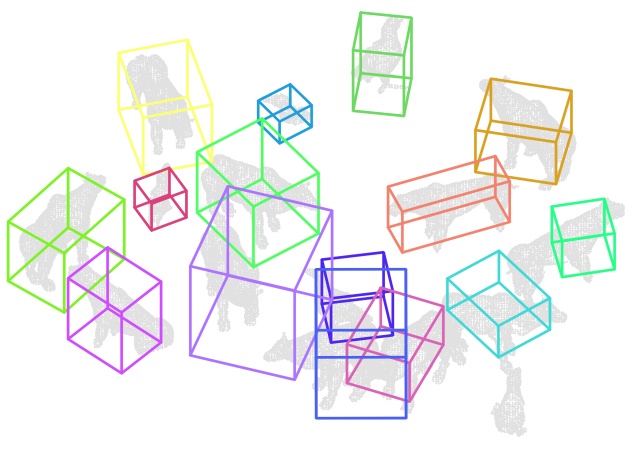}%
  \includegraphics[draft]{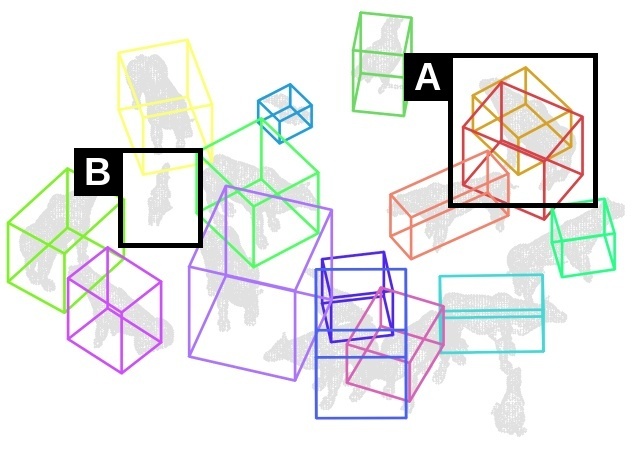}%
  \includegraphics[draft]{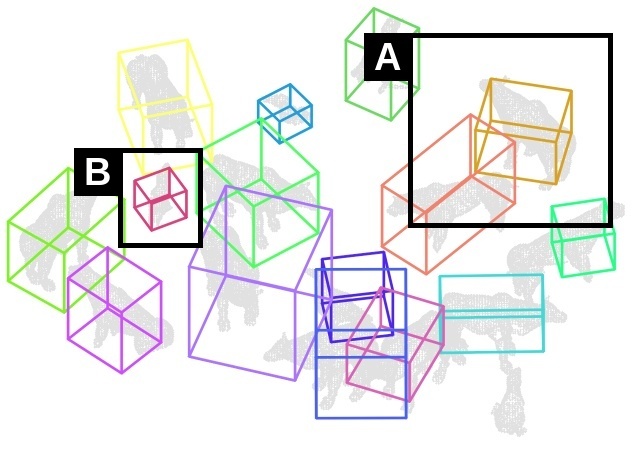}%
  \includegraphics[draft]{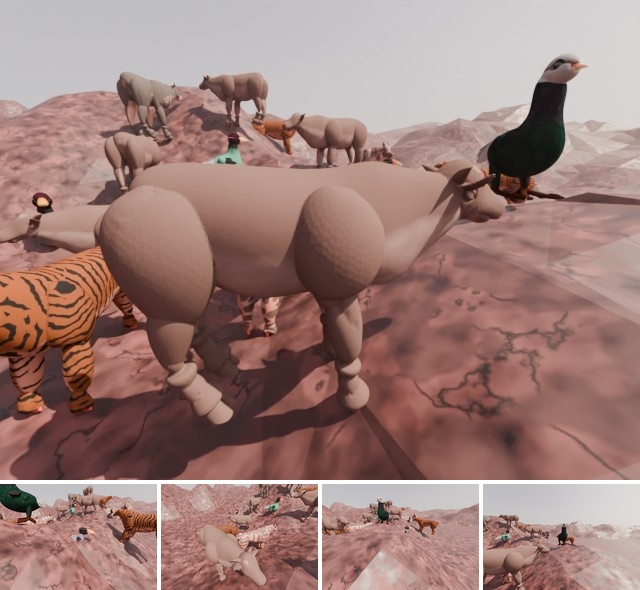}%
  \includegraphics[draft]{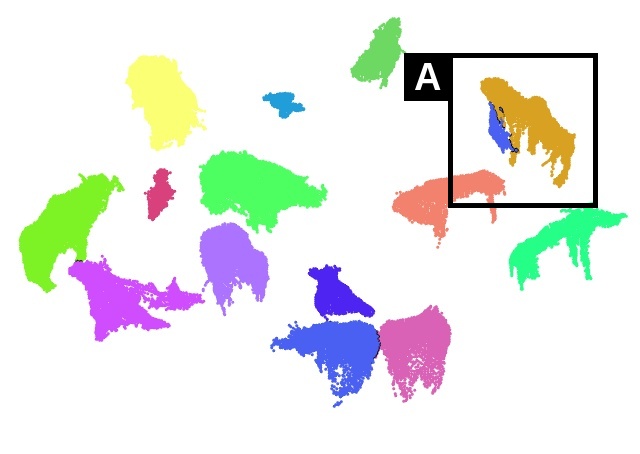}%
  \includegraphics[draft]{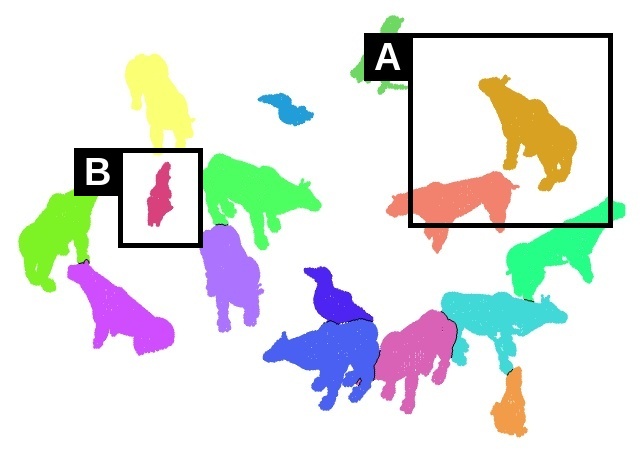}%
  \includegraphics[draft]{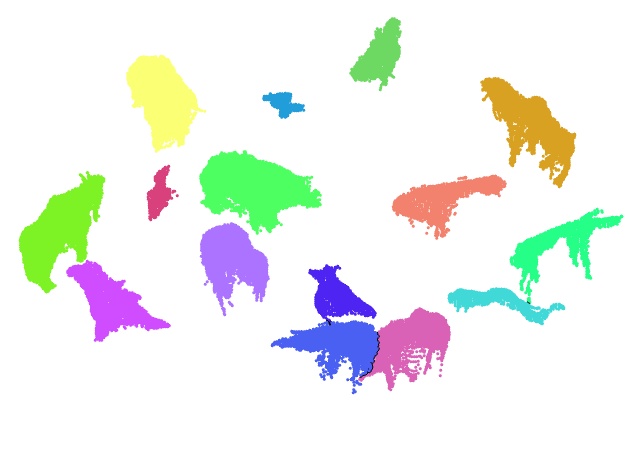}%
  \includegraphics[draft]{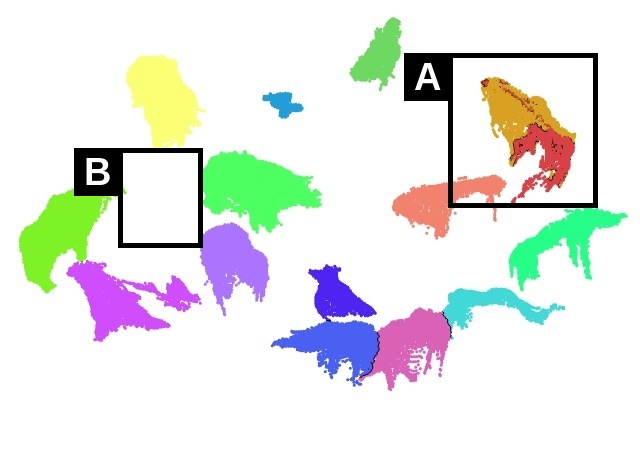}%
  \includegraphics[draft]{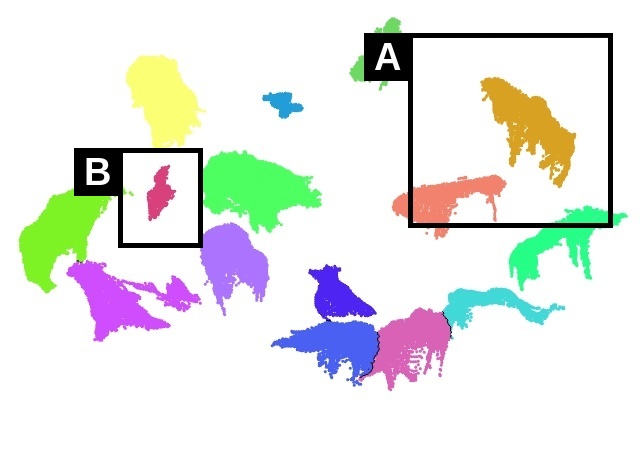}%
  \includegraphics[draft]{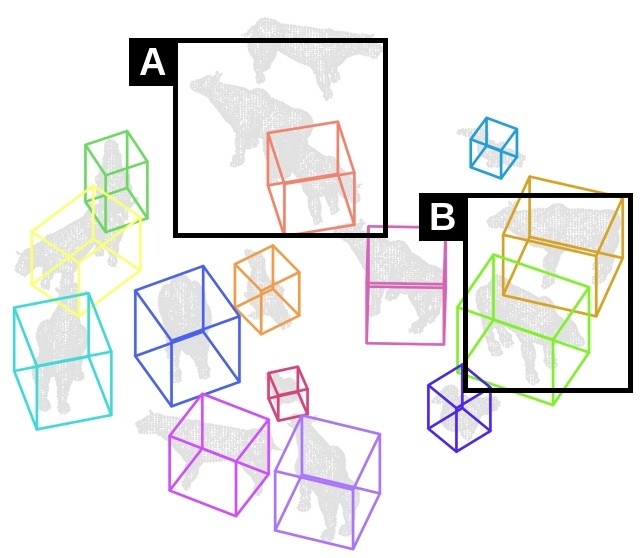}%
  \includegraphics[draft]{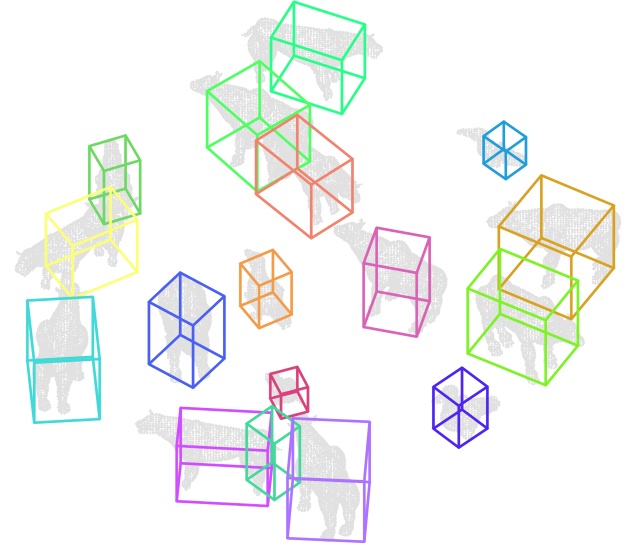}%
  \includegraphics[draft]{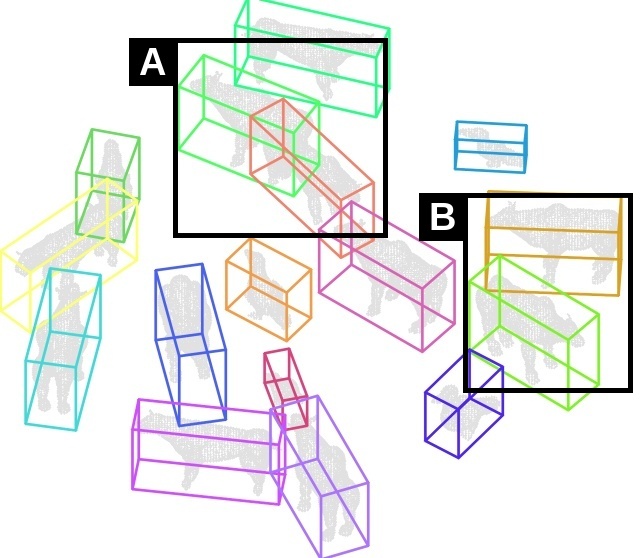}%
  \includegraphics[draft]{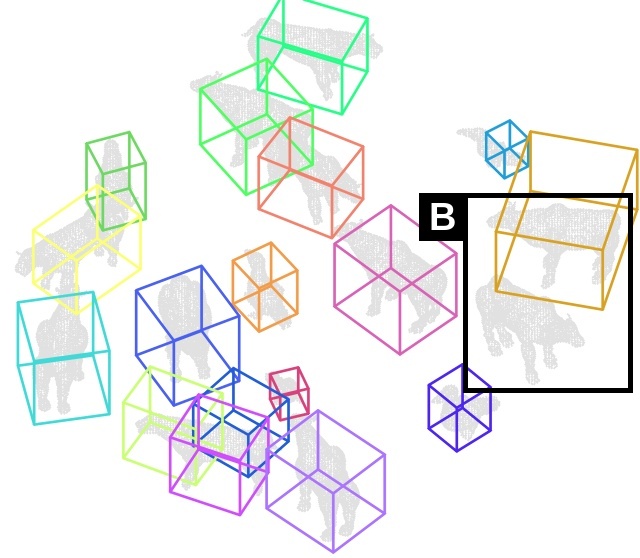}%
  \includegraphics[draft]{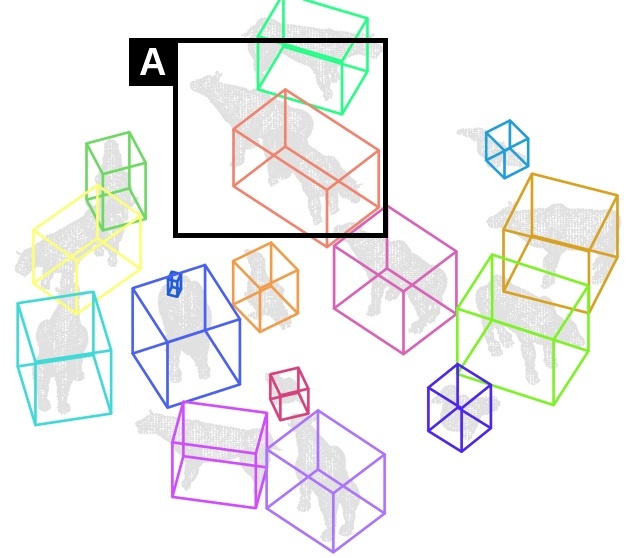}%
  \includegraphics[draft]{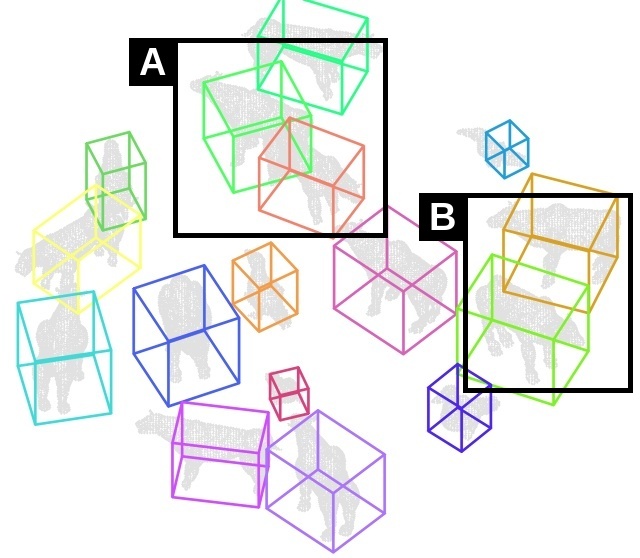}%
  \includegraphics[draft]{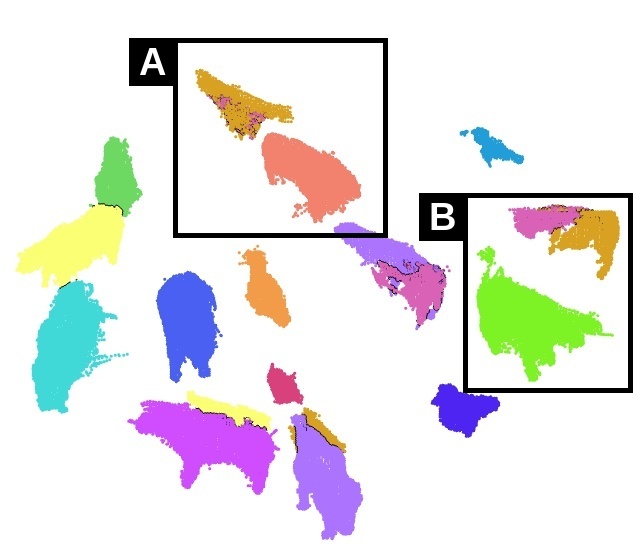}%
  \includegraphics[draft]{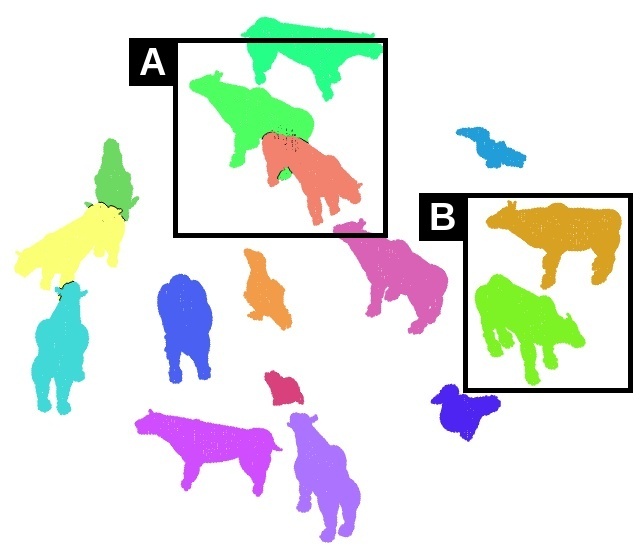}%
  \includegraphics[draft]{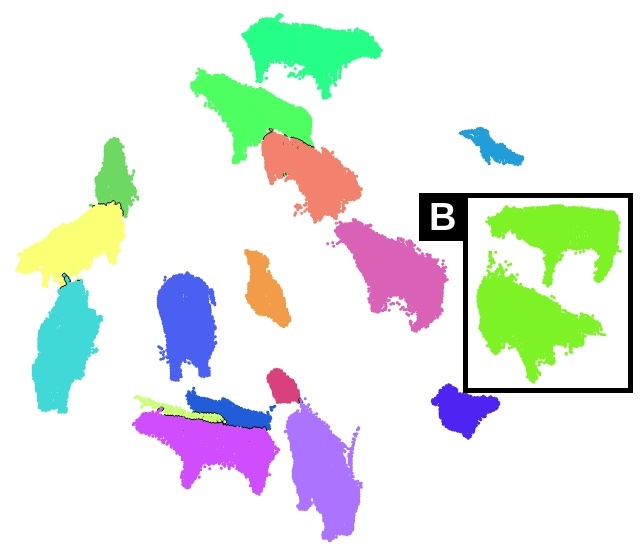}%
  \includegraphics[draft]{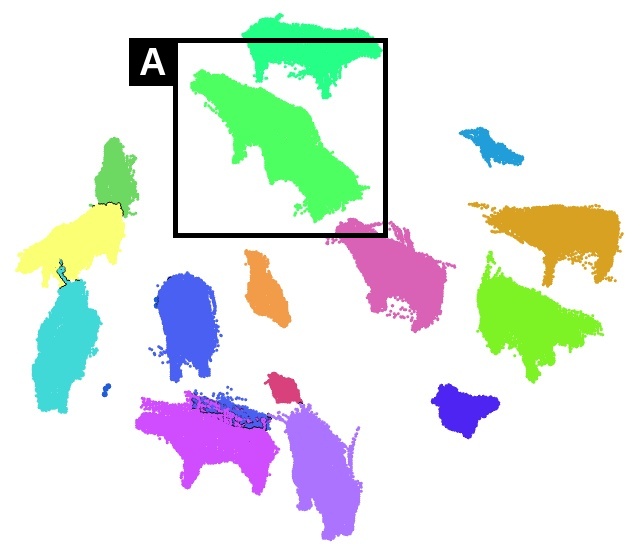}%
  \includegraphics[draft]{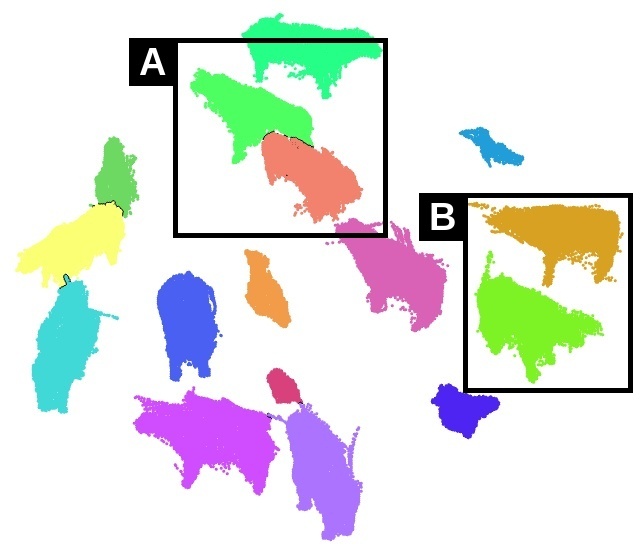}%
  \includegraphics[draft]{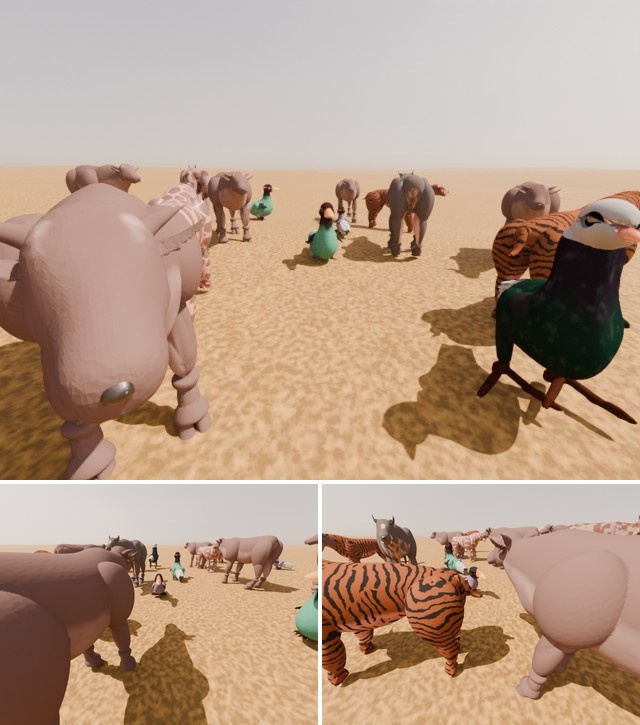}%
  \includegraphics[draft]{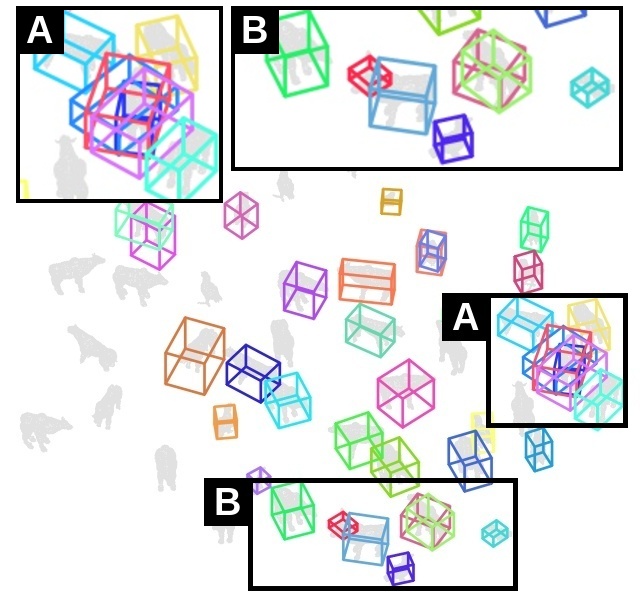}%
  \includegraphics[draft]{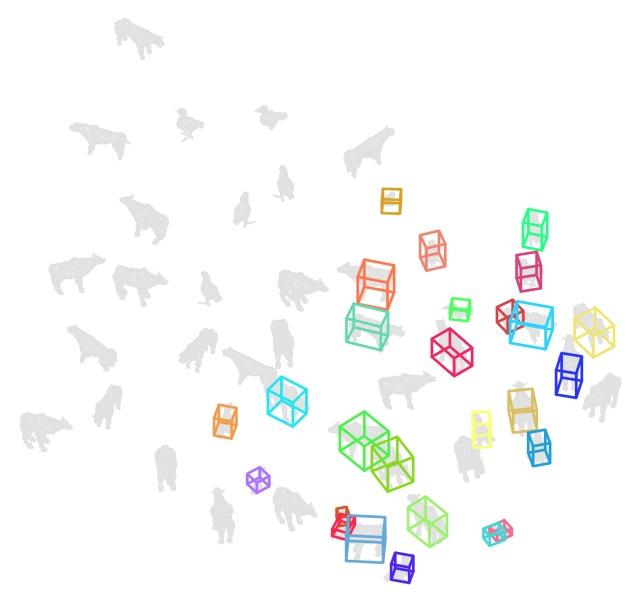}%
  \includegraphics[draft]{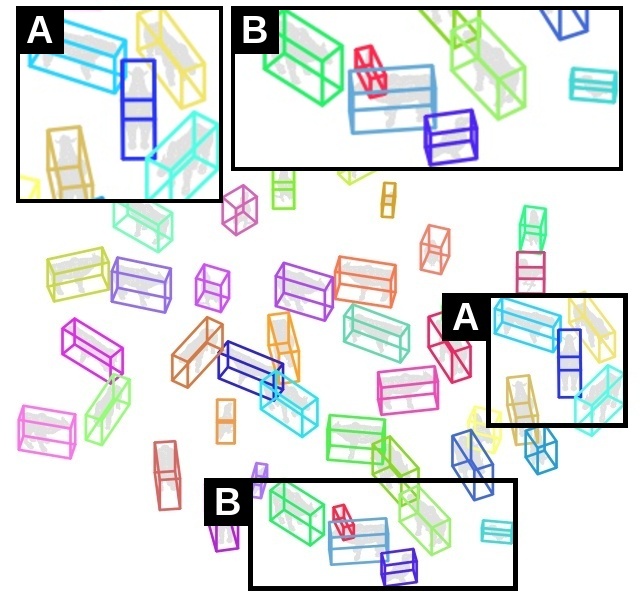}%
  \includegraphics[draft]{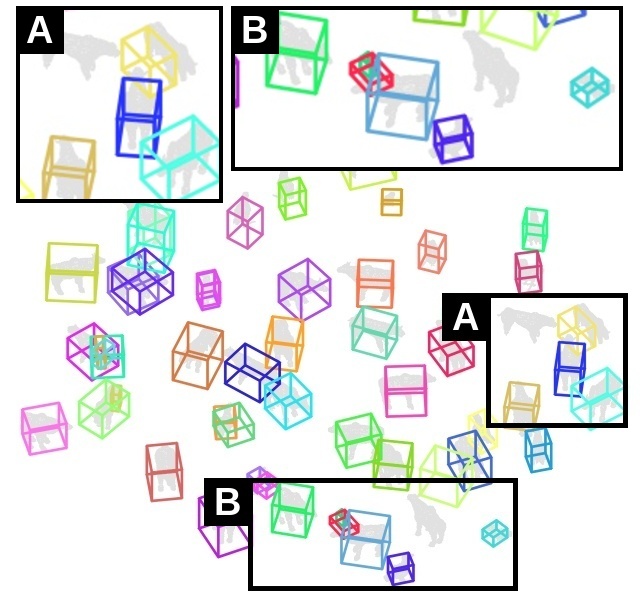}%
  \includegraphics[draft]{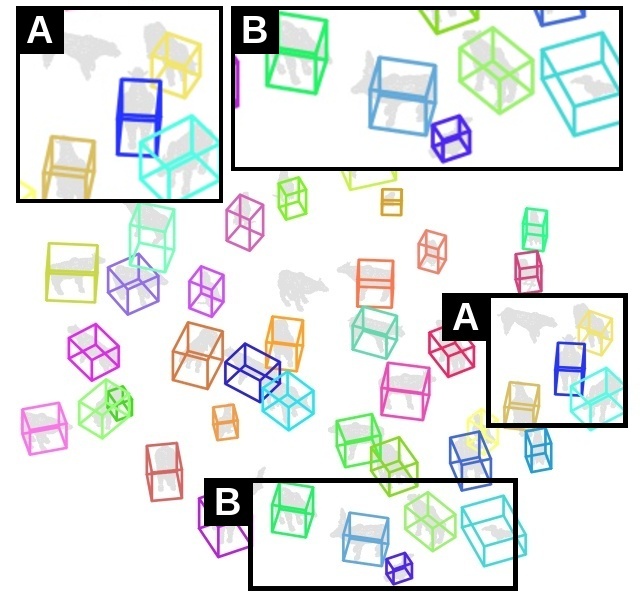}%
  \includegraphics[draft]{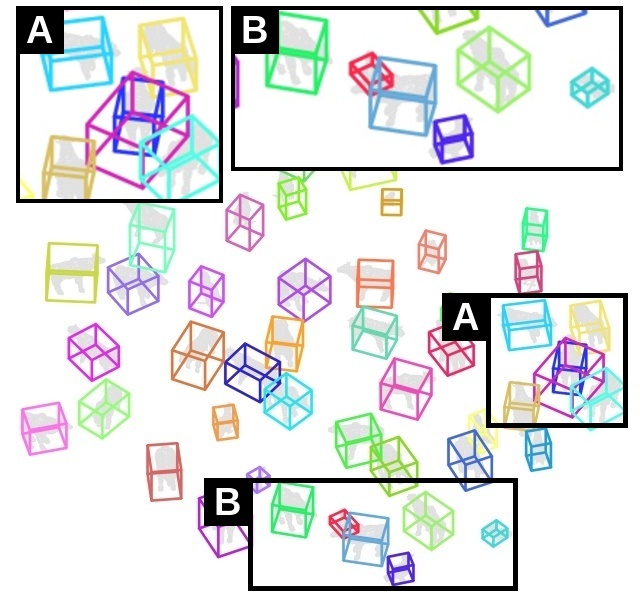}%
  \includegraphics[draft]{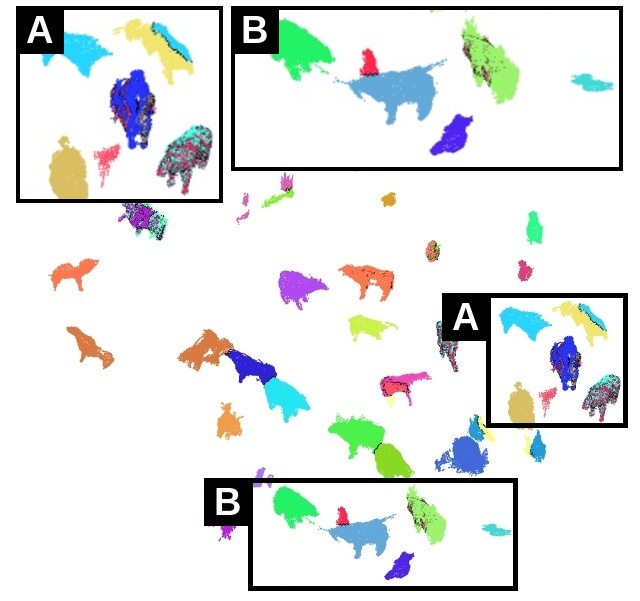}%
  \includegraphics[draft]{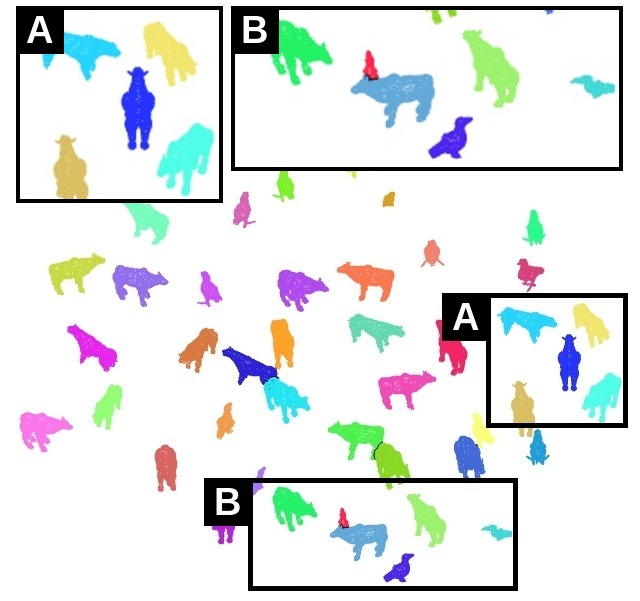}%
  \includegraphics[draft]{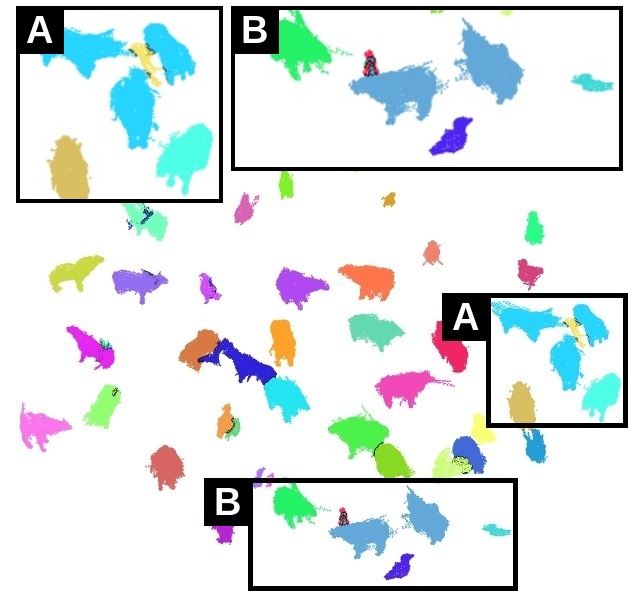}%
  \includegraphics[draft]{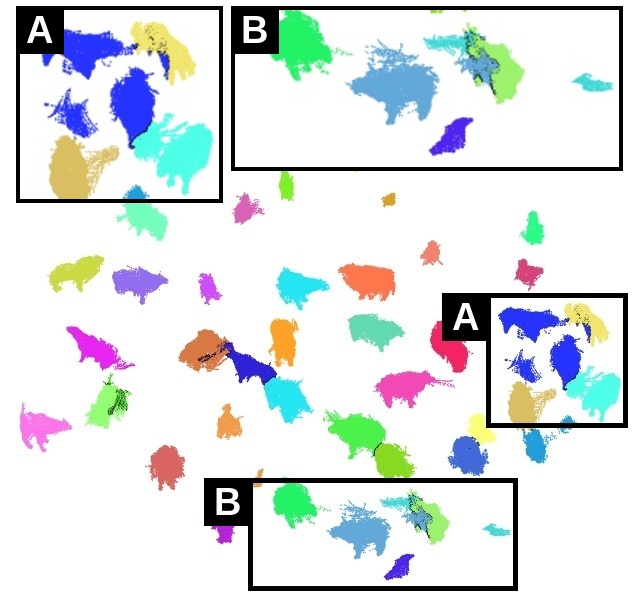}%
  \includegraphics[draft]{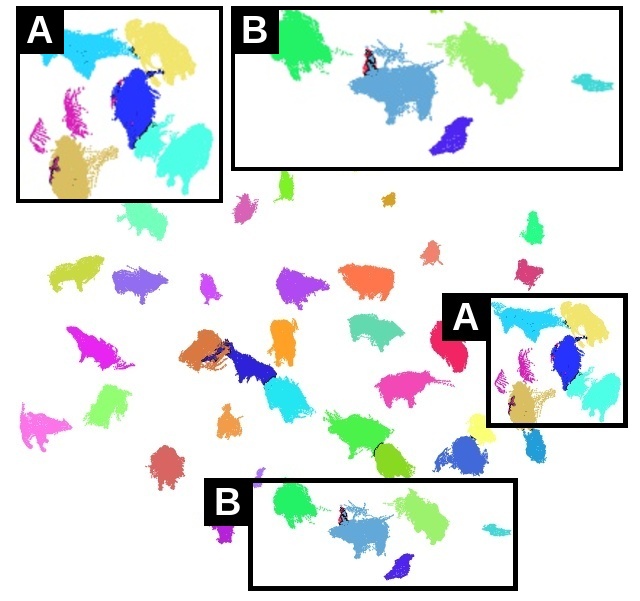}%
  \includegraphics[draft]{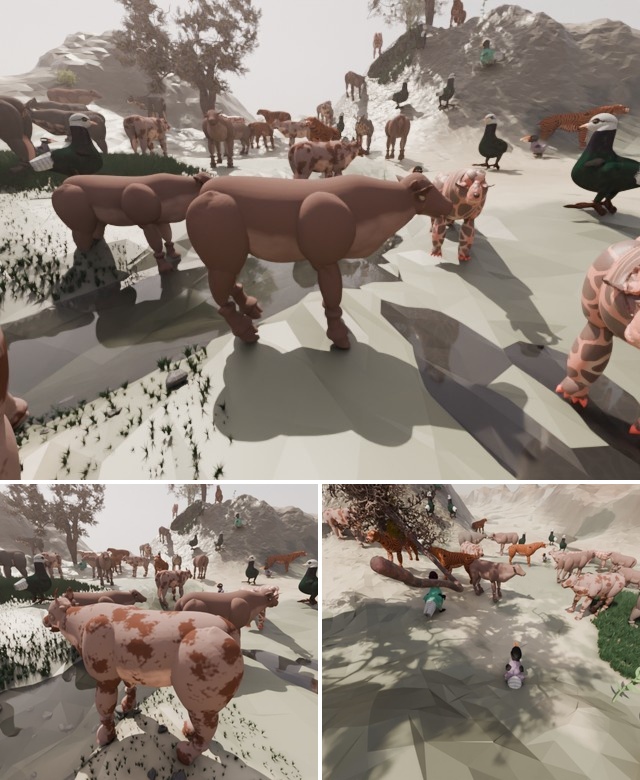}%
  \includegraphics[draft]{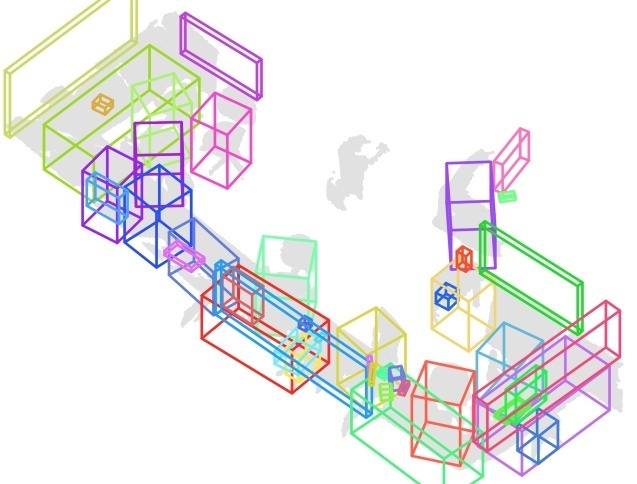}%
  \includegraphics[draft]{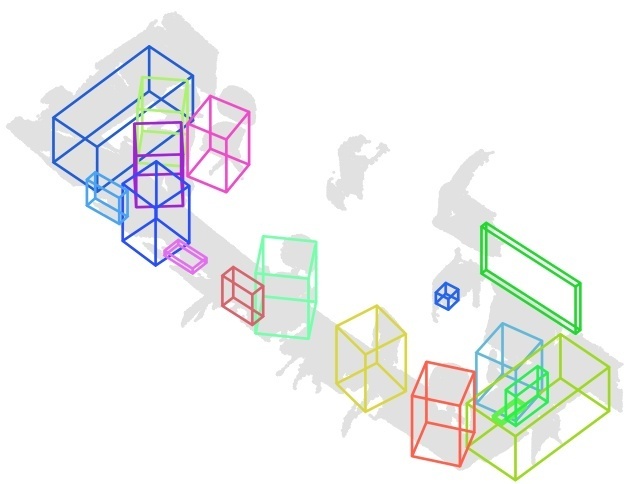}%
  \includegraphics[draft]{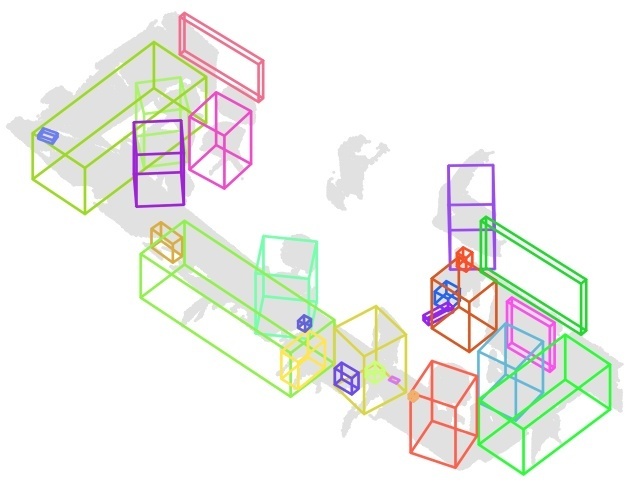}%
  \includegraphics[draft]{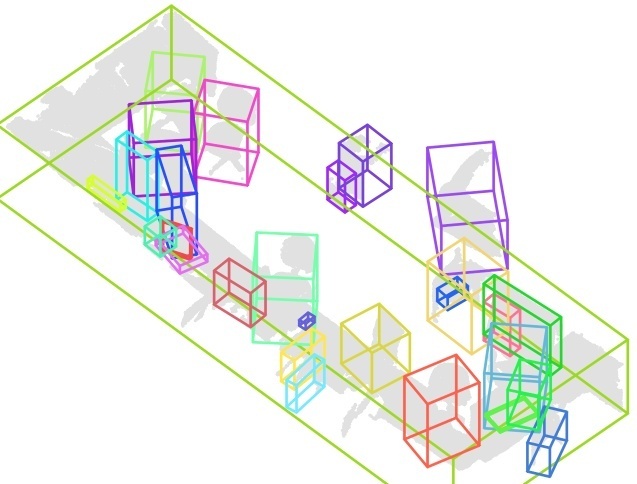}%
  \includegraphics[draft]{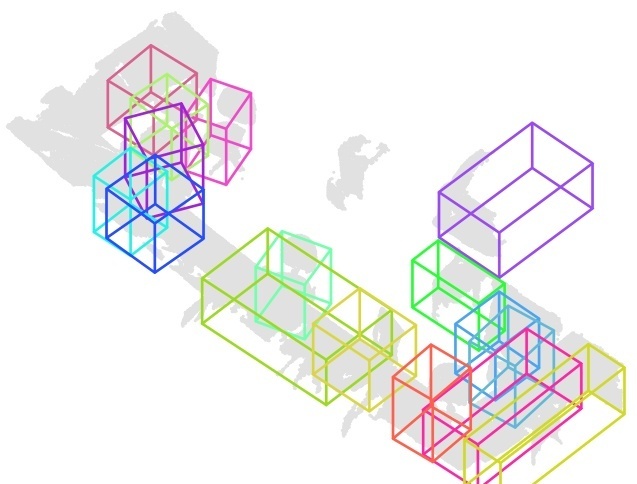}%
  \includegraphics[draft]{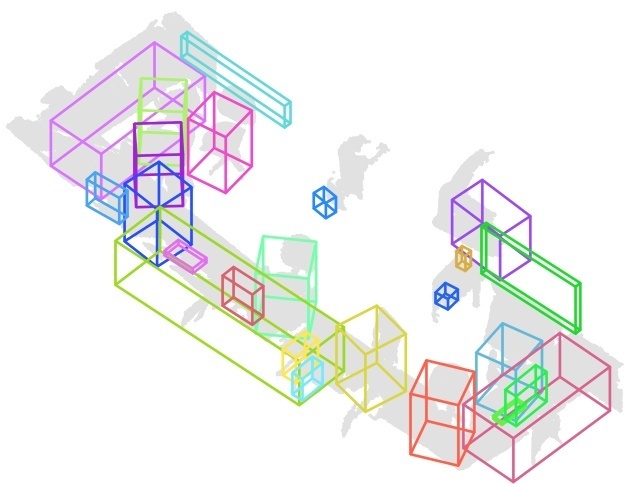}%
  \includegraphics[draft]{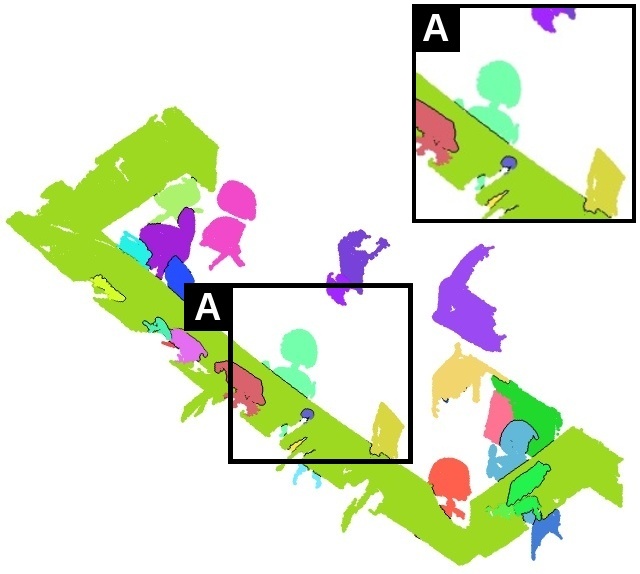}%
  \includegraphics[draft]{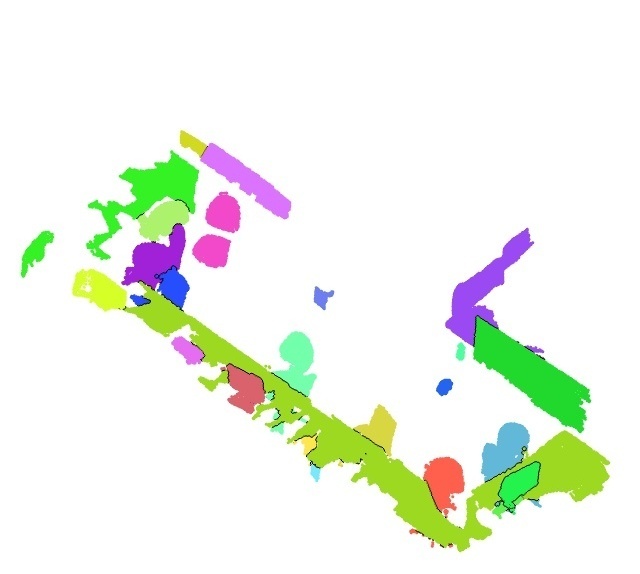}%
  \includegraphics[draft]{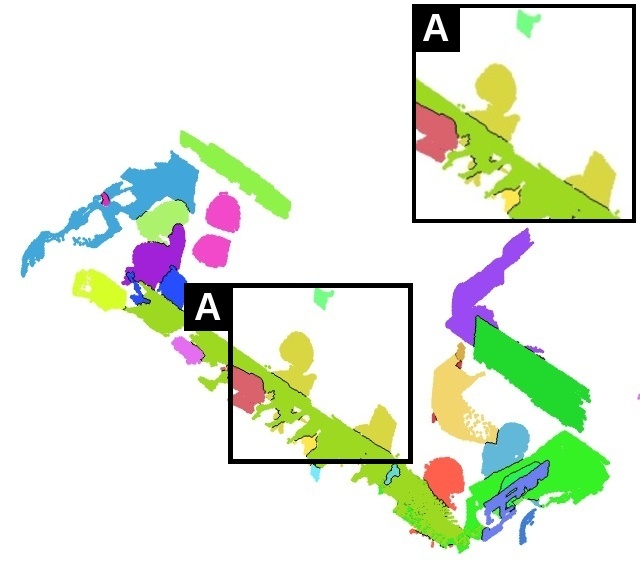}%
  \includegraphics[draft]{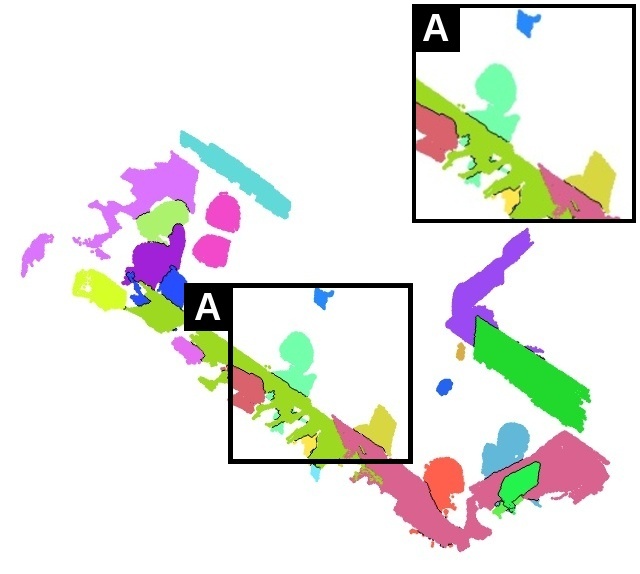}%
  \includegraphics[draft]{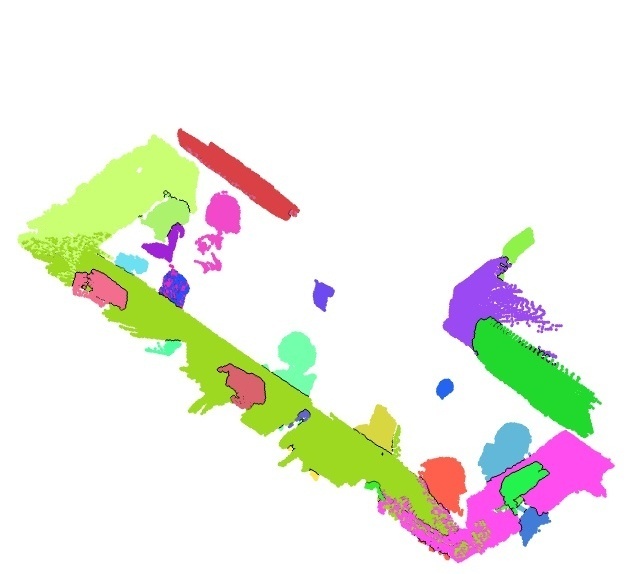}%
  \includegraphics[draft]{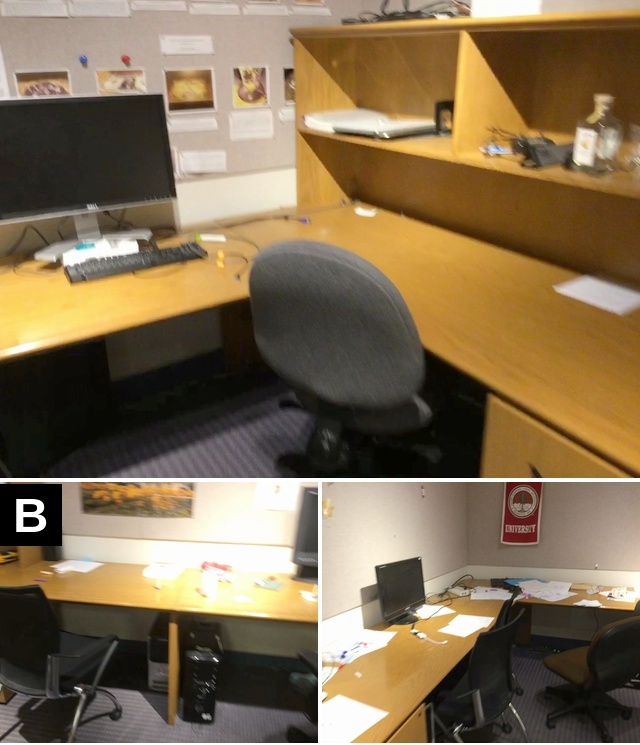}%
  \includegraphics[draft]{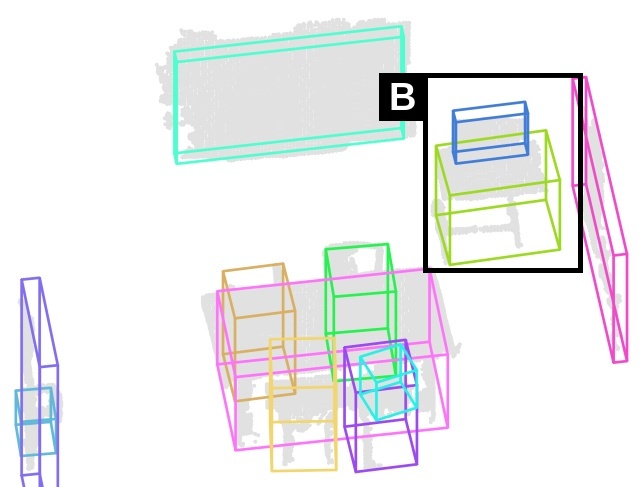}%
  \includegraphics[draft]{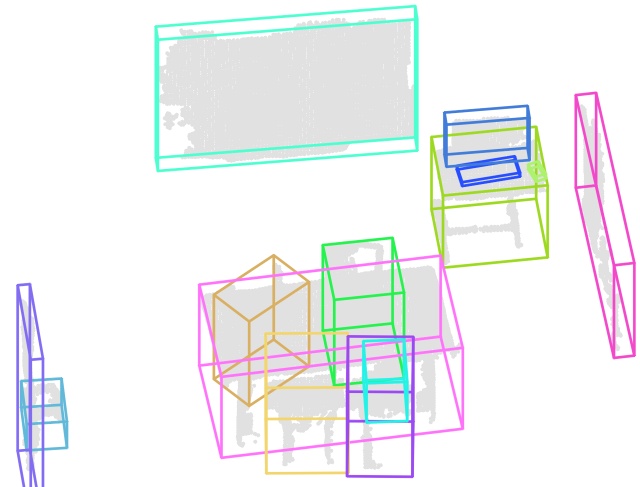}%
  \includegraphics[draft]{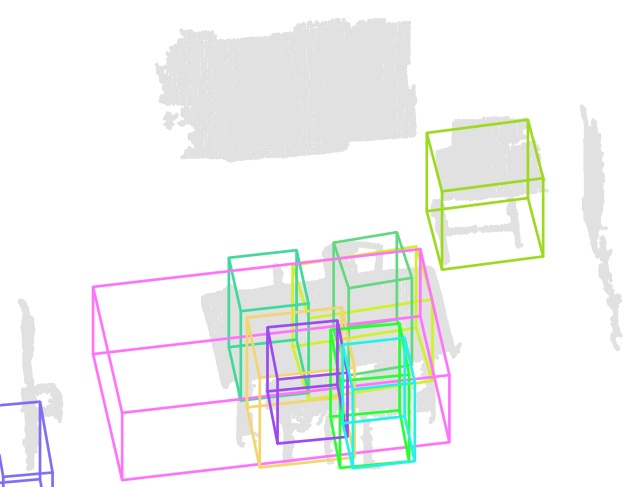}%
  \includegraphics[draft]{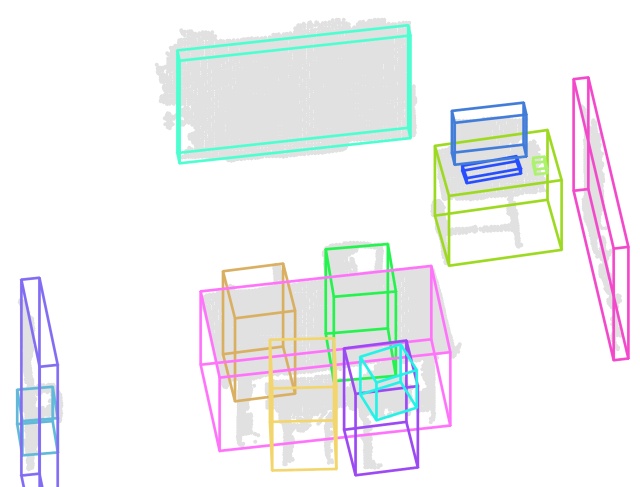}%
  \includegraphics[draft]{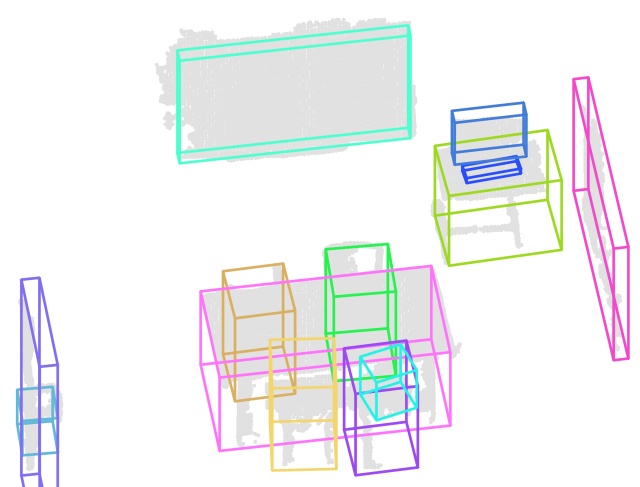}%
  \includegraphics[draft]{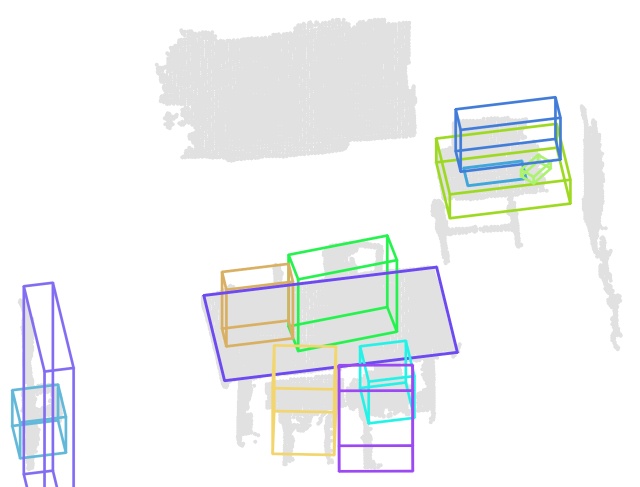}%
  \includegraphics[draft]{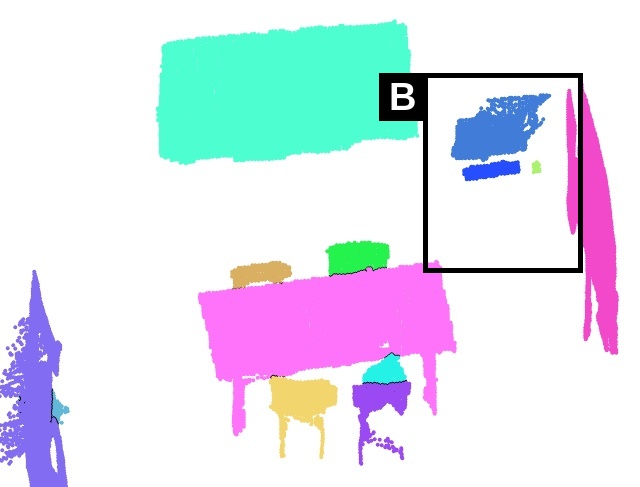}%
  \includegraphics[draft]{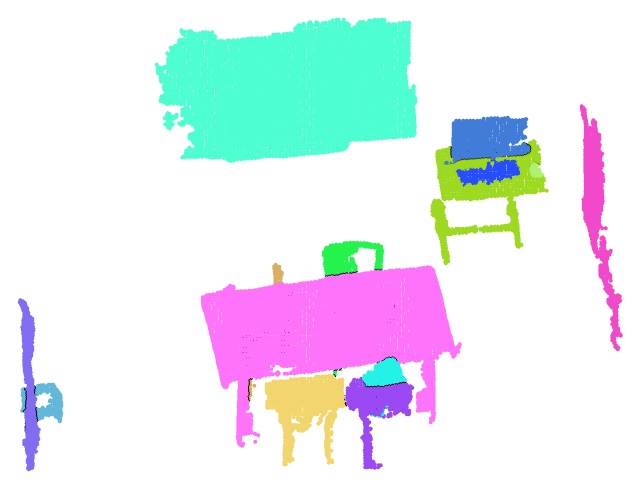}%
  \includegraphics[draft]{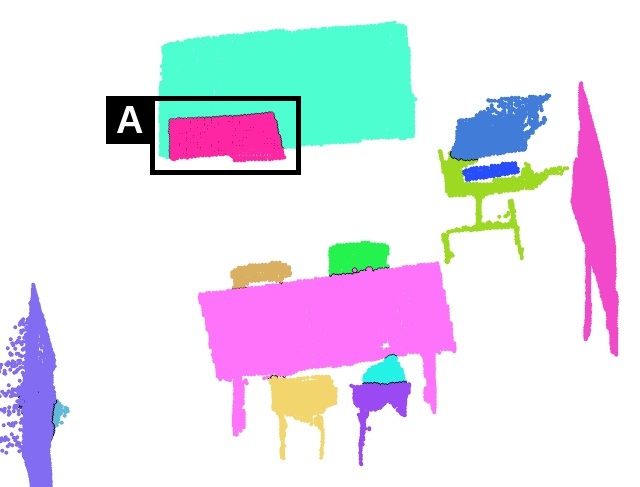}%
  \includegraphics[draft]{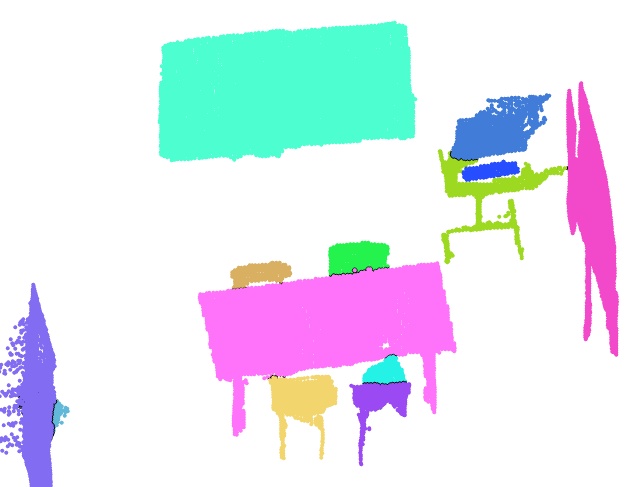}%
  \includegraphics[draft]{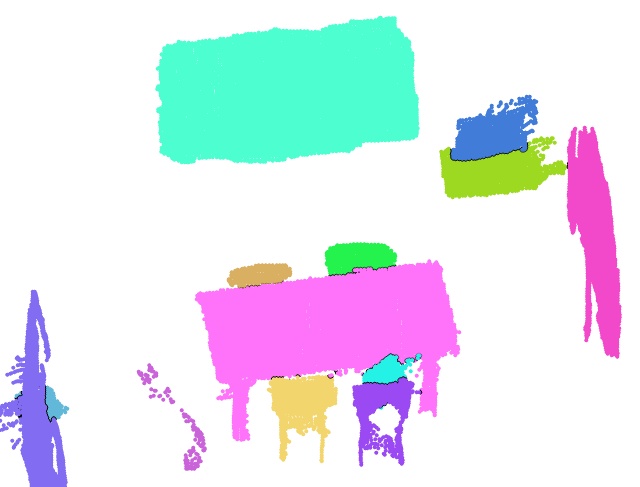}%
  \includegraphics[draft]{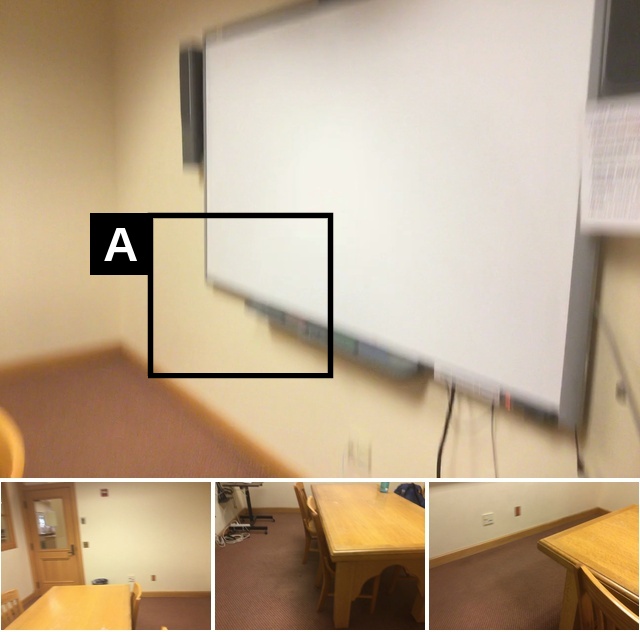}%
  \includegraphics[draft]{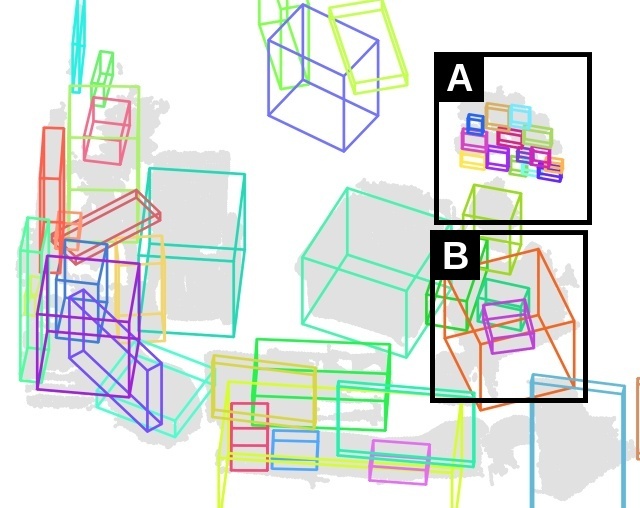}%
  \includegraphics[draft]{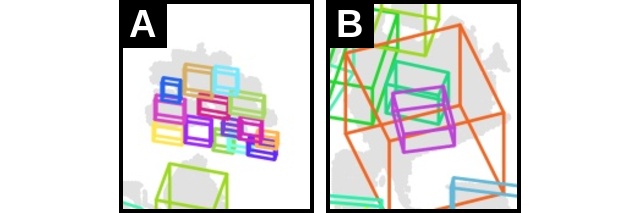}%
  \includegraphics[draft]{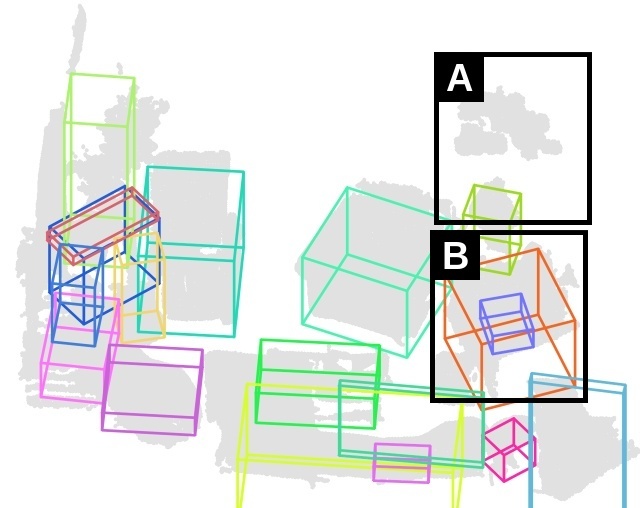}%
  \includegraphics[draft]{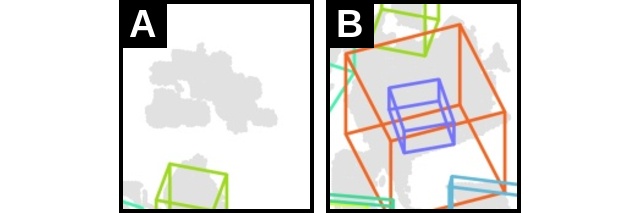}%
  \includegraphics[draft]{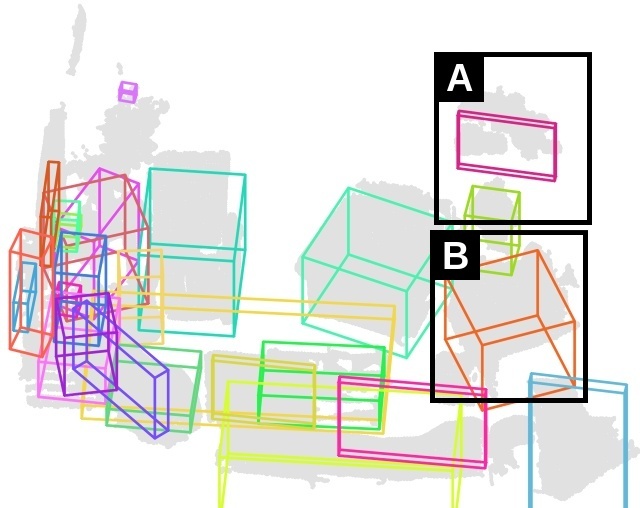}%
  \includegraphics[draft]{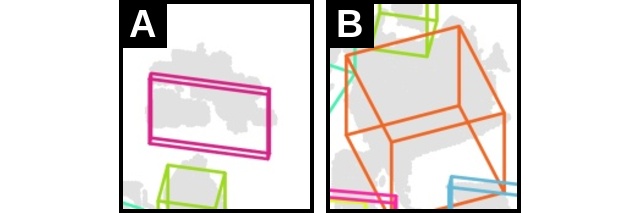}%
  \includegraphics[draft]{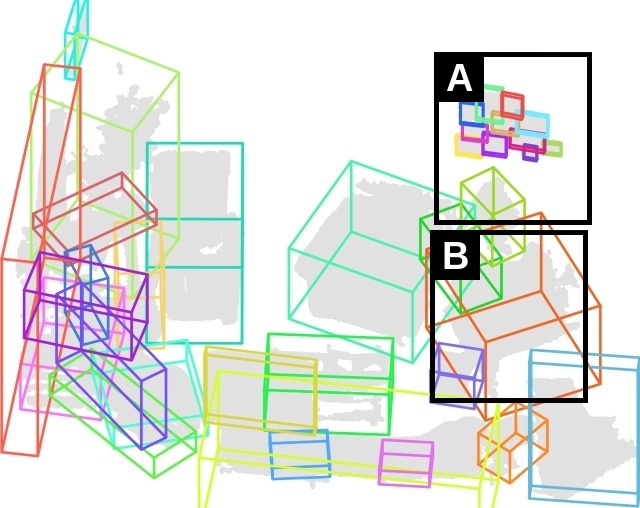}%
  \includegraphics[draft]{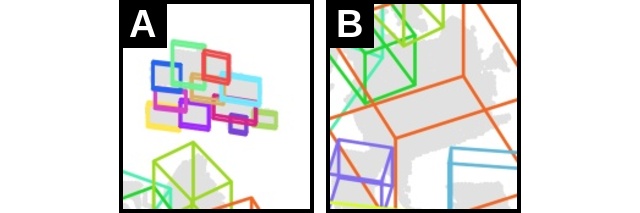}%
  \includegraphics[draft]{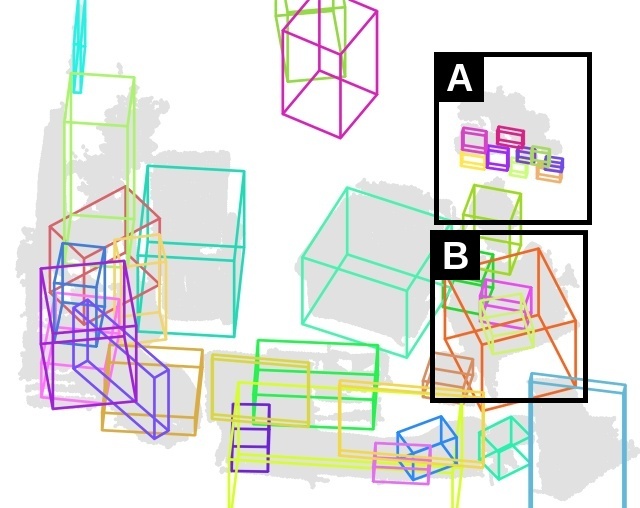}%
  \includegraphics[draft]{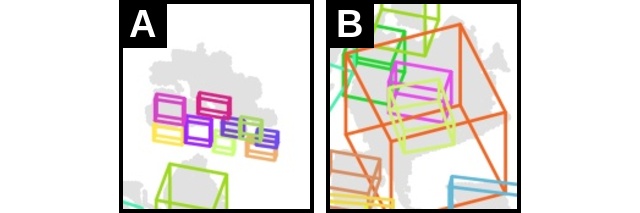}%
  \includegraphics[draft]{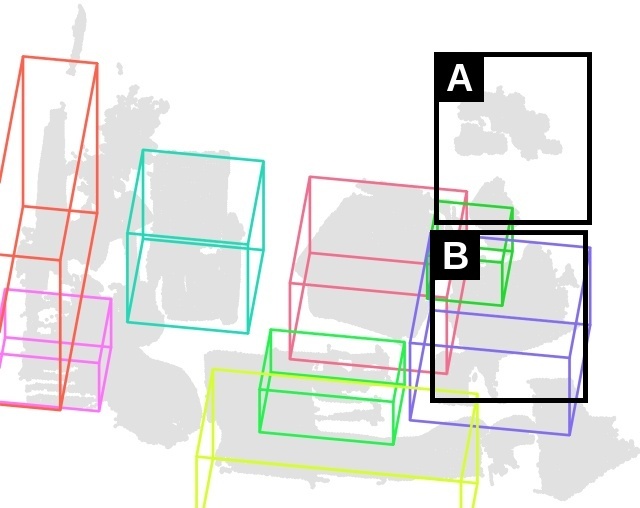}%
  \includegraphics[draft]{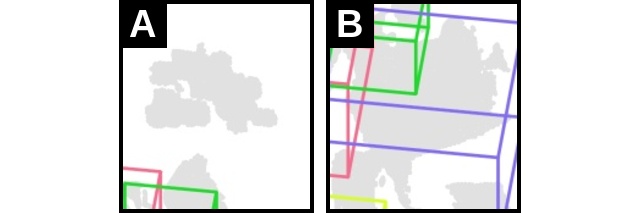}%
  \includegraphics[draft]{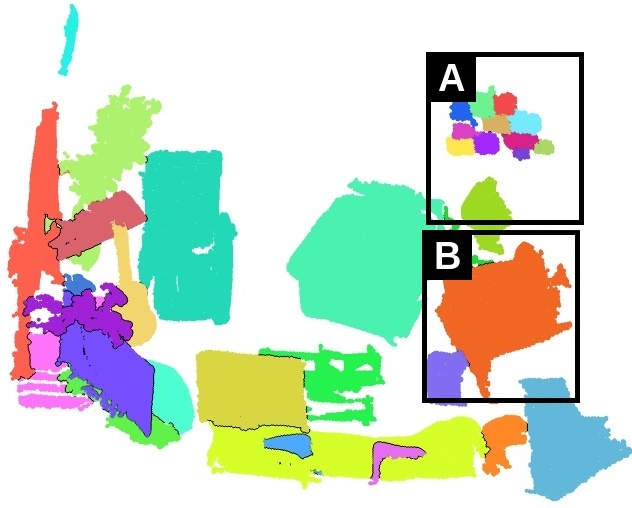}%
  \includegraphics[draft]{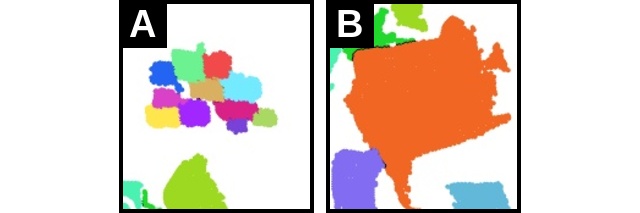}%
  \includegraphics[draft]{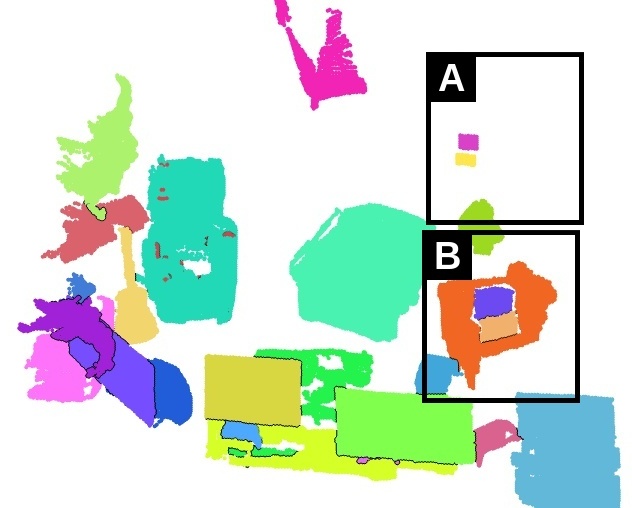}%
  \includegraphics[draft]{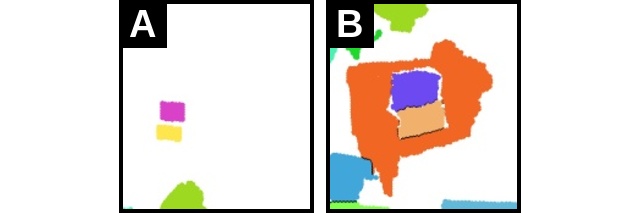}%
  \includegraphics[draft]{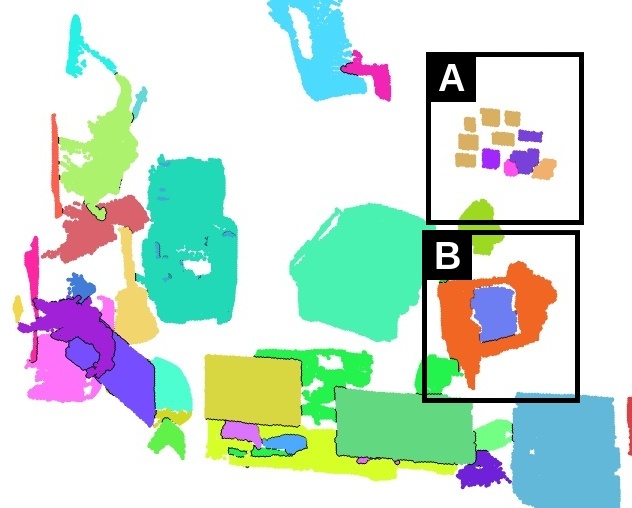}%
  \includegraphics[draft]{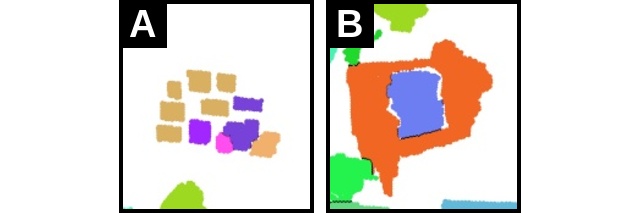}%
  \includegraphics[draft]{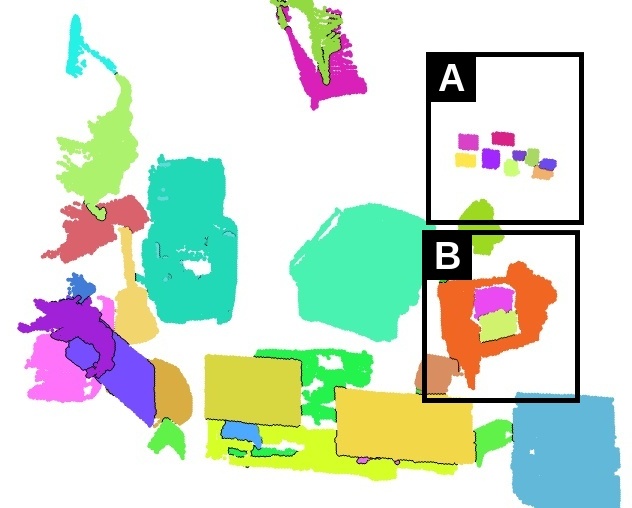}%
  \includegraphics[draft]{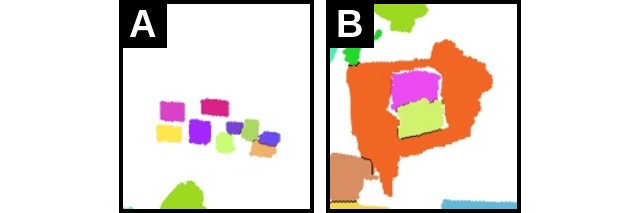}%
  \includegraphics[draft]{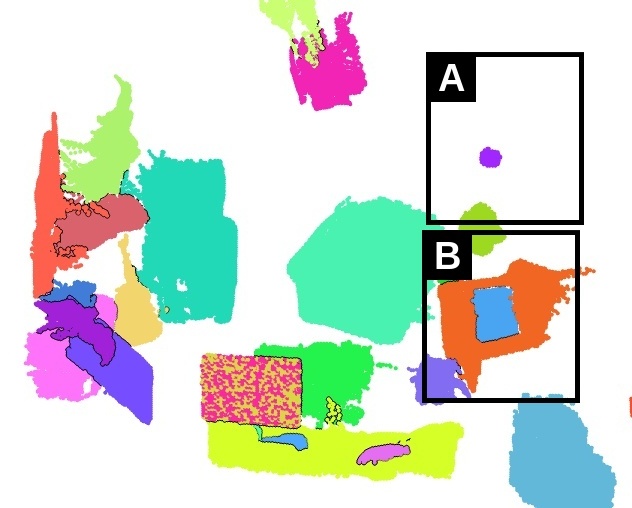}%
  \includegraphics[draft]{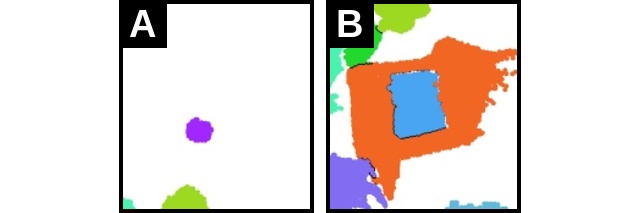}%
  \includegraphics[draft]{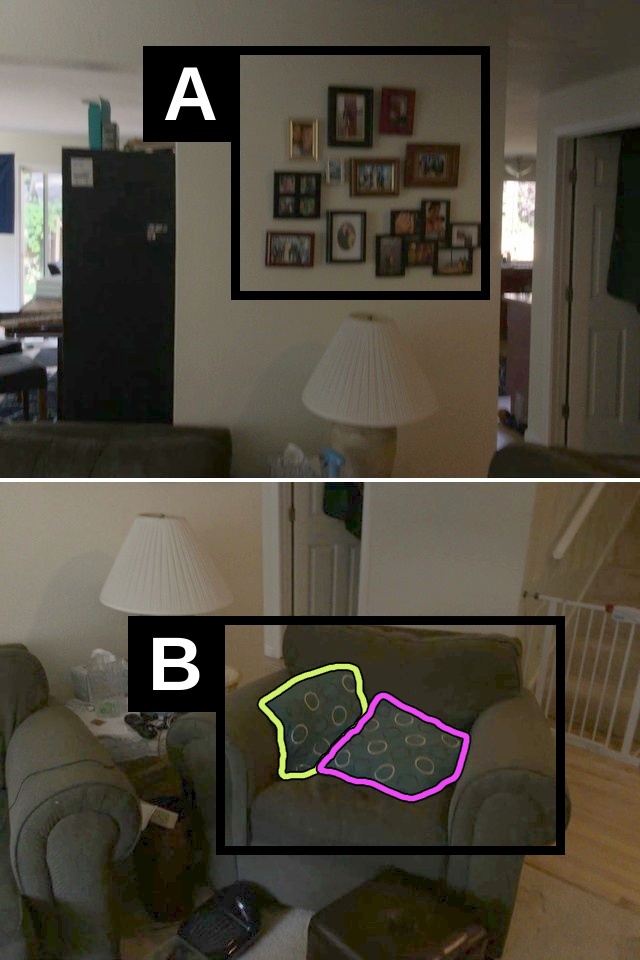}%
  \includegraphics[draft]{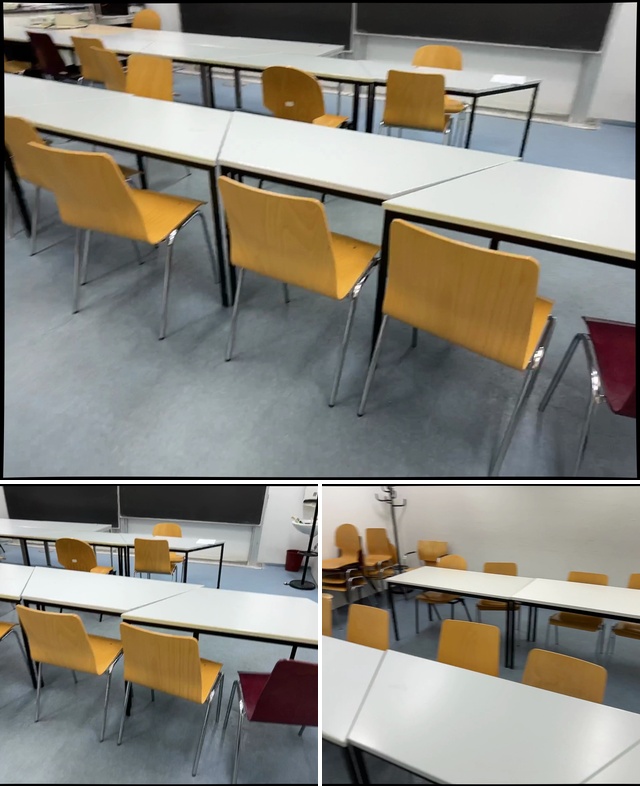}%
  \includegraphics[draft]{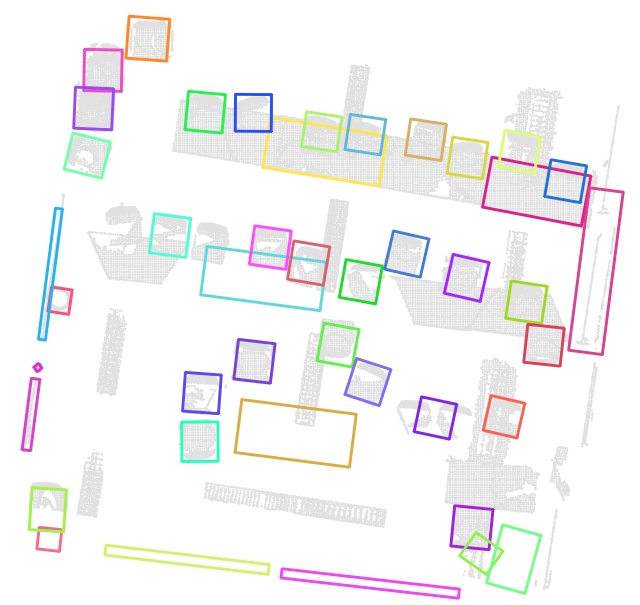}%
  \includegraphics[draft]{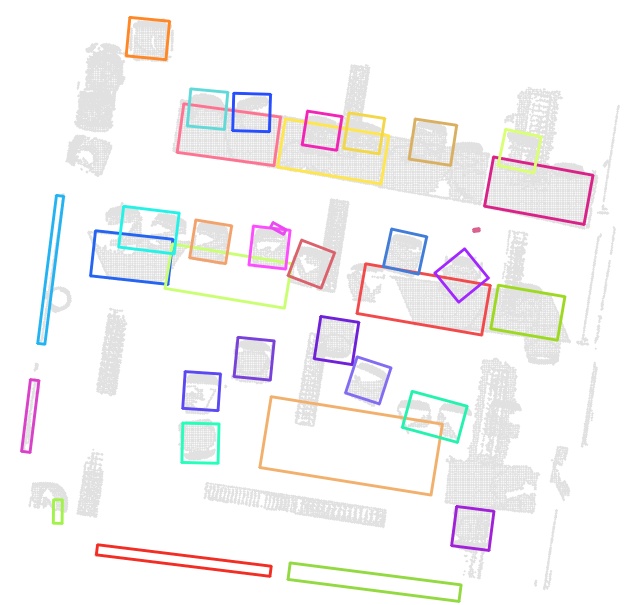}%
  \includegraphics[draft]{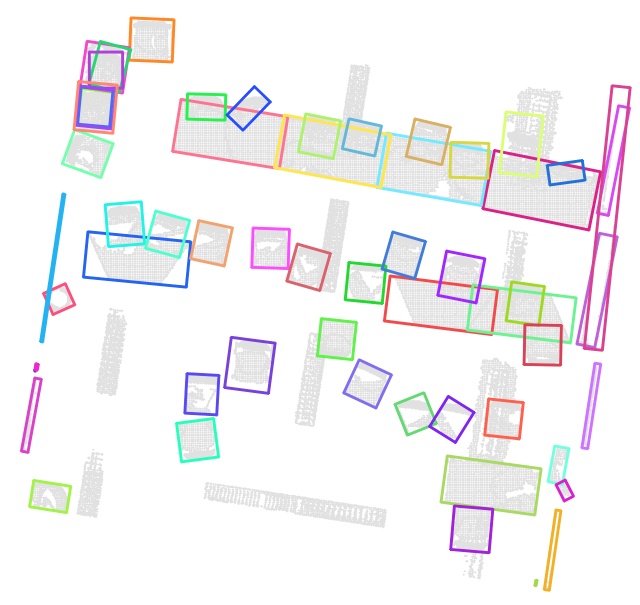}%
  \includegraphics[draft]{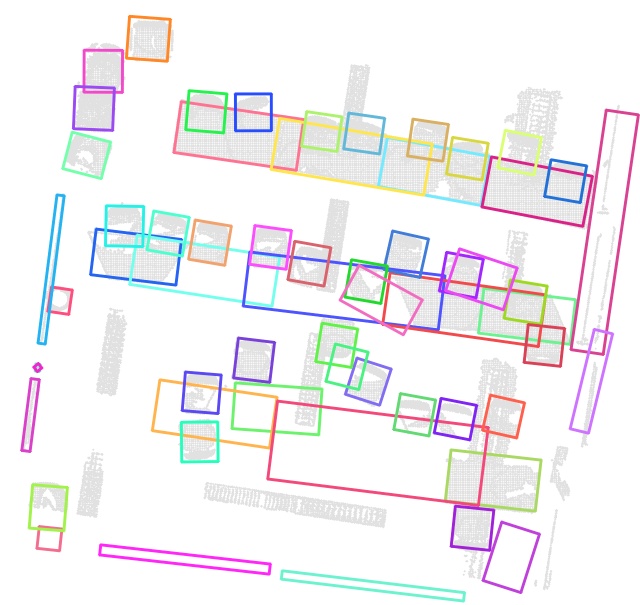}%
  \includegraphics[draft]{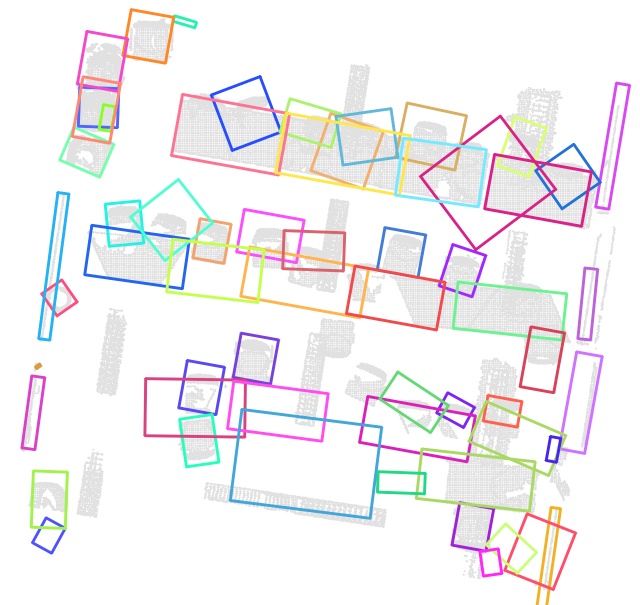}%
  \includegraphics[draft]{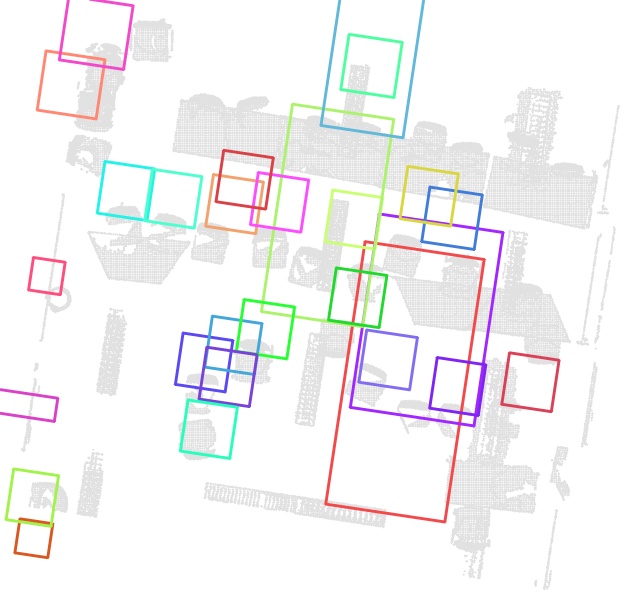}%
  \includegraphics[draft]{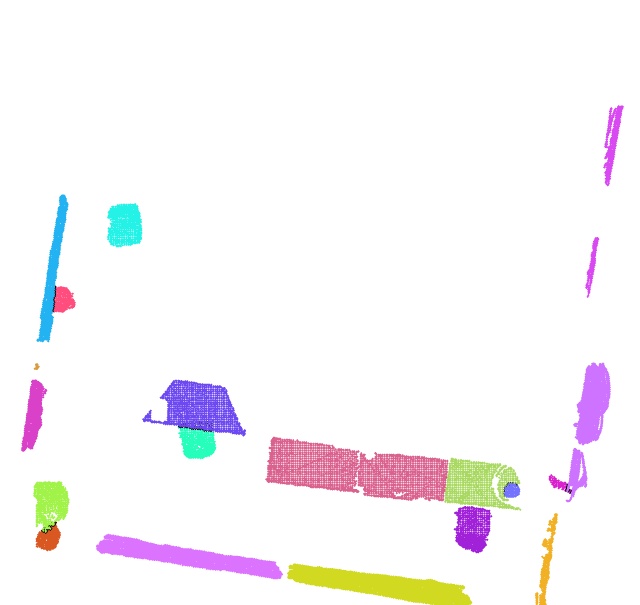}%
  \includegraphics[draft]{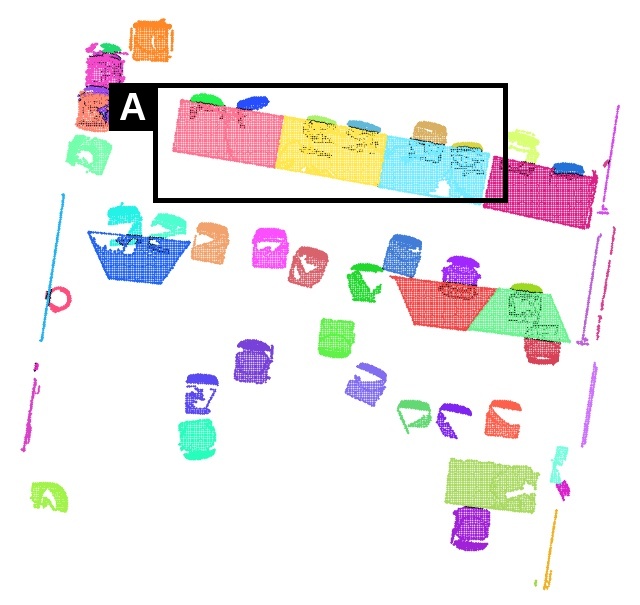}%
  \includegraphics[draft]{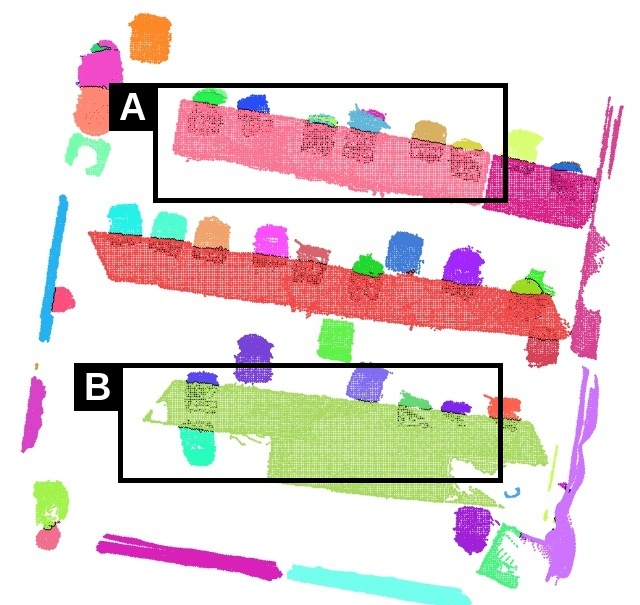}%
  \includegraphics[draft]{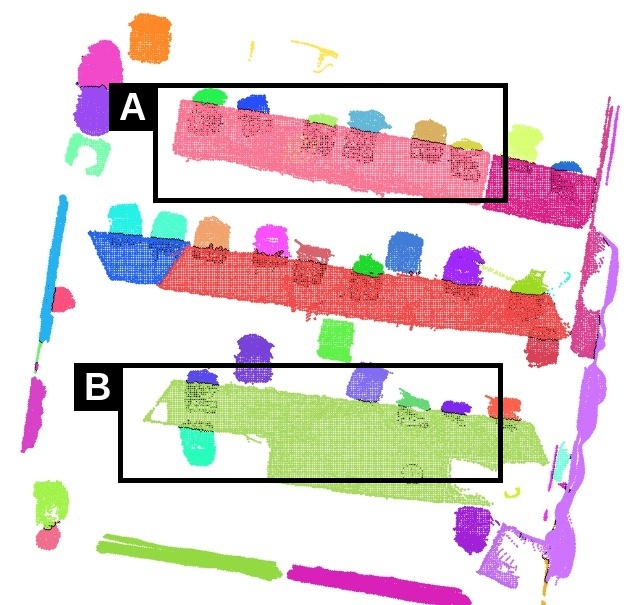}%
  \includegraphics[draft]{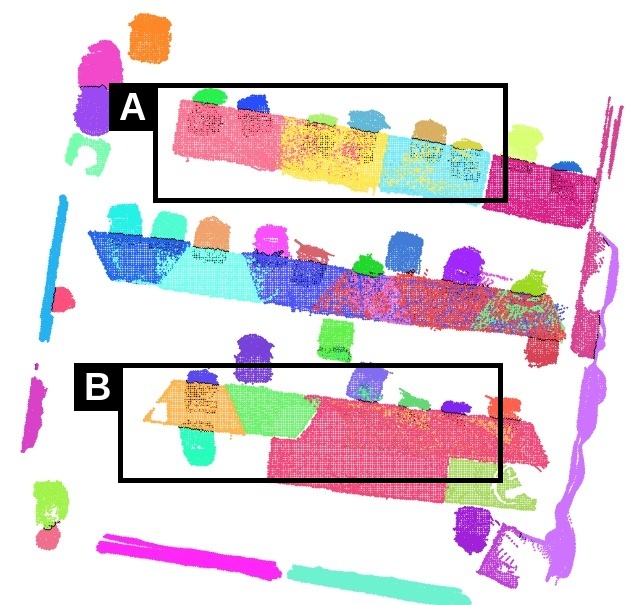}%
  \includegraphics[draft]{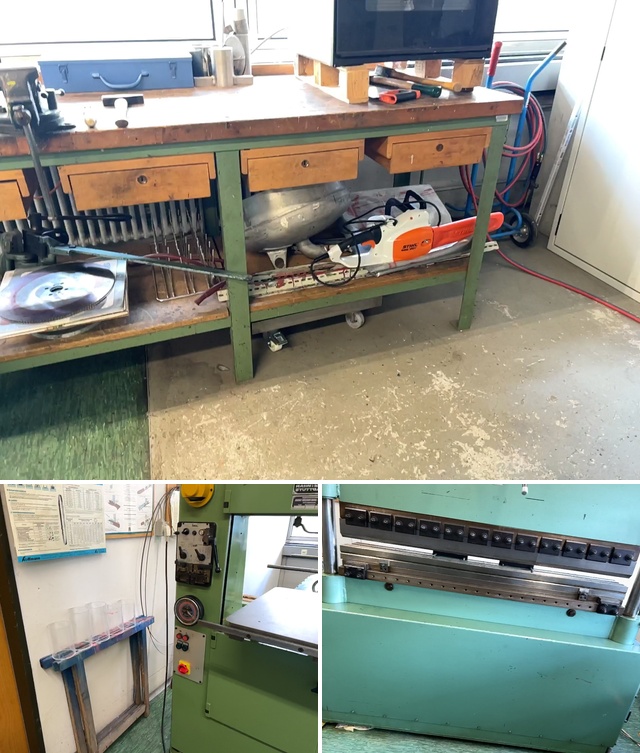}%
  \includegraphics[draft]{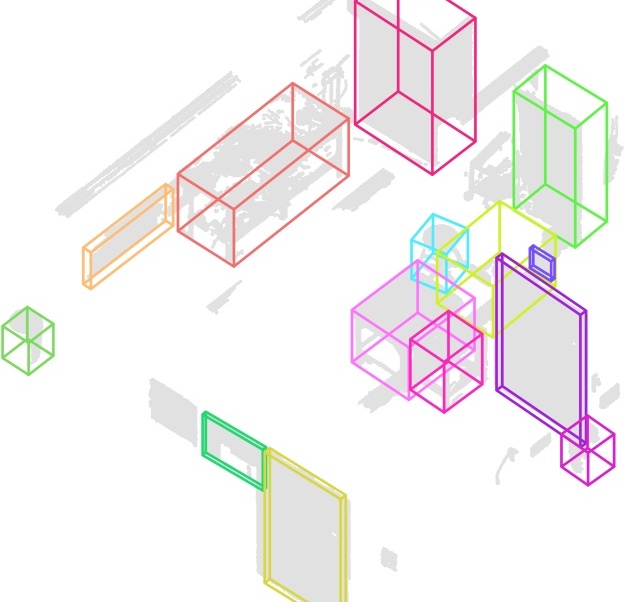}%
  \includegraphics[draft]{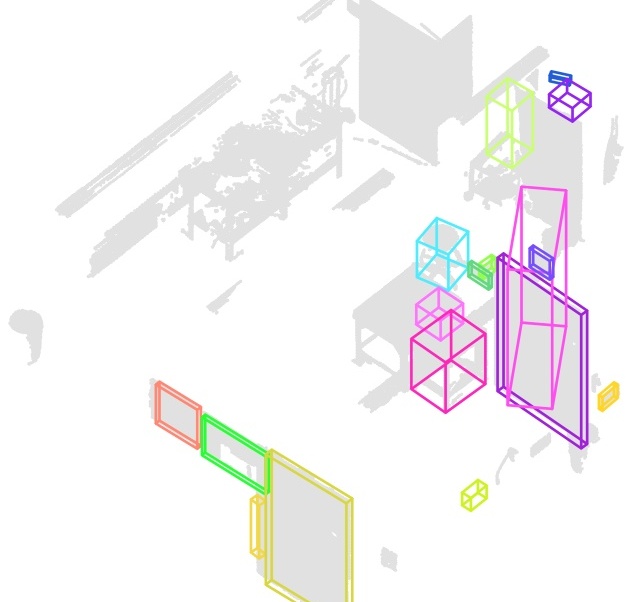}%
  \includegraphics[draft]{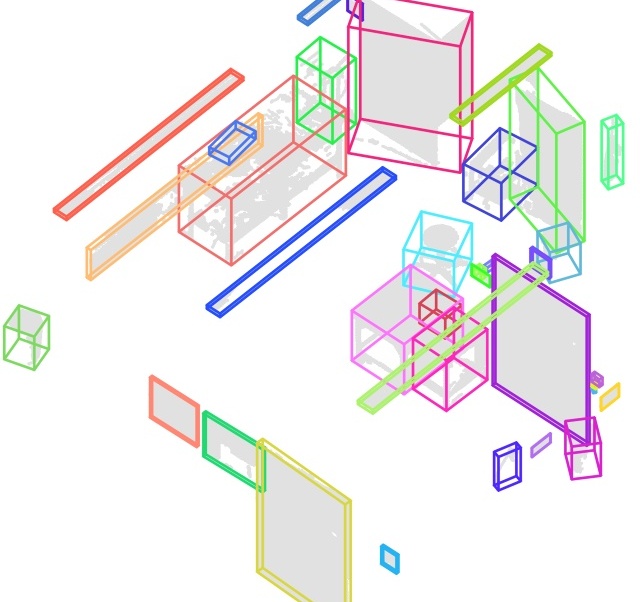}%
  \includegraphics[draft]{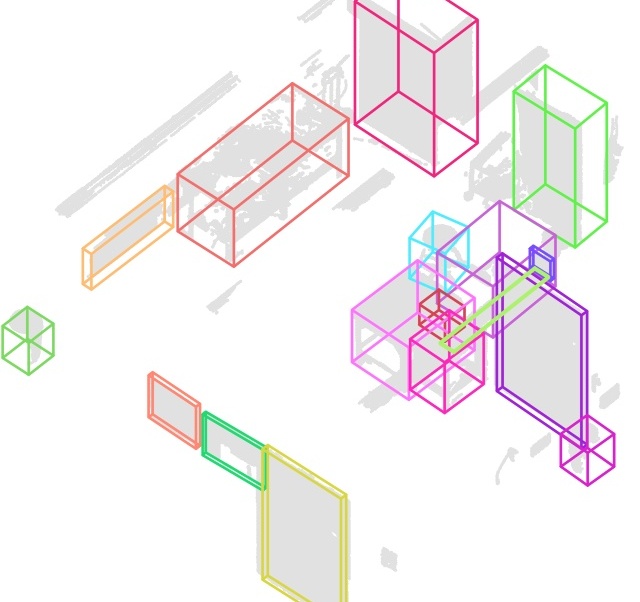}%
  \includegraphics[draft]{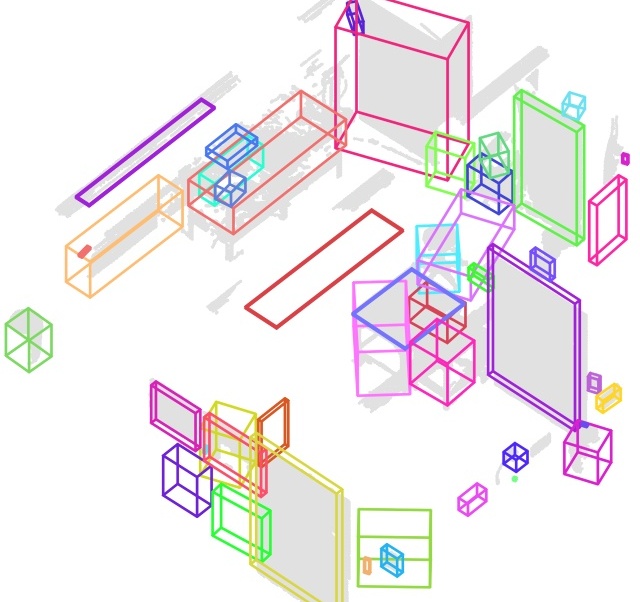}%
  \includegraphics[draft]{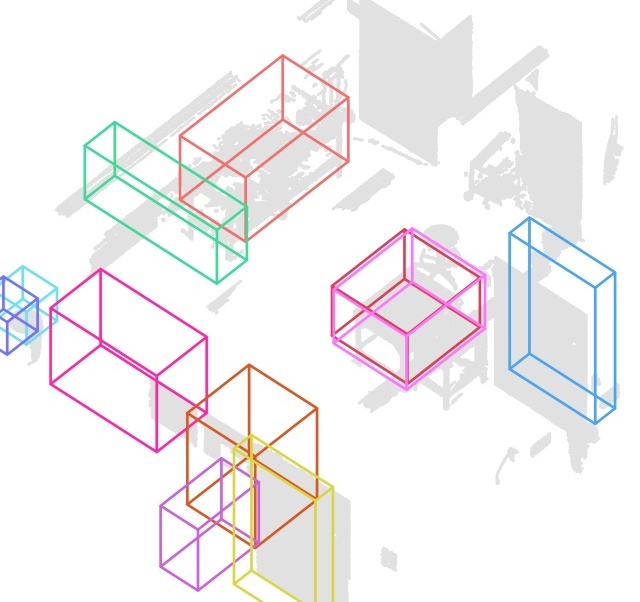}%
  \includegraphics[draft]{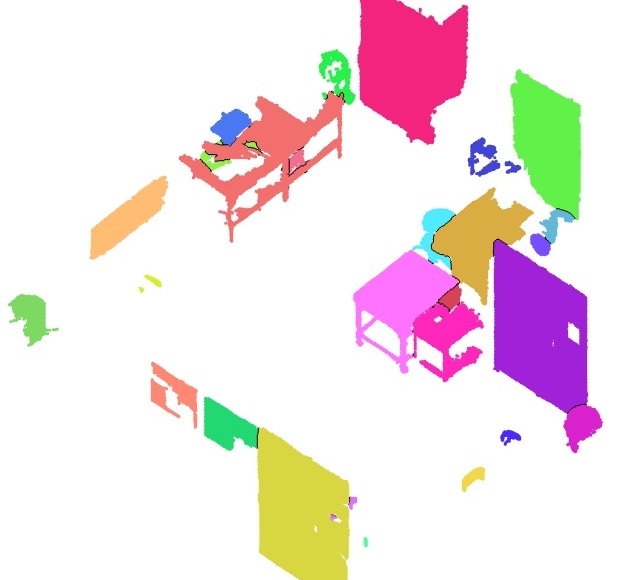}%
  \includegraphics[draft]{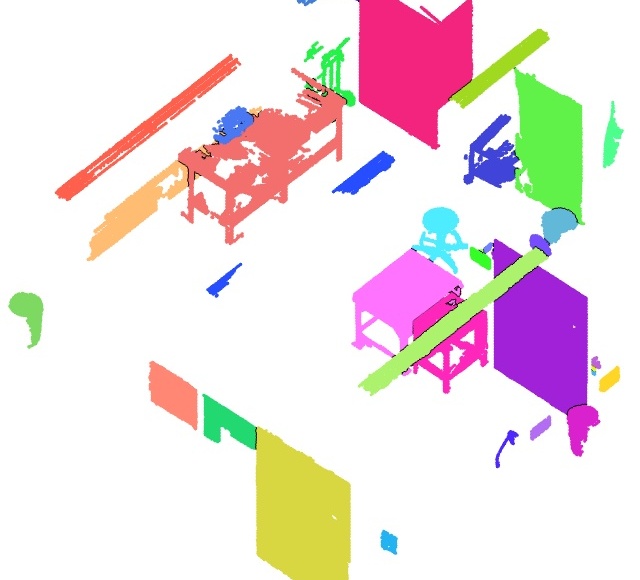}%
  \includegraphics[draft]{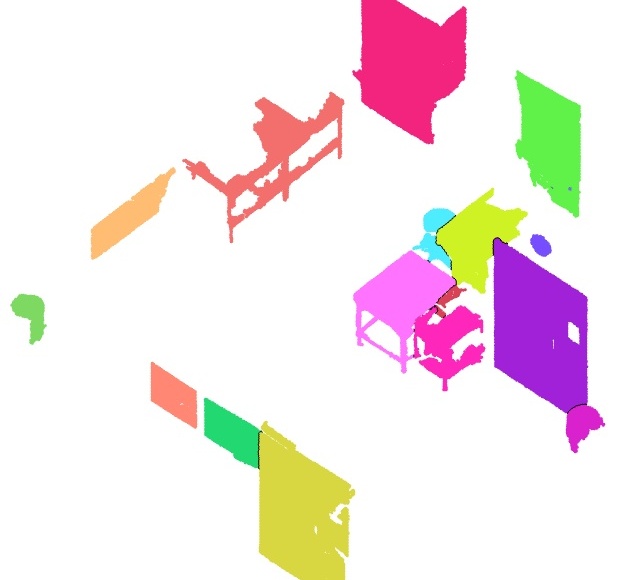}%
  \includegraphics[draft]{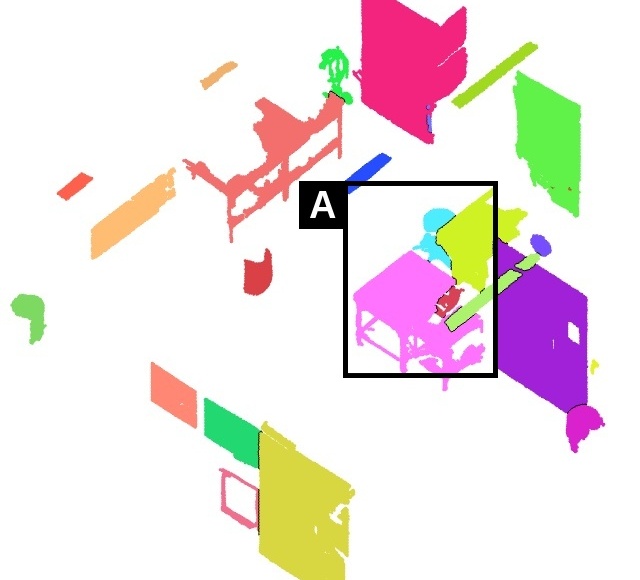}%
  \includegraphics[draft]{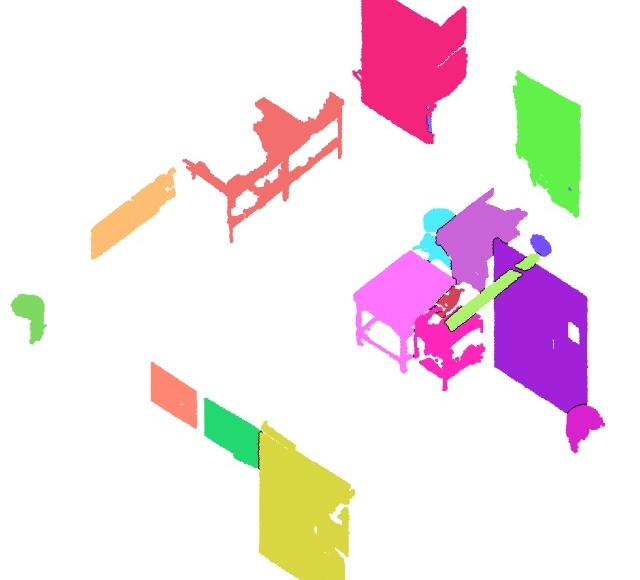}%
  \includegraphics[draft]{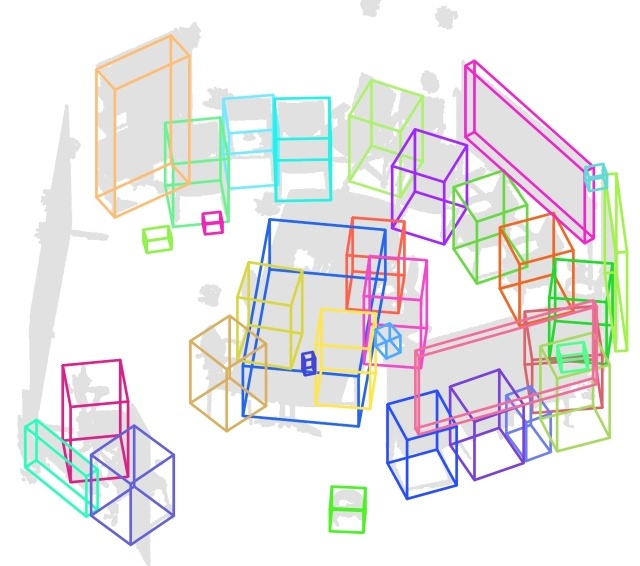}%
  \includegraphics[draft]{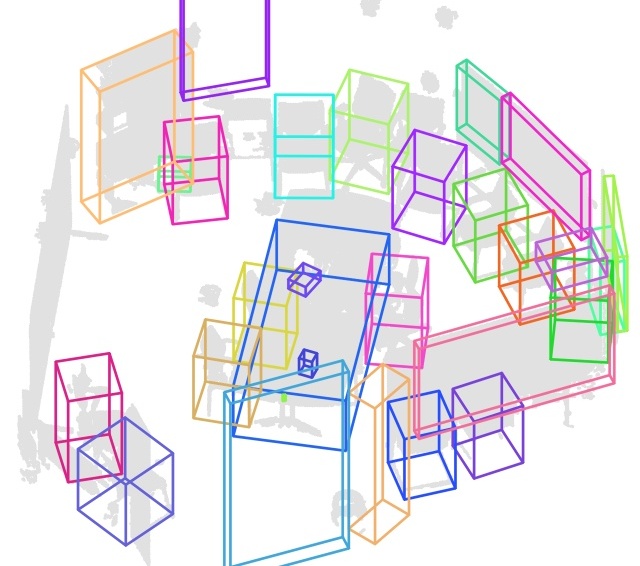}%
  \includegraphics[draft]{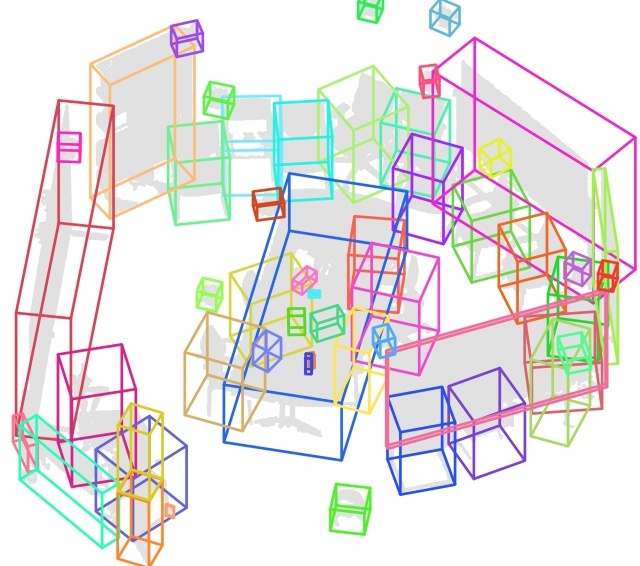}%
  \includegraphics[draft]{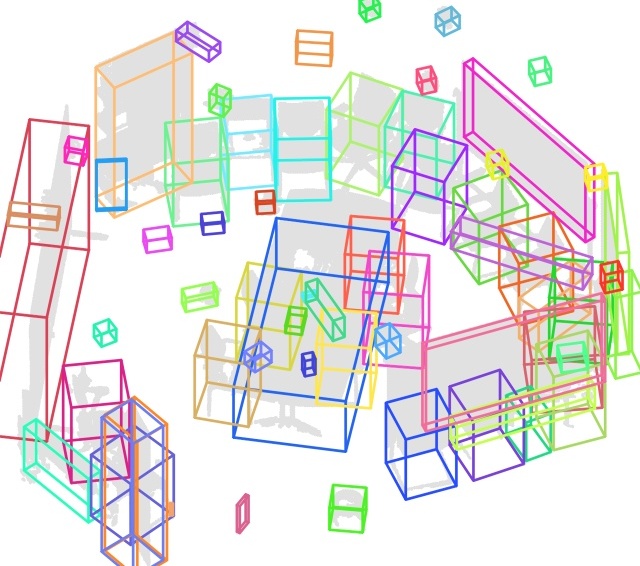}%
  \includegraphics[draft]{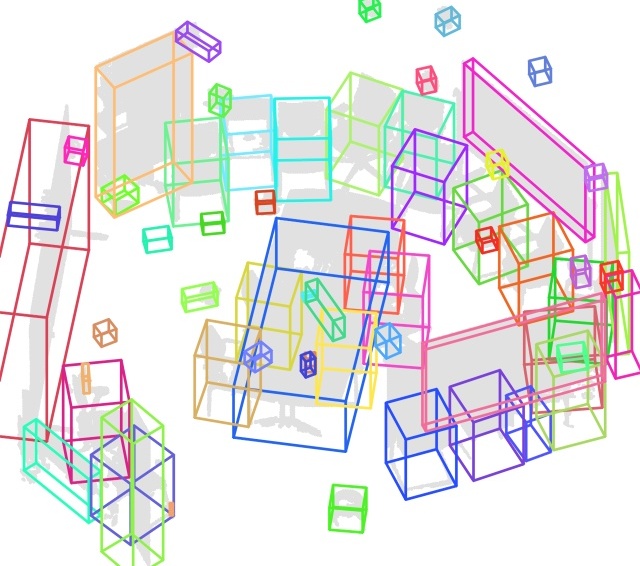}%
  \includegraphics[draft]{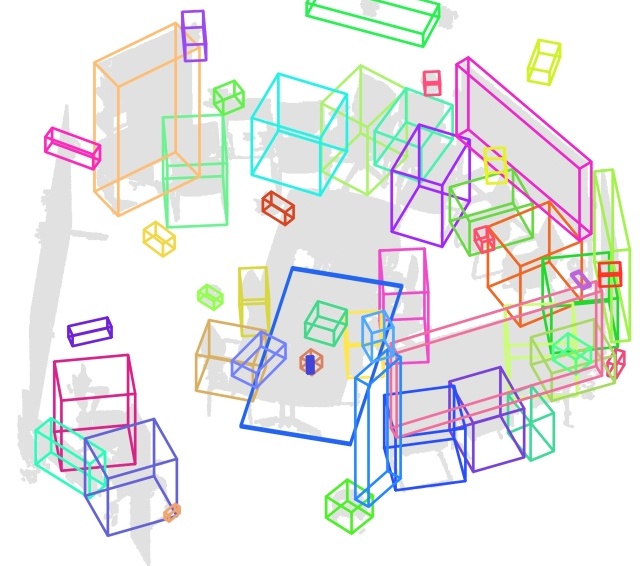}%
  \includegraphics[draft]{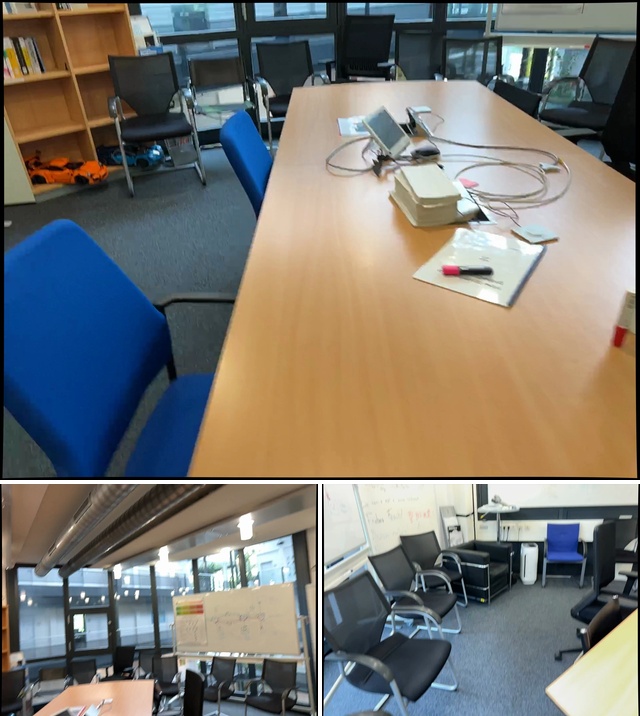}%
  \includegraphics[draft]{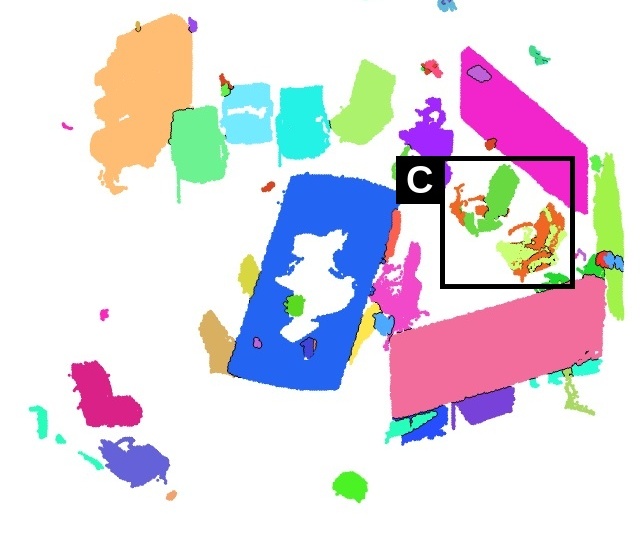}%
  \includegraphics[draft]{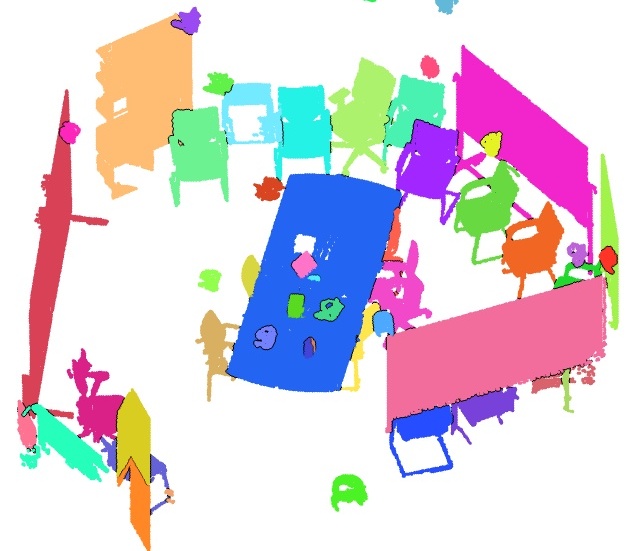}%
  \includegraphics[draft]{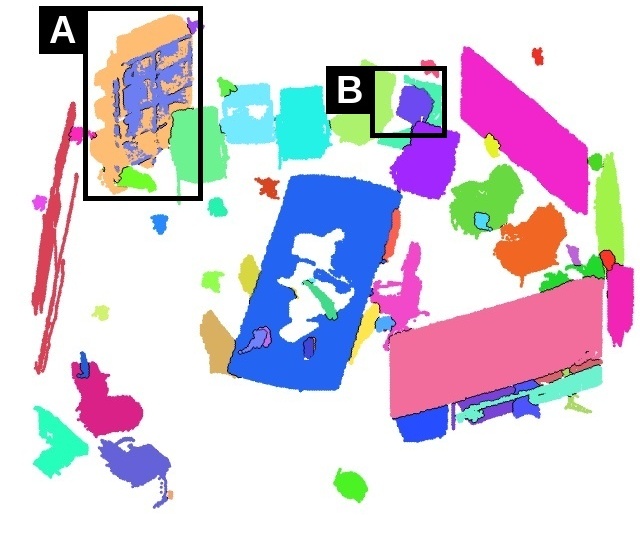}%
  \includegraphics[draft]{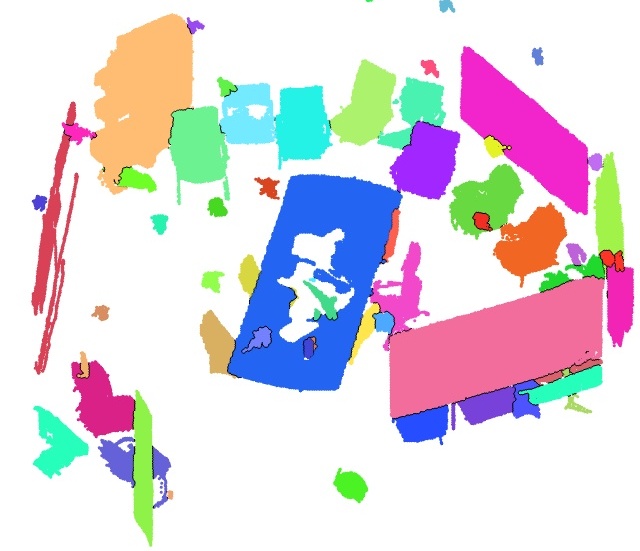}%
  \includegraphics[draft]{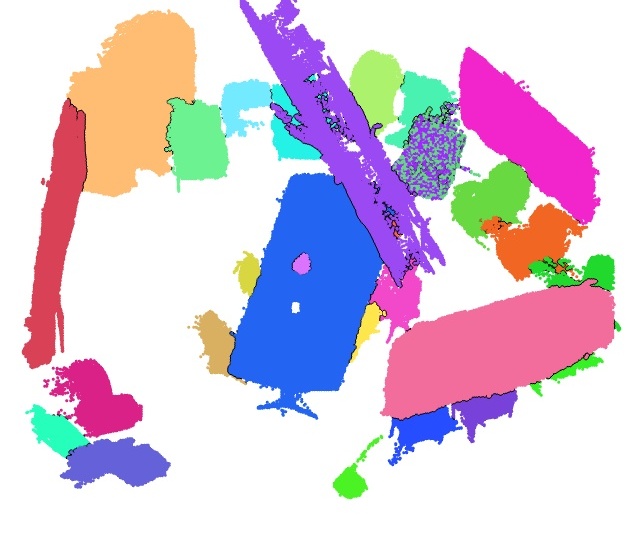}%
}\endgroup

%% file: supp/testset.tex
\section{Evaluation Details}
\label{sec:supp_testset}

\subsection{ScanNet++ and ScanNet}
\label{sec:supp_snpp-sn}

\noindent\textbf{Test Sequences.} Because running all baselines on thousands of scenes is computationally expensive and querying GPT-6 Astra~\cite{openai_gpt6_astra_2026} incurs high API costs, we evaluate on 100 sequences sampled randomly from the official validation splits of the two datasets (50 scenes each). We use the RGB frames of their iPhone (ScanNet++) and iPad (ScanNet) captures as inputs. We extract frames at 3\,fps and feed them into our 3D reconstruction pipeline (Sec.~\ref{sec:supp_3drecon}).

\noindent\textbf{Vocabulary.} ScanNet++~\cite{yeshwanth2023scannet++} and ScanNet~\cite{dai2017scannet,rozenberszki2022scannet200} provide 100 and 200 semantic labels. Many of them are synonyms, \eg `trash bin' and `trash can', or have a parent-child relation, \eg `arm chair' and `chair'. Some are ambiguous. `keyboard' could mean a piano keyboard or a computer keyboard, but both datasets only label the latter. With such labels as queries, it is hard for an open-vocabulary method to answer the exact labeled objects. So we build one unified vocabulary for both datasets. First, we merge synonyms into union classes. Second, we rephrase ambiguous words to match how the datasets annotate them, \eg `sink' to `sink basin'. Last, we leave out classes that are nearly uncountable and often annotated as one merged instance, \eg `clothes' and `books'. The final vocabulary has 59 classes. It covers about 1.2k of the 2.0k annotated instances in our 50 ScanNet scenes, and about 2.2k of the 5.3k in our 50 ScanNet++ scenes. We list the 59 target classes with their raw labels in Tab.~\ref{tab:alias1}, and the raw classes we exclude in Tab.~\ref{tab:alias2}. Sec.~\ref{sec:supp_baseline} describes how we query baselines with these classes.

\noindent\textbf{Missing Annotations.} The manual annotations of ScanNet and ScanNet++ are not exhaustive. Some objects of our target classes are not labeled, such as keyboards on desks or pictures on walls. A method that finds such an object is penalized with a false positive. We analyze how this affects the comparison in Sec.~\ref{sec:supp_annotproblem}.

\subsection{Hypersim}
\label{sec:supp_hypersim}

\noindent\textbf{Test Sequence.} We build our test set from the official test split. For each scene, we concatenate all of its trajectories into one sequence. Many Hypersim trajectories are rendered with their principal points far from the image center. The baselines~\cite{li2025iggt,qu2026segvggt,yang2026mapdet3d,cao2026vggtdet} and our 3D reconstruction are all built on geometry transformers~\cite{wang2026vggtomega,wang2026pi3,wang2025vggt}, which assume a centered principal point and cannot represent such cameras. We therefore keep only trajectories whose principal point is within one pixel of the image center. Two scenes, ai\_005\_001 and ai\_022\_001, contain thousands of chair observations in large halls. Processing them becomes intractable for most methods. For example, GPT-6 Astra~\cite{openai_gpt6_astra_2026} times out, and the end-to-end methods~\cite{li2025iggt,qu2026segvggt,yang2026mapdet3d,cao2026vggtdet,zust2025panst3r} recall only very few of the chairs. We leave both scenes out, so that they do not dominate the score. This leaves 23 scenes with 476 annotated instances.

\noindent\textbf{Vocabulary.} Hypersim labels every instance with one of the 40 NYU classes. We leave out the structural classes wall, floor, ceiling, door and window. We also leave out classes that are hard to count or have no clear meaning, such as books, `otherprop', `otherfurniture' and `otherstructure'. Next, we merge classes that look alike and are easily confused. For example, `desk' and `night stand' are merged into `table', `dresser' into `cabinet', and `blinds' into `curtain'. When we query an open-vocabulary method with a merged class, the query also names its members, \eg `table (desk or nightstand)'. Hypersim also annotates some objects as several parts. A `toilet', for example, is split into its `bowl', `seat', `lid' and `tank', so we merge touching toilet parts into one object. Some instances are a pile of separate objects that share one id, such as a row of chairs. We drop every instance that falls apart into two or more separate pieces in 3D. Finally, masks with at most 200 pixels are not counted as ground truth, since they are mostly tiny slivers far from the camera. The final vocabulary has 23 classes, and 19 of them appear in our test set. We list the 23 classes with their NYU labels, and the labels we exclude, in Tab.~\ref{tab:alias_hypersim}. Sec.~\ref{sec:supp_baseline} describes how each baseline is queried with these classes.

\subsection{Infinigen Nature}
\label{sec:supp_infnatural}

\noindent We generate the outdoor test set with Infinigen Nature~\cite{infinigen2023infinite}. Animals are the target objects, and we place them in three landscapes, forest, plain and river. We build a fixed set of $8$ animal types, three birds, three herbivores and two carnivores. For each landscape, we define two variations of how the animal types are selected. (i) In the single-category variation, one animal type is randomly sampled, and all animals of the scene are copies of it. (ii) In the multi-category variation, every one of the $8$ types appears at least once, and the remaining animals are drawn from them at random. Each variation has $4$ density levels with $8$, $16$, $32$ and $48$ animals. We pick a center on the terrain and sample the animals inside a disk around it with a minimum spacing of $2$\,m. The disk grows with the number of animals, from a radius of about $3.7$\,m for $8$ animals to $9$\,m for $48$.

\noindent\textbf{Test Sequence.} We generate $3 \text{ landscapes}\times2\text{ variations}\times4 \text{ density levels}=24$ scenes in total. The camera moves at a height of $1.6$\,m above the ground. Starting next to the animals, we visit them one after another, always going to the nearest unvisited animal. Around each animal we place up to $4$ viewpoints $1.5$\,m outside its extent, in four directions $90^\circ$ apart, and connect them with collision-free $A^*$ paths. The camera walks at $1$\,m/s and turns smoothly towards the animal it currently visits. It uses a wide field of view of about $100^\circ\times84^\circ$ at $640\times480$ pixels.
We render each sequence at 2\,fps, together with its depth maps and instance masks. The vocabulary has a single class, animal. It covers every animal category. The 24 scenes contain 624 animals in total.

\subsection{Evaluation Metrics}
\label{sec:supp_protocol}
\subsubsection{Multi-view Identity Association}
\noindent\textbf{Setup.} For Tab.~\ref{tab:identity}, every method receives the same ground-truth 2D masks of the keyframes. We drop masks with fewer than 256 pixels on the 518-pixel-wide grid of Pi3X, since they are mostly specks. The masks of one class in one scene form one graph, and each mask is one node. Two masks match if they show the same ground-truth instance. We use a random half of the scenes of each test set (25, 25, 12 and 12 scenes) and the same geometry as in the downstream evaluation.

\noindent\textbf{Pairwise Metrics.} The pairwise metrics judge the affinities. A method decides for every pair of masks in a graph whether they show the same object. For our method, a pair matches when its predicted edge cost is positive, $c_{e}>0$. MaskClustering, OnlineAnySeg and MASA update their affinities after every merge, so for them a pair matches when its two masks end up in the same final cluster. We count true positives, false positives and false negatives over all pairs of all graphs of a test set, and compute precision, recall and $\text{F}_1$ from these counts.

\noindent\textbf{BCubed Metrics.} BCubed F1~\cite{bagga1998bcube} is a standard clustering evaluation metric widely used in information retrieval, topic clustering, and some related computer vision tasks~\cite{wang2019linkage,yang2020clusterface,yang2019faceaffinity}. It scores every mask from its own point of view. For a mask $k$, let $C(k)$ be the set of masks assigned to the same cluster as $k$, and $G(k)$ the set of masks of its ground-truth instance. Both sets contain $k$ itself. The BCubed precision and recall of mask $k$ are
\begin{align}
    \text{B}^3\text{P}(k) = \frac{|C(k)\cap G(k)|}{|C(k)|}, \qquad
    \text{B}^3\text{R}(k) = \frac{|C(k)\cap G(k)|}{|G(k)|}.
\end{align}
BCubed precision measures cluster purity by asking how many masks in $k$'s cluster share the $k$'s identity. BCubed recall measures cluster completeness by asking how many masks of $k$'s object are in $k$'s cluster. We average both over all mask nodes of a test set to calculate dataset-level BCubed precision ($\text{B}^3\text{P}$) and BCubed recall ($\text{B}^3\text{R}$).  $\text{B}^3\text{F}_1$ is the harmonic mean of the two averages. A mask on which a method abstains forms its own singleton cluster. Splitting a cluster consisting of $n$ nodes into $n$ singletons achieves 100\% $\text{B}^3\text{P}$ but only $1/n$ $\text{B}^3\text{R}$. In sum, a low $\text{B}^3\text{P}$ means over-merging, and a low $\text{B}^3\text{R}$ means over-splitting or dropped masks.

\subsubsection{3D Instance Segmentation and Bounding Box}
\label{sec:supp_downstream_eval_protocol}
\noindent\textbf{Coordinate Frame Alignment.} Since we use estimated geometry to unproject predicted objects into 3D (Sec.~\ref{sec:supp_proxyest}), we need to align the estimated geometry with the GT geometry in a shared coordinate frame. We estimate one $\text{Sim}(3)$ transform per scene with the Umeyama algorithm~\cite{umeyama1991least}, between the estimated and the ground-truth camera centers of the input keyframes, and use the $\text{Sim}(3)$ to transform the estimated 3D instance point clouds into the ground-truth frame.

\noindent\textbf{Ground-Truth Point Clouds.} We only evaluate the surfaces that the input frames observe. For ScanNet and ScanNet++, we render the annotated mesh at the keyframes. For each target instance $G_i$, we unproject the rendered depth at all pixels that see the instance. For Hypersim and InfNature, we unproject the ground-truth (GT) depth at the pixels of the ground-truth instance masks in the same way.

\noindent\textbf{F-score between Point Clouds.} We compare a ground-truth instance point cloud $G_i$ with a predicted one $P_j$ by their F-score at a distance threshold $\tau$~\cite{Knapitsch2017tandt,eth3d}. Lifted points are much denser on surfaces that are seen in many views or from close by. So we first downsample both point clouds on a grid of size $\tau/2$ and keep the centroid of each occupied cell. With $e(x, Y)=\min_{y\in Y}\lVert x-y\rVert_2$, we compute
\begin{align}
    \text{Prec}_{ij} &= \frac{1}{|P_j|}\sum_{p\in P_j}\mathbb{I}[e(p, G_i)<\tau], \\
    \text{Rec}_{ij} &= \frac{1}{|G_i|}\sum_{g\in G_i}\mathbb{I}[e(g, P_j)<\tau], \\
    \text{F}_{ij} &= \frac{2\,\text{Prec}_{ij} \cdot \text{Rec}_{ij}}{\text{Prec}_{ij} + \text{Rec}_{ij}}.
\end{align}
We set $\tau=5$\,cm indoors and $\tau=10$\,cm on InfNature, where the scenes are much larger. Precision tells how much of the prediction lies on the instance. Recall tells how much of the instance the prediction covers.

\noindent\textbf{3D Bounding Boxes.} The ground-truth box of an instance is the minimal gravity-aligned box with a yaw angle that encloses the whole object, not only the part that the input frames see. On ScanNet and ScanNet++, we fit it to the annotated mesh of the instance, and on Hypersim and InfNature to surface samples of the whole instance. Predicted boxes are built in the frame of the estimated geometry (Sec.~\ref{sec:supp_proxyest}), whose up axis comes from GeoCalib~\cite{veicht2024geocalib}, and then moved into the ground-truth frame with the same $\text{Sim}(3)$. We compare boxes by their 3D IoU.

\noindent\textbf{Average Precision (AP).} We pool the predictions of all scenes and classes of a test set and rank them by their score. We visit the predictions in this order. Each prediction may only match a ground-truth object of its own class and scene. It takes the unmatched ground-truth object with the highest F-score (for point evaluation) or 3D IoU (for bounding box evaluation), if this metric is above the threshold. Otherwise it is a false positive. So a duplicate of an already matched object is a false positive, as in the ScanNet benchmark. Predictions with equal scores form a single point on the precision-recall curve, so the order within a tie cannot raise the AP. The AP is the area under the interpolated precision-recall curve. We report AP$_{25}$ at a threshold of $0.25$, and mAP averaged over the thresholds $0.05$ to $0.50$ in steps of $0.05$. Dataset-level AP weighs every object equally. Following~\cite{dave2021evaluating}, we compute AP at the dataset level instead of meaning over classes, because several classes of our test sets have only one or two objects, and a single object would then move the AP of its class between 0 and 100.

\noindent\textbf{Void Regions.} Some ground-truth surfaces of ScanNet and ScanNet++ are not annotated or anonymized and hence marked as void. Following their original evaluation protocols, we do not count objects landing on those surfaces as false positives. Specifically, for each lifted point, we look up the ground-truth surface at its pixel in the rendered mesh. A downsampled point is void if most of the lifted points in its cell see void. An unmatched prediction with more than half of its points in void does not count as a false positive. Note that the majority of unannotated objects (Sec.~\ref{sec:supp_annotproblem}) in ScanNet do not land on void regions and thus are still penalized as false positives.

\noindent\textbf{Confidence Scores.} For methods~\cite{zust2025panst3r,qu2026segvggt,yang2026mapdet3d,cao2026vggtdet,boxer2026,xia2026fire3d} that output confidence scores, we rank their predictions by their scores, as described in Sec.~\ref{sec:supp_baseline}. Our method and other baselines~\cite{tang2025onlineanyseg, yan2024maskclustering,zhao2026mv3dis,li2025iggt,openai_gpt6_astra_2026} output no confidence. For them, we use the number of 2D masks of an instance, divided by the number of input frames.

%% file: supp/baselines.tex
\section{Baselines}
\label{sec:supp_baseline}

All baselines receive the same keyframes as our method, and some of them subsample these further to save memory. Methods that need geometry receive the same estimated geometry as our method (Sec.~\ref{sec:supp_3drecon}). Every method that outputs instance masks or points is lifted and boxed with our post-processing (Sec.~\ref{sec:supp_proxyest}), and only VGGT-Det, Map-Det3D and Boxer predict boxes of their own.

\subsection{End-to-End Models}

IGGT, Fire3D and Map-Det3D predict class-agnostic instances, and SegVGGT, PanSt3R and VGGT-Det, run with their ScanNet vocabularies, have no animal class for InfNature. Following the adaptation suggested in IGGT~\cite{li2025iggt}, we label these instances with a vision-language model. We use open-source Gemma 4 31B~\cite{gemmateam2026gemma4technicalreport}, the same model as for our 2D detection, with greedy decoding and without thinking mode, which did not help but was much slower. For each instance, we outline it with a green contour in up to $9$ uniformly sampled views, tile them into one image, and ask whether the outlined object is one of the queried classes or none of them. We show the prompt in Tab.~\ref{tab:prompt_gemma_cls}.

\noindent\textbf{IGGT.} We use the released checkpoint of IGGT~\cite{li2025iggt} and its part-feature head. IGGT only works well with a handful of views, and its paper uses $8$ to $10$. We sample $16$ frames uniformly from the keyframes and run a single forward pass, since none of the sliding-window merging strategies we tried beats it. Following its native implementation, we smooth the part features with a kNN average over the lifted 3D points ($k=20$) and cluster them with HDBSCAN (eps $0.06$, min.\ samples $10$, min.\ cluster size $150$) on every $4$-th pixel. IGGT gives no confidence, so we rank its instances by the number of keyframes in which they have a mask.

\noindent\textbf{SegVGGT.} We use SegVGGT's~\cite{qu2026segvggt} checkpoint trained on ScanNet200. For each of its $400$ instance queries, the decoder predicts a mask over all views and a distribution over the 198 native classes. We binarize the masks at $0.4$, define a query's mask confidence as the mean sigmoid score over its positive pixels, and drop queries with at most $200$ mask pixels, as in its native setting.

For classes inside its native vocabulary, SegVGGT's own classification head works much better than labeling its objects with a VLM, so we use it directly. We map the native classes to our 59 target classes with the aliases in Tab.~\ref{tab:alias1}, and on Hypersim to the 23 classes in Tab.~\ref{tab:alias_hypersim} through the NYU40 labels released with ScanNet. The score of a query for a target class is the summed probability of all native classes mapped to it, multiplied by the query's mask confidence, so one query can yield several instances, as in its native decoding. Probability on native classes without a target class (Tab.~\ref{tab:alias2}) is discarded without renormalization. We keep the 600 highest-scoring (query, class) pairs, as in its native setting, and rank them by this score.

On InfNature, every query is a candidate for the Gemma 4 labeling, scored by its total class probability times its mask confidence. Since SegVGGT degrades considerably outdoors, most of its 600 candidates per scene are invalid, and labeling all of them would be too slow. Therefore, we only label and evaluate the candidates with a score above $0.3$.

\noindent\textbf{PanSt3R.} We use the 512-resolution v2 checkpoint of PanSt3R~\cite{zust2025panst3r} with its default post-processing. As in its paper, it processes $50$ keyframes jointly and decodes the remaining frames one by one against this memory, so all frames get consistent instance ids.

PanSt3R classifies each segment with a text-conditioned head. Following its paper, we run it with the full ScanNet200 vocabulary and map the most likely class of each segment to our target classes as for SegVGGT. Segments of classes outside our target set (Tab.~\ref{tab:alias2}) still claim their pixels, but we never output them. We rank its segments by their class probability times their mean mask confidence, as in its own decoder. On InfNature, every segment is a candidate for the Gemma 4 labeling.

\noindent\textbf{Fire3D.} We use the released perception model of Fire3D~\cite{xia2026fire3d}, which extracts DINOv3 features for a point cloud and predicts an instance id for every point. We feed it our estimated points, sampled on the stride-$16$ grid of the DINOv3 patches and wall-aligned as in its released setting. We keep its default thresholds and drop instances whose box exceeds $0.6$ of the scene diagonal, which are room-scale false positives. We rank its instances by its own confidence.

Fire3D outputs one point per $16\times16$ patch. We evaluate these sparse points directly, since upsampling them to masks creates blocky borders, and our protocol also downsamples prediction and ground truth to a grid of $\tau/2$ (Sec.~\ref{sec:supp_downstream_eval_protocol}). Its native box head only predicts isotropic cubes, so we box its instances with our post-processing.

\noindent\textbf{VGGT-Det.} We use the released ScanNet checkpoint of VGGT-Det~\cite{cao2026vggtdet}. Its native test setting takes $81$ views, but all our keyframes, up to $144$ per scene, fit on one GPU, so we feed it every keyframe. Its released test pipeline reads the ground-truth pose of the first view, ScanNet's axis alignment, and the ground-truth scene scale. We replace them with our estimated geometry, taking the scale from the estimated points and the axis alignment from the dominant wall direction.

VGGT-Det classifies each of its $256$ queries into $18$ ScanNet classes. We map the classes to ours as for SegVGGT, summing the scores of native classes that share a target class. As a closed-vocabulary method, VGGT-Det can predict only $15$ of our $59$ classes on ScanNet and ScanNet++, and $12$ of the $23$ on Hypersim. We rank its boxes by predicted confidence scores. On InfNature, every box is a candidate for the Gemma 4 labeling, for which we draw the 2D box around the 3D points inside the 3D box.

\noindent\textbf{Map-Det3D.} We use the released checkpoint of Map-Det3D~\cite{yang2026mapdet3d} and stream it the keyframes in temporal order, with the intrinsics and metric poses of our estimated geometry. It detects boxes frame by frame and fuses them into tracks with its online memory, greedily matching each new box to a track at a 3D IoU above $0.25$. We keep all its native settings, including that boxes with a side shorter than $0.3\,$m are dropped. Without this limit, small objects split into many tracks and the precision collapses. Its tracker does not keep the 2D boxes, so for the Gemma 4 labeling we record the 2D box of every observation that joins a track and draw these boxes instead of contours. We rank the tracks by the score of their box.

\subsection{Proprietary VLM Pipeline}

\noindent\textbf{GPT-6 Astra.} We give GPT-6 Astra~\cite{openai_gpt6_astra_2026} the keyframes and all class names of the test set in one request. For each class, it returns a list of instances with one polygon in every frame where the instance is visible (Tab.~\ref{tab:prompt_astra}). We use medium reasoning effort and no external tools. When an answer reaches the limit of 128k output tokens before all classes are listed, we ask for the remaining classes in a second request with the same frames. This is needed in 2 of the 23 Hypersim scenes. In 4 of the 24 InfNature scenes the answer for animal is cut off, and we keep the instances listed in full. At the standard API price, GPT-6 Astra costs \$1.90, \$2.62, \$3.73 and \$4.45 per scene on ScanNet, ScanNet++, Hypersim and InfNature.

We fill each polygon and refine it with SAM3~\cite{carion2025sam3segmentconcepts}, prompted with the class name and the polygon's 2D box. We keep the candidate with the highest product of confidence and box IoU, and fall back to the filled polygon if SAM3 returns nothing or the IoU with the polygon is below $0.2$. GPT-6 Astra gives no confidence, so we rank its instances by their number of 2D masks divided by the number of keyframes, as for our method.

\subsection{Modular Methods}
\label{sec:supp_classagnostic}

The modular methods receive the same 2D proposals as our method, on the same estimated geometry, and differ from it only in how the proposals are associated. In the identity evaluation, all of them receive the ground-truth 2D masks instead. OnlineAnySeg and MaskClustering output clusters of masks, and for MV3DIS we derive them from its point segmentation (see below). We lift, label and box these clusters exactly as for our method. Masks that a method leaves out of every cluster yield no object, and they are singletons in the identity evaluation.

MASA, OnlineAnySeg, MaskClustering and MV3DIS are class-agnostic and handle all objects of a scene at once, so we run each of them once per scene on the masks of all classes, as in their papers. We then split every resulting cluster by the category labels of its masks. This split undoes every merge across two categories before the evaluation and never joins masks, so it can only help these methods.

\noindent\textbf{Boxer.} Boxer~\cite{boxer2026} lifts 2D boxes to 3D boxes and fuses them over time. We run its released BoxerNet on the tight 2D box of every 2D mask, together with the keyframe, its camera and its estimated points in our gravity-aligned frame. We then apply Boxer's native fusion with its default settings. It drops boxes with a confidence below $0.55$, groups the boxes of each class that overlap with a 3D IoU above $0.3$, drops groups with fewer than $4$ boxes, and averages each group into one box. We rank the fused boxes by their fused confidence. For the identity evaluation, we run BoxerNet on the tight box of every ground-truth 2D mask and cluster the masks with the grouping step of Boxer's fusion. Its default thresholds drop many boxes, which lowers its recall a lot, so in its favor we tune its IoU threshold on a subset of 32 ScanNet scenes to achieve a peak pairwise $\text{F}_1$ and $\text{B}^3\text{F}_1$.

\noindent\textbf{MASA.} MASA~\cite{li2024masa} learns an appearance embedding and tracks objects online. We only use it in the identity evaluation, with its released ResNet-50 model and default tracker. We feed it the keyframes in temporal order, with the boxes of the ground-truth 2D masks as detections. A track ends after $10$ keyframes without a match, so an object that the camera revisits later starts a new track. Each final track is one cluster.

\noindent\textbf{OnlineAnySeg.} We run OnlineAnySeg~\cite{tang2025onlineanyseg}'s released code with its published ScanNet configuration, but give it our masks and our estimated depth and cameras. Every keyframe is used as a segmented frame, and we raise its maximum depth from $5\,$m to $20\,$m so that larger scenes are not cut. OnlineAnySeg keeps a per-frame record of observed voxels on the GPU. At its default voxel size of $2.5\,$cm, this record would need $0.4$ to $9\,$TB on InfNature and more than $100\,$GB on five Hypersim scenes. We therefore use $25\,$cm voxels on InfNature and the finest size that fits in $40\,$GB, $5$ or $10\,$cm, on those five Hypersim scenes.

\noindent\textbf{MaskClustering.} MaskClustering~\cite{yan2024maskclustering} links two masks when their 3D points are seen inside a common mask in most of the other views that observe them, and merges linked masks iteratively. We run its released code with its published ScanNet configuration, using every keyframe as a frame. Instead of the ScanNet mesh, it receives the confident estimated points at a voxel size of $2\,$cm. It expects one mask per pixel in every frame, so where our masks overlap, we paint the larger masks first and the smaller ones on top.

\label{sec:supp_mv3dis}
\noindent\textbf{MV3DIS.} MV3DIS~\cite{zhao2026mv3dis} segments a 3D point cloud rather than the masks, so we leave MV3DIS out of the identity evaluation. It grows instances from superpoints, using how consistently two superpoints fall into the same 2D mask across views. We run its released code with its default parameters. Instead of using the ground-truth mesh, it receives the confident estimated points at $2\,$cm, as for MaskClustering, with superpoints from the same graph segmentation that ScanNet applies to its meshes.

MV3DIS assigns an instance to every point but not to the masks. We give each mask the instance that holds most of its lifted points, and then lift the masks with our pipeline, so that only the grouping differs from the other modular methods. This adaptation gives much stronger results than the native point segmentation of MV3DIS, with a point AP$_{25}$ of 46.6, 58.5 and 42.2 instead of 37.5, 41.1 and 20.0 on ScanNet, ScanNet++ and Hypersim.

%% file: supp/futuredirection.tex
\section{Limitations and Future Directions}
\label{sec:supp_limit-future}
We analyze our method's limitations in detail and discuss potential improvement for future work.

\subsection{Scaling with Stronger Upstream 2D Proposals}
\label{sec:supp_limit-future2d}

Although combining Gemma 4 and SAM 3 produces accurate 2D proposals in most scenes, it can still miss objects in heavily cluttered regions or under-segment adjacent instances. Because our framework operates purely on pre-extracted 2D masks, it neither filters out false proposals nor recovers missed detections; consequently, upstream 2D errors propagate directly into the final 3D instance segmentation. For example, in Fig.~\ref{fig:supp_vis_sn_2} (inset A), our method recovers fewer wall-mounted photos than GPT-6 Astra because Gemma 4 misses several of them in 2D. Similarly, in Fig.~\ref{fig:supp_vis_pp_3}, our method produces overlapping 3D point segments for a row of touching desks because Gemma 4 occasionally merges neighboring desks in a single 2D proposal. When such an under-segmented 2D proposal is assigned to one desk's cluster, back-projecting it incorporates 3D points from the neighboring desk, causing the resulting 3D instances to overlap.

Because our association is decoupled from the detector, a direct remedy is to pair it with stronger 2D proposals as foundation models advance. Sec.~\ref{sec:supp_ablate_downstream} shows that identity-agnostic 2D boxes from GPT-6 Astra already raise our point mAP without any retraining (Tab.~\ref{tab:ablation_downstream}). With these proposals, our method also outperforms GPT-6 Astra prompted end-to-end for identity-consistent masks (Tab.~\ref{tab:downstream_ap_merged}) on all four test sets, at a $30\%$ lower API cost.

\subsection{Enhancing Robustness to Severe Reconstruction Collapse}

As shown in our ablations, 3D geometry is the main cue for multi-view identity association (Sec.~\ref{sec:supp_ablate}). \modelname{} is robust to moderate geometric noise, as its accuracy barely changes on the coarse feed-forward geometry, and bundle adjustment mainly improves the alignment of the lifted points (Sec.~\ref{sec:supp_ablate_downstream}).
However, in extreme scenarios such as disjoint views with no spatial overlap or abrupt, large viewpoint changes where state-of-the-art 3D reconstruction collapses, geometric cues become fully unusable and our identity association fails accordingly. Exploring stronger appearance-based fallbacks or semantic scene priors to bridge disconnected view graphs is a promising direction for future work.

\subsection{Point-Level Refinement for High-fidelity Object Reconstruction}
\label{sec:supp_limit_point}
Our framework focuses on cross-view identity association rather than fine-grained 3D shape reconstruction. Currently, we obtain 3D instances by back-projecting 2D mask pixels using estimated depth, discarding low-confidence depth estimates, and applying a simple cross-view check step (Sec.~\ref{sec:supp_proxyest}) to prune boundary pixels and suppress background bleeding. However, as illustrated in Fig.~\ref{fig:supp_vis_hs_3}, even when object identities are accurately recovered, the lifted point clouds still suffer from noisy geometric boundaries caused by depth estimation errors and capture only visible surface points rather than complete object geometry. Similarly, in outdoor environments (Fig.~\ref{fig:supp_vis_nat_3}), a few mid-air geometric floaters can persist as spurious ghost objects.

MaskClustering~\cite{yan2024maskclustering} directly drops entire 2D masks with low-confidence depth estimation or insufficient covisibility to yield a cleaner instance segmentation. However, this rule also misses many valid objects. A better remedy is to train an additional head that can disambiguate valid object surface points from noisy geometry floaters.

Additionally, a promising future direction is to feed our identity-consistent multi-view 2D masks into object-level 3D generative models such as SAM 3D Objects~\cite{Chen_2026_SAM3D}, MV-SAM3D~\cite{li2026mvsam3d}, and ShapeR~\cite{siddiqui2026shaper}. Using our extracted 3D object map as an object-centric geometric scaffold allows these generative models to reconstruct individual, complete meshes without duplicating or omitting scene objects, yielding a high-fidelity, decomposable 3D scene representation.

\subsection{Calibrating Object Predictions}

Unlike end-to-end 3D detectors~\cite{qu2026segvggt,cao2026vggtdet,zust2025panst3r,yang2026mapdet3d}, our modular framework does not output a per-object confidence score, since \modelname{} only predicts pairwise affinities between proposals. Therefore, we currently rank predictions using their 2D observation count as a proxy. However, observation count alone cannot distinguish valid sparsely observed objects from low-confidence clusters or single-view false positives. As calibrated confidence scores still have practical value, a natural extension is to train a lightweight scoring head on top of \modelname{} that aggregates cluster-level features and affinity structure to predict per-object confidence.

\subsection{Extending to Dynamic Scenes}

Our current \modelname{} is limited to matching 2D observations in static 3D environments, as dynamic scenes and moving objects were excluded from our training data. However, the architecture can be naturally adapted to dynamic environments by replacing static 3D point maps with dynamic geometry and dense point tracks estimated by recent 4D reconstruction models~\cite{wang2026vggtomega,Lai_2026_CVPR,xiao2025spatialtracker}. Moreover, the remaining components of our modular framework, specifically frame-level 2D proposals and minimum-cost multicut clustering, transfer seamlessly to dynamic sequences without structural changes. Building on this formulation, we plan to extend our framework toward 4D object mapping and dynamic object-centric representation in future work.

%% file: tabs/alias.tex
\begin{table*}[p]
    \scriptsize
    \centering
    \caption{\textbf{Vocabulary mapping for ScanNet and ScanNet++.} We map the raw labels of these two test sets to 59 classes to alleviate their semantic ambiguity. See more details in Sec.~\ref{sec:supp_snpp-sn}.}\label{tab:alias1}
    \setlength{\tabcolsep}{3pt}
    \renewcommand{\arraystretch}{0.96}  %
    \begin{tabular}{p{0.025\textwidth} p{0.14\textwidth} p{0.32\textwidth} p{0.46\textwidth}}
    \toprule \# & Class & ScanNet~\cite{dai2017scannet} labels & ScanNet++~\cite{yeshwanth2023scannet++} labels \\ \midrule
    1 & chair & armchair, bench, chair, folded chair, office chair, ottoman, seat, stool & armchair, bench, chair, footrest, footstool, office chair, ottoman, piano bench, seat, step stool, stepstool, stool \\
    2 & sofa & couch, sofa chair & couch, sofa, sofa chair \\
    3 & table & coffee table, desk, dining table, end table, ironing board, nightstand, stand, table, tv stand & coffee table, desk, dining table, end table, folded table, foosball table, ironing board, nightstand, ping pong table, podium, pool table, round table, side table, stand, table, tv stand, workbench \\
    4 & bed & bed & air mattress, bed, loft bed \\
    5 & closet or wardrobe & bathroom cabinet, cabinet, closet, dresser, file cabinet, kitchen cabinet, wardrobe & bathroom cabinet, cabinet, closet, dresser, file cabinet, kitchen cabinet, wardrobe \\
    6 & bookshelf & bookshelf & bookshelf \\
    7 & counter & bar, bathroom counter, bathroom vanity, counter, kitchen counter & bar, bathroom counter, counter, kitchen counter, kitchen island \\
    8 & door & bathroom stall door, closet door, door, shower door & door, garage door, shower door, sliding door \\
    9 & curtain & curtain, shower curtain & curtain, shower curtain \\
    10 & mirror & mirror & mirror, wall mirror \\
    11 & picture & picture, poster, sign & map, painting, photo, picture, poster, sign, wall hanging \\
    12 & writing board or bulletin board & blackboard, board, bulletin board, whiteboard & blackboard, board, bulletin board, whiteboard \\
    13 & radiator or heater & radiator & boiler, heater, radiator, water heater \\
    14 & lamp & ceiling light, lamp, light & ceiling lamp, ceiling light, chandelier, desk lamp, lamp, light, night lamp, studio light, table lamp, wall lamp \\
    15 & piano & keyboard piano, piano & keyboard piano, piano \\
    16 & sink & sink & sink, washbasin \\
    17 & toilet & toilet & toilet, urinal \\
    18 & bathtub & bathtub & bathtub \\
    19 & shower & shower & shower \\
    20 & refrigerator & mini fridge, refrigerator & mini fridge, refrigerator \\
    21 & microwave or oven & microwave, oven, stove, toaster, toaster oven & microwave, microwave oven, oven, stove, stovetop, toaster, toaster oven \\
    22 & dishwasher & dishwasher & dishwasher \\
    23 & range hood & range hood & exhaust hood, range hood \\
    24 & coffee maker & coffee kettle, coffee maker & coffee maker, kettle, teapot \\
    25 & dish rack & dish rack & dish rack \\
    26 & tray & tray & tray \\
    27 & cup or bottle & bottle, cup, laundry detergent, water bottle, water pitcher & bottle, coffee mug, cup, glass, jar, laundry detergent, lotion bottle, mug, pitcher, shampoo bottle, soap bottle, spray bottle, thermos, water bottle, water pitcher \\
    28 & towel & towel & hand towel, towel, washcloth \\
    29 & paper towel dispenser & paper towel dispenser, toilet paper dispenser & paper towel dispenser, toilet paper dispenser \\
    30 & plunger & plunger & plunger \\
    31 & TV screen or monitor & monitor, tv & display, monitor, screen, tv \\
    32 & computer tower & computer tower & computer tower, pc tower \\
    33 & computer keyboard & keyboard & keyboard \\
    34 & computer mouse & mouse & computer mouse, mouse \\
    35 & laptop & laptop & laptop \\
    36 & printer & copier, printer & copier, printer, scanner \\
    37 & phone & telephone & phone, telephone \\
    38 & speaker & speaker & speaker \\
    39 & light switch & light switch & light switch \\
    40 & fan & fan & ceiling fan, fan \\
    41 & clock & alarm clock, clock & alarm clock, clock \\
    42 & paper cutter & paper cutter & paper cutter \\
    43 & hair dryer & hair dryer & hair dryer \\
    44 & vacuum cleaner & vacuum cleaner & vacuum cleaner \\
    45 & tissue box & tissue box & tissue box \\
    46 & pillow & cushion, pillow & cushion, pillow \\
    47 & blanket & blanket & blanket \\
    48 & bag or backpack & backpack, bag, paper bag, purse & backpack, bag, cosmetic bag, duffel bag, food bag, laundry bag, messenger bag, paper bag, purse, shopping bag \\
    49 & suitcase & suitcase & briefcase, suitcase, trunk \\
    50 & container (box or bin or basket or bucket) & basket, bin, box, bucket, container, crate, laundry basket, laundry hamper, recycling bin, storage bin, storage container, trash bin, trash can & basket, bin, box, bucket, cardboard, container, crate, laundry basket, laundry hamper, plastic bin, plastic container, storage bin, storage box, storage container, trash bag, trash bin, trash can, tupperware \\
    51 & plant & plant, potted plant & plant, potted plant \\
    52 & person & person &  \\
    53 & hat & hat & hat \\
    54 & ball & ball & ball \\
    55 & dumbbell & dumbbell & dumbbell \\
    56 & guitar & guitar & acoustic guitar, electric guitar, guitar \\
    57 & bicycle & bicycle & bicycle \\
    58 & cart & cart & cart \\
    59 & broom & broom & broom \\
    \bottomrule
    \end{tabular}
    \end{table*}

    \begin{table*}[!tp]
    \footnotesize
    \centering
    \caption{\textbf{Excluded classes of ScanNet and ScanNet++.} We do not evaluate these classes, since they are barely countable or lack high-quality annotations. See more details in Sec.~\ref{sec:supp_snpp-sn}.}\label{tab:alias2}
    \renewcommand{\arraystretch}{1.3}  %
    \begin{tabular}{p{0.15\textwidth} p{0.80\textwidth}}
    \toprule Dataset & Excluded labels \\ \midrule
    ScanNet & bathroom stall, blinds, book, bowl, calendar, candle, case of water bottles, cd case, ceiling, closet rod, closet wall, clothes, clothes dryer, coat rack, column, decoration, divider, doorframe, dustpan, fire alarm, fire extinguisher, fireplace, floor, furniture, guitar case, handicap bar, headphones, jacket, ladder, ledge, luggage, machine, mailbox, mat, mattress, music stand, object, paper, paper towel roll, pillar, pipe, plate, power outlet, power strip, projector, projector screen, rack, rail, scale, shelf, shoe, shower curtain rod, shower floor, shower head, shower wall, soap dish, soap dispenser, stair rail, stairs, storage organizer, structure, stuffed animal, toilet paper, toilet paper holder, toilet seat cover dispenser, tube, vent, wall, washing machine, water cooler, window, windowsill \\
    ScanNet++ & air vent, binder, blind rail, blinds, book, bowl, ceiling, cloth, clothes hanger, coat hanger, cutting board, doorframe, electrical duct, exhaust fan, file folder, floor, headphones, jacket, marker, pan, paper, paper towel, pipe, plant pot, pot, power strip, rack, shelf, shoe rack, shoes, shower wall, slippers, smoke detector, soap dispenser, socket, stapler, storage cabinet, tap, toilet brush, toilet paper, wall, whiteboard eraser, window, window frame, windowsill \\
    \bottomrule
    \end{tabular}
    \end{table*}

    \begin{table*}[!tp]
    \footnotesize
    \centering
    \caption{\textbf{Vocabulary mapping for Hypersim.} Hypersim labels every instance with one of the 40 NYU classes. We map them into 23 classes and exclude the rest from evaluation. Classes marked with $^*$ do not appear in our 23 test scenes. See more details in Sec.~\ref{sec:supp_hypersim}.}\label{tab:alias_hypersim}
    \setlength{\tabcolsep}{4pt}
    \renewcommand{\arraystretch}{1.3}  %
    \begin{tabular}{@{}p{0.15\textwidth} p{0.82\textwidth}@{}}
    \toprule Class & Hypersim~\cite{roberts2021hypersim} (NYU40) labels \\ \midrule
    cabinet & cabinet, dresser \\
    table & table, desk, night stand \\
    curtain or blinds & curtain, blinds \\
    20 other classes & bed, chair, sofa, picture, pillow, mirror, floor mat, clothes, refrigerator, television, paper, towel, shower curtain$^*$, box, whiteboard$^*$, toilet$^*$, sink, lamp, bathtub, bag$^*$, each mapped to itself \\ \midrule
    Excluded & wall, floor, ceiling, door, window, books, bookshelf, shelves, counter, person, otherstructure, otherfurniture, otherprop \\
    \bottomrule
    \end{tabular}
    \end{table*}

%% file: tabs/prompt-gemma-cls.tex
\begin{table*}[!tp]
    \footnotesize
    \centering
    \caption{\textbf{Prompt for labeling class-agnostic instances with Gemma 4.} One request per instance. The text follows a single image that tiles up to $9$ views of the instance in three columns, with the instance outlined by a green contour in each view. The list contains the $C$ query classes of the test set, \eg the 59 classes of Tab.~\ref{tab:alias1} on ScanNet and ScanNet++. Instances labeled ``unknown'' are dropped.}\label{tab:prompt_gemma_cls}
    \fbox{\parbox{0.96\textwidth}{
    The provided image contains multi-view observations of a single object, with the object framed by a green contour in each view.\\[0.4em]
    Classify the object within the green contour into one of the following categories: \textbf{[class name 1], [class name 2], \ldots, [class name C]}.\\[0.4em]
    If it does not belong to any of these categories, output ``unknown''.\\[0.4em]
    If the green contour covers only a fragment of an object (e.g., a small part of it) while other large parts of the same object are visible outside the contour (a typical over-segmentation), output ``unknown''.\\[0.4em]
    Respond with only a single word that exactly matches one of the provided category names or ``unknown''.
    }}
\end{table*}

%% file: tabs/prompt-astra.tex
\begin{table*}[!tp]
    \footnotesize
    \centering
    \caption{\textbf{Prompt of GPT-6 Astra~\cite{openai_gpt6_astra_2026}.} One request per scene. The frames follow the text, each preceded by its label ``Frame $i$:'' and sent as an image. $N$ is the number of keyframes of the scene, and the list contains the $C$ query classes of the test set. The answer is constrained to a JSON schema in which the category is one of the listed class names.}\label{tab:prompt_astra}
    \fbox{\parbox{0.96\textwidth}{
    You are segmenting every object instance of an indoor scene across a video.\\[0.4em]
    You are given \textbf{$N$} frames of one continuous walkthrough video, each preceded by its label ``Frame $\langle i\rangle$''. Frame numbers are not consecutive; they index the video's keyframes. Together the frames cover the whole scene.\\[0.4em]
    \textbf{TASK}\\
    Find every individual physical instance of the categories listed below that is visible in any frame, and segment it in EVERY frame in which it is visible. Only use these categories (spelled exactly as given):\\
    \textbf{- [class name 1]}\\
    \textbf{- [class name 2]}\\
    \textbf{\ldots}\\
    \textbf{- [class name C]}\\[0.4em]
    \textbf{Identity rules:}
    \begin{itemize}\setlength\itemsep{0pt}\setlength\topsep{0pt}
        \item The same physical object usually appears in many frames: report it ONCE, as one instance, with one mask per frame it is visible in. Never split one object into several instances.
        \item Two different objects of the same category are always two separate instances, even when they look identical. Use the surrounding scene (what is next to the object, where it is in the room) to keep track of which is which as the camera moves.
    \end{itemize}
    \textbf{Output format:} the answer is grouped by category. List every category above exactly once, in the order given, as \texttt{\{"category": <category>, "instances": [...]\}}; use an empty instances list for a category with no visible instance. For each instance give:
    \begin{enumerate}\setlength\itemsep{0pt}\setlength\topsep{0pt}
        \item \texttt{"instance\_id"}: an integer, unique within its category (0, 1, 2, \ldots).
        \item \texttt{"masks"}: one mask for EVERY frame in which the instance is visible, including frames where it is small, partly occluded or cut off by the image border; skip only frames where it is not visible at all. Each mask is \texttt{\{"frame": <frame number>, "polygon": [[x, y], ...]\}}: a closed polygon of at most \textbf{12} vertices tracing the object's visible outline in that frame (only the visible part). Image coordinates are integers normalized to 0..\textbf{1000} on both axes: x from the left edge (0) to the right edge (\textbf{1000}), y from the top edge (0) to the bottom edge (\textbf{1000}), whatever the image's pixel size. Only use frame numbers that you were shown, and at most one mask per instance per frame.
    \end{enumerate}
    Output only the JSON object that matches the required schema, listing every instance you found.
    }}
\end{table*}